\documentclass[twoside]{article}
\usepackage[preprint]{aistats2027}

\usepackage{array}
\usepackage{makecell}
\usepackage{float,xcolor,todonotes}
\usepackage{mathtools}
\usepackage{amsmath, amssymb, natbib, graphicx, url}
\usepackage{algorithm,algorithmic}
\usepackage{booktabs}
\usepackage{dsfont,enumitem}
\usepackage{footnote}
\usepackage{caption}
\usepackage{subcaption}
\usepackage{tikz}
\usepackage{circuitikz}
\usepackage{tcolorbox}
\usepackage{hyperref}
\definecolor{Bleu}{HTML}{20bd89}
\definecolor{Red}{HTML}{f14e0c}
\hypersetup{colorlinks,citecolor=Bleu,linkcolor=Red}

\newcommand{\real}{\mathbb{R}}
\newcommand{\E}{\mathbb{E}}
\newcommand{\bx}{\mathbf{x}}
\newcommand{\by}{\mathbf{y}}
\newcommand{\bnu}{\ensuremath{\boldsymbol{\nu}}}

\newcommand{\bz}{\mathbf{z}}

\newcommand{\arms}{K}

\newcommand \model {\ensuremath{\bnu}}

\newcommand \defn {\mathrel{\triangleq}}

\DeclareMathOperator*{\argmax}{arg\,max}
\DeclareMathOperator*{\argmin}{arg\,min}

\newcommand \expect {\mathop{\mbox{\ensuremath{\mathbb{E}}}}\nolimits}
\newcommand \Var {\mathop{\mbox{\ensuremath{\mathbb{V}}}}\nolimits}
\newcommand \prob {\mathop{\mbox{\ensuremath{\mathbb{P}}}}\nolimits}

\newcommand \norm[1]{\left\|#1\right\|}

\newcommand \ind[1] {\mathds{1}\left\{#1\right\}}
\newcommand \KL[2] {\mathrm{KL}\left( #1 ~\middle\|~ #2\right)}

\newcommand{\eps}{\epsilon}

\newcommand{\simp}{\Delta_K}

\newcommand{\seop}{S$\epsilon$OP}

\usepackage{amsthm}
\newtheorem{theorem}{Theorem}
\newtheorem{corollary}{Corollary}
\newtheorem{lemma}{Lemma}
\newtheorem{proposition}{Proposition}
\newtheorem{definition}{Definition}
\newtheorem{remark}{Remark}

\newtheorem{assumption}{Assumption}
\newtheorem{fact}{Fact}

\makeatletter
\newtheorem*{rep@theorem}{\rep@title}
\newcommand{\newreptheorem}[2]{%
	\newenvironment{rep#1}[1]{%
		\def\rep@title{\textbf{#2} \ref{##1}}%
		\begin{rep@theorem}}%
		{\end{rep@theorem}}}
\makeatother
\newreptheorem{theorem}{Theorem}
\newreptheorem{lemma}{Lemma}
\newreptheorem{proposition}{Proposition}
\newreptheorem{assumption}{Assumption}
\newreptheorem{corollary}{Corollary}
\newreptheorem{definition}{Definition}

\DeclareRobustCommand{\bigO}{\text{\usefont{OMS}{cmsy}{m}{n}O}}
\allowdisplaybreaks%
\newif\ifdoublecol
\doublecoltrue

\usepackage[nohints]{minitoc}

\usepackage{mathrsfs}
\DeclareRobustCommand{\bigO}{%
  \text{\usefont{OMS}{cmsy}{m}{n}O}%
}

\usepackage{tikz}
\usetikzlibrary{automata}
\usetikzlibrary{bayesnet, arrows, calc, shapes, backgrounds,arrows,decorations.pathmorphing,fit,positioning}
\tikzset{
   container/.style = {rectangle, rounded corners, draw=yellow, dashed,
fit=#1, inner sep=6mm, node contents={}},
circle-label/.style = {circle, draw}
        }
\tikzset{box/.style={draw, diamond, thick, text centered, minimum height=0.5cm, minimum width=1cm, text width=0.9cm}}
\tikzset{line/.style={draw, thick, -latex'}}
\allowdisplaybreaks

\newcommand{\framework}{{\color{blue}\ensuremath{\mathsf{PRUNE}}}}

\newcommand{\cJ}{\mathcal{J}}
\newcommand{\Jp}{\cJ_{\bp}}
\newcommand{\sint}{\mathring{\Delta}_K}
\newcommand{\costmat}{B}

\usepackage{bm}

\newcommand{\simplex}{\triangle_{K}}

\newcommand{\cC}{\mathcal{C}}
\newcommand{\cU}{\mathcal{U}}
\newcommand{\cV}{\mathcal{V}}
\newcommand{\cE}{\mathcal{E}}

\newcommand{\eqdef}{ := }

\newcommand{\blambda}{\ensuremath{\boldsymbol{\lambda}}}
\newcommand{\pol}{\ensuremath{\boldsymbol{\pi}}}
\newcommand{\bmu}{\ensuremath{\boldsymbol{\mu}}}
\newcommand{\btheta}{\ensuremath{\boldsymbol{\theta}}}

\newcommand{\bomega}{\ensuremath{\boldsymbol{\omega}}}
\newcommand{\identity}{\mathbf{I}}
\newcommand{\sumk}{\sum_{a=1}^K}
\renewcommand{\ln}{\log}

\newcommand{\bpi}{\boldsymbol{\pi}}

\newcommand{\opt}{\boldsymbol{p}^{\star}}
\newcommand{\phat}{\hat{\boldsymbol{p}}}
\newcommand{\cL}{\mathcal{L}}
\newcommand{\reals}{\mathbb{R}}

\newcommand{\cD}{\mathcal{D}}
\newcommand{\altcorrect}{\ensuremath{\Lambda(\bnu)}}

\newcommand{\bp}{\boldsymbol{p}}
\newcommand{\cF}{\mathcal{F}}

\newcommand{\bu}{\boldsymbol{u}}
\newcommand{\bv}{\boldsymbol{v}}

\newcommand{\correctset}{\Pi(\bnu,\epsilon)}
\newcommand{\altepsp}{\Lambda(\bnu,\bp,\epsilon)}
\newcommand{\altepspr}{\Lambda^{r} (\bnu,\bp,\epsilon)}
\newcommand{\altepspc}{\Lambda^{c} (\bnu,\bp,\epsilon)}

\newcommand{\altepspcj}{\Lambda^c (\bnu,\bp,\epsilon,j)}
\newcommand{\altepsprq}{\Lambda^r (\bnu,\bp,\epsilon,\bq)}
\newcommand{\cl}[1]{\mathrm{cl}(#1)}
\newcommand{\cA}{\mathcal{A}}
\newcommand{\cN}{\mathcal{N}}
\newcommand{\bq}{\boldsymbol{q}}

\newcommand{\bc}{\mathbf{c}}
\newcommand{\bxi}{\ensuremath{\mathbf{\xi}}}
\newcommand{\bgamma}{\ensuremath{\boldsymbol{\gamma}}}
\newcommand{\bX}{\mathbb{X}}

\newcommand{\cX}{\mathcal{X}}
\newcommand{\dlin}{d_{\rm lin}}
\newcommand{\vomega}{V(\bomega)}

\newcommand{\subdiff}{H_F(\bomega,r, \bp)}

\newcommand{\bh}{\mathbf{h}}

\newcommand{\cG}{\mathcal{G}}
\newcommand{\htundbar}{\underbar{h}(T)}
\newcommand{\cP}{\mathcal{P}}

\newcommand{\Fstar}{F^{\star}}                 %
\newcommand{\bg}{\boldsymbol{g}}
\newcommand{\Grid}{G_{\eta}}                   %
\newcommand{\pbar}{\bar{\bp}}                  %
\newcommand{\kapeta}{\kappa_{\eta}}            %
\newcommand{\Tstareta}{T^{\star}_{\eta}}       %
\newcommand{\Cev}[1]{\mathcal{C}_{#1}}         %
\newcommand{\Mset}{\mathcal{M}_{\eta}}          %
\newcommand{\Wev}{\mathcal{W}}                 %

\newif\ifdoublecol
\doublecolfalse
\newif\iflinear
\linearfalse

\begin{document}
\runningtitle{Safely Optimal Policy Identification}

\runningauthor{ Das, Azize, Basu}

\onecolumn 
\aistatstitle{Safely Optimal: Pure Exploration in Bandits\\ with Unknown Linear Constraints}
\aistatsauthor{ Udvas Das \And Achraf Azize \And  Debabrota Basu }

\aistatsaddress{ Univ. Lille, Inria, CNRS, \\Centrale Lille, UMR 9189 – \\CRIStAL F-59000 Lille, France \And  Toulouse School of Economics,\\ University of Toulouse Capitole,\\ Toulouse,  France (TSE) \And Univ. Lille, Inria, CNRS, \\Centrale Lille, UMR 9189 – \\CRIStAL F-59000 Lille, France}

\begin{abstract}
In sequential decision-making tasks, such as adaptive clinical trials, we aim to identify a reward-maximising policy over possible decisions while abiding by safety and resource constraints, which might not be known \textit{a priori}.
We study these problems in terms of identifying a safe and optimal policy with a fixed confidence level in the multi-armed bandit setting, where pulling each arm yields correlated, noisy reward and cost signals.  
First, we characterise the statistical instability of exactly identifying the safely optimal policy.
Then, we derive information-theoretic lower bounds for identifying a safe and $\epsilon$-optimal policy for unstructured and linear bandits with multiple linear constraints. These results significantly extend the existing lower bound on identifying the unique best arm under a single constraint. 
Next, we design a lower-bound-driven algorithmic framework, PRUNE, that plugs in the sequentially estimated reward and cost means in the lower bound, and solves it for sampling and stopping with safely optimal recommendations.
Finally, we prove that PRUNE is $\delta$-correct and, for unstructured Gaussian bandits with unknown linear constraints, asymptotically optimal up to the discretisation of its answer set: its expected stopping time matches the lower bound of a grid of answers of mesh $\eta$, which converges to the lower bound as $\eta\to0$, without assuming a unique easiest answer. 
\end{abstract}

\setcounter{parttocdepth}{2}
\parttoc %
\tableofcontents %

\section{\MakeUppercase{Introduction}}
Sequential decision making under uncertainty is a central problem across science, economics, and engineering. 
Stochastic multi-armed bandits~\citep{lattimore_szepesvari_2020} offer a clean formalisation of this problem, where at every round an agent pulls one of $K$ decisions (called arms), receives a noisy reward,
and must balance gathering information (\emph{exploration}) against acting with it (\emph{exploitation}). 
For the fixed-confidence \emph{pure exploration} (or \emph{best-arm identification}, in brief BAI) tasks, the agent collects evidence by strategically pulling the arms and stops as soon as it can certify the validity of its recommended policy being a reward-maximising policy (or arm) with a pre-decided confidence level $1-\delta$~\citep{even06,bubeck2009pure,kaufmann2016complexity}. 

\textbf{Motivation.}
In many consequential applications, the reward-maximising arm is not a valid recommendation on its own. The agent must ultimately commit to a \emph{policy}, i.e., a distribution over
arms, that simultaneously optimises reward \emph{and} satisfies operational constraints. 
For example, in an \textit{adaptive clinical trial}~\citep{amani2019linear,
thomas2015high}, we test different dosage levels, each corresponding to an individual arm, with incoming patients to recommend a certified and efficacy-maximising treatment policy. This policy maps patients to doses while keeping the \emph{average toxicity} below a statutory threshold. 
The toxicity coefficients are \textit{unknown a priori}. They need to be estimated from noisy side-effect measurements that are \textit{correlated} with the efficacy signal, as applying a dosage simultaneously reveals information about both benefit and harm. 
Crucially, the answer the clinician aims to certify is a policy $\bp \in \simplex$ satisfying
$\costmat\bp \leq 0$, where $\costmat$ is the unknown mean cost (toxicity) matrix. Analogous problems appear in \textit{energy dispatch}~\citep{pacchiano2020stochastic, bui2024critical,kumari2021reinforcement}, where a grid operator must commit to an allocation policy that has to
respect supply, capacity, and fairness limits, and in \textit{portfolio construction}~\citep{li2024cardinality,
wang2025risk} with linear budget and risk constraints. In all of these problems, the agent plays arms to finally identify a
policy that is simultaneously \textit{safe} (feasible under the true constraints) and
\textit{optimal} (best achievable reward).

\setlength{\textfloatsep}{4pt}
\begin{figure*}[t!]
    \centering
    \begin{minipage}{0.32\textwidth}
    \centering
       \includegraphics[width=\textwidth]{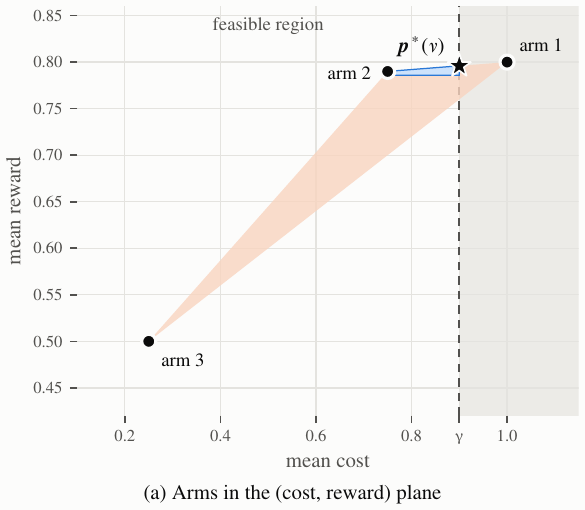} 
    \end{minipage}\hfill
    \begin{minipage}{0.32\textwidth}
    \centering
       \includegraphics[width=\textwidth]{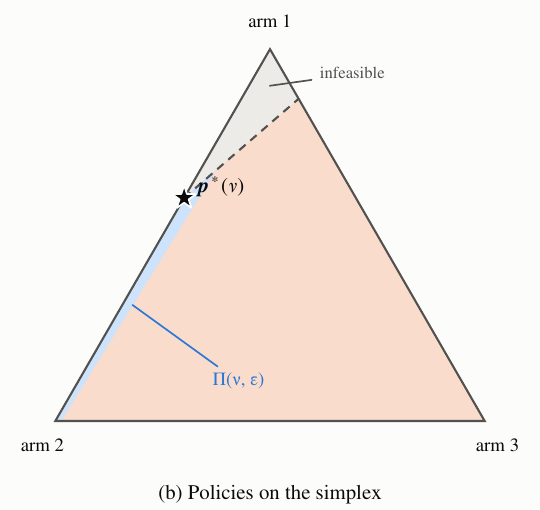} 
    \end{minipage}\hfill
    \begin{minipage}{0.32\textwidth}
    \centering
       \includegraphics[width=\textwidth]{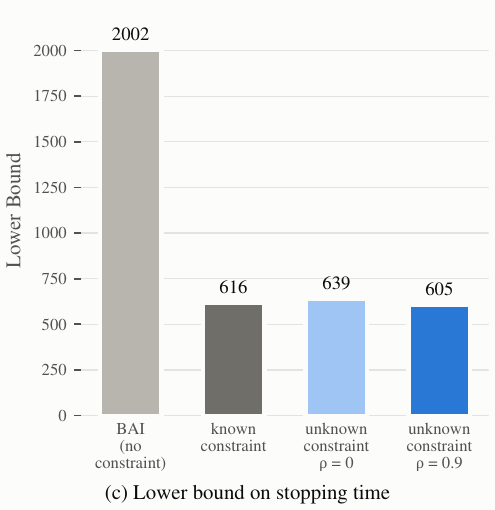} 
    \end{minipage}%
    \caption{(a) A 3-arm bandit instance $\bnu$ with mean rewards $\bmu=[0.80, 0.79, 0.50]$, and expected costs $(1.00, 0.75, 0.25)$ with threshold $\gamma= 0.9$, i.e.\ the single constraint row $\costmat=(0.10,-0.15,-0.65)$; (b) Equivalent simplex representation of (a); (c) Lower bound comparison of unconstrained (exact) BAI, $\epsilon$-optimal pure exploration with known constraints~\citep{carlsson2024pure}, and $\epsilon$-optimal safe pure exploration under unknown constraints with uncorrelated reward-cost and correlated reward-cost (Pearson correlation coefficient $\rho = 0.9$). We fix $\epsilon=0.01$ and $\delta=0.01$.}\label{fig:intro}%
\end{figure*} 

\textbf{Related Work.} Though a rich line of work studies regret minimisation while respecting safety or resource budgets during learning~\citep{pacchiano2020stochastic,pacchiano2024contextual,gangrade2024safe}, including bandits with knapsacks~\citep{10.1145/3164539,10.1145/2600057.2602844,NIPS2016_f3144cef,pmlr-v49-agrawal16,10.1145/3557045} and conservative bandits~\citep{wu2016conservative,kazerouni2017conservative}, pure exploration with fixed confidence demands a different algorithm design. Safe exploration~\citep{Camilleri22,lindner2022interactively} and feasible-arm identification~\citep{katz2018feasible,katz2019top} do not identify an optimal policy among the feasible ones. Our answer rule builds on pure exploration with multiple~\citep{Degenne2019PureEW,jourdan2022choosing} and infinitely many~\citep{poiani2025pure} correct answers.

\textit{Known Constraints.} \cite{carlsson2024pure} study the safely-optimal policy identification problem with \textit{known} constraints $\costmat$. They derive the corresponding lower bound, and leverage it to design two asymptotically optimal algorithms by extending the techniques of~\citet{pmlr-v49-garivier16a} and~\cite{degenne2019nonasymptotic}. We address their open problem of \textit{deriving the lower bound and designing an optimal algorithm when $\costmat$ is unknown and estimated from data}: we derive the lower bound, and our algorithm is optimal up to the discretisation of its answer set. 

\emph{Unknown Constraints.} \citet{lardy2025constrained} study fixed-confidence BAI with a
\emph{single} unknown constraint.
They design an asymptotically optimal algorithm enabled by a lower bound. In their setting, the optimal policy is only an arm (arm 2 in Figure~\ref{fig:intro}).  {They expected that handling $d > 1$ unknown constraints would incur a computational cost exponential in $d$. Each round of our algorithm costs time polynomial in $d$, given an oracle for an inner minimisation (Appendix~\ref{app:complexity}).}
Complementarily, in the absence of a lower bound for multiple unknown constraints, \citet{das2024learning} propose a Lagrangian relaxation of the lower bound for known constraints, and use it for algorithm design. Their approach inflates the sample complexity by the condition number of $\costmat$-- \textit{a price that we avoid by deriving and solving the exact lower bound}.

\emph{Feasibility Testing.}  \citet{gangrade2024testing} study feasibility testing of a linear program $\costmat\bz \leq 0$. They derive a $B$-dependent lower bound and design efficient algorithms. We underline that \textit{identifying the
safely-optimal policy is a strictly harder problem}. It requires certifying both feasibility \emph{and} optimality, and inherits a similar instability as feasibility testing when the optimal policy is close to the constrained boundary.

\citet{carlsson2024pure} argues that the presence of linear constraints might make a problem \textit{harder or easier} depending on the geometry it induces. Fig~\ref{fig:intro} demonstrates a similar phenomenon where solving the unconstrained BAI problem is more than $3\times$ harder than solving pure exploration with/without knowing the constraints. Furthermore, while under independent reward-cost feedback, solving pure exploration with unknown constraints is strictly more difficult, \textit{high positive correlation} ($\rho=0.9$) between the reward-cost feedback pair might make the problem easier to solve. In this work, we explain these phenomena by studying
\begin{center}
    \textit{What is the fundamental hardness of identifying the safely-optimal policy with unknown linear constraints, and how to design a statistically and computationally efficient algorithm to achieve this limit?}
\end{center}
\textbf{Our contributions} span in the following three axes.

\textbf{1. Novel information-theoretic lower bounds.} First, we show that if a bandit instance has \textbf{at least one} tight constraint at the true safely-optimal policy $\opt(\bnu)$, identifying it, is statistically intractable for any $\delta$-correct algorithm (Lemma~\ref{lem:stat_instability}). %
Thus, we explore a natural relaxation of safely $\epsilon$-optimal identification.
We derive lower bounds on the expected stopping time of any $\delta$-correct algorithm for identifying an
$\epsilon$-optimal safe policy for both unstructured multi-armed bandits (Theorem~\ref{thm:lb_unstructured}) and linear bandits
(Theorem~\ref{thm:lb_lin}) with $d$ unknown linear constraints. Both bounds expose
a fundamental two-way trade-off: the agent must be able to distinguish the true bandit instance from a confusing one
that renders the recommended policy as infeasible, or one that reveals a superior alternative for optimality, with the coupling between reward and cost observations entering via joint covariance. 
 
\textbf{2. {Asymptotically $\eta$-optimal} and computationally efficient algorithm design.}
We propose \framework{} (Algorithm~\ref{alg:prune}) that combines {four} components. {First, a \emph{sticky answer rule} on a finite grid of candidate answers (Equation~\eqref{eq:answer_selection}).} Second, a \emph{Frank-Wolfe allocation
player} that plugs empirical reward-cost statistics into the lower
bound and optimises over the simplex, while ensuring convergence to the optimal allocation strategy {of the selected answer}. 
Third, novel \emph{Chernoff stopping rules}
for multivariate Gaussian (Lemma~\ref{lemm:stopping}) and linear bandit (Lemma~\ref{lemm:stopping_lin}) settings, ensuring that \framework~recommends a correct policy with probability at least $1-\delta$ once it stops. 
{Fourth, a \emph{recommendation rule} that outputs the selected answer at stopping time.} 
{We prove that \framework{} is $\delta$-correct and asymptotically $\eta$-optimal for unstructured Gaussian bandits. Its expected stopping time is at most $\Tstareta(\bnu,\eps)\log(1/\delta)(1+o(1))$, where $\Tstareta$ is the characteristic time of a grid of mesh $\eta$ and converges to the lower bound $T^\star(\bnu,\eps)$ as $\eta\to0$ (Theorem~\ref{thm:asymp_opt}). For linear bandits, we specify the algorithm and sketch how the analysis extends (Remark~\ref{rem:linear_extension}).} 
Apart from the answer rule on an $\eta$-granular grid, and given an oracle for the inner minimisation over the confusing policy, the per-round computation of \framework{} is \textit{polynomial} in $K$ and $d$. This addresses the concern of~\citet{lardy2025constrained} that handling $d$ unknown constraints would incur a cost exponential in $d$. Statistically, it improves over the condition-number-inflated sample complexity of
\citet{das2024learning}.
 
\textbf{3. Empirical efficiency.} Our experimental analysis (Section~\ref{sec:experiments}) demonstrates that \framework{} is more sample-efficient and more accurate than the existing baselines~\citep{das2024learning,lardy2025constrained} across synthetic bandit instances and an instance built from the IMDB-50K dataset.

\section{\MakeUppercase{Problem Formulation}}\label{sec:formulation}\vspace*{-.4em}
We formalise pure exploration under unknown linear constraints for unstructured bandits with independent arms and correlated reward-cost feedback signals.%

A bandit instance $\model$ consists of $K$ independent arms~\citep{lattimore_szepesvari_2020}. Each arm $a\in[K]$ represents a joint distribution over reward and cost $(P_a, C_a) \in \cP(\reals^{d+1})$.
Here, $P_a \in \cP(\reals)$ and $C_a \in \cP(\reals^d)$ denote the reward and $d$-dimensional cost distributions, respectively. 
Further, $\bmu \in \real^K$ is the mean rewards and $\costmat \in \real^{d \times K}$ denotes the mean costs, i.e. $\bmu_a \defn \expect_{R \sim P_a}[R] \in \real$ and the $a$-th column of $\costmat$ is $\costmat_a \defn \expect_{C \sim C_a}[C] \in \real^d$; $\costmat_j$ denotes the $j$-th row.
The goal is to identify the \textbf{unique}\footnote{{For exact identification (Lemma~\ref{lem:stat_instability} and Appendix~\ref{app:exact}), we assume that the linear program \eqref{eq:sop} has a unique solution. The relaxed problem of Section~\ref{sec:lb_epsilon}, which \framework{} solves, does not need this assumption.}} safely optimal policy \eqref{eq:sop} for the given instance:
\begin{align}\label{eq:sop}
    \bp^\star(\model) \defn \argmax_{\bp \in \Delta_K : \costmat \bp \leq  0} \bmu^{\top} \bp\,.\tag{SOP}
\end{align} 
Here, $\simplex$ is the probability simplex: $\bp_a$ denotes the probability of choosing arm \(a\), so $\bmu^{\top}\bp$ and $\costmat \bp$ are the policy’s expected reward and cost vector. Costs are expressed relative to their prescribed thresholds, making feasibility equivalent to $\costmat\bp\leq 0$. These constraints apply to the recommended policy; individual exploration pulls need not satisfy them.
When the \eqref{eq:sop} reduces to a pure strategy, i.e. a specific arm, this setting reduces to the constrained best-arm identification problem~\citep{lardy2025constrained} with $d$-constraints.
At each time $t \in \mathbb{N}$, an agent pulls an arm $A_t \in [K]$ according to a history-dependent sampling (or allocation) policy $\bomega_t \in \simplex$.
Pulling $A_t$ yields a scalar reward $R_t \sim P_{A_t}$ and a cost vector $C_t \sim C_{A_t}$, which are, given $A_t$, jointly conditionally independent of the observed history $H_{t-1} \defn \lbrace (A_s, R_s, C_s)\rbrace_{s=1}^{t-1}$. 
Here, $H_{t-1}$ denotes the history of arm pulls, rewards, and cost vectors generated by the sampling policies till $t$, and $\mathbb{P}_{\bnu, \pol}$ is marginal distribution of history.

\textbf{Goal: Efficiency and Correctness.} The goal is to design an algorithm that \textit{efficiently} samples different arms, and \textit{correctly} stops at time $\tau_{\delta}\in\mathbb{N}$ to recommend a policy $\phat$ that matches the \eqref{eq:sop} with probability at least $(1-\delta)$. 

\begin{definition}[$\delta$-correctness]
  A pure exploration algorithm $\bpi$ is \emph{$\delta$-correct} over a class $\mathcal{E}$
  of bandit instances if, for all $\bnu \in \mathcal{E}$,
  $\prob_{\bnu,\bpi}\!\left[\hat{\bp} \ne \opt(\bnu)\right] \le \delta.$
  Additionally, it is \emph{$\delta$-feasible} over $\mathcal{E}$ if,
  for all $\bnu \in \mathcal{E}$,
  $\prob_{\bnu,\bpi}\!\left[\costmat\hat{\bp} \not\le 0\right] \le \delta$.
  Here, $X \not\le 0 \Leftrightarrow \exists j : X_j > 0$.
\end{definition}

For brevity, the formalism of linear bandits, algorithm, and results are deferred to Appendix~\ref{app:lb_epsilon_lin} and~\ref{app:lin_algo}.

\section{\MakeUppercase{Fundamental Hardness of Identifying SOP}}\label{sec:lower_bounds}
The fundamental hardness of a fixed-confidence pure exploration is quantified by a lower bound on its expected stopping time, $\mathbb{E}_{\bnu}[\tau_{\delta}]$, to yield a $\delta$-correct recommendation of the true answer, i.e., the \eqref{eq:sop}. %
Here, we extend the generic lower bound of~\cite{pmlr-v49-garivier16a} for identifying \eqref{eq:sop}.

\begin{lemma}[Lower bound on expected stopping time]\label{lemma:lower_bound_correctness}
For any bandit model $\bnu = \{P_a , C_a\}_{a=1}^K$ and $\delta\in(0,1)$, expected stopping time of any $\delta$-correct pure exploration strategy to identify the unique  \eqref{eq:sop} satisfies, $\mathbb{E}_{\bnu}[\tau_{\delta}] \geq T^{\star}\left(\bnu\right) \log (1/(2.4 \delta))$, where $( T^{\star}\left(\bnu\right))^{-1} = $
\begin{align}\label{eq:exact_lb}
\sup_{\bomega\in\simplex}\inf_{\blambda\in \altcorrect} \sum_{a=1}^K \bomega_a \KL{P_a,C_a}{P'_a,C'_a}\,,
\end{align}
is called the inverse characteristic time. 
Here, $\Lambda (\bnu) \defn \{\blambda \defn (P'_a, C'_a)_{a \in [K]} \text{ s.t. } \bp^\star(\blambda) \neq \bp^\star(\bnu) \}$ is the set of alternative instances (Alt-set) from the same family of reward-cost distributions as $\bnu$ with a different \eqref{eq:sop}.
\end{lemma}

The lower bound further suggests that an agent should sample the arms according to the oracle allocation $\bomega^\star(\bnu)$ that attains the supremum in Equation~\eqref{eq:exact_lb}, in order to achieve a small stopping time. This drives our algorithm design.

\subsection{{Instability of Exact Identification}}

While aiming to solve Equation~\eqref{eq:exact_lb}, we observe that one can always find an alternative instance consisting of constraint means $\costmat'$, which are infinitesimally close to the true constraints $\costmat$ while exhibiting a different \eqref{eq:sop}. Such Alt-instances can be constructed by changing any one of the tight constraints for $\opt(\bnu)$ by a small perturbation $\varepsilon>0$ to render $\opt(\bnu)$ as infeasible. This leads to instability in any $\delta$-correct algorithm for exact identification in this setting. The detailed proof is in Appendix~\ref{app:exact}.
\begin{lemma}[Statistical instability of exact identification]\label{lem:stat_instability}
      Let $\bnu$ have Gaussian costs $C_a \sim \mathcal{N}_d (\costmat_a, \sigma^2 \identity_d)$, independent of the rewards, and \textbf{at least one tight constraint} at the \eqref{eq:sop} $\opt(\bnu)$, i.e., $\exists j \in [d]$ such that $\sum_{a=1}^K \costmat_{j,a}\opt_a(\bnu) = 0$. Then, for every $\delta\in(0,1/2)$ and any cost perturbation $\varepsilon>0$, the expected stopping time of a $\delta$-correct policy satisfies $\mathbb{E}_{\bnu}[\tau_{\delta}] \geq \frac{2\sigma^2\mathrm{kl}(1- \delta, \delta)   }{\varepsilon^2}$. Thus, $ \mathbb{E}_{\bnu}[\tau_{\delta}] = \infty$. 
\end{lemma}
This result echoes the sample complexity lower bound for identifying feasibility of a linear program: whether there exists $\bx \in \reals^K$ such that $\costmat \bx \le 0$ or not~\citep{gangrade2024testing}. \citeauthor{gangrade2024testing} show that the complexity of this test scales as $\Gamma^{-2}$, where $\Gamma$ is the minimum slack of the constraints. Thus, even to check feasibility of a policy under linear constraints, we need the slack with respect to $\bp^*(\bnu)$ to be away from zero.
Identifying \eqref{eq:sop}, being a harder problem of identifying both feasible and optimal policy, exhibits similar instability. In a similar spirit, it is common in the regret minimisation literature for bandits with constraints to assume the existence of at least one safe arm with non-zero slack~\citep{pacchiano2020stochastic,pacchiano2024contextual} for obtaining tractable lower bounds and algorithms. Lemma~\ref{lem:stat_instability} provides an explanation. Note that \cite{lardy2025constrained} do not explicitly need this assumption as they aim to identify the safely optimal arm with a non-zero slack.

\subsection{{Lower Bound for Identifying Safely $\epsilon$-Optimal Policy}}\label{sec:lb_epsilon}

To make the safely-optimal identification tractable, we relax the problem and aim to identify an $\epsilon$-optimal and safe policy for bounded domains. \citet{das2024learning} resort to the same setting, but do not provide a formal justification for the relaxation.
\begin{definition}[\seop{} Set]\label{def:correct set}
The set of safely $\epsilon$-optimal policies is defined as
    $\correctset \defn \{ \bp \in\simplex \mid \bmu^{\top}\bp + \epsilon \geq V(\bnu) \wedge \costmat\bp \le \mathbf{0} \}$ for some $\epsilon > 0$, where $V(\bnu)\defn\max_{\bq\in\simplex:\costmat\bq\le\mathbf{0}}\bmu^\top\bq=\bmu^\top\opt(\bnu)$ is the optimal value of \eqref{eq:sop}.
\end{definition}
\begin{assumption}[Domains, Slater point, and reward-cost model]\label{assmp:constraint_matrix_and_mean}
     1. Reward and cost means lie in closed, bounded, {convex} domains, $\bmu \in \cD_{\bmu}$ and $\costmat \in \cD_{\costmat}$, {and the true instance $\bnu$ is an interior point of $(\cD_{\bmu},\cD_{\costmat})$}. Without loss of generality, $\|\costmat_j\|_2 \leq 1$ for all $j\in[d]$. 2. Reward and cost distributions jointly follow a $d+1$-parameter exponential family (Definition~\ref{def:exp_family}). 3. (Slater) Every instance $(\bmu',\costmat')$ of the domain admits $\bp_0\in\simplex$ with $\costmat'\bp_0<\mathbf{0}$. 4. (Non-degenerate domain) For every $\bp\in\simplex$, some instance of the domain does not have $\bp$ in its \seop{} set; and for all $\bp,\bq\in\simplex$ and $j\in[d]$, if some instance of the domain satisfies $\costmat'_j\bp\ge0$ (resp.\ ${\bmu'}^\top(\bq-\bp)\ge\epsilon$ and $\costmat'\bq\le\mathbf{0}$), then some instance of the domain satisfies it with the first inequality strict.
\end{assumption}\vspace*{-0.5em}
Assumption~\ref{assmp:constraint_matrix_and_mean}.3 makes the set of correct answers non-empty, with a non-empty slack interior, for every instance of the domain (Appendix~\ref{app:Reduction}). Assumption~\ref{assmp:constraint_matrix_and_mean}.4 ensures that every candidate policy has an alternative instance in the domain, and excludes domains whose boundary touches a constraint exactly; it holds, e.g., when the domain is large compared to the instance.
Thus, the modified aim of a pure exploration algorithm is to \textit{efficiently} sample the arms to collect reward-cost feedbacks to identify \textit{any one of the policies} in $\correctset$ with confidence level $(1-\delta)$. Accordingly, in the rest of the paper, an algorithm is \emph{$\delta$-correct} if $\prob_{\bnu,\bpi}[\tau_\delta<\infty,\ \hat\bp\notin\correctset]\le\delta$ for every instance $\bnu$ of the domain; since $\correctset$ only contains feasible policies, this implies $\delta$-feasibility. %
We observe that our set of correct answers i.e., $\correctset$ has infinitely many possible candidate policies. Thus, proving the new lower bound requires extending the lower bound of Lemma~\ref{lemma:lower_bound_correctness} with \citet{poiani2025pure}'s argument for infinitely many correct answers. 
We prove that the lower bound on expected stopping time for identifying a ``correct answer'' from the \seop{} set is $\liminf_{\delta\rightarrow 0}\frac{\mathbb{E}_{\bnu}[\tau_{\delta}]}{\log (1/\delta)} \geq T^{\star}\left(\bnu,\epsilon\right)$ with $(T^{\star}\left(\bnu,\epsilon\right))^{-1 } \defn $\vspace{-.5em}
\begin{align}\label{eq:charac_inverse_epsilon}
    \sup_{\substack{\bp\in\correctset\\\bomega \in \simp}} \inf\limits_{\blambda \in \altepsp}  \sum_{a =1}^K \bomega_a \KL{P_a ,C_a}{P'_a , C'_a}\,.
\end{align}
Here, the Alt-set $\altepsp$ consists of the bandit instances $\blambda \in (\cD_{\bmu},\cD_{\costmat})$ whose \seop{} set $\Pi(\blambda,\epsilon)$ does not contain the answer $\bp$. Specifically, $\altepsp \defn  \left\{ \blambda \defn (\bmu'_a, \costmat'_a)_{a \in [K]} : \bp \notin \Pi(\blambda,\epsilon) \right\}.$

Intuitively, the additional supremum with respect to $\bp$ captures the difficulty of identifying the \textit{easiest answer} out of the all the correct answers. We further show that, with this relaxation, the lower bound of Equation~\eqref{eq:charac_inverse_epsilon} can be reduced to a stable optimisation problem involving tractable but nested $\max$ and $\min$s.
\begin{theorem}[Lower bound on expected stopping time for unstructured bandits]\label{thm:lb_unstructured}
For a bandit instance $\bnu$ satisfying Assumption~\ref{assmp:constraint_matrix_and_mean}, any pure explorer that is $\delta$-correct for identifying a safely $\epsilon$-optimal policy, for every $\delta\in(0,1)$, satisfies
\begin{align*}
    \liminf_{\delta \rightarrow 0}\frac{\mathbb{E}_{\bnu}[\tau_{\delta}]}{\log (1/\delta)} \geq T^{\star}\left(\bnu,\epsilon\right),~~~
    T^{\star}\left(\bnu,\epsilon\right)^{-1}=\max_{\bp\in\correctset}\max_{\bomega\in\simplex} F(\bomega,\bp)\,,~~~
    F(\bomega,\bp)\defn\min\Big\{ D^r(\bnu, \epsilon, \bomega, \bp), D^c(\bnu, \bomega, \bp)\Big\}\,,
\end{align*}
where, with $\mathrm{KL}_a \defn \KL{\bmu_a,\costmat_a}{\bmu'_a,\costmat'_a}$,
\begin{align}\label{eq:charac_inv}
D^r(\bnu, \epsilon, \bomega, \bp) \defn \min_{\bq\in\simplex}\ \min_{\substack{\bmu'\in\cD_{\bmu}:\, \bmu'^{\top} (\bq-\bp) \geq \epsilon\\ \costmat'\in\cD_{\costmat}:\,\costmat'\bq \leq \mathbf{0}}}\ \sum_{a=1}^K \bomega_a \mathrm{KL}_a \,, \qquad
D^c(\bnu, \bomega, \bp) \defn
\min_{j\in[d]}\ \min_{\substack{\bmu'\in\cD_{\bmu},\,\costmat'\in\cD_{\costmat}:\\ \costmat'_j \bp \geq 0}}\ \sum_{a=1}^K \bomega_a \mathrm{KL}_a\,.
\end{align}
\end{theorem}

\textit{Proof Sketch.} The reduction includes three main steps. The detailed proof is in Appendix~\ref{app:lb_unstructured}.

1. \textit{Decomposition of the Alt-set.} We decompose Alt-set $\altepsp$ into a reward branch, which is a union over $\bq\in\simplex$ of convex sets, and $d$ convex cost branches. Hence the objective $F(\bomega,\bp)$ is an infimum of concave functions of $\bomega$-- one for each alternative policy $\bq$, and one for each constraint. 2. \textit{Inner optimisation.} Since the closure of each branch is compact and the KL-divergence is continuous, Corollary~\ref{cor:inf-min} turns the inner $\inf$ into a $\min$. In Proposition~\ref{prop:unique+continuous}, we show that the inner minimiser $(\bmu'^*,\costmat'^*)$ of each piece is unique and continuous in $\bomega$ for Gaussian reward-costs. Though the minimiser $\bq^*$ need not be unique, the minimum over $\bq$ is attained, and $D^r(\bnu,\epsilon,\cdot,\bp)$ is concave, hence continuous on the interior of the simplex (Proposition~\ref{prop:q_unique}).
3. \textit{Outer optimisation.} Further, $\correctset$ is a compact polytope and $\bp \mapsto \max_{\bomega}F(\bomega,\bp)$ is upper semicontinuous. Hence, the outer $\sup_{\bp}$ is attained (Proposition~\ref{prop:finite_p}). Moreover, for every $\bomega$, $F(\bomega,\bp)$ is quasi-concave on $\bp \in \correctset$, meaning its superlevel sets are intersections of half-spaces indexed by the alternative instances (Proposition~\ref{prop:quasiconcave_p}). 
{Moreover, $F(\bomega,\bp)>0$ if and only if all the constraints defining $\correctset$ have slack at $\bp$. Hence, the solutions to $\max_{\bp}$ lie in the relative interior of the \seop{} set (Proposition~\ref{prop:interior_max}).} Finally, $F(\cdot,\bp)$ is an infimum of linear functions of $\bomega$, hence concave and upper semicontinuous on the compact set $\simplex$, which turns $\sup_{\bomega}$ into $\max_{\bomega}$.

\textit{Consequences.} The lower bound in Theorem~\ref{thm:lb_unstructured} implies that identifying a policy in \seop{}{} encounters two alternatives: changing the constraints to turn a policy infeasible, or changing both the correlated reward and constraints to exclude $\bp$ from the \seop{}. 
The former, given by $D^c(\bnu, \bomega, \bp)$, reduces to feasibility testing for the loosest policy in \seop{}{}~\citep{gangrade2024testing}; whereas $D^r(\bnu, \epsilon, \bomega, \bp)$ encodes the impact of correlated reward-cost observations in terms of optimality.
If rewards and costs were independent, we could decompose $D^r(\bnu, \epsilon, \bomega, \bp)$ into two decoupled terms dependent on each, and optimise them separately. %

{\textit{Challenge: Multiple correct answers.} The set $\cE(\correctset)\defn\argmax_{\bp\in\correctset}\max_{\bomega}F(\bomega,\bp)$ of \emph{easiest answers} need not be a singleton, and $\bomega\mapsto\max_{\bp}F(\bomega,\bp)$ is not concave in general (Appendix~\ref{app:why_answer_rule}). This poses an additional challenge.}

\textbf{Case study: Jointly multivariate Gaussian rewards and costs.} To gain further insights on the constraints' impacts on the lower bound, we consider the special case where each arm is a $d+1$-variate Gaussian distribution $\mathcal{N}\!\left([\bmu_a~ \costmat_a]^\top, \Sigma\right)$ with known covariance matrix
$\Sigma \defn \begin{bmatrix}
    \sigma_r^2 & \Sigma_{rc}^{\top}\\
    \Sigma_{rc} & \Sigma_c^{d\times d}
\end{bmatrix} \succ 0$. 
Here, $\Sigma_{rc}\in \reals^{d}$ is a non-zero vector encoding the reward-cost correlations.
In this case, the KL divergence between the true and the alternative of arm $a$ reduces to the Mahalanobis distance between their reward-cost means:
$\KL{\bmu_a, \costmat_a}{\bmu_a', \costmat_a'}
  = \frac{1}{2}
    \begin{pmatrix} \bmu_a - \bmu_a' \\ \costmat_a - \costmat_a' \end{pmatrix}^\top
    \Sigma^{-1}
    \begin{pmatrix} \bmu_a - \bmu_a' \\ \costmat_a - \costmat_a'  \end{pmatrix}$. 
Enabled by this structure, we now derive an analytical lower bound.
\begin{corollary}[LB for multivariate Gaussians]\label{corr:lb_unstructured_gaussian}
The inverse characteristic time for jointly $d+1$-variate Gaussian reward-costs with known covariance $\Sigma \succ 0$ is $ (T^{\star}\left(\bnu,\epsilon\right))^{-1} = \max\limits_{\substack{\bp\in\correctset,\bomega\in\simplex}} \min\Big\{ D^r(\bnu, \epsilon, \bomega, \bp), D^c(\bnu, \bomega, \bp)\Big\}$ where
\begin{align}\vspace*{-2em}
    &D^r(\bnu, \epsilon, \bomega, \bp) = \min_{\bq\in\simplex\setminus\{\bp\}} \frac{1}{2}\Bigg\|\begin{pmatrix} \epsilon - \bmu^\top(\bq-\bp) \\ \costmat\bq \end{pmatrix}_{\cA_{\bq}}\Bigg\|^2_{G_{\bq,\cA_{\bq}}^{-1}}\notag\\
    &D^c(\bnu, \bomega, \bp) = \min_{j\in[d]} \frac{(\costmat \bp)_j^2}{2 (\Sigma_c)_{j,j}\|\bp\|_{W^{-1}}^2}\,.\label{eq:lb_multi_gaussian}
\end{align}
Here, $W \defn \mathrm{Diag}(\bomega)$, $\beta_{rr} \defn\|\bq - \bp\|_{W^{-1}}^2, 
\beta_{rc} \defn \bq^\top W^{-1}(\bq - \bp), \beta_{cc} \defn \|\bq\|_{W^{-1}}^2$, $\cA_{\bq}\subseteq\{0,1,\ldots,d\}$ is the set of constraints, among the reward constraint $0$ and the cost constraints $1,\dots,d$, that are active at the most confusing instance for $\bq$ (Equation~\eqref{eq:active_set} in Appendix~\ref{app:Gaussian_lb_unstructured}), and $$G_{\bq} \defn \begin{bmatrix} \sigma_r^2\,\beta_{rr} & -\beta_{rc}\,\Sigma_{rc}^\top \\ -\beta_{rc}\,\Sigma_{rc} & \beta_{cc}\,\Sigma_c \end{bmatrix}.$$
\end{corollary}
Corollary~\ref{corr:lb_unstructured_gaussian} is derived for unrestricted parameter domains (Appendix~\ref{app:Gaussian_lb_unstructured}). It coincides with Theorem~\ref{thm:lb_unstructured} whenever the minimising alternatives lie in the domain of Assumption~\ref{assmp:constraint_matrix_and_mean}, and otherwise it is a lower bound on the inner minima of Theorem~\ref{thm:lb_unstructured}. The analysis of \framework{} does not use these closed forms.

\textbf{Discussions:} \textit{1. Effect of active and known constraints.} The active set $\cA_{\bq}$ identifies the constraints that the most confusing instance must satisfy exactly, and only these contribute to $D^r(\bnu,\eps,\bomega,\bp)$. If only cost constraints are active, i.e., $\emptyset\neq\cA_{\bq}\subseteq \{1,\ldots, d\}$, then $D^r$ becomes $\frac{(\costmat\bq)_{\cA_{\bq}}^\top\,\Sigma_{c,\cA_{\bq}\cA_{\bq}}^{-1}\,(\costmat\bq)_{\cA_{\bq}}}{2\|\bq\|_{W^{-1}}^2}$. 

If the reward constraint is only active, i.e., $\cA_{\bq}=\{0\}$, value of $D^r$ reduces to $\frac{(\eps-\bmu^{\top}(\bq-\bp))^2}{2\sigma_r^2\|\bq-\bp\|_{W^{-1}}^2}$. As $\eps \to 0$, this term exactly matches with Gaussian inverse characteristic time for known constraints~\citep{carlsson2024pure}. This underlines that for known constraints, there is no feasibility testing requirement. Thus, we can ignore cost feedbacks and their coupling with rewards.

\begin{figure}[t!]
    \centering
    \includegraphics[width=0.6\linewidth]{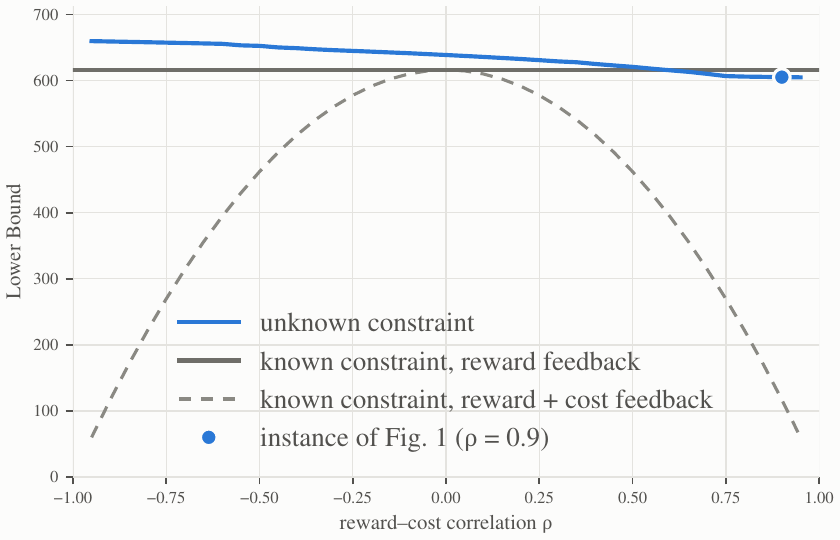}\vspace*{-.4em}
    \caption{Effect of reward-cost correlation on lower bounds under known and unknown constraints.}\label{fig:effect_of_rho}
\end{figure}

\textit{2. Reduction for BAI with single unknown constraint.} In BAI, we only consider the pure strategies, i.e. playing individual arms, as both $\bp$ and $\bq$. Thus, the allocation policy has mass over only two arms, and we can set $\epsilon \to 0$. Under this reduction, we retrieve the lower bound of~\cite{lardy2025constrained} for Gaussian reward-costs with known covariance. Note that, we do not consider \citet{lardy2025constrained}'s additional case when no arm is feasible as it works the same in our setting.

\textit{3. Testing feasibility vs. S$\epsilon$OP.} While $D^c(\bnu, \bomega, \bp)$ in Equation~\eqref{eq:lb_multi_gaussian} represents the cost of feasibility testing of $\bp$, $D^r(\bnu, \epsilon, \bomega, \bp)$ is more nuanced.
When all the constraints are active, a Schur complement splits it into two parts (Appendix~\ref{app:Gaussian_lb_unstructured}): $\frac{1}{2\beta_{cc}}\|\costmat\bq\|_{\Sigma_{c}^{-1}}^2$ checks feasibility of the alternative policy $\bq$, and the other term looks into the effective reward gap-square between $\bp$ and $\bq$ recalibrated with the conditional variance of reward, given cost. Thus, the trade-off between weighted slack of $\bq$ plus the effective gap between $\bp$ and $\bq$, and weighted slack of $\bp$ dictates the fundamental hardness.

\textit{4. Effect of noise correlation.} In Figure~\ref{fig:effect_of_rho}, we plot the values of the lower bounds in Corollary~\ref{corr:lb_unstructured_gaussian} using a single constraint of $\Sigma_{rc}=\rho\in(-1,1)$. In addition, we plot the lower bounds for known constraints~\citep{carlsson2024pure}, where we both ignore and use the information of cost feedback. Using cost feedback reduces the reward noise variance to $\sigma_r^2 (1-\rho^2)$ with known constraints, so the effect of $\rho$ is symmetric. For unknown constraints it is asymmetric (Equation~\eqref{eq:lb_multi_gaussian}): with a high positive correlation, arm 1 appears both more rewarding and costlier, which is true in this instance, and the problem becomes easier than with known constraints that ignore the cost feedback.

\section{\MakeUppercase{Algorithm Design:} \framework}
The lower bound in Theorem~\ref{thm:lb_unstructured} prescribes how an optimal algorithm should behave. An oracle knowing $\bnu$ would fix an easiest answer $\bp$, sample arms according to $\bomega^\star(\bnu)$-- the maximiser  of $F(\bomega, \bp)$, and would stop as soon as the accumulated evidence exceeds $\log(1/\delta)$. Since $\bnu$ is unknown, \framework{} deploys four components: {1. an \textit{answer rule} (Section~\ref{subsec:answer}) that selects a candidate answer $\bp_t$ at every round and makes $\{\bp_t\}_t$ converge to one easiest answer;} 2. an \textit{allocation rule} (Section~\ref{subsec:alloc}) that solves the lower bound for $\bp_t$ at every round after substituting the empirical instance $\hat\bnu_t$ into it to yield the arm selection policy $\bomega_t(\hat\bnu_t)$; 3. a \textit{stopping rule} (Section~\ref{subsec:stop}) that tests whether the collected evidence certifies $\bp_t$ as a safe and $\eps$-optimal policy at confidence $1-\delta$; and finally, 4. a \textit{recommendation rule} that outputs the selected answer once \framework{} stops at $\tau_\delta \in \mathbb{N}$: $\hat\bp  \defn  \bp_{\tau_\delta}$.

\textbf{(O1)} \textbf{Double non-smoothness.} Observe that $F(\bomega,\bp) = \min\{D^r(\bnu,\eps,\bomega,\bp), D^c(\bnu,\bomega,\bp)\}$ is the minimum of the reward branch and the $d$ cost branches (Theorem~\ref{thm:alt-set_union}). Hence, it can be non-differentiable wherever two branches yield the same value. Furthermore, the reward branch carries an \emph{inner} minimisation over the alternative policy $\bq$ whose minimiser need not be unique, which makes the reward branch itself non-smooth. Thus, we need to extend the existing Frank-Wolfe analyses for pure exploration~\citep{wang2021fast} that assume smoothness once all inner optima are plugged in.
 
\textbf{(O2)} \textbf{Degeneracy at the boundary.} The gradients of the branches are bounded, but their curvature grows as $\bigO(1/\min_a \bomega_a)$ when $\min_a \bomega_a \rightarrow 0$ (Appendix~\ref{app:grad&curv}). Thus, a na\"ive gradient method can drive allocations to corners of $\simplex$, where its steps are no longer controlled.
 
\textbf{(O3)} \textbf{A moving target with moving answer set.} Unlike unconstrained pure exploration, here the unknown instance comprises both $\bmu$ and $\costmat$, and the alternative set $\altepsp$ depends on both. Consequently the set of correct answers $\correctset$ is a polytope estimated from data, and the outer maximisation $\max_{\bp \in \correctset}$ is taken over a domain that shifts with $\hat\bnu_t$.

{\textbf{(O4)} \textbf{Multiple correct answers.} The easiest answer need not be unique, and a plug-in answer that oscillates between easiest answers makes the sampling proportions average their oracle allocations, which can be suboptimal~\citep{Degenne2019PureEW,poiani2025pure}.}

\subsection{{Allocation Rule: Frank-Wolfe on a Non-Smooth Objective}}
\label{subsec:alloc}

Rather than solving the lower bound from scratch at every round, \framework{} performs a single Frank-Wolfe (FW) iteration per round with the plug-in estimates and the selected answer $\bp_t$. FW is a natural choice over projected-gradient or mirror-ascent schemes. FW's linear minimisation oracle operates over $\simplex$, so no projection step is required, and the iterate is a convex combination of vertices.

\setlength{\textfloatsep}{12pt}
\begin{algorithm}[t!]
\caption{\framework~ - \textbf{P}ure explo\textbf{R}ation \textbf{U}nder u\textbf{N}known lin\textbf{E}ar constraints\label{alg:prune}}
\begin{algorithmic}[1]
\STATE \textbf{Input:} Confidence level $\delta\in(0,1)$, {grid $\Grid$ with order $\prec$, schedule $r_t=t^{-1/16}$}
\STATE \textbf{Initialise:} Sample each arm once, so that $\bomega_K= (1/K, \ldots , 1/K)$, {$t\leftarrow K$, and $\bp_K\leftarrow\min_{\prec}\Grid$}
\LOOP
\STATE \textbf{Answer rule:} if $t=2^k$ for an integer $k\ge k_0$, update $\bp_t$ by Equation~\eqref{eq:answer_selection}; else $\bp_t\leftarrow\bp_{t-1}$
\STATE \textbf{Stopping rule:} if $t\,F(\hat\bomega_t,\bp_t\mid\hat\bnu_t)>\beta(t,\delta)$ (Lemma~\ref{lemm:stopping}), \textbf{recommend} $\bp_t$ and stop
\IF{$\sqrt{(t+1)/K}\in\mathbb{N}$ or $\hat\bnu_t\notin(\cD_{\bmu},\cD_{\costmat})$}
\STATE \textbf{Forced Exploration:} $\bx_{t+1} \leftarrow (1/K, \ldots , 1/K)$
\ELSE
\STATE \textbf{$\blambda$-player:} Compute the confusing instances of the pieces of $F(\bomega_t,\bp_t\mid\hat\bnu_t)$ (Appendix~\ref{app:complexity})
\STATE \textbf{Sub-Differential Set:} $H_F(\bomega_t,r_{t+1},\bp_t\mid\hat\bnu_t)$ (Equation~\eqref{eq:subdiff_defn})
\STATE \textbf{FW vertex:} $\bx_{t+1}\in\argmax_{\bx\in\simplex}\min_{\bh\in H_F(\bomega_t,r_{t+1},\bp_t\mid\hat\bnu_t)}\langle\bx-\bomega_t,\bh\rangle$ (Equation~\eqref{eq:fw_update})
\ENDIF
\STATE $\bomega_{t+1}\leftarrow\frac{t}{t+1}\bomega_t+\frac{1}{t+1}\bx_{t+1}$
\STATE \textbf{C-Tracking:} $A_{t+1} \in \argmin_{a\in[K]} N_{a,t} - (t+1)\bomega_{a,t+1}$
\STATE \textbf{Feedback and update:} observe $(R_{t+1},C_{t+1}) \in \reals^{d+1}$, update $\hat\bnu_{t+1}$ and $N_{t+1}$, $t\leftarrow t+1$
\ENDLOOP
\end{algorithmic}
\end{algorithm}
\textbf{Handling (O1): An $r$-sub-differential set.} When the values of two pieces are tied, no single gradient describes the local behaviour of $F(\bomega,\bp)$, and the exact sub-differential of $F(\bomega,\bp)$ is computationally intractable. Instead, we exploit the structure granted by Theorem~\ref{thm:alt-set_union}: $F(\bomega,\bp)$ is the infimum of concave pieces $f_\pi$, one for each alternative policy $\bq$ in the reward branch and one for each cost constraint (Equation~\eqref{eq:pieces}), and each piece is differentiable on $\sint$ for Gaussian reward-costs (Proposition~\ref{prop:grad_curv_fj}). It therefore suffices to collect the gradients of the \textit{nearly} active pieces. For $r>0$, they are
\begin{align}\label{eq:subdiff_defn}
  \subdiff
  \defn \cl{\mathrm{conv}}\Bigl\{\nabla_{\bomega} f_\pi(\bomega,\bp) \;\Big|\; \pi\in\cP,\ f_\pi(\bomega,\bp) < F(\bomega,\bp)+r \Bigr\}\,,
\end{align}
where $\mathrm{conv}(\cdot)$ denotes the convex hull, evaluated at the selected answer $\bp=\bp_t$ and at $\hat\bnu_t$. Keeping one piece per alternative policy $\bq$ handles a non-unique inner minimiser over $\bq$. This construction only requires gradients at $\bomega$ itself, never in a neighbourhood of $\bomega$. Instead of continuity of $\bomega\mapsto\subdiff$, we bound how much the active pieces and their gradients move when $\bnu$ is replaced by $\hat\bnu_t$ (Lemma~\ref{lem:perturbation}), which gives explicit rates.

\textbf{Update rule.} Given $H_F(\bomega_t,r_{t+1},\bp_t\mid\hat\bnu_t)$, the FW step solves a zero-sum game between an adversary choosing a gradient from the sub-differential set, and an $\bomega$-player choosing an allocation policy. Mathematically,
\begin{align}
    \bx_{t+1} \in \argmax_{\bx\in \simplex}\min_{\bh\in H_F(\bomega_t,r_{t+1},\bp_t\mid\hat\bnu_t)} \langle  \bx- \bomega_t,\bh\rangle, \qquad
    \bomega_{t+1} \defn \frac{t}{t+1} \bomega_t + \frac{1}{t+1}\bx_{t+1}\,. \label{eq:fw_update}
\end{align}
When finitely many pieces are nearly active, Equation~\eqref{eq:fw_update} is a matrix game between the simplex and their gradients, solved by a single linear program. When exactly one piece is nearly active, \eqref{eq:fw_update} reduces to the classical FW step.

\textbf{Handling (O2) and (O3): Forced exploration and tracking.} Both remaining obstacles are removed by one device. At rounds $t$ with $\sqrt{t/K} \in \mathbb{N}$, or whenever $\hat\bnu_t$ leaves the bounded parameter domain, we push the iterate towards the centre of the simplex: $\bx_{t+1} \defn (1/K,\dots,1/K)$. This keeps $\bomega_t \in \sint$ with $\min_a \bomega_{a,t} \ge 1/(2K\sqrt{tK})$ (Lemma~\ref{lemm:tracking_forced}), which bounds the curvature constant of every piece by $\bigO(dD K^{3/2}\sqrt t)$ (Proposition~\ref{prop:grad_curv_fj}) and answers (O2). It also guarantees that every arm is sampled $\Omega(\sqrt{t})$ times, so that $\hat\bnu_t \to \bnu$ fast enough to answer (O3). Finally, since $\bomega_t$ is a \emph{target} allocation and not a realisable pull, \framework{} converts it to pull an arm using C-tracking \citep{kaufmann2016complexity} that ensures $\|\hat\bomega_t - \bomega_t\|_1 \le 2(K-1)/t$, where $\hat\bomega_t \defn (N_{a,t}/t)_{a \in [K]}$.

{\subsection{{Answer Rule: Sticky Answers on a Grid}}
\label{subsec:answer}
\textbf{Handling (O4).} \framework{} fixes a finite grid $\Grid\subset\simplex$ of mesh $\eta$ in $\ell_1$, with a fixed order $\prec$, and updates its answer only at the rounds $t_k=2^k$, where the integer $k\ge k_0\defn\lceil\log_2(4K)\rceil$ counts the updates. At update $k$, it computes for every $\bg\in\Grid$ a $\frac1k$-accurate value $\hat\kappa_k(\bg)$ of $\Fstar(\bg\mid\hat\bnu_{t_k})\defn\max_{\bomega\in\simplex}F(\bomega,\bg\mid\hat\bnu_{t_k})$, and selects, for $t\in[t_k,t_{k+1})$,
\begin{align}\label{eq:answer_selection}
    \bp_t\defn\min\nolimits_{\prec}\Bigl\{\bg\in\Grid:\ \hat\kappa_k(\bg)\ge\max_{\bg'\in\Grid}\hat\kappa_k(\bg')-2e_k\Bigr\},
\end{align}
the first \emph{plausibly easiest} grid answer, where the tolerance $e_k$ dominates the estimation error (Appendix~\ref{app:answer_selection}). This is the sticky rule of~\citet{Degenne2019PureEW} on a finite set of answers. Once the tolerance falls below a quarter of the gap between the best and second-best grid values, the selected answer is constant (Lemma~\ref{lem:sticky_stabilisation}), \emph{whether or not the easiest answer is unique}. The grid approximates the characteristic time: $\Tstareta(\bnu,\eps)\defn(\max_{\bg\in\Grid}\Fstar(\bg\mid\bnu))^{-1}$ converges to $T^\star(\bnu,\eps)$ as $\eta\to0$, because the easiest answers lie in the relatively open slack interior of $\correctset$ (Lemma~\ref{lem:grid_approx}).}
With a continuum of answers, sticking to the first answer of a fixed
order can fail, and the Sticky-Sequence Track-and-Stop
of~\citet{poiani2025pure}, asymptotically optimal under their conditions, needs, at every round, the easiest answers of every instance in a
confidence region, i.e.\ non-concave maximisations over a continuum of instances. Our rule
replaces this oracle by $|\Grid|$ concave maximisations at rounds $2^k$, tolerates
inexact evaluation, and gives a non-asymptotic bound. Its price, the gap between
$\Tstareta$ and $T^\star$, vanishes as $\eta\to0$ (Remark~\ref{rem:why_grid}).

\textbf{Convergence of allocation.} {With $r_t=t^{-1/16}$, which dominates the estimation error of the active pieces, and once the answer has settled on $\pbar$, the iterates satisfy $\Fstar(\pbar\mid\bnu)-F(\bomega_t,\pbar\mid\bnu)=\bigO(t^{-1/16})$ on a concentration event of summable failure probability (Lemma~\ref{lem:conv_FW}), with $\Fstar(\pbar\mid\bnu)=\Tstareta(\bnu,\eps)^{-1}$. The constants are polynomial in $d$ (Appendix~\ref{app:grad&curv}).}%

\subsection{{Stopping Time}}\label{subsec:stop}
Now, we derive the stopping criterion that tests whether the selected answer $\bp_t$ (Equation~\eqref{eq:answer_selection}) is in S$\epsilon$OP. These proofs extend the mixture of martingale technique of~\cite{kaufmann2021mixture} and leverage the rescaling of the multivariate Gaussian means with their covariance matrix.
\begin{lemma}[Stopping with correctness]\label{lemm:stopping}
Let the reward-costs be multivariate Gaussian with known covariance, let the instance lie in the domain of Assumption~\ref{assmp:constraint_matrix_and_mean}, and let the candidate $\bp_t$ be any function of the history up to round $t$, e.g.\ the selected answer of Equation~\eqref{eq:answer_selection}. Stopping at the first $t\ge K$ with
    \begin{align}
        t\, F(\hat\bomega_t,\bp_t\mid \hat\bnu_t)=\min_{\blambda\in\cl{\Lambda(\hat\bnu_t,\bp_t,\epsilon)}}\sumk N_{a,t}\KL{\hat{\bnu}_{a,t}}{\blambda_a}> \beta(t,\delta)\,,\label{eq:stopping_unstructured}
    \end{align}
and recommending $\bp_t$ is $\delta$-correct, where $\hat\bomega_t\defn N_t/t$, $\beta(t,\delta) = 2(d+1)\sum_{a=1}^K \ln \left(4+\ln \left(N_{a,t}\right)\right)+ (d+1)K\mathcal{T}\left(\frac{\ln \left(1/\delta\right)}{(d+1)K}\right)$, and $\mathcal{T}(x) =x + \bigO(\ln x)$~\citep{kaufmann2021mixture}. The analogous rule for linear bandits is Lemma~\ref{lemm:stopping_lin}.
\end{lemma}

The threshold is calibrated by mixtures of martingales, which are e-processes; Appendix~\ref{app:stopping} discusses this connection to anytime-valid testing of constrained hypotheses.

\subsection{{Asymptotic Optimality}}%
Now, we show that \framework{} is {asymptotically $\eta$-optimal} for Gaussian bandits with multiple linear constraints.
\begin{theorem}[Asymptotic $\eta$-Optimality]\label{thm:asymp_opt}
{Let the bandit be unstructured with Gaussian reward-costs of known covariance, and let Assumption~\ref{assmp:constraint_matrix_and_mean} hold. There is $\eta_0>0$ such that, for every mesh $\eta\in(0,\eta_0)$, \framework{} is $\delta$-correct and}
\begin{align*}
{\limsup_{\delta \rightarrow 0} \frac{\E[\tau_\delta]}{\log(1/\delta)} \leq \Tstareta(\bnu, \epsilon)\,,}
\end{align*}
{with $T^\star(\bnu,\eps)\le\Tstareta(\bnu,\eps)\xrightarrow[\eta\to0]{}T^\star(\bnu,\eps)$.}\vspace*{-0.5em}
\end{theorem}
{With Theorem~\ref{thm:lb_unstructured}, \framework{} is asymptotically $\eta$-optimal for every mesh $\eta\in(0,\eta_0)$. The proof (Appendix~\ref{app:sample_comp_FW}) combines stabilisation of the sticky answer, convergence of the FW allocation, tracking, concentration, and the stopping threshold, and gives a non-asymptotic bound (Lemma~\ref{lem:sample_complexity}).} {For linear bandits, the lower bound and the $\delta$-correctness of the stopping rule are proved, and Remark~\ref{rem:linear_extension} lists the replacements in the sample-complexity proof.}
\setlength{\textfloatsep}{4pt}
\begin{table*}[t!]
\centering
\caption{Stopping times for $\delta=0.01$: mean $\pm$ standard error and median over
$100$ runs. Superscripts give the fraction of runs whose recommendation is not in $\Pi(\bnu,\epsilon)$; entries without superscript have none. TopTwo-TCI and TaS return a single arm, and in (b) no single arm lies in $\Pi(\bnu,\epsilon)$; in (c) they are the $\epsilon$-relaxed versions.} %
\label{tab:lardy}
\vspace*{-.6em}
\resizebox{0.64\linewidth}{!}{
\setlength{\tabcolsep}{4pt}
\begin{tabular}{l rr rr rr}
\toprule
 & \multicolumn{2}{c}{(a) Easy, $\epsilon=0.05$} & \multicolumn{2}{c}{(b) Hard, $\epsilon=0.05$}
 & \multicolumn{2}{c}{(c) Hard, $\epsilon=0.16$} \\
\cmidrule(lr){2-3} \cmidrule(lr){4-5} \cmidrule(lr){6-7}
Algorithm & mean $\pm$ s.e. & median & mean $\pm$ s.e. & median & mean $\pm$ s.e. & median \\
\midrule
    \framework{}      & $\mathbf{51.8 \pm 1.2}$  & $\mathbf{50}$  & $\mathbf{1509 \pm 18}$ & $\mathbf{1510}$
           & $\mathbf{176.3 \pm 3.8}$ & $\mathbf{177}$ \\
\textsc{TopTwo-TCI} & $56.5 \pm 1.8$  & $54$  & $3016 \pm 132^{\,(100\%)}$ & $2823$ & $786.6 \pm 39.0^{\,(9\%)}$  & $744$ \\
\textsc{LAGEX}      & $88.3 \pm 2.7$  & $83$  & $4292 \pm 45$              & $4214$ & $587.8 \pm 26.0$            & $520$ \\
\textsc{TaS}        & $69.2 \pm 2.1$  & $64$  & $3077 \pm 130^{\,(100\%)}$ & $2939$ & $712.8 \pm 32.3^{\,(17\%)}$ & $672$ \\
\textsc{Uniform}    & $117.7 \pm 4.4$ & $107$ & $4494 \pm 46$              & $4528$ & $284.1 \pm 6.8$             & $280$ \\
\bottomrule
\end{tabular}}\vspace*{-.5em}
\end{table*}

\textit{Improving on~\citep{das2024learning}:} \citet{das2024learning} solve a Lagrangian relaxation of the lower bound with Track-and-Stop and Gamified Explorer~\citep{kaufmann2016complexity,degenne2019nonasymptotic}, namely LATS and LAGEX. LATS is not asymptotically optimal, and the sample complexity of LAGEX is inflated by the ratio of the largest and smallest singular values of $\costmat$. By solving the exact lower bound, \framework{} avoids this factor.

\textbf{Per-Round computational complexity.} Excluding the answer rule, \framework{} incurs $\bigO(K^2 d +Kd^4)$ computations per round for unstructured bandits, given an evaluation oracle for the minimisation over the confusing policy $\bq$ (Appendix~\ref{app:complexity}). The sticky answer rule costs $\bigO(|\Grid|\,d^2D^2\ln K\,(\log t)^3)$ evaluations of $F$ up to round $t$, where $D$ bounds the gradients of the pieces (Proposition~\ref{prop:grad_curv_fj}), i.e.\ $o(1)$ per round on average, and it can be spread evenly over rounds. The grid size $|\Grid|=\bigO((c/\eta)^{K-1})$, for an absolute constant $c$, is exponential in $K$ but does not depend on $d$. Hence, given this oracle, the computational complexity grows polynomially in the number $d$ of constraints, whereas~\citet{lardy2025constrained} expected a cost exponential in $d$.%

\section{\MakeUppercase{Experimental Analysis}}\label{sec:experiments}
We test the empirical performance of \framework{} across two unstructured bandit instances, and against four baselines. Existing works~\citep{das2024learning,lardy2025constrained} do not provide algorithm designs for linear bandits. We present our results in Table~\ref{tab:lardy}.

\textbf{Four baselines.} (a) \textsc{TopTwo-TCI}- A Top-Two style algorithm~\citep{jourdan2022top} adapted to handle constraints by \citet{lardy2025constrained}. We impose equal weights to leader and challenger for decision-making since \citet{lardy2025constrained} does not specify the weights. (b) \textsc{TaS}: Track-and-Stop style algorithm proposed by \citet{lardy2025constrained}. (c) \textsc{LAGEX}: The best performing relaxed lower bound driven algorithm prescribed by \citet{das2024learning}. It solves a relaxed lower bound as a two player zero-sum game. (d) \textsc{Uniform}: It samples all the arms in a round-robin fashion. To make the comparison fair, we have extended the two BAI baselines, \textsc{TopTwo-TCI} and \textsc{TaS}, to handle $\epsilon$-optimal identification, though their solution remain a pure strategy (an arm).

\textbf{Bandit Instances.} We test \framework{} on the same two instances used by \citet{lardy2025constrained}, with $K=5$ arms and $d=1$ constraint. Each arm has a Gaussian reward-cost pair with covariance $\Sigma=\bigl[\begin{smallmatrix}0.10&0.05\\0.05&0.09\end{smallmatrix}\bigr]$, and a policy is feasible if its expected cost is at most a threshold $\gamma$, i.e.\ $\costmat\bp\le0$ for the $1\times K$ row $\costmat_a=\E[C_a]-\gamma$. 1. \textit{Easy:} $\bmu=(0.60, 0.20, 0.19, 0.10, 0.05)$, expected costs $(0.50,0.65,0.70,1.00,1.00)$ and $\gamma=0.75$, so $\costmat=(-0.25, -0.10, -0.05, 0.25, 0.25)$. 2. \textit{Hard:} $\bmu=(1.00, 0.85, 0.80, 0.70, 0.65)$, expected costs $(0.95,0.80,0.75,0.60,0.50)$ and $\gamma=0.90$, so $\costmat=(0.05,-0.10,-0.15, -0.30, -0.40)$; the highest-reward arm is infeasible and the safely optimal policy mixes it with a feasible arm.

\textbf{Implementation.} For a fair comparison, all algorithms use $\delta=0.01$ and the heuristic threshold $\log((1+\log t)/\delta)$ of~\citet{lardy2025constrained}. It is smaller than $\beta(t,\delta)$, so Lemma~\ref{lemm:stopping} does not cover it; Table~\ref{tab:lardy} therefore reports the empirical errors, and \framework{} made none. \framework{} uses $r_t=t^{-0.9}/K$ and the practical answer update of Appendix~\ref{app:complexity}; Theorem~\ref{thm:asymp_opt} is proved for $r_t=t^{-1/16}$ and the sticky grid rule.

\textbf{Observations.}(i) On ``Easy'', \framework{} and \textsc{TopTwo-TCI} are competitive. On ``Hard'' with $\epsilon=0.05$, no single arm is safely $\epsilon$-optimal, so \textsc{TopTwo-TCI} and \textsc{TaS}, which return an arm, are wrong in every run; among the methods that return a correct policy, \framework{} needs about $2.8\times$ and $3\times$ fewer samples (median) than \textsc{LAGEX} and \textsc{Uniform}, respectively, and its mean stopping time is within a factor $1.6$ of the lower bound $T^\star(\bnu,\epsilon)\log(1/\delta)\approx997$. (ii) With $\epsilon=0.16$, arm 2 also becomes a correct answer. \framework{} beats its closest baseline, \textsc{Uniform}, by a factor $1.6$ and the arm-based baselines by more than $3.5\times$, which also make errors in $9$--$17\%$ of the runs. (iii) \textsc{LAGEX} solves a Lagrangian relaxation of the lower bound~\citep{das2024learning}. It is slower than the arm-based baselines on ``Easy'', but it is correct on ``Hard'' and faster than them with $\epsilon=0.16$.

Appendix~\ref{app:additional_exp} reports two further synthetic instances, the IMDB-50K instance with three constraints of~\citet{carlsson2024pure}, the effect of the reward-cost correlation, and the runtime as the number of constraints grows.

\section{\MakeUppercase{Discussions}}
We study the safely optimal policy identification with fixed confidence for bandits with correlated reward-cost observations and linear constraints on the costs.
We show the statistical instability of exact identification, and derive lower bounds on expected stopping times for identifying safely $\epsilon$-optimal policy with multiple constraints in both unstructured and linear bandits. We leverage the lower bound to design \framework{}, {whose per-round cost is polynomial in the number of constraints, given an oracle for the inner minimisation over the confusing policy, and which is asymptotically $\eta$-optimal for every small enough mesh $\eta$ of its answer grid, with a gap to the lower bound that vanishes as $\eta\to0$.}
This addresses, up to the answer discretisation, the open problem of \textit{optimally} handling unknown constraints in pure exploration~\citep{carlsson2024pure}, {and indicates that $d$ constraints need not force a cost exponential in $d$, contrary to the expectation of~\cite{lardy2025constrained}. Removing the answer grid and completing the linear-bandit analysis (Remark~\ref{rem:linear_extension}) are open.}

{Beyond Gaussians, the obstacle is the stopping rule.} 
{Without a mixture-of-martingales bound for multivariate families~\citep{kaufmann2021mixture}, one can pair the Lagrangian stopping rule of~\cite{das2024learning} with our allocation.}
Another important direction is to study the impacts of unknown nonlinear constraints.

\section*{Acknowledgements}
D.BASU and U.DAS would like to acknowledge the Inria-ISI Kolkata associate team SeRAI for supporting the collaboration. DB and UD would also like to acknowledge ANR JCJC project REPUBLIC (ANR-22-CE23-0003-01) and PEPR project FOUNDRY (ANR23-PEIA-0003). A.AZIZE acknowledges support from ANR under grant ANR-17-EURE-0010 (Investissements d’Avenir program), and through the Chaire de Professeur Junior IA-TSE at Toulouse School of Economics.
\bibliographystyle{apalike} %
\bibliography{ref}

@inproceedings{carlsson2024pure,
  title={Pure exploration in bandits with linear constraints},
  author={Carlsson, Emil and Basu, Debabrota and Johansson, Fredrik and Dubhashi, Devdatt},
  booktitle={International Conference on Artificial Intelligence and Statistics},
  pages={334--342},
  year={2024},
  organization={PMLR}
}

@book{lattimore_szepesvari_2020, 
place={Cambridge}, title={Bandit Algorithms}, DOI={10.1017/9781108571401}, publisher={Cambridge University Press}, author={Lattimore, Tor and Szepesvári, Csaba}, year={2020}}

@inproceedings{Camilleri22,
 author = {Camilleri, Romain and Wagenmaker, Andrew and Morgenstern, Jamie H and Jain, Lalit and Jamieson, Kevin G},
 booktitle = {Advances in Neural Information Processing Systems},
 editor = {S. Koyejo and S. Mohamed and A. Agarwal and D. Belgrave and K. Cho and A. Oh},
 pages = {33201--33214},
 publisher = {Curran Associates, Inc.},
 title = {Active Learning with Safety Constraints},
 volume = {35},
 year = {2022}
}

@inproceedings{lindner2022interactively,
  title={Interactively Learning Preference Constraints in Linear Bandits},
  author={Lindner, David and Tschiatschek, Sebastian and Hofmann, Katja and Krause, Andreas},
  booktitle={International Conference on Machine Learning},
  pages={13505--13527},
  year={2022},
  organization={PMLR}
}

@inproceedings{lardy2025constrained,
  title={Constrained Best Arm Identification},
  author={Lardy, Tyron Darnell and Katsimerou, Christina and Koolen, Wouter M},
  booktitle={The Thirty-ninth Annual Conference on Neural Information Processing Systems (NeurIPS)},
  year={2025}
}

@inproceedings{bubeck2009pure,
  title={Pure exploration in multi-armed bandits problems},
  author={Bubeck, S{\'e}bastien and Munos, R{\'e}mi and Stoltz, Gilles},
  booktitle={Algorithmic Learning Theory: 20th International Conference, ALT 2009, Porto, Portugal, October 3-5, 2009. Proceedings 20},
  pages={23--37},
  year={2009},
  organization={Springer}
}

@inproceedings{das2024learning,
  title={Learning to Explore with Lagrangians for Bandits under Unknown Linear Constraints},
  author={Das, Udvas and Basu, Debabrota},
  booktitle={International Conference on Artificial Intelligence and Statistics},
  pages={},
  year={2026},
  organization={PMLR}
}

@misc{tikhonov1977solutions,
  title={Solutions of ill-posed problems. VH Winston \& Sons},
  author={Tikhonov, Andrey N and Arsenin, Vasiliy Y},
  year={1977},
  publisher={Washington, DC: John Wiley \& Sons, New York}
}

@article{even06,
  author  = {Eyal Even-Dar and Shie Mannor and Yishay Mansour},
  title   = {Action Elimination and Stopping Conditions for the Multi-Armed Bandit and Reinforcement Learning Problems},
  journal = {Journal of Machine Learning Research},
  year    = {2006},
  volume  = {7},
  number  = {39},
  pages   = {1079--1105},
  url     = {http://jmlr.org/papers/v7/evendar06a.html}
}

@article{pacchiano2024contextual,
  title={Contextual Bandits with Stage-wise Constraints},
  author={Pacchiano, Aldo and Ghavamzadeh, Mohammad and Bartlett, Peter},
  journal={arXiv preprint arXiv:2401.08016},
  year={2024}
}

@article{fiez2019sequential,
  title={Sequential experimental design for transductive linear bandits},
  author={Fiez, Tanner and Jain, Lalit and Jamieson, Kevin G and Ratliff, Lillian},
  journal={Advances in neural information processing systems},
  volume={32},
  year={2019}
}

@misc{pacchiano2020stochastic,
      title={Stochastic Bandits with Linear Constraints}, 
      author={Aldo Pacchiano and Mohammad Ghavamzadeh and Peter Bartlett and Heinrich Jiang},
      year={2020},
      eprint={2006.10185},
      archivePrefix={arXiv},
      primaryClass={cs.LG}
}

@inproceedings{katz2018feasible,
  title={Feasible arm identification},
  author={Katz-Samuels, Julian and Scott, Clay},
  booktitle={International Conference on Machine Learning},
  pages={2535--2543},
  year={2018},
  organization={PMLR}
}

@misc{amani2019linear,
      title={Linear Stochastic Bandits Under Safety Constraints}, 
      author={Sanae Amani and Mahnoosh Alizadeh and Christos Thrampoulidis},
      year={2019},
      eprint={1908.05814},
      archivePrefix={arXiv},
      primaryClass={cs.LG}
}

@misc{kazerouni2017conservative,
      title={Conservative Contextual Linear Bandits}, 
      author={Abbas Kazerouni and Mohammad Ghavamzadeh and Yasin Abbasi-Yadkori and Benjamin Van Roy},
      year={2017},
      eprint={1611.06426},
      archivePrefix={arXiv},
      primaryClass={stat.ML}
}

@article{10.1145/3164539,
author = {Badanidiyuru, Ashwinkumar and Kleinberg, Robert and Slivkins, Aleksandrs},
title = {Bandits with Knapsacks},
year = {2018},
issue_date = {June 2018},
publisher = {Association for Computing Machinery},
address = {New York, NY, USA},
volume = {65},
number = {3},
issn = {0004-5411},
url = {https://doi.org/10.1145/3164539},
doi = {10.1145/3164539},
journal = {J. ACM},
month = {mar},
articleno = {13},
numpages = {55}
}

@inproceedings{NIPS2016_f3144cef,
 author = {Agrawal, Shipra and Devanur, Nikhil},
 booktitle = {Advances in Neural Information Processing Systems},
 editor = {D. Lee and M. Sugiyama and U. Luxburg and I. Guyon and R. Garnett},
 pages = {},
 publisher = {Curran Associates, Inc.},
 title = {Linear Contextual Bandits with Knapsacks},
 url = {https://proceedings.neurips.cc/paper_files/paper/2016/file/f3144cefe89a60d6a1afaf7859c5076b-Paper.pdf},
 volume = {29},
 year = {2016}
}

@article{10.1145/3557045,
author = {Immorlica, Nicole and Sankararaman, Karthik and Schapire, Robert and Slivkins, Aleksandrs},
title = {Adversarial Bandits with Knapsacks},
year = {2022},
issue_date = {December 2022},
publisher = {Association for Computing Machinery},
address = {New York, NY, USA},
volume = {69},
number = {6},
issn = {0004-5411},
url = {https://doi.org/10.1145/3557045},
doi = {10.1145/3557045},
journal = {J. ACM},
month = {nov},
articleno = {40},
numpages = {47}
}

@inproceedings{10.1145/2600057.2602844,
author = {Agrawal, Shipra and Devanur, Nikhil R.},
title = {Bandits with concave rewards and convex knapsacks},
year = {2014},
isbn = {9781450325653},
publisher = {Association for Computing Machinery},
address = {New York, NY, USA},
url = {https://doi.org/10.1145/2600057.2602844},
doi = {10.1145/2600057.2602844},
booktitle = {Proceedings of the Fifteenth ACM Conference on Economics and Computation},
pages = {989--1006},
numpages = {18},
location = {Palo Alto, California, USA},
series = {EC '14}
}

@InProceedings{pmlr-v49-agrawal16,
  title = 	 {An efficient algorithm for contextual bandits with knapsacks, and an extension to concave objectives},
  author = 	 {Agrawal, Shipra and Devanur, Nikhil R. and Li, Lihong},
  booktitle = 	 {29th Annual Conference on Learning Theory},
  pages = 	 {4--18},
  year = 	 {2016},
  editor = 	 {Feldman, Vitaly and Rakhlin, Alexander and Shamir, Ohad},
  volume = 	 {49},
  series = 	 {Proceedings of Machine Learning Research},
  address = 	 {Columbia University, New York, New York, USA},
  month = 	 {23--26 Jun},
  publisher =    {PMLR},
  url = 	 {https://proceedings.mlr.press/v49/agrawal16.html}
}

@inproceedings{Degenne2019PureEW,
  title={Pure Exploration with Multiple Correct Answers},
  author={R{\'e}my Degenne and Wouter M. Koolen},
  booktitle={Neural Information Processing Systems},
  year={2019},
  url={https://api.semanticscholar.org/CorpusID:60440353}
}

@article{article,
author = {Nedic, Angelia and Ozdaglar, A.},
year = {2009},
month = {07},
pages = {205-228},
title = {Subgradient Methods for Saddle-Point Problems},
volume = {142},
journal = {Journal of Optimization Theory and Applications},
doi = {10.1007/s10957-009-9522-7}
}

@misc{kaufmann2016complexity,
      title={On the Complexity of Best Arm Identification in Multi-Armed Bandit Models}, 
      author={Emilie Kaufmann and Olivier Cappé and Aurélien Garivier},
      year={2016},
      eprint={1407.4443},
      archivePrefix={arXiv},
      primaryClass={stat.ML}
}

@InProceedings{pmlr-v49-garivier16a,
  title = 	 {Optimal Best Arm Identification with Fixed Confidence},
  author = 	 {Garivier, Aurélien and Kaufmann, Emilie},
  booktitle = 	 {29th Annual Conference on Learning Theory},
  pages = 	 {998--1027},
  year = 	 {2016},
  editor = 	 {Feldman, Vitaly and Rakhlin, Alexander and Shamir, Ohad},
  volume = 	 {49},
  series = 	 {Proceedings of Machine Learning Research},
  address = 	 {Columbia University, New York, New York, USA},
  month = 	 {23--26 Jun},
  publisher =    {PMLR},
  url = 	 {https://proceedings.mlr.press/v49/garivier16a.html}
}

@misc{degenne2019nonasymptotic,
      title={Non-Asymptotic Pure Exploration by Solving Games}, 
      author={Rémy Degenne and Wouter M. Koolen and Pierre Ménard},
      year={2019},
      eprint={1906.10431},
      archivePrefix={arXiv},
      primaryClass={stat.ML}
}

@article{kaufmann2021mixture,
  author  = {Emilie Kaufmann and Wouter M. Koolen},
  title   = {Mixture Martingales Revisited with Applications to Sequential Tests and Confidence Intervals},
  journal = {Journal of Machine Learning Research},
  year    = {2021},
  volume  = {22},
  number  = {246},
  pages   = {1--44},
  url     = {http://jmlr.org/papers/v22/18-798.html}
}

@book{berge1963topological,
  title={Topological Spaces: Including a Treatment of Multi-valued Functions, Vector Spaces and Convexity},
  author={Berge, C.},
  lccn={a64001063},
  url={https://books.google.fr/books?id=0QJRAAAAMAAJ},
  year={1963},
  publisher={Macmillan}
}

@inproceedings{garivier:hal-03369546,
  TITLE = {{Epsilon Best Arm Identification in Spectral Bandits}},
  AUTHOR = {Garivier, Aur{\'e}lien and Koc{\'a}k, Tom{\'a}{\v s}},
  URL = {https://hal.science/hal-03369546},
  BOOKTITLE = {{Thirtieth International Joint Conference on Artificial Intelligence \{IJCAI-21\}}},
  ADDRESS = {Montreal, Canada},
  PUBLISHER = {{International Joint Conferences on Artificial Intelligence Organization}},
  PAGES = {2636-2642},
  YEAR = {2021},
  MONTH = Aug,
  DOI = {10.24963/ijcai.2021/363},
  HAL_ID = {hal-03369546},
  HAL_VERSION = {v1},
}

@inproceedings{thomas2015high,
  title={High-confidence off-policy evaluation},
  author={Thomas, Philip and Theocharous, Georgios and Ghavamzadeh, Mohammad},
  booktitle={Proceedings of the AAAI Conference on Artificial Intelligence},
  volume={29},
  year={2015}
}

@article{bui2024critical,
  title={A critical review of safe reinforcement learning techniques in smart grid applications},
  author={Bui, Van-Hai and Das, Srijita and Hussain, Akhtar and Hollweg, Guilherme Vieira and Su, Wencong},
  journal={arXiv preprint arXiv:2409.16256},
  year={2024}
}

@article{kumari2021reinforcement,
  title={A reinforcement-learning-based secure demand response scheme for smart grid system},
  author={Kumari, Aparna and Tanwar, Sudeep},
  journal={IEEE Internet of Things Journal},
  volume={9},
  number={3},
  pages={2180--2191},
  year={2021},
  publisher={IEEE}
}

@inproceedings{li2024cardinality,
  title={Cardinality and bounding constrained portfolio optimization using safe reinforcement learning},
  author={Li, Yiran and Du, Nanjiang and Song, Xingke and Yang, Xiaoying and Cui, Tianxiang and Xue, Ning and Farjudian, Amin and Ren, Jianfeng and Cheah, Wooi Ping},
  booktitle={2024 International Joint Conference on Neural Networks (IJCNN)},
  pages={1--8},
  year={2024},
  organization={IEEE}
}

@article{wang2025risk,
  title={Risk-Sensitive Deep Reinforcement Learning for Portfolio Optimization},
  author={Wang, Xinyao and Liu, Lili},
  journal={Journal of Risk and Financial Management},
  volume={18},
  number={7},
  pages={347},
  year={2025},
  publisher={MDPI}
}

@article{gangrade2024testing,
  title={Testing the feasibility of linear programs with bandit feedback},
  author={Gangrade, Aditya and Gopalan, Aditya and Saligrama, Venkatesh and Scott, Clayton},
  journal={arXiv preprint arXiv:2406.15648},
  year={2024}
}

@inproceedings{gangrade2024safe,
  title={Safe linear bandits over unknown polytopes},
  author={Gangrade, Aditya and Chen, Tianrui and Saligrama, Venkatesh},
  booktitle={The Thirty Seventh Annual Conference on Learning Theory},
  pages={1755--1795},
  year={2024},
  organization={PMLR}
}

@article{wang2021fast,
  title={Fast pure exploration via frank-wolfe},
  author={Wang, Po-An and Tzeng, Ruo-Chun and Proutiere, Alexandre},
  journal={Advances in Neural Information Processing Systems},
  volume={34},
  pages={5810--5821},
  year={2021}
}

@misc{ossb,
      title={Minimal Exploration in Structured Stochastic Bandits}, 
      author={Richard Combes and Stefan Magureanu and Alexandre Proutiere},
      year={2017},
      eprint={1711.00400},
      archivePrefix={arXiv},
      primaryClass={stat.ML},
      url={https://arxiv.org/abs/1711.00400}, 
}

@phdthesis{soare2015sequential,
  title={Sequential resource allocation in linear stochastic bandits},
  author={Soare, Marta},
  year={2015},
  school={Universit{\'e} Lille 1-Sciences et Technologies}
}

@article{clerico2024optimal,
  title={Optimal e-value testing for properly constrained hypotheses},
  author={Clerico, Eugenio},
  journal={arXiv preprint arXiv:2412.21125},
  year={2024}
}

@article{agrawal2025stopping,
  title={On Stopping Times of Power-one Sequential Tests: Tight Lower and Upper Bounds},
  author={Agrawal, Shubhada and Ramdas, Aaditya},
  journal={arXiv preprint arXiv:2504.19952},
  year={2025}
}

@inproceedings{poiani2025pure,
  title={Pure exploration with infinite answers},
  author={Poiani, Riccardo and Bernasconi, Martino and Celli, Andrea},
  booktitle={Proceedings of The 29th International Conference on Artificial Intelligence and Statistics},
  series={Proceedings of Machine Learning Research},
  volume={300},
  pages={2989--2997},
  year={2026}
}

@article{jourdan2022top,
  title={Top two algorithms revisited},
  author={Jourdan, Marc and Degenne, R{\'e}my and Baudry, Dorian and de Heide, Rianne and Kaufmann, Emilie},
  journal={Advances in Neural Information Processing Systems},
  volume={35},
  pages={26791--26803},
  year={2022}
}

@article{chen2018robust,
  title={A robust learning approach for regression models based on distributionally robust optimization},
  author={Chen, Ruidi and Paschalidis, Ioannis Ch},
  journal={Journal of Machine Learning Research},
  volume={19},
  number={13},
  pages={1--48},
  year={2018}
}

@article{laurent2000adaptive,
  title={Adaptive estimation of a quadratic functional by model selection},
  author={Laurent, Beatrice and Massart, Pascal},
  journal={The Annals of Statistics},
  volume={28},
  number={5},
  pages={1302--1338},
  year={2000}
}

@inproceedings{abbasi2011improved,
  title={Improved algorithms for linear stochastic bandits},
  author={Abbasi-Yadkori, Yasin and P{\'a}l, D{\'a}vid and Szepesv{\'a}ri, Csaba},
  booktitle={Advances in Neural Information Processing Systems},
  volume={24},
  year={2011}
}

@inproceedings{wu2016conservative,
  title={Conservative bandits},
  author={Wu, Yifan and Shariff, Roshan and Lattimore, Tor and Szepesv{\'a}ri, Csaba},
  booktitle={International Conference on Machine Learning},
  year={2016}
}

@inproceedings{jourdan2022choosing,
  title={Choosing Answers in $\varepsilon$-Best-Answer Identification for Linear Bandits},
  author={Jourdan, Marc and Degenne, R{\'e}my},
  booktitle={International Conference on Machine Learning},
  year={2022}
}

@inproceedings{katz2019top,
  title={Top feasible arm identification},
  author={Katz-Samuels, Julian and Scott, Clayton},
  booktitle={International Conference on Artificial Intelligence and Statistics},
  year={2019}
}

@article{bubeck2015convex,
  title={Convex Optimization: Algorithms and Complexity},
  author={Bubeck, S{\'e}bastien},
  journal={Foundations and Trends in Machine Learning},
  volume={8},
  number={3--4},
  pages={231--357},
  year={2015}
}

@book{aliprantis2006infinite,
  title={Infinite Dimensional Analysis: A Hitchhiker's Guide},
  author={Aliprantis, Charalambos D. and Border, Kim C.},
  edition={3},
  year={2006},
  publisher={Springer}
}

\clearpage
\appendix
 
\part{Appendix}

\section{\MakeUppercase{Notations}}
\begin{table}[h!]
\centering
\small
\begin{tabular}{l|l}

\toprule
\textbf{Symbol} & \textbf{Description} \\
\midrule

\multicolumn{2}{l}{\textit{General Notation}} \\
$[n]$ & Set $\{1,2,\dots,n\}$ \\
$x, \mathbf{x}, \mathcal{X}$ & Scalar, vector, and set respectively \\
$\|\cdot\|_p$ & $\ell_p$-norm \\
$\Delta_K$ & Probability simplex over $K$ arms \\
$\sint$ & $ = \{\bomega\in\simplex: \bomega_a > 0, \forall a\in[K] \}$ (relative interior of the simplex)\\
$\Delta_c$ & $ = \{\bomega\in\simplex: \bomega_a \ge c, \forall a\in[K] \}$ for $c\in(0,1/K)$\\
$\mathrm{KL}(P \| Q)$ & Kullback–Leibler divergence between distributions \\
$\mathrm{conv}(\cA)$ & Convex hull of a set $\cA$\\

\midrule
\multicolumn{2}{l}{\textit{Bandit Model}} \\
$K$ & Number of arms \\
$A_t$ & Arm selected at time $t$ \\
$R_t, C_t$ & Reward and cost observed at time $t$ \\
$\mathcal{H}_t$ & History up to time $t$ \\
$\bnu$ & Bandit instance \\

\midrule
\multicolumn{2}{l}{\textit{Reward and Cost Distributions}} \\
$P_a, C_a$ & Reward and cost distributions of arm $a$ \\
$\bmu$ & Vector of mean rewards \\
$\costmat$ & Constraint matrix \\
$d$ & Number of constraints \\

\midrule
\multicolumn{2}{l}{\textit{Policies and Optimization}} \\
$\bp \in \simplex$ & Policy (distribution over arms) \\
$\opt(\bnu)$ & Safely optimal policy (SOP) \\
$\hat{\bp}$ & Recommended policy \\
$\Pi(\bnu, \epsilon)$ & Set of $\epsilon$-optimal safe policies \\

\midrule
\multicolumn{2}{l}{\textit{Linear Bandit Setting}} \\
$\bX$ & Feature matrix $[x_1, \dots, x_K]$ \\
$\bx_t$ & action chosen at time $t$\\
$\btheta$ & Unknown reward parameter \\
$B$ & Unknown constraint parameter \\
$r_t$ & Observed reward at time $t$ \\
$c_t$ & Observed cost at time $t$ \\
$\Sigma$ & Noise covariance matrix \\

\midrule
\multicolumn{2}{l}{\textit{Sampling and Complexity}} \\
$\bomega \in \simplex$ & Sampling allocation \\
$\bomega^\star$ & Oracle (optimal) allocation \\
$\tau_\delta$ & Stopping time \\
$\delta$ & Confidence level \\
$T^\star(\bnu)$ & Characteristic time of exact identification \\
$T^{\star}(\bnu,\epsilon)$ & Characteristic time in the unstructured bandit setting \\
$T^{\star}_{\rm lin}(\bnu,\epsilon)$ & Characteristic time in the linear bandit setting \\
$N_{a,t}$ & Number of pulls of arm $a$ up to time $t$ \\

\midrule
\multicolumn{2}{l}{{\textit{Answer Selection}}} \\
{$\Fstar(\bp\mid\bnu)$} & {$\max_{\bomega\in\simplex}F(\bomega,\bp\mid\bnu)$, best value achievable for answer $\bp$} \\
{$\cE(\correctset)$} & {Set of easiest answers, $\argmax_{\bp\in\correctset}\Fstar(\bp\mid\bnu)$} \\
{$\Grid$, $\eta$} & {Finite grid of candidate answers of mesh $\eta$ in $\ell_1$, with a fixed order $\prec$} \\
{$\bp_t$} & {Answer selected at round $t$ (Equation~\eqref{eq:answer_selection}), updated at rounds $t_k=2^k$} \\
{$\kapeta$, $\Tstareta$} & {$\max_{\bg\in\Grid}\Fstar(\bg\mid\bnu)$ and $\kapeta^{-1}$, characteristic time of the grid} \\
{$\pbar$} & {Sticky easiest grid answer, first maximiser of $\Fstar(\cdot\mid\bnu)$ on $\Grid$} \\
{$\cP$, $f_\pi$} & {Pieces of the objective, Equation~\eqref{eq:pieces}} \\
{$\Cev{t}$, $\varrho_t$} & {Concentration event and its radius (Lemma~\ref{lemm:concentration_event})} \\

\bottomrule
\end{tabular}

\end{table}
\clearpage
\section{\MakeUppercase{Proof of Lower Bounds for Exact Identification}}\label{app:exact}

In this section, first we present formal proof for the fundamental hardness in identification of the \textit{unique} \eqref{eq:sop}, i.e., a lower bound on the expected number of interaction needed to do so. Then we prove existence of a statistical instability in Lemma~\ref{lem:stat_instability}. It shows that we can create indistinguishable alternative instances by only perturbing a single constraint that is \textit{active} for the \eqref{eq:sop}. 

\subsection{Lower Bound}\label{sec:lower_bound}

\begin{replemma}{lemma:lower_bound_correctness}[Lower bound on expected stopping time under $\delta$-correctness]

For any bandit model $\bnu = \{P_a , C_a\}_{a=1}^K$ and $\delta\in(0,1)$, expected stopping time any $\delta$-correct pure exploration strategy to identify the unique  \eqref{eq:sop} satisfies,    $$\mathbb{E}_{\bnu}[\tau_{\delta}] \geq T^{\star}\left(\bnu\right) \log (1/(2.4 \delta))$$ where
\begin{align*}
    T^{\star}\left(\bnu\right)^{-1}
   =\sup_{\bomega\in\simplex}\inf_{\blambda\in \altcorrect} \sum_{a=1}^K \bomega_a \KL{P_a,C_a}{P'_a,C'_a}
\end{align*}
\end{replemma}
\begin{proof}
Let $\pol$ be a $\delta$-correct policy. Let $\bnu$ be a bandit instance and $\blambda \in \altcorrect$, where the alternative instances are all instances $$\Lambda (\bnu) \defn \{\blambda \defn (P'_a, C'_a)_{a \in [K]} \text{ s.t. } \bp^\star(\blambda) \neq \bp^\star(\bnu) \}.$$

The data-processing inequality gives that
\begin{align}
\KL{\mathbb{P}_{\bnu, \pol}}{\mathbb{P}_{\blambda, \pol}} & \geq \mathrm{kl}\left(\mathbb{P}_{\bnu, \pol}\left(\hat{\bp}=\bp^{\star}(\bnu)\right), \mathbb{P}_{\blambda, \pol}\left(\hat{\bp}=\bp^{\star}(\bnu)\right)\right) \notag\\
& \geq \mathrm{kl}(1-\delta, \delta) .
\end{align}
where the second inequality is because $\pol$ is $\delta$-correct i.e. $\mathbb{P}_{\bnu, \pol}\left(\hat{\bp}=\bp^{\star}(\bnu)\right) \geq 1 - \delta$ and $\mathbb{P}_{\blambda, \pol}\left(\hat{\bp}=\bp^{\star}(\bnu)\right) \leq \delta$, and the monotonicity of the $\mathrm{kl}$.
Since this inequality holds for all $\blambda \in \altcorrect$, we get
\begin{align*}
    \mathrm{kl}(1- &\delta, \delta)  \leq \inf_{\blambda \in \altcorrect} \sum_{a = 1}^K \expect[N_a(\tau_{\delta})] \KL{P_a ,C_a}{P'_a , C'_a}\\
    & \stackrel{(a)}{=} \expect_{\bnu}[\tau_{\delta}] \inf_{\blambda \in \altcorrect} \sum_{a=1}^K \frac{\expect\left[N_a(\tau_{\delta})\right]}{\expect_{\bnu}[\tau_{\delta}]} \KL{P_a ,C_a}{P'_a , C'_a}\\
    & \stackrel{(b)}{\leq} \expect_{\bnu}[\tau_{\delta}]\left(\sup _{\bomega \in \simp} \inf _{\blambda \in \altcorrect} \sum_{a=1}^K \bomega_a \KL{P_a ,C_a}{P'_a , C'_a}  \right) \: .
\end{align*}

(a) is due to the fact that $\expect_{\bnu}[\tau_{\delta}]$ does not depend on $\blambda$. (b) is obtained by noting that the vector $\left(\bomega_a\right)_{a \in[K]} \triangleq \left(\frac{\mathbb{E}_{\bnu, \pol}\left[N_a(\tau_{\delta})\right]}{\mathbb{E}_{\bnu, \pol}[\tau_{\delta}]}\right)_{a \in[K]}$ belongs to the simplex $\Delta_\arms$. 

By noting that for $\delta \in(0,1), \mathrm{kl}(1-\delta, \delta) \geq \log (1 / 2.4 \delta)$, we get

$$\mathbb{E}_{\bnu}[\tau_{\delta}] \geq T^{\star}\left(\bnu\right) \log (1/(2.4 \delta))$$ with
\begin{align*}
    T^{\star}\left(\bnu\right)^{-1 } \defn\sup\limits_{\bomega \in \simp} \inf\limits_{\blambda \in \altcorrect}  \sum_{a =1}^K \bomega_a \KL{P_a ,C_a}{P'_a , C'_a}
\end{align*}    
\end{proof}

The above lower bound is only valid under the assumption that there \textbf{exists} a unique \eqref{eq:sop} given any bandit instance $\bnu = \{P_a, C_a\}_{a=1}^K$. One might be interested to characterise the lower bound on the expected number of samples required to recommend a policy that is (only) feasible with high probability. We present it below.

\begin{lemma}[Lower bound on expected stopping time under $\delta'$ feasibility]\label{lemma:lower_bound_feasibility}

For any bandit model $\bnu = \{P_a , C_a\}_{a=1}^K$ and $\delta'\in(0,1)$, any $\delta'$-feasible pure exploration strategy satisfies,
$$\mathbb{E}_{\bnu}[\tau_{\delta'}] \geq T^{\star}_C\left(\bnu\right) \log (1/(2.4 \delta'))$$ 
where $$T^{\star}_C\left(\bnu\right)^{-1 } \defn \sup\limits_{\bomega \in \simp} \inf\limits_{\blambda \in \Lambda_C(\bnu)}  \sum\limits_{a \in [K]} \bomega_a \KL{C_a}{C'_a}.$$ and {$\Lambda_C(\bnu) \defn \{\blambda \defn (P_a, C'_a)_{a \in [K]} \text{ s.t. } \forall \bp \in \Delta_K: \;  \costmat\bp \leq \mathbf{0} \Rightarrow \costmat' \bp  \nleq \mathbf{0} \}$, the instances under which no policy that is feasible for $\bnu$ remains feasible.}

\end{lemma}

\begin{proof}
Let $\pol$ be a $\delta'$-feasible policy. Let $\bnu$ be a bandit instance and $\blambda \in \Lambda_C (\bnu)$, where the alternative instances are all instances {$$\Lambda_C(\bnu) \defn \{\blambda \defn (P_a, C'_a)_{a \in [K]} \text{ s.t. } \forall \bp \in \Delta_K: \;  \costmat\bp \leq \mathbf{0} \Rightarrow \costmat' \bp  \nleq \mathbf{0} \}$$ where $\costmat' = (\costmat'_a)_{a \in [K]}$, $\costmat'_a \defn \expect_{X \sim C'_a}[X]$ and for $X \in \real^d$, $X \nleq 0  \Leftrightarrow \exists  
 j \in [d]: X_j > 0$, and  $X \leq 0  \Leftrightarrow \forall  
 j \in [d]: X_j \leq 0$.}

The data-processing inequality gives that
\begin{align}
\KL{\mathbb{P}_{\bnu, \pol}}{\mathbb{P}_{\blambda, \pol}} & \geq \mathrm{kl}\left(\mathbb{P}_{\bnu, \pol}\left( \costmat \hat{\bp} \leq \mathbf{0} \right), \mathbb{P}_{\blambda, \pol}\left(\costmat \hat{\bp} \leq \mathbf{0}\right)\right) \notag\\
& \geq \mathrm{kl}(1-\delta', \delta') .
\end{align}
where the second inequality is because $\pol$ is $\delta'$-feasible i.e. $\mathbb{P}_{\bnu, \pol}\left(\costmat \hat{\bp} \leq \mathbf{0}\right) \geq 1 - \delta'$ and $\mathbb{P}_{\blambda, \pol}\left(\costmat \hat{\bp} \leq \mathbf{0}\right) \leq \mathbb{P}_{\blambda, \pol}\left(\costmat' \hat{\bp} \nleq \mathbf{0}\right)  \leq \delta'$, and the monotonicity of the $\mathrm{kl}$.

Since this inequality holds for all $\blambda \in \Lambda_C (\bnu)$, we get
\begin{align*}
    \mathrm{kl}(1- &\delta', \delta')  \leq \inf_{\blambda \in \Lambda_C (\bnu)} \sum_{a = 1}^K \expect[N_a(\tau_{\delta'})] \KL{P_a ,C_a}{P_a , C'_a}\\
    & \stackrel{(a)}{=} \expect[\tau_{\delta'}] \inf_{\blambda \in \Lambda_C(\bnu)} \sum_{a=1}^K \frac{\expect\left[N_a(\tau_{\delta'})\right]}{\expect[\tau_{\delta'}]} \KL{P_a ,C_a}{P_a , C'_a}\\
    & \stackrel{(b)}{\leq} \expect[\tau_{\delta'}]\left(\sup _{\bomega \in \simp} \inf _{\blambda \in \Lambda_C (\bnu)} \sum_{a=1}^K \bomega_a \KL{P_a ,C_a}{P_a , C'_a} \right) \: .
\end{align*}

(a) is due to the fact that $\expect[\tau_{\delta'}]$ does not depend on $\blambda$. (b) is obtained by noting that the vector $\left(\bomega_a\right)_{a \in[K]} \triangleq \left(\frac{\mathbb{E}_{\bnu, \pol}\left[N_a(\tau_{\delta'})\right]}{\mathbb{E}_{\bnu, \pol}[\tau_{\delta'}]}\right)_{a \in[K]}$ belongs to the simplex $\Delta_\arms$. 

By noting that for $\delta' \in(0,1)$, $\mathrm{kl}(1-\delta', \delta') \geq \log (1 / (2.4 \delta'))$, and $\KL{P_a,C_a}{P_a,C'_a}=\KL{C_a}{C'_a}$ we get---
$$\mathbb{E}_{\bnu}[\tau_{\delta'}] \geq T^{\star}_C\left(\bnu\right) \log (1/(2.4 \delta'))$$ 
with $$T^{\star}_C\left(\bnu\right)^{-1 } \defn \sup\limits_{\bomega \in \simp} \inf\limits_{\blambda \in \Lambda_C(\bnu)}  \sum\limits_{a \in [K]} \bomega_a \KL{C_a}{C'_a}.$$    
\end{proof}

\subsection{Impossibility of Learning under $\delta$-correctness}
\begin{replemma}{lem:stat_instability}[Statistical instability of exact identification]
     Let $\bnu \defn (\bmu_a, \costmat_a)_{a=1}^K$ have Gaussian costs $C_a \sim \mathcal{N}_d (\costmat_a, \sigma^2 \identity_d)$, independent of the rewards, and at least one tight constraint at the optimal solution $\opt(\bnu)$, i.e., $\exists j \in [d]$ such that $\sum_{a=1}^K \costmat_{j,a}\opt_a(\bnu) = 0$. Then, for every $\delta\in(0,1/2)$, every $\delta$-correct algorithm and every $\varepsilon>0$, $\mathbb{E}_{\bnu}[\tau_{\delta}] \geq \frac{2\sigma^2\mathrm{kl}(1- \delta, \delta)   }{\varepsilon^2}$. Hence $\mathbb{E}_{\bnu}[\tau_{\delta}] = \infty$.  
\end{replemma}

\begin{proof}

Let $\pol$ be a $\delta$-correct. Let $\bnu$ be a bandit instance and $\blambda \in \altcorrect$, where the alternative instances are all instances $$\Lambda (\bnu) \defn \{\blambda \defn (P'_a, C'_a)_{a \in [K]} \text{ s.t. } \bp^\star(\blambda) \neq \bp^\star(\bnu) \}.$$

The data-processing inequality gives that
\begin{align}
\KL{\mathbb{P}_{\bnu, \pol}}{\mathbb{P}_{\blambda, \pol}} & \geq \mathrm{kl}\left(\mathbb{P}_{\bnu, \pol}\left(\phat=\bp^{\star}(\bnu)\right), \mathbb{P}_{\blambda, \pol}\left(\phat=\bp^{\star}(\bnu)\right)\right) \notag\\
& \geq \mathrm{kl}(1-\delta, \delta) .
\end{align}
where the second inequality is because $\pol$ is $\delta$-correct i.e. $\mathbb{P}_{\bnu, \pol}\left(\phat=\opt(\bnu)\right) \geq 1 - \delta$ and $\mathbb{P}_{\blambda, \pol}\left(\phat = \opt(\bnu)\right) \leq \delta$, and the monotonicity of the $\mathrm{kl}$.
Since this inequality holds for all $\blambda \in \altcorrect$, we get
\begin{align*}
    &\mathrm{kl}(1- \delta, \delta)  \leq \inf_{\blambda \in \altcorrect} \sum_{a = 1}^K \expect[N_a(\tau_{\delta})] \KL{P_a ,C_a}{P'_a , C'_a}\\
    \implies&\mathrm{kl}(1- \delta, \delta)  \leq \expect[\tau_{\delta}]\left(\inf_{\blambda \in \altcorrect} \sum_{a = 1}^K \bomega_a \KL{P_a ,C_a}{P'_a , C'_a}\right).
\end{align*}
\textit{Defining the harder case (Only changing constraints).} Let us define a specific alternative environment $(P'_a, C'_a)_{a=1}^K \in \altcorrect$ such that $\expect_{R\sim P'_a}[R] = \bmu_a$ and $\expect_{C\sim C'_a}[C] = \costmat'_a$. Specifically, for an index $j \in [d]$ with $\sum_{a=1}^K \costmat_{j,a}\opt_a(\bnu)=0$, we define $\costmat'_{j,a} \defn \costmat_{j,a} + \varepsilon$ for all $a \in [K]$, and $\costmat'_{i,a} \defn \costmat_{i,a}$ for all $i\neq j$ and $a\in[K]$. Then $\costmat'_j\opt(\bnu)=\varepsilon>0$, so $\opt(\bnu)$ is infeasible under $\costmat'$ and $\blambda\in\altcorrect$. Thus, we have

\begin{align*}
   \mathrm{kl}(1- \delta, \delta)  \leq \expect[\tau_{\delta}]\left(\inf_{\blambda \in \altcorrect} \sum_{a = 1}^K \bomega_a \KL{P_a ,C_a}{P'_a , C'_a}\right) \leq \expect[\tau_{\delta}]\left(\sum_{a = 1}^K \bomega_a \KL{C_a}{C'_a}\right). 
\end{align*}

Now, let us characterise this hardness for Multi-variate Gaussian cost vectors. Specifically, we assume $C_a \sim \mathcal{N}_d (\costmat_a, \sigma^2 \identity_d)$ and $C'_a \sim \mathcal{N}_d (\costmat'_a, \sigma^2 \identity_d)$. Thus,
\begin{align}
    \mathrm{kl}(1- \delta, \delta)  \leq \expect[\tau_{\delta}]\left(\sum_{a = 1}^K \bomega_a \KL{\costmat_a}{\costmat'_a} \right)\label{eqn:data_processong_for_impossibility}
\end{align}
Now, following the definition of $\costmat'_a$, we have $\KL{\costmat_a}{\costmat'_a} = \frac{\varepsilon^2}{2\sigma^2}$. Hence, Equation \eqref{eqn:data_processong_for_impossibility} yields,
\begin{align*}
    &\mathrm{kl}(1- \delta, \delta)  \leq \expect[\tau_{\delta}]\left(\sum_{a = 1}^K \bomega_a\frac{\varepsilon^2}{2\sigma^2}\right) = \expect[\tau_{\delta}] \frac{\varepsilon^2}{2\sigma^2}\\ 
    \implies& \expect[\tau_{\delta}] \geq \frac{2\sigma^2\mathrm{kl}(1- \delta, \delta)   }{\varepsilon^2}
\end{align*}
The choice of $\varepsilon$ can be arbitrarily close to $0$, since for any positive value of $\varepsilon$, $\costmat'_j\opt(\bnu)=\varepsilon>0$, so $\opt(\bnu)$ is infeasible with respect to the alternative constraint matrix $\costmat'$. The monotonicity of $\mathrm{kl}$ used above requires $\delta<1/2$, so that $\mathrm{kl}(1-\delta,\delta)>0$. Since the bound holds for every $\varepsilon>0$ and its left-hand side does not depend on $\varepsilon$, $\expect [\tau_{\delta}] = \infty$.    
\end{proof}

We extend Lemma~\ref{lem:stat_instability} to prove even a stronger result. Under similar conditions as Lemma~\ref{lem:stat_instability} we prove that any arm in the support of $\opt(\bnu)$ has to be pulled infinitely many times in order to identify \eqref{eq:sop}. 
\begin{lemma}[Learning Impossibility under $\delta$-correctness (Stronger result)]
     Let there exists at least one tight constraint at the optimal solution $\opt(\bnu)$ i.e., $\exists \text{ at least one index } j \in [d] \text{ s.t. } \sum_{a=1}^K \costmat_{j,a}\opt_a(\bnu) = 0$. Under the model of Lemma~\ref{lem:stat_instability}, for every $\delta\in(0,1/2)$, every $\delta$-correct algorithm, every arm $a$ with $\opt_a(\bnu)>0$ and every $\varepsilon>0$, $\expect[N_a(\tau_{\delta})] \geq \frac{ 2\sigma^2\mathrm{kl}(1- \delta, \delta) }{\varepsilon^2}$.Hence $\expect[N_a(\tau_{\delta})]=\infty$.
\end{lemma}

\begin{proof}
    We start from the data-processing inequality:
\begin{align*}
    \mathrm{kl}(1- \delta, \delta)  \leq \inf_{\blambda \in \altcorrect} \sum_{a = 1}^K \expect[N_a(\tau_{\delta})] \KL{P_a ,C_a}{P'_a , C'_a}.
\end{align*}
Now, define an alternative environment where $(P'_a, C'_a)_{a=1}^K \in \altcorrect$ such that $\expect_{R\sim P'_a}[R] = \bmu_a$ and $\expect_{C\sim C'_a}[C] = \costmat'_a$. Specifically, for the fixed arm $a$ with $\opt_a(\bnu)>0$ and the tight constraint $j$, we define $\costmat'_{j,a} \defn \costmat_{j,a} + \varepsilon$, and leave all the other entries and all the other arms unchanged. Then $\costmat'_j\opt(\bnu)=\varepsilon\,\opt_a(\bnu)>0$, so $\opt(\bnu)$ is infeasible under $\costmat'$ and $\blambda\in\altcorrect$; only the term of arm $a$ survives in the sum. Thus, we have,
\begin{align*}
    \mathrm{kl}(1- \delta, \delta)  \leq   \sum_{a = 1}^K \expect[N_a(\tau_{\delta})] \KL{\costmat_a}{\costmat'_a} = \expect[N_a(\tau_{\delta})] \KL{\costmat_a}{\costmat'_a}
\end{align*}
Now, let us characterise this hardness for Multi-variate Gaussian cost vectors. Specifically, we assume $C_a \sim \mathcal{N}_d (\costmat_a, \sigma^2 \identity_d)$ and $C'_a \sim \mathcal{N}_d (\costmat'_a, \sigma^2 \identity_d)$. Thus,
\begin{align*}
    &\mathrm{kl}(1- \delta, \delta)  \leq  \expect[N_a(\tau_{\delta})] \KL{\costmat_a}{\costmat'_a} = \expect[N_a(\tau_{\delta})] \frac{\varepsilon^2}{2\sigma^2}\\
    \implies& \expect[N_a(\tau_{\delta})] \geq \frac{ 2\sigma^2\mathrm{kl}(1- \delta, \delta) }{\varepsilon^2}
\end{align*}

Thus, $\varepsilon \rightarrow 0$ forces the expected number of interaction $\expect [N_a(\tau_{\delta})] \rightarrow \infty$.

\end{proof}

Then, the natural question arises:

\begin{center}
    \textit{What are the necessary conditions for a $\delta$-correct policy to be learnable?}
\end{center}

\textit{New Goal.} Rather than going for exact optimality, we now relax the optimisation goal to find a safe $\epsilon$-optimal ($\epsilon>0$) policy, that is a policy that has reward inside an $\epsilon$-ball around the reward of $\opt(\bnu)$, i.e., \eqref{eq:sop}. 

In the next section, we characterise the fundamental hardness of identifying such a $\epsilon$-optimal safe policy.

\clearpage
\section{\MakeUppercase{Lower Bound for Identifying S$\epsilon$OP in Unstructured Bandits}}\label{app:lb_unstructured}

We first remind definition of the set of \textit{correct answers} and our choice of \textit{reward-cost model}. 
\begin{repdefinition}{def:correct set}[S$\epsilon$OP Set]
The set of $\epsilon$-optimal safe policies is defined as
    $\correctset \defn \{ \bp \in\simplex \mid \bmu^{\top}\bp + \epsilon \geq V(\bnu) \wedge \costmat\bp \le \mathbf{0} \}$ for some $\epsilon > 0$, where $V(\bnu)\defn\max_{\bq\in\simplex:\costmat\bq\le\mathbf{0}}\bmu^\top\bq$.
\end{repdefinition}

\begin{definition}[$d$-Parameter Exponential Family]\label{def:exp_family}
Let $X = (X_1,\ldots,X_d)$ be a $d$-dimensional random vector with a distribution $P_\theta, \theta \in \Theta$ and mean $\bmu \in \mathcal M \subset \reals^d$. Suppose $X_1,\ldots, X_d$ are jointly continuous. Then, the family of distributions $\{P_\theta, \theta \in \Theta\}$ belongs to the $d$ parameter exponential family if its density of $X$ can be represented as $f(X\vert\theta) \eqdef h(X) \exp\left( \eta(\theta)T(X)- \psi(\theta)\right)$. $\eta : \Theta \rightarrow \mathbb{R}^s$ is the natural parametrization for some $s \geq d$. $T : \mathbb{R}^d \rightarrow \mathbb{R}^s$ is the sufficient statistic for the natural parameter. $h(\boldsymbol{X})$ is the base density such that $h: \mathbb{R}^d \rightarrow [0,\infty)$. Finally, $\psi(\boldsymbol{\theta}) = \log \left( \int_{\mathcal{X}} h(\boldsymbol{X}) \exp\left( \langle \eta(\boldsymbol{\theta}), T(\boldsymbol{X})\rangle \mathrm{d}\boldsymbol{x}\right) \right)$ is the log-normaliser or log-partition function. Additionally, we assume that the exponential family is non-singular, i.e. $\nabla^2_{\theta}\psi(\theta) \geq \beta$ for some $\beta>0$ and for all $\theta$.
\end{definition}

\textit{Goal.} To recommend a policy $\phat$ such that \textit{$\phat$ is $\epsilon$-optimal and safe with confidence at least $(1-\delta)$}:
\begin{align*}
    \prob\left(\phat \in \correctset\right) \geq 1-\delta
\end{align*}
i.e., reward of the recommended policy is at most $\epsilon$ away that of the true optimal policy $\opt(\bnu)$.

\begin{reptheorem}{thm:lb_unstructured}[Lower bound on expected stopping time for unstructured bandits]
    For a bandit instance $\bnu$ satisfying Assumption~\ref{assmp:constraint_matrix_and_mean} and $\delta\in(0,1)$, any $\delta$-correct pure explorer for identifying an $\epsilon$-optimal safe policy satisfies    
    $$\lim\inf_{\delta\rightarrow 0}\frac{\mathbb{E}_{\bnu}[\tau_{\delta}]}{\log (1/\delta)} \geq T^{\star}\left(\bnu,\epsilon\right) \,,$$  
\begin{align*}%
\text{s.t. }T^{\star}\left(\bnu,\epsilon\right)^{-1}= \max_{\bp\in\correctset} \max_{\bomega\in\simplex} \min\Bigg\{ &\min_{\bq\in\simplex}\min_{\substack{\bmu'\in \cD_{\bmu}: \bmu'^{\top} (\bq-\bp) \geq \epsilon\\\costmat'\in \cD_{\costmat}:\costmat'\bq \leq \mathbf{0} }}\sum_{a=1}^K \bomega_a \KL{\bmu_a,\costmat_a}{\bmu'_a,\costmat'_a}, \notag\\
&\min_{\substack{\bmu'\in\cD_{\bmu}\\j\in[d],\costmat' \in\cD_{\costmat}:\costmat'_j \bp \geq 0}}\sum_{a=1}^K \bomega_a \KL{\bmu_a,\costmat_a}{\bmu'_a ,\costmat'_a} \Bigg\}\,.
\end{align*}
\end{reptheorem}

\begin{proof}

\textbf{Step 1: Lower bound for identifying one of the $\epsilon$-optimal safe policy in \seop{} set.}
We observe that our set of correct answers i.e., $\correctset$ has infinitely many possible candidate policies. Thus, proving the new lower bound requires extending the lower bound proved in Lemma~\ref{lemma:lower_bound_correctness} with \citet{poiani2025pure}'s argument for infinitely many correct answers. \citet{poiani2025pure} states the desired extension to $\correctset$ is provable if Conditions 1 and 2 are met.

\begin{enumerate}[leftmargin=2cm]
    \item[Condition 1] \textbf{Compactness:} The model class is compact, i.e., the reward and cost domains $(\cD_{\bmu},\cD_{\costmat})$ are compact. Additionally, the set of all possible answers is compact, and the correspondence between an instance and its set of correct answers, i.e., $\bnu \rightrightarrows \correctset$, is compact-valued and continuous.
    \item[Condition 2]  \textbf{Identifiability:} Some correct answer must remain correct throughout a neighbourhood of the true instance. Mathematically, for all $\bnu \in (\cD_{\bmu}, \cD_{\costmat})$, there exists at least a correct answer $\bar\bp \in \correctset$ such that $\bnu \notin \cl{\Lambda(\bnu,\bar\bp,\eps)}$.
\end{enumerate}

We verify these two conditions for the safely $\epsilon$-optimal policy identification. Throughout, $\cD\defn(\cD_{\bmu},\cD_{\costmat})$ denotes the domain, $V(\bnu)\defn\max_{\bp\in\simplex:\costmat\bp\le\mathbf{0}}\bmu^\top\bp$ is the optimal value of \eqref{eq:sop}, and $C(\bnu)\defn2\max_{a\in[K]}|\bmu_a|$.

\textit{A correct answer with slack.} Fix $\bnu_0=(\bmu,\costmat)\in\cD$. By Assumption~\ref{assmp:constraint_matrix_and_mean}.3, there is $\bp_0\in\simplex$ with $\costmat\bp_0<\mathbf{0}$. Let $\bp^\star$ be a maximiser of \eqref{eq:sop} at $\bnu_0$, and set $\bar\bp\defn(1-s)\bp^\star+s\bp_0$ with $s\in(0,1]$ such that $s\,C(\bnu_0)<\epsilon$. By linearity,
\begin{align*}
\costmat\bar\bp &= (1-s)\,\costmat\bp^\star + s\,\costmat\bp_0 \;\le\; s\,\costmat\bp_0 \;<\; \mathbf{0}\,,\\
\bmu^\top\bar\bp &= V(\bnu_0) - s\,\bigl(\bmu^\top\bp^\star - \bmu^\top\bp_0\bigr) \;\ge\; V(\bnu_0) - s\,C(\bnu_0) \;>\; V(\bnu_0)-\epsilon\,.
\end{align*}
Hence all the $d+1$ inequalities defining $\Pi(\bnu_0,\epsilon)$ hold strictly at $\bar\bp$.

\textit{Verification of Condition 1.}
(a) The domain $\cD$ is closed and bounded by Assumption~\ref{assmp:constraint_matrix_and_mean}.1, hence compact.

(b) The set of all possible answers for all the instances, i.e., $\simplex$, is a closed bounded subset of $\real^K$, and hence compact.

(c) For fixed $\bnu \in \cD$,
\begin{align*}
\correctset = \simplex \cap \big\{\bp : \costmat\bp \le \mathbf{0}\big\} \cap \big\{\bp : \bmu^\top\bp \ge V(\bnu) - \eps\big\}
\end{align*}
is an intersection of the compact set $\simplex$ with finitely many closed half-spaces, and hence compact. It is non-empty since $\bp^\star$ belongs to it.

(d) We prove that the correspondence $\bnu \rightrightarrows \correctset$ is continuous on $\cD$. We first show that the feasibility correspondence $\bnu \rightrightarrows \cF(\bnu) \defn \{\bp \in \simplex : \costmat\bp \le \mathbf{0}\}$ is continuous and compact-valued, and that $V$ is continuous on $\cD$.

\emph{Compact-valued and u.h.c.} $\cF$ has a closed graph, since $\{(\bnu,\bp) : \costmat\bp \le \mathbf{0}\}$ is closed by continuity of $(\bnu,\bp)\mapsto\costmat\bp$, and it takes values in the compact set $\simplex$. A closed-graph correspondence into a compact set is compact-valued and upper hemicontinuous~\citep[Theorem 17.11]{aliprantis2006infinite}.

\emph{Lower hemicontinuous.} Fix $\bnu_0=(\bmu,\costmat)\in\cD$, $\bp_0$ as above, and an open set $W$ with $\cF(\bnu_0)\cap W \ne \emptyset$. Pick $\bq \in \cF(\bnu_0)\cap W$. For $s \in (0,1)$, the point $\bq_s \defn (1-s)\bq + s\bp_0$ satisfies $\costmat\bq_s \le s\,\costmat\bp_0 < \mathbf{0}$. Choose $s$ small enough that $\bq_s \in W$, which is possible as $W$ is open and $\bq_s \to \bq$ as $s \downarrow 0$. By continuity of $\costmat'\mapsto \costmat'\bq_s$, there is a neighbourhood $U$ of $\bnu_0$ such that $\costmat'\bq_s < \mathbf{0}$ for all $(\bmu',\costmat') \in U\cap\cD$. Then $\bq_s \in \cF(\bnu')\cap W$ for every $\bnu'\in U\cap\cD$. Hence $\cF$ is lower hemicontinuous.

\emph{Continuity of $V$.} The objective $(\bnu,\bp)\mapsto\bmu^\top\bp$ is continuous and $\cF$ is a continuous, compact-valued and non-empty-valued correspondence, so Berge's maximum theorem (Theorem~\ref{thm:berge}) gives the continuity of $V$.

Now, write $\correctset = \{\bp \in \simplex : g_i(\bnu,\bp) \le 0, \ i = 1,\dots,d+1\}$ with
\begin{align*}
g_i(\bnu,\bp) = (\costmat\bp)_i \ \ (i \le d),
\qquad
g_{d+1}(\bnu,\bp) = V(\bnu) - \eps - \bmu^\top\bp .
\end{align*}
Each $g_i$ is continuous in $(\bnu,\bp)$ and affine in $\bp$.

\textit{Upper hemicontinuity} follows as for $\cF$: the graph $\{(\bnu,\bp) : g_i(\bnu,\bp)\le 0 \ \forall i\}$ is closed and the values lie in the compact set $\simplex$.

\textit{Lower hemicontinuity.} Fix $\bnu_0 \in \cD$ and let $\bar\bp$ be the correct answer with slack constructed above, so that $g_i(\bnu_0,\bar\bp) < 0$ for every $i \le d+1$. Let $W$ be open with $\Pi(\bnu_0,\eps)\cap W \ne \emptyset$, and pick $\bq$ in that intersection. For $s \in (0,1)$, put $\bq_s \defn (1-s)\bq + s\bar\bp$. Since each $g_i(\bnu_0,\cdot)$ is affine and $g_i(\bnu_0,\bq)\le 0$,
\begin{align*}
g_i(\bnu_0,\bq_s) \le (1-s)\,g_i(\bnu_0,\bq)+s\,g_i(\bnu_0,\bar\bp) < 0, \qquad i = 1,\dots,d+1 .
\end{align*}
Choose $s$ with $\bq_s \in W$. By continuity of each $g_i$, there is a neighbourhood $U \ni \bnu_0$ on which $g_i(\bnu',\bq_s) < 0$ for all $i$, whence $\bq_s \in \Pi(\bnu',\eps)\cap W$ for every $\bnu' \in U\cap\cD$. Hence $\Pi(\cdot,\eps)$ is lower hemicontinuous, and, being also upper hemicontinuous, continuous.

\textit{Verification of Condition 2.} Fix $\bnu_0\in\cD$ and let $\bar\bp$ be the correct answer with slack constructed above. The map $\bnu'\mapsto\bigl(\costmat'\bar\bp,\ V(\bnu')-\epsilon-{\bmu'}^\top\bar\bp\bigr)$ is continuous on $\cD$ (by continuity of $V$), and it is entrywise negative at $\bnu_0$. Hence there is an open neighbourhood $U$ of $\bnu_0$ on which it stays entrywise negative, i.e.\ $\bar\bp \in \Pi(\bnu',\eps)$ for any $\bnu' \in U\cap\cD$. Therefore, $U \cap \Lambda(\bnu_0,\bar\bp,\eps) = \emptyset$, and since $U$ is open, $\bnu_0 \notin \cl{\Lambda(\bnu_0,\bar\bp,\eps)}$. This is the place where the tolerance $\epsilon>0$ is essential.

Thus, we verify Conditions 1 and 2, and can directly apply Theorem 2 of \citet{poiani2025pure} for infinite possible answers in our setting. Hence, the lower bound on expected stopping time for identifying any one of the safely $\eps$-optimal answers in the \seop{} is given by-- 
$$\liminf_{\delta\rightarrow 0} \dfrac{\mathbb{E}_{\bnu}[\tau_{\delta}]}{\log (1/\delta)} \geq T^{\star}\left(\bnu,\epsilon\right) $$ with
\begin{align}\label{eq:primary_lb}
    T^{\star}\left(\bnu,\epsilon\right)^{-1 } \defn \sup_{\bp\in\correctset} \sup\limits_{\bomega \in \simp} \inf\limits_{\blambda \in \altepsp}  \sum_{a \in [K]} \bomega_a \KL{P_a ,C_a}{P'_a , C'_a}\,.
\end{align}
Here, the alt-set is defined as  
\begin{align*}
    \altepsp \defn&  \left\{ \blambda \defn (\bmu'_a, \costmat'_a)_{a \in [K]}\in(\cD_{\bmu},\cD_{\costmat}) : \bp \notin \Pi(\blambda,\epsilon) \right\}\,.
\end{align*}

Thus, applying Lemma~\ref{lem:structure_alt_set} on Equation~\eqref{eq:primary_lb} yields
\begin{align}\label{eq:T_inv}
    T^{\star}\left(\bnu,\epsilon\right)^{-1} =& \sup_{\bp\in \correctset}\sup_{\bomega\in\simplex}\min\Biggl\{ \inf_{\bq \in \simp}\inf_{\blambda\in\altepsprq}\sum_{a=1}^K \bomega_a \KL{\bnu_a}{\blambda_a},\notag\\
    &\qquad\qquad\qquad\qquad\qquad\min_{j\in[d]}\inf_{\blambda\in\altepspcj}\sum_{a=1}^K \bomega_a \KL{\bnu_a}{\blambda_a} \Biggr\}\notag\\
    &=\sup_{\bp\in\correctset}\sup_{\bomega\in\simplex}\min\Biggl\{ {\inf_{\bq\in\simplex}\inf_{\substack{\bmu'\in\cD_{\bmu}: \bmu'^{\top} (\bq-\bp) > \epsilon\\\costmat'\in\cD_{\costmat}:\costmat'\bq \le \mathbf{0}}}\sum_{a=1}^K \bomega_a \KL{\bmu_a,\costmat_a}{\bmu'_a,\costmat'_a}}, \notag\\
    &\qquad\qquad\qquad\qquad\qquad {\inf_{\substack{\bmu'\in\cD_{\bmu}\\j\in[d],\costmat' \in \cD_{\costmat}:\costmat'_j \bp > 0}}\sum_{a=1}^K \bomega_a \KL{\bmu_a,\costmat_a}{\bmu'_a,\costmat'_a}} \Biggr\}\,.
\end{align}
\textbf{Step 2: Structural reduction of the inner $\inf$ problems to $\min$ problems.}

\textit{Step 2a: $D^r(\bnu, \epsilon, \bomega, \bp)$.} Corollary~\ref{cor:inf-min} converts the inner $\inf$ over $\cl{\altepsprq}$ into a $\min$, and Corollary~\ref{cor:split_q} splits the reward branch into $\min_{\bq}\min_{\blambda}$. In the Gaussian model, Proposition~\ref{prop:unique+continuous} shows that the inner minimiser $(\bmu'^*,\costmat'^*)$ of each piece is unique and continuous in $\bomega\in\sint$.

\textit{Step 2b: $D^c(\bnu, \bomega, \bp)$.} By the same intuition for $\altepspcj$ for any $j\in[d]$, in Corollary~\ref{corr:inf-min-cost} we show that for a given allocation $\bomega\in\simplex$, and correct answer $\bp\in\correctset$, the inner $\inf$ optimisation can be reduced to a $\min$ problem.

\textbf{Step 3: Reducing the outer $\sup$ problems to $\max$.}
Finally, $F(\cdot,\bp)$ is an infimum of linear functions of $\bomega$, hence concave (Theorem~\ref{thm:alt-set_union}) and upper semicontinuous on the compact set $\simplex$, so $\sup_{\bomega}$ is attained. By Proposition~\ref{prop:finite_p}, $\correctset$ is a compact polytope and $\bp\mapsto\max_{\bomega}F(\bomega,\bp)$ is upper semicontinuous, so $\sup_{\bp}$ is attained as well. The objective is quasi-concave in $\bp$ (Proposition~\ref{prop:quasiconcave_p}) and vanishes on the constraint boundary, so the maximisers lie in the relative interior $\correctset^{\circ}$ (Proposition~\ref{prop:interior_max}).

Hence, the characteristic time inverse takes the form of a $\max-\max-\min \{ \min-\min , \min-\min\}$ nested optimisation problem as below: 
\begin{align}\label{eq:dr&dc}
    T^{\star}\left(\bnu,\epsilon\right)^{-1}= \max_{\bp\in\correctset}  \max_{\bomega\in\simplex}\min\Bigg\{ &\underbrace{\min_{\bq\in\simplex}\min_{\substack{\bmu'\in \cD_{\bmu}: \bmu'^{\top} (\bq-\bp) \geq \epsilon\\\costmat'\in \cD_{\costmat}:\costmat'\bq \leq \mathbf{0} }}\sum_{a=1}^K \bomega_a \KL{\bmu_a,\costmat_a}{\bmu'_a,\costmat'_a}}_{\defn D^r(\bnu, \epsilon, \bomega, \bp)}, \notag\\
&\underbrace{\min_{\substack{\bmu'\in\cD_{\bmu}\\j\in[d],\costmat' \in\cD_{\costmat}:\costmat'_j \bp \geq 0}}\sum_{a=1}^K \bomega_a \KL{\bmu_a,\costmat_a}{\bmu'_a ,\costmat'_a}}_{\defn D^c(\bnu, \bomega, \bp)} \Bigg\}\,.
\end{align}

\end{proof}

\newpage
\subsection{Reward and Cost Model: Gaussian with Known and fixed Covariance}\label{app:Gaussian_lb_unstructured}

We assume for arm $a\in[K]$, the reward distribution $P_a \equiv \mathcal{N}(\bmu_a,\sigma_r^2)$ and cost distribution $C_a \equiv \mathcal{N}_d(\costmat_a, \Sigma_c)$, where $\sigma_r^2$ and $\Sigma^{d\times d}$ is known and fixed across all $a\in[K]$. In this subsection only, $\cD_{\bmu}=\reals^K$ and $\cD_{\costmat}=\reals^{d\times K}$, so that the inner problems have closed forms. The inner infima are attained by coercivity of the Gaussian KL for $\bomega\in\mathring{\Delta}_K$, which replaces the compactness argument of Corollary~\ref{cor:inf-min}. With the bounded domain of Assumption~\ref{assmp:constraint_matrix_and_mean}, these closed forms are lower bounds on the inner minima, and they are equal to them whenever the unrestricted minimisers lie in the domain. Elsewhere in the paper, ``the Gaussian model'' refers to these distributions with the bounded domain of Assumption~\ref{assmp:constraint_matrix_and_mean}, and none of the results of Appendices~\ref{app:grad&curv}--\ref{app:sample_comp_FW} uses the closed forms.
\paragraph{Case I: Uncorrelated Reward and Cost.} 
We assume for any arm $a\in[K]$, the joint covariance between $P_a$ and $C_a$ is given by $\begin{bmatrix}
    \sigma_r^2 & \mathbf{0}^{1\times d}\\
    \mathbf{0}^{d\times 1} & \Sigma_c^{d\times d}
\end{bmatrix}$, i.e., reward and cost signals are uncorrelated. Thus, from the KL-divergence takes the form:
\begin{align*}
    \KL{\bmu_a,\costmat_a}{\bmu'_a,\costmat'_a} = \frac{(\bmu_a - \bmu'_a)^2}{2\sigma_r^2} + \frac{1}{2}(\costmat_a - \costmat'_a)^{\top} \Sigma_c^{-1}(\costmat_a - \costmat'_a)
\end{align*}

\textbf{Step 1:} We focus on the Term $D^r(\bnu, \epsilon, \bomega, \bp)$ in Equation~\eqref{eq:dr&dc}, i.e.,
\begin{align}\label{eq:T1_decomp_uncorr}
    D^r(\bnu, \epsilon, \bomega, \bp) = &\min_{\bq\in\simplex}\min_{\substack{\bmu': \bmu'^{\top} (\bq-\bp) \ge \epsilon\\\costmat': \costmat'\bq \le \mathbf{0}}}\sum_{a=1}^K \bomega_a \KL{\bmu_a,\costmat_a}{\bmu'_a,\costmat'_a}\notag\\
    =& \min_{\bq\in\simplex\setminus\{\bp\}}\min_{\substack{\bmu': \bmu'^{\top} (\bq-\bp) \ge \epsilon\\\costmat': \costmat'\bq \le \mathbf{0}}}\sum_{a=1}^K \bomega_a\left( \frac{(\bmu_a - \bmu'_a)^2}{2\sigma_r^2} + \frac{1}{2}(\costmat_a - \costmat'_a)^{\top} \Sigma_c^{-1}(\costmat_a - \costmat'_a) \right) 
\end{align}

We formulate the Lagrangian dual with respect to the constraints as:
\begin{align}\label{eq:lagrangian_uncorrelated}
    \cL(\bmu',\costmat';\eta,\bgamma) \defn& \sum_{a=1}^K \bomega_a \frac{(\bmu_a - \bmu'_a)^2}{2\sigma_r^2} + \frac{1}{2}\bomega_a(\costmat_a - \costmat'_a)^{\top} \Sigma_c^{-1}(\costmat_a - \costmat'_a) + \eta (\eps- \sumk {\bmu'_a} (\bq-\bp)_a ) + \sumk \bq_a\bgamma^{\top} \costmat'_a    
\end{align}

We differentiate the Lagrangian dual w.r.t. $\bmu'_a$ to get:
\begin{align*}
    &\nabla_{\bmu'_a} \cL(\bmu',\costmat';\eta,\bgamma)\mid_{\bmu_a^\ast}= 0\\
    \implies&\bomega_a \frac{({\bmu'}_a^\ast - \bmu_a)}{\sigma_r^2} - \eta \bv_a = 0\\
    \implies& {\bmu'}_a^\ast = \bmu_a + \frac{\eta\sigma_r^2 \bv_a}{\bomega_a}\,,
\end{align*}
where $\bv_a = (\bq-\bp)_a$. Thus, putting the value of ${\bmu'}_a^\ast$ in the Lagrangian dual, we get the optimal value of the Lagrangian multiplier $\eta$ as $\eta^{\star} = \frac{
(\eps- \sumk\bmu_a \bv_a)_+ }{\sigma_r^2\sumk \frac{\bv_a^2}{\bomega_a}}$. 

Consequently, we get the exact form of the confusing instance ${\bmu'}_a^\ast =  \bmu_a + \frac{\eta^{\star}\sigma_r^2 \bv_a}{\bomega_a} = \bmu_a + \left(\frac{(\eps-\bmu^\top(\bq-\bp))_+ }{\|\bq - \bp\|_{W^{-1}}^2}\right)\frac{\bv_a}{\bomega_a}$. 

Now, we substitute ${\bmu'}^\ast$ and $\eta^\ast$ in Equation~\eqref{eq:lagrangian_uncorrelated},  and differentiate $\cL(\costmat';\bgamma)$ w.r.t. $\costmat'_a$ to get:
\begin{align*}
    &\nabla_{\costmat'_a} \cL(\costmat'; \bgamma)\mid_{{\costmat'}_a^\ast} = \mathbf{0}\\
    \implies& \bomega_a \Sigma_c^{-1}({\costmat'}_a^\ast -\costmat_a) + \bgamma \bq_a = \mathbf{0}\\
    \implies & {\costmat'}_a^\ast = \costmat_a - \frac{\bq_a}{\bomega_a}\Sigma_c \bgamma
\end{align*}

We put the value of the confusing instance ${\costmat'}_a^\ast$ in the in the constraint ${\costmat'}_a^\ast\bq \leq 0$, and observe that all the legal $\bgamma$'s has to satisfy this constraint in addition to $\bgamma\ge \mathbf{0}$.

Now, replacing the $\costmat'$ in  $\cL(\costmat';\bgamma)$, we get
\begin{align}
    \bgamma^\ast = \max_{\bgamma \ge \mathbf{0}} \bgamma^\top \costmat\bq - \frac{\|\bq\|_{W^{-1}}^2}{2}\bgamma^\top \Sigma_c \bgamma
\end{align}
as rest of the terms are independent of $\bgamma$.

Solving this optimisation problem, we get
\begin{align}
    \bgamma^\ast = \frac{\Sigma_c^{-1}(\costmat\bq - \bz^\ast_{\bq})}{\|\bq\|_{W^{-1}}^2}\,,\quad\text{such that}\quad \bz^\ast_{\bq} \defn \argmin_{\bz \le \mathbf{0}} \| \costmat\bq - \bz\|_{\Sigma_c^{-1}}^2\,.
\end{align}

Hence, we get the final expression for the term $D^r(\bnu, \epsilon, \bomega, \bp)$ as:
\begin{align*}
    D^r(\bnu, \epsilon, \bomega, \bp) = \min_{\bq\in\simplex\setminus\{\bp\}} \Bigg(&\frac{\left(\epsilon - \bmu^{\top}(\bq-\bp)\right)_+^2}{2\sigma_r^2 \|\bq-\bp\|_{W^{-1}}^2}
    + \frac{\|\costmat\bq\|^2_{\Sigma_c^{-1}}-\|\bz^\ast_{\bq}\|^2_{\Sigma_c^{-1}}}{2\|\bq\|_{W^{-1}}^2}  \Bigg)\,,
\end{align*}

where $W \in \reals^{K\times K}$ is a diagonal matrix with $(a,a)$-th entry as $\bomega_a$.

\textbf{Step 2:} We now carry out the analysis for the cost term
\begin{align*}
    D^c(\bnu, \bomega, \bp) = \min_{j\in[d]}\ \min_{\substack{\bmu',\costmat':\\ \costmat'_j \bp \ge 0}} \sumk \bomega_a\left(\frac{(\bmu_a-\bmu'_a)^2}{2\sigma_r^2}+\frac{1}{2}(\costmat_a - \costmat'_a)^{\top} \Sigma_c^{-1}(\costmat_a - \costmat'_a)\right),
\end{align*}
where $\costmat'_j \bp \defn \sumk \costmat'_{j,a}\bp_a = (\costmat'\bp)_j$ is the $j$-th cost of the policy $\bp$ under the alternative instance.

Fix $j\in[d]$. Since there is no constraint on the rewards, the reward term is minimised at $\bmu' = \bmu$, where it vanishes. By Corollary~\ref{corr:inf-min-cost}, the infimum over the open half-space $\{(\costmat'\bp)_j > 0\}$ equals the minimum over its closure. Hence, the inner problem for a fixed $j$ is the convex quadratic program
\begin{align}\label{eq:Dc_inner_uncorr}
    \min_{\costmat'}\ \sumk \frac{\bomega_a}{2}(\costmat_a - \costmat'_a)^{\top} \Sigma_c^{-1}(\costmat_a - \costmat'_a)\quad \text{subject to}\quad \sumk \bp_a\, e_j^\top\costmat'_a \ge 0\,,
\end{align}
where $e_j\in\reals^d$ is the $j$-th standard basis vector. Problem~\eqref{eq:Dc_inner_uncorr} has a single linear constraint and is feasible, so strong duality holds. We formulate the Lagrangian with a scalar multiplier $\bgamma_j \ge 0$:
\begin{align}\label{eq:lagrangian_uncorrelated_cost}
    \cL(\costmat';\bgamma_j) \defn \sumk \frac{\bomega_a}{2}(\costmat_a - \costmat'_a)^{\top} \Sigma_c^{-1}(\costmat_a - \costmat'_a) - \bgamma_j \sumk \bp_a\, e_j^\top\costmat'_a\,.
\end{align}
The constraint involves only the $j$-th row of $\costmat'$, but the quadratic term couples all the rows of $\costmat'$ through $\Sigma_c^{-1}$. Thus, we differentiate Equation~\eqref{eq:lagrangian_uncorrelated_cost} with respect to the whole column $\costmat'_a\in\reals^d$ (i.e., with respect to all the rows of $\costmat'$ jointly) to get
\begin{align*}
    &\nabla_{\costmat'_{a}}\cL(\costmat';\bgamma_j)\mid_{{\costmat'}_{a}^*} = \mathbf{0}\\
    \implies& \bomega_a \Sigma_c^{-1}({\costmat'}_{a}^* - \costmat_{a}) -\bgamma_j \bp_a e_j = \mathbf{0}\\
    \implies& {\costmat'}_{a}^* = \costmat_a + \frac{\bgamma_j\bp_a}{\bomega_a} \Sigma_c e_j\,.
\end{align*}
Hence, every arm is shifted in the same direction $\Sigma_c e_j$ (the $j$-th column of $\Sigma_c$), proportionally to $\bp_a/\bomega_a$. In particular, if $\Sigma_c$ is not diagonal, the costs $i\neq j$ also move. Freezing them at $\costmat$ and optimising only the $j$-th row would replace $(\Sigma_c)_{j,j}$ by $1/(\Sigma_c^{-1})_{j,j} \le (\Sigma_c)_{j,j}$ below, and thus overestimate the minimum.

Substituting ${\costmat'}_{a}^*$ in Equation~\eqref{eq:lagrangian_uncorrelated_cost}, and using $e_j^\top\Sigma_c\Sigma_c^{-1}\Sigma_c e_j = (\Sigma_c)_{j,j}$, we get the dual function
\begin{align}\label{eq:lagrangian_uncorrelated_cost_gamma}
    \cL(\bgamma_j) = \frac{\bgamma_j^2}{2}(\Sigma_c)_{j,j}\|\bp\|_{W^{-1}}^2 - \bgamma_j\left((\costmat\bp)_j + \bgamma_j(\Sigma_c)_{j,j}\|\bp\|_{W^{-1}}^2\right)
    = -\bgamma_j(\costmat\bp)_j - \frac{\bgamma_j^2}{2}(\Sigma_c)_{j,j}\|\bp\|_{W^{-1}}^2\,.
\end{align}
Equation~\eqref{eq:lagrangian_uncorrelated_cost_gamma} is strictly concave in $\bgamma_j$, since $(\Sigma_c)_{j,j}>0$ and $\|\bp\|_{W^{-1}}^2 > 0$ for $\bp\in\simplex$. Maximising it over $\bgamma_j\ge 0$ yields
\begin{align*}
    \bgamma_j^\ast = \frac{\big(-(\costmat\bp)_j\big)_+}{(\Sigma_c)_{j,j}\|\bp\|_{W^{-1}}^2} = \frac{-(\costmat\bp)_j}{(\Sigma_c)_{j,j}\|\bp\|_{W^{-1}}^2} \ge 0\,,
\end{align*}
where the second equality holds since $\bp\in\correctset$ implies $\costmat\bp\le \mathbf{0}$. Thus, the non-negativity of the multiplier is automatically preserved: the constraint of the alternative instance is always active. The corresponding confusing instance
\begin{align*}
    {\costmat'}_{a}^* = \costmat_a - \frac{(\costmat\bp)_j}{(\Sigma_c)_{j,j}\|\bp\|_{W^{-1}}^2}\,\frac{\bp_a}{\bomega_a}\, \Sigma_c e_j
\end{align*}
satisfies $({\costmat'}^*\bp)_j = 0$, i.e., it makes the $j$-th constraint of $\bp$ exactly tight. By strong duality, the optimal value of Problem~\eqref{eq:Dc_inner_uncorr} is $\cL(\bgamma_j^\ast) = \frac{(\costmat\bp)_j^2}{2(\Sigma_c)_{j,j}\|\bp\|_{W^{-1}}^2}$. Minimising over $j\in[d]$ gives the final expression:
\begin{align*}
    D^c(\bnu, \bomega, \bp) = \min_{j\in[d]}\frac{(\costmat\bp)_j^2}{2(\Sigma_c)_{j,j}\|\bp\|_{W^{-1}}^2}\,.
\end{align*}
Only the marginal variance $(\Sigma_c)_{j,j}$ of the $j$-th cost appears, since the confusing instance optimally co-moves the other costs.

Thus, the final expression for the characteristic time inverse in Equation~\eqref{eq:T_inv} is:
\begin{align*}
    {T^{\star}\left(\bnu,\epsilon\right)}^{-1} = \max_{\bp\in \correctset}\max_{\bomega\in\simplex}\min\Biggr\{&\min_{\bq\in\simplex} \Bigg(\frac{\left(\epsilon - \bmu^{\top}(\bq-\bp)\right)_+^2}{2\sigma_r^2 \|\bq-\bp\|_{W^{-1}}^2}
    + \frac{\|\costmat\bq\|^2_{\Sigma_c^{-1}}-\|\bz^\ast_{\bq}\|^2_{\Sigma_c^{-1}}}{2\|\bq\|_{W^{-1}}^2}  \Bigg)\,,
    \min_{j\in[d]}\frac{(\costmat\bp)_j^2}{2(\Sigma_c)_{j,j}\|\bp\|_{W^{-1}}^2}\Biggl\}\,.
\end{align*}

\paragraph{Case II: Correlated Reward and Cost}

We now allow the reward and the costs of each arm to be correlated. For $\bp\in\correctset$, $\bq\in\simplex$ and $\bomega\in\simplex$ with $\bomega_a>0$ for all $a\in[K]$, we write $W \defn \mathrm{Diag}(\bomega)$, $\bv \defn \bq-\bp$, and
\begin{align*}
  \beta_{rr} \defn \|\bq - \bp\|_{W^{-1}}^2, \qquad
  \beta_{rc} \defn \bq^\top W^{-1}(\bq - \bp), \qquad
  \beta_{cc} \defn \|\bq\|_{W^{-1}}^2\,.
\end{align*}
We index the coordinates of $\reals^{d+1}$ by $\{0,1,\dots,d\}$, where the coordinate $0$ corresponds to the reward constraint and the coordinates $1,\dots,d$ to the cost constraints. We define the \emph{constraint-violation vector} $\bh_{\bq}\in\reals^{d+1}$ and the \emph{coupling matrix} $G_{\bq}\in\reals^{(d+1)\times(d+1)}$ as
\begin{align}\label{eq:h_G}
  \bh_{\bq} \defn \begin{pmatrix} \epsilon - \bmu^\top(\bq-\bp) \\ \costmat\bq \end{pmatrix},
  \qquad
  G_{\bq} \defn \begin{bmatrix} \sigma_r^2\,\beta_{rr} & -\beta_{rc}\,\Sigma_{rc}^\top \\ -\beta_{rc}\,\Sigma_{rc} & \beta_{cc}\,\Sigma_c \end{bmatrix}.
\end{align}
For an index set $\cA\subseteq\{0,\dots,d\}$, $\bh_{\bq,\cA}$ and $G_{\bq,\cA\cA}$ denote the corresponding sub-vector and principal sub-matrix, and $\cA^c \defn \{0,\dots,d\}\setminus\cA$.

\begin{repcorollary}{corr:lb_unstructured_gaussian}[Analytical LB for multivariate Gaussians]
Let the reward and the costs of each arm be jointly $(d+1)$-variate Gaussian with a known covariance matrix $\Sigma = \begin{bmatrix} \sigma_r^2 & \Sigma_{rc}^\top \\ \Sigma_{rc} & \Sigma_c \end{bmatrix} \succ 0$, common to all arms. The inverse characteristic time is $ (T^{\star}\left(\bnu,\epsilon\right))^{-1} = \max\limits_{\bp\in\correctset}\max\limits_{\bomega\in\simplex} \min\Big\{ D^r(\bnu, \epsilon, \bomega, \bp), D^c(\bnu, \bomega, \bp)\Big\}$, such that
\begin{align*}
    &D^r(\bnu, \epsilon, \bomega, \bp) = \min_{\bq\in\simplex\setminus\{\bp\}}\ \frac{1}{2}\,\bh_{\bq,\cA_{\bq}}^\top\, G_{\bq,\cA_{\bq}\cA_{\bq}}^{-1}\,\bh_{\bq,\cA_{\bq}}\,,\\
    &D^c(\bnu, \bomega, \bp) = \min_{j\in[d]} \frac{(\costmat \bp)_j^2}{2 (\Sigma_c)_{j,j}\|\bp\|_{W^{-1}}^2}\,.
\end{align*}
Here, $\cA_{\bq}\subseteq\{0,\dots,d\}$ is the set of \emph{active constraints} satisfying
\begin{align}\label{eq:active_set}
  \text{(i)}\ \ G_{\bq,\cA_{\bq}\cA_{\bq}}^{-1}\,\bh_{\bq,\cA_{\bq}} \;\ge\; \mathbf{0}\,,
  \qquad
  \text{(ii)}\ \ \bh_{\bq,\cA_{\bq}^c} - G_{\bq,\cA_{\bq}^c\cA_{\bq}}\,G_{\bq,\cA_{\bq}\cA_{\bq}}^{-1}\,\bh_{\bq,\cA_{\bq}} \;\le\; \mathbf{0}\,,
\end{align}
with the convention that the value is $0$ when $\cA_{\bq}=\emptyset$. Such a set always exists, and every set satisfying~\eqref{eq:active_set} gives the same value. Equivalently, the inner value of $D^r$ is
\begin{align*}
  \max_{\boldsymbol{\zeta}\in\reals^{d+1},\,\boldsymbol{\zeta}\ge\mathbf{0}}\ \boldsymbol{\zeta}^\top\bh_{\bq} - \frac{1}{2}\boldsymbol{\zeta}^\top G_{\bq}\,\boldsymbol{\zeta}
  \;=\; \frac{1}{2}\min_{\bu\in\reals^{d+1},\,\bu\le\mathbf{0}} \|\bh_{\bq}-\bu\|^2_{G_{\bq}^{-1}}\,.
\end{align*}
\end{repcorollary}

\begin{proof}

We assume for any arm $a\in[K]$, the joint covariance between $P_a$ and $C_a$ is given by $\begin{bmatrix}
    \sigma_r^2 & \Sigma_{rc}^{\top}\\
    \Sigma_{rc} & \Sigma_c^{d\times d}
\end{bmatrix}$, where $\Sigma_{rc}\in \reals^{d }$ is a non-zero vector.
Under Case II, the joint distribution of $(P_a, C_a)$ is
\begin{align*}
  \begin{pmatrix} P_a \\ C_a \end{pmatrix}
  \sim \mathcal{N}\!\left(
    \begin{pmatrix} \bmu_a \\ \costmat_a \end{pmatrix},\;
    \Sigma
  \right), \qquad
  \Sigma = \begin{bmatrix} \sigma_r^2 & \Sigma_{rc}^\top \\ \Sigma_{rc} & \Sigma_c \end{bmatrix} \succ 0,
\end{align*}
with $\Sigma_c \in \mathbb{R}^{d \times d}$ and $\Sigma_{rc} \in \mathbb{R}^d$ both known and fixed.
Since the covariance $\Sigma$ is common across instances, the KL divergence between
the original and alternative arm $a$ reduces to a Mahalanobis term:
\begin{align}\label{eq:kl_joint}
  \KL{\bmu_a, \costmat_a}{\bmu_a', \costmat_a'}
  = \frac{1}{2}
    \begin{pmatrix} \delta\bmu_a \\ \delta \costmat_a \end{pmatrix}^\top
    \Sigma^{-1}
    \begin{pmatrix} \delta\bmu_a \\ \delta \costmat_a \end{pmatrix},
\end{align}
where $\delta\bmu_a \defn \bmu_a - \bmu_a' \in \mathbb{R}$ and
$\delta \costmat_a \defn \costmat_a - \costmat_a' \in \mathbb{R}^d$.
Let $S \defn \Var(P_a \mid C_a) = \sigma_r^2 - \Sigma_{rc}^\top \Sigma_c^{-1} \Sigma_{rc} > 0$
be the conditional variance of the reward given the cost, and we define the
\emph{conditional mean shift}
\[
  \widetilde{\delta}_a
  \;\defn\; \delta\bmu_a - \Sigma_{rc}^\top \Sigma_c^{-1} \delta \costmat_a.
\]
By the block-matrix inversion formula, the KL divergence decomposes as
\begin{equation}\label{eq:kl_decomp}
  \KL{\bmu_a, \costmat_a}{\bmu_a', \costmat_a'}
  = \frac{\widetilde{\delta}_a^2}{2S}
    + \frac{1}{2}\,\delta \costmat_a^\top \Sigma_c^{-1}\, \delta \costmat_a.
\end{equation}

\textbf{Step 1: Analysis of $D^r(\bnu, \epsilon, \bomega, \bp)$.}
Fix $\bomega\in\simplex$ with $\bomega_a>0$ for all $a$, $\bp \in \correctset$ and $\bq\in\simplex$. If $\bq=\bp$, the reward constraint reads $0\ge\epsilon>0$, so the inner problem is infeasible and $\bq=\bp$ does not contribute to the minimum over $\bq$. Hence, hereby $\bq\neq\bp$, i.e., $\bv\neq\mathbf{0}$. By Corollary~\ref{cor:inf-min}, the inner problem of $D^r(\bnu, \epsilon, \bomega, \bp)$ is
\begin{equation}\label{eq:inner}
  \min_{\bmu',\, \costmat'}
  \sum_{a=1}^K \bomega_a\, \KL{\bmu_a, \costmat_a}{\bmu_a', \costmat_a'},
  \quad \text{subject to} \quad
  \begin{cases}
    \displaystyle\sum_{a=1}^K (\bq_a - \bp_a)\,\bmu_a' \;\geq\; \epsilon, \\[6pt]
    \displaystyle\sum_{a=1}^K \bq_a\, \costmat_a' \;\leq\; \mathbf{0}.
  \end{cases}
\end{equation}
Problem~\eqref{eq:inner} is a convex quadratic program with linear constraints. It is feasible: for $t>0$ large enough, $\bmu'=\bmu+t\bv$ and $\costmat'_a=\costmat_a-t\mathbf{1}$ satisfy both constraints, since $\bv^\top\bv>0$ and $\sumk\bq_a=1$. Hence, the minimum is attained and strong duality holds.

\textit{Step 1a: Confusing instance for given multipliers.}
The Lagrangian relaxation of Problem~\eqref{eq:inner}, with multipliers $\eta\ge 0$ and $\bgamma\in\reals^d$, $\bgamma\ge\mathbf{0}$, is
\begin{align}\label{eq:lag_corr}
  \cL(\bmu', \costmat'; \eta, \bgamma)
  = \sum_{a=1}^K \bomega_a\, \left( \frac{\widetilde{\delta}_a^2}{2S}
    + \frac{1}{2}\,\delta \costmat_a^\top \Sigma_c^{-1}\, \delta \costmat_a\right)
    - \eta\!\left(\sum_{a}(\bq_a - \bp_a)\bmu_a' - \epsilon\right)
    + \bgamma^\top \sum_{a} \bq_a\, \costmat_a'.
\end{align}
Using Equation~\eqref{eq:kl_decomp} and $\partial \widetilde\delta_a / \partial\bmu_a' = -1$:
\begin{align*}
  \frac{\partial \cL}{\partial \bmu_a'} = 0
  \;\implies\;
  -\frac{\bomega_a\,\widetilde{\delta}_a}{S} - \eta(\bq_a - \bp_a) = 0.
\end{align*}
Solving gives the conditional shift:
\begin{align}\label{eq:cond_shift}
  \widetilde{\delta}_a^* = -\frac{\eta S\,(\bq_a - \bp_a)}{\bomega_a}.
\end{align}
Using $\frac{\partial}{\partial \costmat_a'}[\frac{\widetilde\delta_a^2}{2S}] = \frac{\widetilde\delta_a}{S}\Sigma_c^{-1}\Sigma_{rc}$
and $\frac{\partial}{\partial \costmat_a'}[\delta \costmat_a^\top\Sigma_c^{-1}\delta \costmat_a/2] = -\Sigma_c^{-1}\delta \costmat_a$:
\begin{align*}
  \frac{\partial \cL}{\partial \costmat_a'} = \mathbf{0}
  \implies \bomega_a\Sigma_c^{-1}\!\left(\frac{\widetilde{\delta}_a}{S}\,\Sigma_{rc} - \delta \costmat_a\right)
  + \bq_a\,\bgamma = \mathbf{0}.
\end{align*}
Substituting Equation~\eqref{eq:cond_shift} and multiplying through by $\Sigma_c$ yields the
cost shift:
\begin{align}\label{eq:cost_shift}
  \delta \costmat_a^*
  = -\frac{\eta(\bq_a - \bp_a)}{\bomega_a}\,\Sigma_{rc}
    + \frac{\bq_a}{\bomega_a}\,\Sigma_c\,\bgamma.
\end{align}
Recovering $\delta\bmu_a = \widetilde{\delta}_a + \Sigma_{rc}^\top\Sigma_c^{-1}\delta \costmat_a$,
substituting Equations~\eqref{eq:cond_shift}--\eqref{eq:cost_shift},
and using $S + \Sigma_{rc}^\top\Sigma_c^{-1}\Sigma_{rc} = \sigma_r^2$ gives
$\delta\bmu_a^* = -\frac{\eta\sigma_r^2(\bq_a-\bp_a)}{\bomega_a}+ \frac{\bq_a\,\Sigma_{rc}^\top\bgamma}{\bomega_a}$.
Thus, for given multipliers $(\eta,\bgamma)$, the minimiser of the Lagrangian is
\begin{equation}\label{eq:optim_params}
  \bmu_a'^* = \bmu_a + \frac{\eta\,\sigma_r^2(\bq_a - \bp_a)}{\bomega_a} -\frac{\bq_a\,\Sigma_{rc}^\top\bgamma}{\bomega_a},
  \qquad
  \costmat_a'^* = \costmat_a + \frac{\eta(\bq_a - \bp_a)}{\bomega_a}\,\Sigma_{rc} - \frac{\bq_a}{\bomega_a}\,\Sigma_c\,\bgamma.
\end{equation}
Equivalently, in the joint coordinates of Equation~\eqref{eq:kl_joint}, $\begin{pmatrix} \delta\bmu_a^* \\ \delta \costmat_a^* \end{pmatrix} = \frac{1}{\bomega_a}\Sigma\begin{pmatrix} -\eta\bv_a \\ \bq_a\bgamma \end{pmatrix}$. The correlation couples the two constraints: the reward multiplier $\eta$ drags the costs along $\Sigma_{rc}$, and the cost multipliers $\bgamma$ drag the reward along $\Sigma_{rc}^\top\bgamma$.

\textit{Step 1b: The dual function.}
We collect the multipliers in $\boldsymbol{\zeta}\defn(\eta,\bgamma)\in\reals^{d+1}$. Summing Equation~\eqref{eq:optim_params} over the arms,
\begin{align}\label{eq:constraints_at_opt}
  \sumk (\bq_a-\bp_a)\,\bmu_a'^* &= \bmu^\top(\bq-\bp) + \eta\,\sigma_r^2\,\beta_{rr} - \beta_{rc}\,\Sigma_{rc}^\top\bgamma
  = -\big(\bh_{\bq} - G_{\bq}\boldsymbol{\zeta}\big)_0 + \epsilon\,, \notag\\
  \sumk \bq_a\, \costmat_a'^* &= \costmat\bq + \eta\,\beta_{rc}\,\Sigma_{rc} - \beta_{cc}\,\Sigma_c\,\bgamma
  = \big(\bh_{\bq} - G_{\bq}\boldsymbol{\zeta}\big)_{1:d}\,.
\end{align}
Substituting Equations~\eqref{eq:cond_shift}--\eqref{eq:cost_shift} back into~\eqref{eq:kl_decomp}
and using the definition of $S$, the KL term of arm $a$ is
\begin{align*}
  \bomega_a\,\mathrm{KL}_a^*
  = \frac{1}{2\bomega_a}
    \Bigl[
      \eta^2\sigma_r^2(\bq_a-\bp_a)^2 - 2\eta(\bq_a-\bp_a)\bq_a\,\Sigma_{rc}^\top\bgamma+\bq_a^2\,\bgamma^\top\Sigma_c\,\bgamma\Bigr],
\end{align*}
and summing over the arms gives
\begin{align}\label{eq:opt_value}
  \sum_{a=1}^K \bomega_a\,\mathrm{KL}_a^*
  = \frac{\eta^2\sigma_r^2}{2}\,\beta_{rr}-\eta\,\beta_{rc}\,\Sigma_{rc}^\top\bgamma+ \frac{\bgamma^\top\Sigma_c\,\bgamma}{2}\,\beta_{cc}
  = \frac{1}{2}\boldsymbol{\zeta}^\top G_{\bq}\,\boldsymbol{\zeta}\,.
\end{align}
Substituting Equations~\eqref{eq:constraints_at_opt} and~\eqref{eq:opt_value} in Equation~\eqref{eq:lag_corr}, the dual function is
\begin{align}\label{eq:dual_corr}
  g_{\bq}(\boldsymbol{\zeta}) \defn \min_{\bmu',\costmat'}\cL(\bmu', \costmat'; \eta, \bgamma)
  = \frac{1}{2}\boldsymbol{\zeta}^\top G_{\bq}\boldsymbol{\zeta} + \boldsymbol{\zeta}^\top\big(\bh_{\bq} - G_{\bq}\boldsymbol{\zeta}\big)
  = \boldsymbol{\zeta}^\top \bh_{\bq} - \frac{1}{2}\boldsymbol{\zeta}^\top G_{\bq}\,\boldsymbol{\zeta}\,.
\end{align}

\textit{Step 1c: $G_{\bq}$ is positive definite.}
For $\bz_a \defn (\eta\bv_a,\, -\bq_a\bgamma)\in\reals^{d+1}$, expanding the quadratic form shows
\begin{align*}
  \boldsymbol{\zeta}^\top G_{\bq}\,\boldsymbol{\zeta} = \sumk \frac{1}{\bomega_a}\,\bz_a^\top\Sigma\,\bz_a \;\ge\; 0\,.
\end{align*}
Since $\Sigma\succ 0$, equality holds only if $\bz_a=\mathbf{0}$ for all $a$. As $\bq\in\simplex$ has some $\bq_a>0$, this forces $\bgamma=\mathbf{0}$, and as $\bv\neq\mathbf{0}$, it forces $\eta=0$. Hence, $G_{\bq}\succ 0$ for every $\bq\neq\bp$. Note that the positive definiteness of $\Sigma$ ensures that $G_{\bq}$ is invertible, but \emph{not} that $G_{\bq}^{-1}\bh_{\bq}$ is non-negative: the non-negativity of the multipliers has to be enforced explicitly, as we do next.

\textit{Step 1d: Solving the dual problem.}
By strong duality, the inner value of $D^r$ equals
\begin{align}\label{eq:dual_qp}
  D_{\bq} \defn \max_{\boldsymbol{\zeta}\ge\mathbf{0}}\ \boldsymbol{\zeta}^\top \bh_{\bq} - \frac{1}{2}\boldsymbol{\zeta}^\top G_{\bq}\,\boldsymbol{\zeta}\,,
\end{align}
which is a non-negative quadratic program. Since $G_{\bq}\succ 0$, the objective is strictly concave and Problem~\eqref{eq:dual_qp} has a unique maximiser $\boldsymbol{\zeta}^* = (\eta^*,\bgamma^*)$. 

The KKT conditions, which are necessary and sufficient here, read
\begin{align}\label{eq:kkt_corr}
  \boldsymbol{\xi} \defn G_{\bq}\boldsymbol{\zeta} - \bh_{\bq} \;\ge\; \mathbf{0},\qquad
  \boldsymbol{\zeta}\;\ge\;\mathbf{0},\qquad
  \boldsymbol{\zeta}_i\,\boldsymbol{\xi}_i = 0\ \ \forall i\in\{0,\dots,d\}\,.
\end{align}
By Equation~\eqref{eq:constraints_at_opt}, $\boldsymbol{\xi}_0 = \sumk(\bq_a-\bp_a)\bmu_a'^*-\epsilon$ and $\boldsymbol{\xi}_{1:d} = -\sumk\bq_a\costmat_a'^*$. Thus, $\boldsymbol{\xi}\ge\mathbf{0}$ is exactly the primal feasibility of the confusing instance in Equation~\eqref{eq:optim_params}, and $\boldsymbol{\zeta}_i\boldsymbol{\xi}_i=0$ is complementary slackness: a multiplier is positive only if the corresponding constraint is tight.

Let $\cA\subseteq\{0,\dots,d\}$ be an index set. Setting $\boldsymbol{\zeta}_{\cA^c}=\mathbf{0}$ and $\boldsymbol{\xi}_{\cA}=\mathbf{0}$ in Equation~\eqref{eq:kkt_corr} gives
\begin{align*}
  \boldsymbol{\zeta}_{\cA} = G_{\bq,\cA\cA}^{-1}\,\bh_{\bq,\cA}\,,\qquad
  \boldsymbol{\xi}_{\cA^c} = G_{\bq,\cA^c\cA}\,G_{\bq,\cA\cA}^{-1}\,\bh_{\bq,\cA} - \bh_{\bq,\cA^c}\,,
\end{align*}
where $G_{\bq,\cA\cA}$ is invertible as a principal sub-matrix of $G_{\bq}\succ 0$. The remaining KKT conditions $\boldsymbol{\zeta}_{\cA}\ge\mathbf{0}$ and $\boldsymbol{\xi}_{\cA^c}\ge\mathbf{0}$ are exactly Conditions~(i) and~(ii) of Equation~\eqref{eq:active_set}. 

Taking $\cA = \{i:\boldsymbol{\zeta}^*_i>0\}$ shows that a set satisfying~\eqref{eq:active_set} exists. This corresponds to the set of active constraints. 

Conversely, any set $\cA_{\bq}$ satisfying Equation~\eqref{eq:active_set} defines a KKT point, which by uniqueness is $\boldsymbol{\zeta}^*$:
\begin{align}\label{eq:zeta_star}
  \boldsymbol{\zeta}^*_{\cA_{\bq}} = G_{\bq,\cA_{\bq}\cA_{\bq}}^{-1}\,\bh_{\bq,\cA_{\bq}}\,,\qquad \boldsymbol{\zeta}^*_{\cA_{\bq}^c} = \mathbf{0}\,.
\end{align}
By complementary slackness, $\boldsymbol{\zeta}^{*\top}\boldsymbol{\xi}^* = 0$, i.e., $\boldsymbol{\zeta}^{*\top}G_{\bq}\boldsymbol{\zeta}^* = \boldsymbol{\zeta}^{*\top}\bh_{\bq}$. Hence,
\begin{align}\label{eq:Dq_value}
  D_{\bq} = g_{\bq}(\boldsymbol{\zeta}^*) = \frac{1}{2}\boldsymbol{\zeta}^{*\top}\bh_{\bq}
  = \frac{1}{2}\,\bh_{\bq,\cA_{\bq}}^\top\, G_{\bq,\cA_{\bq}\cA_{\bq}}^{-1}\,\bh_{\bq,\cA_{\bq}}\,.
\end{align}

\textit{Step 1e: Projection form.}
For any $\boldsymbol{\zeta}\ge\mathbf{0}$ and $\bu\le\mathbf{0}$, expanding the square gives
\begin{align*}
  \frac{1}{2}\|\bh_{\bq}-\bu\|^2_{G_{\bq}^{-1}} - g_{\bq}(\boldsymbol{\zeta})
  = \frac{1}{2}\|\bh_{\bq}-\bu\|^2_{G_{\bq}^{-1}} - \boldsymbol{\zeta}^\top \bh_{\bq} + \frac{1}{2}\boldsymbol{\zeta}^\top G_{\bq}\,\boldsymbol{\zeta} = \frac{1}{2}\big\|\bh_{\bq}-\bu-G_{\bq}\boldsymbol{\zeta}\big\|^2_{G_{\bq}^{-1}} - \boldsymbol{\zeta}^\top\bu \;\ge\; 0\,.
\end{align*}
Equality holds for $\boldsymbol{\zeta}=\boldsymbol{\zeta}^*$ and $\bu = \bu^* \defn \bh_{\bq}-G_{\bq}\boldsymbol{\zeta}^* = -\boldsymbol{\xi}^*\le\mathbf{0}$, since $\boldsymbol{\zeta}^{*\top}\bu^*=0$. Therefore, \begin{align*}
    D_{\bq} = \frac{1}{2}\min_{\bu\le\mathbf{0}}\|\bh_{\bq}-\bu\|^2_{G_{\bq}^{-1}}\,,
\end{align*}
i.e., $D_{\bq}$ is half of the squared $G_{\bq}^{-1}$-distance of the constraint-violation vector $\bh_{\bq}$ to the non-positive orthant. The minimiser $\bu^*$ collects the constraint values of the confusing instance, $\bu^* = \big(\epsilon-\sumk(\bq_a-\bp_a)\bmu_a'^*,\ \sumk\bq_a\costmat_a'^*\big)$.

Finally, the confusing instance is obtained by plugging $(\eta^*,\bgamma^*)$ from Equation~\eqref{eq:zeta_star} in Equation~\eqref{eq:optim_params}, and minimising Equation~\eqref{eq:Dq_value} over $\bq\in\simplex\setminus\{\bp\}$ yields the expression of $D^r(\bnu, \epsilon, \bomega, \bp)$.

\textbf{Step 2: Analysis of $D^c(\bnu, \bomega, \bp)$.}
Fix $j\in[d]$. As in Case~I, by Corollary~\ref{corr:inf-min-cost}, the inner problem of $D^c(\bnu, \bomega, \bp)$ is
\begin{align}\label{eq:T2inner}
  \min_{\bmu',\costmat'}\;
  \sum_{a=1}^K \bomega_a\left(\frac{\widetilde{\delta}_a^2}{2S}
    + \frac{1}{2}\delta \costmat_a^\top \Sigma_c^{-1}\delta \costmat_a\right)
  \quad\text{subject to}\quad
  \sum_{a=1}^K \bp_a\, e_j^\top \costmat'_a \ge 0\,.
\end{align}
The constraint does not involve $\bmu'$. For any fixed $\costmat'$, the first term is minimised by choosing $\bmu'_a = \bmu_a - \Sigma_{rc}^\top\Sigma_c^{-1}\delta\costmat_a$, i.e., $\widetilde{\delta}_a = 0$, where it vanishes. Hence, Problem~\eqref{eq:T2inner} reduces to Problem~\eqref{eq:Dc_inner_uncorr} of Case~I, and the analysis of Step~2 of Case~I applies verbatim. With the multiplier $\bgamma_j^\ast = \frac{-(\costmat\bp)_j}{(\Sigma_c)_{j,j}\|\bp\|_{W^{-1}}^2}\ge 0$, the confusing instance is
\begin{align*}
  \costmat_a'^* = \costmat_a + \frac{\bgamma_j^\ast\,\bp_a}{\bomega_a}\,\Sigma_c e_j\,,
  \qquad
  \bmu_a'^* = \bmu_a + \frac{\bgamma_j^\ast\,\bp_a}{\bomega_a}\,(\Sigma_{rc})_j\,,
\end{align*}
i.e., the rewards co-move with the $j$-th cost through the correlation $(\Sigma_{rc})_j$ without incurring any KL cost. The optimal value is $\frac{(\costmat\bp)_j^2}{2(\Sigma_c)_{j,j}\|\bp\|_{W^{-1}}^2}$, and minimising over $j\in[d]$ yields
\begin{equation}\label{eq:obj_T2}
  D^c(\bnu, \bomega, \bp) = \min_{j\in[d]}\frac{(\costmat\bp)_{j}^2}{2(\Sigma_c)_{j,j}\|\bp\|_{W^{-1}}^2}\,.
\end{equation}
In particular, $D^c$ does not depend on $\sigma_r^2$ and $\Sigma_{rc}$, and coincides with the one of Case~I.
\end{proof}

\paragraph{Discussion: Special cases of Corollary~\ref{corr:lb_unstructured_gaussian}.}
The active set $\cA_{\bq}$ in Corollary~\ref{corr:lb_unstructured_gaussian} can be computed exactly, e.g., by enumerating the $2^{d+1}$ subsets of $\{0,\dots,d\}$ and keeping one satisfying Equation~\eqref{eq:active_set}, or by solving the non-negative least-squares problem $\min_{\boldsymbol{\zeta}\ge\mathbf{0}}\frac{1}{2}\|R\boldsymbol{\zeta}-R^{-\top}\bh_{\bq}\|_2^2$ with $G_{\bq}=R^\top R$ the Cholesky factorisation. Below, we write $h_{\bq,0} \defn \epsilon-\bmu^\top(\bq-\bp)$, $\sigma_{rc}^2\defn\Sigma_{rc}^\top\Sigma_c^{-1}\Sigma_{rc}$, and list the cases in which $D_{\bq}$ admits a closed form.

\textit{(a) Uncorrelated reward and costs.} If $\Sigma_{rc}=\mathbf{0}$, $G_{\bq}$ is block-diagonal, and Problem~\eqref{eq:dual_qp} separates in $\eta$ and $\bgamma$. Then, $\eta^*=\frac{(h_{\bq,0})_+}{\sigma_r^2\beta_{rr}}$ and
\begin{align*}
  D_{\bq} = \frac{\left(\epsilon - \bmu^{\top}(\bq-\bp)\right)_+^2}{2\sigma_r^2 \|\bq-\bp\|_{W^{-1}}^2} + \frac{1}{2\|\bq\|_{W^{-1}}^2}\min_{\bz\le\mathbf{0}}\|\costmat\bq-\bz\|^2_{\Sigma_c^{-1}}\,,
\end{align*}
which recovers Case~I, since $\|\costmat\bq-\bz^\ast_{\bq}\|^2_{\Sigma_c^{-1}} = \|\costmat\bq\|^2_{\Sigma_c^{-1}}-\|\bz^\ast_{\bq}\|^2_{\Sigma_c^{-1}}$ for the projection $\bz^\ast_{\bq}$ onto the non-positive orthant. If, in addition, $\Sigma_c$ is diagonal, the cost term becomes $\frac{1}{2\|\bq\|_{W^{-1}}^2}\sum_{j=1}^d\frac{\big((\costmat\bq)_j\big)_+^2}{(\Sigma_c)_{j,j}}\,$.

\textit{(b) Only the reward constraint is active.} $\cA_{\bq}=\{0\}$ satisfies~\eqref{eq:active_set} if and only if
\begin{align*}
  h_{\bq,0}\ge 0 \qquad\text{and}\qquad \costmat\bq + \frac{\beta_{rc}\,h_{\bq,0}}{\sigma_r^2\beta_{rr}}\,\Sigma_{rc}\le\mathbf{0}\,.
\end{align*}
Then, $\bgamma^*=\mathbf{0}$, $\eta^* = \frac{\epsilon-\bmu^\top(\bq-\bp)}{\sigma_r^2\|\bq-\bp\|_{W^{-1}}^2}$, and
\begin{align*}
  D_{\bq} = \frac{\left(\epsilon - \bmu^{\top}(\bq-\bp)\right)^2}{2\sigma_r^2 \|\bq-\bp\|_{W^{-1}}^2}\,.
\end{align*}
Note that $\costmat\bq\le\mathbf{0}$ is not sufficient for $\bgamma^*=\mathbf{0}$: the shift of the rewards drags the costs along $\beta_{rc}\Sigma_{rc}$, which can violate a cost constraint that is satisfied under $\bnu$.

\textit{(c) Only cost constraints are active.} $\cA_{\bq}=\cC\subseteq[d]$, $\cC\neq\emptyset$, satisfies~\eqref{eq:active_set} if and only if
\begin{align*}
  \Sigma_{c,\cC\cC}^{-1}(\costmat\bq)_{\cC}\ge\mathbf{0},\qquad
  (\costmat\bq)_{\cC^c} - \Sigma_{c,\cC^c\cC}\Sigma_{c,\cC\cC}^{-1}(\costmat\bq)_{\cC}\le\mathbf{0},\qquad
  h_{\bq,0} + \frac{\beta_{rc}}{\beta_{cc}}\,\Sigma_{rc,\cC}^\top\Sigma_{c,\cC\cC}^{-1}(\costmat\bq)_{\cC}\le 0\,,
\end{align*}
where $\cC^c\defn[d]\setminus\cC$. Then, $\eta^*=0$, $\bgamma^*_{\cC}=\frac{1}{\beta_{cc}}\Sigma_{c,\cC\cC}^{-1}(\costmat\bq)_{\cC}$, and
\begin{align*}
  D_{\bq} = \frac{(\costmat\bq)_{\cC}^\top\,\Sigma_{c,\cC\cC}^{-1}\,(\costmat\bq)_{\cC}}{2\|\bq\|_{W^{-1}}^2}\,.
\end{align*}
The last condition shows that the reward constraint can be inactive even if $\bmu^\top(\bq-\bp)<\epsilon$: pushing the costs of $\bq$ back to feasibility already shifts the rewards enough, through $\Sigma_{rc}$, to make $\bq$ $\epsilon$-better than $\bp$. Hence, $\eta^*>0$ is not automatic when $\Sigma_{rc}\neq\mathbf{0}$.

\textit{(d) All constraints are active.} $\cA_{\bq}=\{0,\dots,d\}$ satisfies~\eqref{eq:active_set} if and only if the vector $G_{\bq}^{-1}\bh_{\bq}$ is non-negative, i.e.,
\begin{align*}
  \eta^* = \frac{\beta_{cc}\big(\epsilon - \bmu^\top(\bq-\bp)\big) + \beta_{rc}\,\Sigma_{rc}^\top\Sigma_c^{-1}\costmat\bq}{\sigma_r^2\,\beta_{rr}\beta_{cc} - \beta_{rc}^2\,\sigma_{rc}^2}\ \ge 0\,,
  \qquad
  \bgamma^* = \frac{1}{\beta_{cc}}\,\Sigma_c^{-1}\big(\costmat\bq + \eta^*\beta_{rc}\,\Sigma_{rc}\big)\ \ge\mathbf{0}\,.
\end{align*}
Then, using the Schur complement of the cost block of $G_{\bq}$,
\begin{align*}
  D_{\bq} = \frac{\|\costmat\bq\|^2_{\Sigma_c^{-1}}}{2\|\bq\|_{W^{-1}}^2}
  + \frac{\beta_{cc}\left(\epsilon - \bmu^\top(\bq-\bp) + \frac{\beta_{rc}}{\beta_{cc}}\Sigma_{rc}^\top\Sigma_c^{-1}\costmat\bq\right)^2}{2\left(\sigma_r^2\,\beta_{rr}\beta_{cc} - \beta_{rc}^2\,\sigma_{rc}^2\right)}\,.
\end{align*}
The denominator is positive, since $\sigma_r^2\beta_{rr}\beta_{cc} - \beta_{rc}^2\sigma_{rc}^2 = S\beta_{rr}\beta_{cc} + \sigma_{rc}^2(\beta_{rr}\beta_{cc}-\beta_{rc}^2)$, $S>0$, and $\beta_{rc}^2\le\beta_{rr}\beta_{cc}$ by the Cauchy--Schwarz inequality. Note that the conditions $\eta^*\ge 0$ and $\bgamma^*\ge\mathbf{0}$ cannot be dropped, nor replaced by truncating $\bgamma^*$ to its positive part: since $\Sigma_c^{-1}$ has negative off-diagonal entries in general, $\bgamma^*$ can have negative components even if $\costmat\bq + \eta^*\beta_{rc}\Sigma_{rc} > \mathbf{0}$, and then (d) does not apply. More generally, if $\cA_{\bq}=\{0\}\cup\cC$ for $\cC\subseteq[d]$, the same formulas hold with $\Sigma_c$, $\Sigma_{rc}$, and $\costmat\bq$ replaced by $\Sigma_{c,\cC\cC}$, $\Sigma_{rc,\cC}$, and $(\costmat\bq)_{\cC}$, respectively.

\textit{(e) Cost term.} In both Case~I and Case~II, $D^c(\bnu,\bomega,\bp)$ depends only on the marginal variances $(\Sigma_c)_{j,j}$. The correlations among the costs, and between the reward and the costs, are absorbed by the confusing instance, which co-moves the other costs and the rewards along the column of $\Sigma$ associated with the $j$-th cost, at no additional KL cost.

\clearpage
\section{\MakeUppercase{Lower Bound for Identifying S$\epsilon$OP in Linear Bandits}}\label{app:lb_epsilon_lin}

\vspace*{-.3em}\subsection{Linear Bandits with Linear Constraints}\label{sec:formulation_linear}\vspace*{-.2em}

Linear bandits~\citep{soare2015sequential,fiez2019sequential} generalise the unstructured bandit setting by assuming that each arm $a\in[K]$ corresponds to a feature vector $\bx_a \in \reals^{\dlin}$ and the rewards of the arms depend on a linear regression parameter $\btheta \in \reals^{\dlin}$.
In our constrained problem, a bandit \emph{environment} is a pair $\bnu \triangleq (\btheta, \costmat)$, where
$\btheta \in \cD_{\btheta} \subseteq \mathbb{R}^{\dlin}$ governs rewards and
$\costmat \in \cD_{\costmat} \subseteq \mathbb{R}^{d \times \dlin}$ is the unknown constraint matrix. At each time step, pulling an arm $A_t$ at round $t$ yields:
\begin{align}\label{eq:lin_model}
  r_t &= \langle \bx_{A_t}, \btheta \rangle + \eta_t, \quad
  \bc_t = \costmat\bx_{A_t} + \bxi_t\,.
\end{align}
We assume that the noises are zero centered and jointly distributed: $(\eta_t,\bxi_t)\sim \mathcal{N}(\mathbf{0}^{d+1},\Sigma)$, where the covariance matrix $\Sigma \triangleq \begin{bmatrix}
    \sigma_r^2 & \Sigma_{rc}^{\top}\\
    \Sigma_{rc} & \Sigma_c
\end{bmatrix}$ is known and positive definite, and $\Sigma_{rc}\in\reals^d$.
The goal is to sequentially and adaptively sample from these arms for identifying the SOP:
\begin{align}\label{eq:sop_lin}
  \bp^*(\btheta, \costmat)
  \defn \argmax_{\bp \in \simplex:\; \costmat\bX\bp \leq \mathbf{0}} \bp^\top \bX^\top \btheta\,.\tag{SOP-lin}
\end{align}
Here, $\bX \triangleq [\bx_1, \dots, \bx_K] \in \reals^{\dlin \times K}$ denotes the feature matrix of all the arms.
Note that this is a special setting of transductive linear bandits where the answer set is the \eqref{eq:sop_lin}~\citep{fiez2019sequential}. The unstructured setting of Appendix~\ref{app:lb_unstructured} is recovered with $\dlin = K$ and $\bX = \identity_K$, i.e., $\bmu = \bX^\top\btheta$ and $\costmat_a = \costmat\bx_a$ for every arm $a$. Throughout, the set of correct answers $\correctset$ is defined as in Definition~\ref{def:correct set} with $\bmu = \bX^\top\btheta$ and $\costmat$ replaced by $\costmat\bX$.
\begin{assumption}[Domains of linear bandits]\label{ass:domains_lin}
1. $\cD_{\btheta}$ and $\cD_{\costmat}$ are closed, bounded and convex, $(\btheta,\costmat)\in\cD_{\btheta}\times\cD_{\costmat}$, and $\norm{\costmat_j}_2 \le 1$ for every row $\costmat_j$, $j \in [d]$, of $\costmat\in\cD_{\costmat}$. 2. Items 3 and 4 of Assumption~\ref{assmp:constraint_matrix_and_mean} hold with $(\bmu',\costmat')$ replaced by $(\bX^\top\btheta',\costmat'\bX)$, for all $(\btheta',\costmat')\in\cD_{\btheta}\times\cD_{\costmat}$.
\end{assumption}

\paragraph{Information matrix.} For an allocation $\bomega \in \simplex$, the \emph{information matrix} of the design $\bomega$ is
\begin{align*}
  \vomega \defn \sumk \bomega_a\, \bx_a\bx_a^\top = \bX W \bX^\top \in \reals^{\dlin\times\dlin}\,,\qquad W\defn\mathrm{Diag}(\bomega)\,.
\end{align*}
If arm $a$ is pulled $\bomega_a t$ times, the design matrix $V_t = \sum_{s=1}^t \bx_{A_s}\bx_{A_s}^\top$ satisfies $V_t = t\,\vomega$. Throughout, we assume that $\bX$ has rank $\dlin$ and consider allocations with $\vomega\succ 0$; the remaining allocations are handled by continuity, as for $\bomega_a = 0$ in the unstructured case.

\subsection{Lower Bound}\label{sec:linear_lb}

For $\bnu = (\btheta,\costmat)$ and an alternative $\tilde\bnu = (\btheta',\costmat')$, we write $\varepsilon_{\btheta} \defn \btheta-\btheta' \in\reals^{\dlin}$ and $\varepsilon_{\costmat} \defn \costmat-\costmat' \in\reals^{d\times\dlin}$, and $S \defn \Var(\eta_t\mid\bxi_t) = \sigma_r^2 - \Sigma_{rc}^\top\Sigma_c^{-1}\Sigma_{rc} > 0$.

\begin{theorem}[Lower Bound for Linear Bandits under Multiple Constraints]\label{thm:lb_lin}
For a linear bandit instance $\bnu$ satisfying Assumption~\ref{ass:domains_lin} and $\delta\in(0,1)$, any $\delta$-correct pure explorer for identifying an $\epsilon$-optimal safe policy satisfies
$\liminf_{\delta\rightarrow 0}\frac{\mathbb{E}_{\bnu}[\tau_{\delta}]}{\log (1/\delta)} \geq T^{\star}_{\rm lin}\left(\bnu,\epsilon\right)$, such that
    \begin{align*}
    \left(T^\ast_{\rm lin}(\bnu, \epsilon)\right)^{-1} = \max_{\bp\in \correctset}\max_{\bomega\in \simplex}  \inf_{(\btheta',\costmat') \in \Lambda(\bnu, \bp, \epsilon)} \frac{\|\varepsilon_{\btheta}-\varepsilon_{\costmat}^\top\Sigma_c^{-1}\Sigma_{rc}\|_{\vomega}^2}{2S}
    +\frac{1}{2}\sum_{i=1}^d \|(\Sigma_c^{-1/2}\varepsilon_{\costmat})_i\|_{\vomega}^2 \,,
\end{align*}
where $(\Sigma_c^{-1/2}\varepsilon_{\costmat})_i\in\reals^{\dlin}$ is the $i$-th row of $\Sigma_c^{-1/2}\varepsilon_{\costmat}$.
The alternative set is
\begin{align*}
  \Lambda(\bnu, \bp, \epsilon) \defn
  \left\{
    \tilde{\bnu} = (\btheta', \costmat') \in\cD_{\btheta}\times\cD_{\costmat} :
    \bp \notin \Pi(\tilde{\bnu}, \epsilon)
  \right\} = \altepspc \cup \altepspr,
\end{align*}
i.e., all environments under which $\bp$ is no longer a valid $\epsilon$-correct answer, where
\begin{align*}
    \altepspc &= \bigcup_{j\in[d]} \left\{ (\btheta',\costmat') : (\costmat'\bX \bp)_j > 0 \right\}\,,\\
    \altepspr &=\bigcup_{\bq\in\simplex}\left\{ (\btheta',\costmat'): \btheta'^{\top}\bX(\bq -\bp) > \epsilon \;\wedge\; \costmat'\bX \bq \leq \mathbf{0} \right\}\,.
\end{align*}
\end{theorem}

\begin{proof}
\textbf{Step 1: KL divergence of one observation.}
Fix an arm $a\in[K]$. Under $\bnu$, the observation $(r,\bc)$ of arm $a$ is distributed as $\mathcal{N}\big((\bx_a^\top\btheta,\, \costmat\bx_a), \Sigma\big)$, and under $\tilde\bnu$ as $\mathcal{N}\big((\bx_a^\top\btheta',\, \costmat'\bx_a), \Sigma\big)$. Since the covariance is common to both instances, the log-likelihood ratio of one observation is
\begin{align*}
  \log\frac{\prob_{\bnu}(r,\bc\mid\bx_a)}{\prob_{\tilde\bnu}(r,\bc\mid\bx_a)}
  = \frac{1}{2}\|\bgamma'\|^2_{\Sigma^{-1}} - \frac{1}{2}\|\bgamma\|^2_{\Sigma^{-1}}\,,
\end{align*}
where $\bgamma \defn (r-\bx_a^\top\btheta,\ \bc-\costmat\bx_a)$ and $\bgamma' \defn (r-\bx_a^\top\btheta',\ \bc-\costmat'\bx_a) = \bgamma + \bz_a$ with $\bz_a \defn (\bx_a^\top\varepsilon_{\btheta},\ \varepsilon_{\costmat}\bx_a)\in\reals^{d+1}$. As $\expect_{\bnu}[\bgamma]=\mathbf{0}$, taking expectation yields
\begin{align}\label{eq:kl_lin_joint}
  \KL{\bnu_a}{\tilde\bnu_a} = \frac{1}{2}\,\bz_a^\top\Sigma^{-1}\bz_a\,.
\end{align}
Factorising the joint density into the density of the cost noise and the conditional density of the reward noise, $\eta\mid\bxi\sim\mathcal{N}(\Sigma_{rc}^\top\Sigma_c^{-1}\bxi, S)$, or equivalently using the block-matrix inversion formula as in Equation~\eqref{eq:kl_decomp},
\begin{align}\label{eq:kl_lin_decomp}
  \KL{\bnu_a}{\tilde\bnu_a} = \frac{\big(\bx_a^\top\varepsilon_{\btheta} - \Sigma_{rc}^\top\Sigma_c^{-1}\varepsilon_{\costmat}\bx_a\big)^2}{2S} + \frac{1}{2}(\varepsilon_{\costmat}\bx_a)^\top\Sigma_c^{-1}(\varepsilon_{\costmat}\bx_a)\,.
\end{align}
For an allocation $\bomega\in\simplex$, summing Equation~\eqref{eq:kl_lin_decomp} over the arms gives
\begin{align}\label{eq:kl_lin_sum}
  \sumk\bomega_a\KL{\bnu_a}{\tilde\bnu_a}
  &= \frac{\|\varepsilon_{\btheta}-\varepsilon_{\costmat}^\top\Sigma_c^{-1}\Sigma_{rc}\|_{\vomega}^2}{2S} + \frac{1}{2}\mathrm{tr}\big(\Sigma_c^{-1}\varepsilon_{\costmat}\vomega\varepsilon_{\costmat}^\top\big)\notag\\
  &= \frac{\|\varepsilon_{\btheta}-\varepsilon_{\costmat}^\top\Sigma_c^{-1}\Sigma_{rc}\|_{\vomega}^2}{2S} + \frac{1}{2}\sum_{i=1}^d \|(\Sigma_c^{-1/2}\varepsilon_{\costmat})_i\|_{\vomega}^2\,.
\end{align}
The cost part is a sum over the rows of $\Sigma_c^{-1/2}\varepsilon_{\costmat}$ only, without cross terms between different rows: the correlations among the costs are entirely captured by the whitening $\Sigma_c^{-1/2}$. In the uncorrelated case $\Sigma_{rc}=\mathbf{0}$, we have $S=\sigma_r^2$ and the reward part reduces to $\|\varepsilon_{\btheta}\|^2_{\vomega}/(2\sigma_r^2)$.

\textbf{Step 2: Lower bound for infinitely many correct answers.}
The instance enters the problem only through the arm means $\bmu = \bX^\top\btheta$ and the arm costs $\costmat\bX$, which are continuous (linear) functions of $(\btheta,\costmat)$. Hence, the verification of Conditions~1 and~2 in Step~1 of the proof of Theorem~\ref{thm:lb_unstructured} carries over verbatim, with $\bmu$ replaced by $\bX^\top\btheta$ and $\costmat$ by $\costmat\bX$. Applying Theorem~2 of \citet{poiani2025pure}, with the expected log-likelihood ratio of Step~1, yields
\begin{align}\label{eq:lb_lin_}
  \liminf_{\delta\rightarrow 0}\frac{\mathbb{E}_{\bnu}[\tau_{\delta}]}{\log (1/\delta)} \geq T^{\star}_{\rm lin}\left(\bnu,\epsilon\right)\,,\qquad
  \left(T^\ast_{\rm lin}(\bnu, \epsilon)\right)^{-1} = \sup_{\bp\in \correctset}\sup_{\bomega\in \simplex}  \inf_{\tilde\bnu \in \Lambda(\bnu, \bp, \epsilon)} \sumk\bomega_a\KL{\bnu_a}{\tilde\bnu_a}\,.
\end{align}

\textbf{Step 3: Structure of the alternative set.}
The policy $\bp$ is not a correct answer for $\tilde\bnu$ if and only if either $\bp$ is infeasible under $\tilde\bnu$, i.e., $(\costmat'\bX\bp)_j > 0$ for some $j\in[d]$, or $\bp$ is feasible but not $\epsilon$-optimal, i.e., there exists a feasible $\bq$ with $\costmat'\bX\bq\le\mathbf{0}$ and $\btheta'^\top\bX\bq > \btheta'^\top\bX\bp+\epsilon$. This is Lemma~\ref{lem:structure_alt_set} with $\bmu'=\bX^\top\btheta'$ and $\costmat'\bX$ in place of $\costmat'$, and gives $\Lambda(\bnu,\bp,\epsilon) = \altepspc\cup\altepspr$. Combining with Equations~\eqref{eq:kl_lin_sum} and~\eqref{eq:lb_lin_}, and reducing the outer suprema to maxima as in Step~3 of the proof of Theorem~\ref{thm:lb_unstructured}, concludes the proof.
\end{proof}

Thus, as in the unstructured case, the inverse characteristic time splits into a reward and a cost term:
\begin{align}\label{eq:dr_dc_lin}
  \left(T^\ast_{\rm lin}(\bnu, \epsilon)\right)^{-1} = \max_{\bp\in \correctset}\max_{\bomega\in \simplex}\min\Big\{D^r_{\rm lin}(\bnu,\epsilon,\bomega,\bp),\, D^c_{\rm lin}(\bnu,\bomega,\bp)\Big\}\,,
\end{align}
where
\begin{align*}
  D^r_{\rm lin}(\bnu,\epsilon,\bomega,\bp) &\defn \inf_{\bq\in\simplex}\ \inf_{\substack{(\btheta',\costmat'):\\ \btheta'^{\top}\bX(\bq -\bp) > \epsilon,\ \costmat'\bX \bq \leq \mathbf{0}}}\ \sumk\bomega_a\KL{\bnu_a}{\tilde\bnu_a}\,,\\
  D^c_{\rm lin}(\bnu,\bomega,\bp) &\defn \min_{j\in[d]}\ \inf_{(\btheta',\costmat'):\ (\costmat'\bX \bp)_j > 0}\ \sumk\bomega_a\KL{\bnu_a}{\tilde\bnu_a}\,.
\end{align*}

\subsection{Analytical Form of the Lower Bound}\label{sec:linear_lb_analytic}

As in Appendix~\ref{app:Gaussian_lb_unstructured}, we compute $D^r_{\rm lin}$ and $D^c_{\rm lin}$ in closed form for the unrestricted class $\cD_{\btheta}=\reals^{\dlin}$ and $\cD_{\costmat}=\reals^{d\times\dlin}$. The role of the bounded domains of Assumption~\ref{assmp:constraint_matrix_and_mean} is discussed at the end of this section.

For $\bp\in\correctset$, $\bq\in\simplex$, and $\bomega\in\simplex$ with $\vomega\succ0$, we overload the notation of Case~II in Appendix~\ref{app:Gaussian_lb_unstructured} and define
\begin{align}\label{eq:beta_lin}
  \beta_{rr} \defn \|\bX(\bq - \bp)\|_{\vomega^{-1}}^2, \qquad
  \beta_{rc} \defn (\bX\bq)^\top \vomega^{-1}\bX(\bq - \bp), \qquad
  \beta_{cc} \defn \|\bX\bq\|_{\vomega^{-1}}^2\,,
\end{align}
and
\begin{align}\label{eq:h_G_lin}
  \bh_{\bq} \defn \begin{pmatrix} \epsilon - \btheta^\top\bX(\bq-\bp) \\ \costmat\bX\bq \end{pmatrix},
  \qquad
  G_{\bq} \defn \begin{bmatrix} \sigma_r^2\,\beta_{rr} & -\beta_{rc}\,\Sigma_{rc}^\top \\ -\beta_{rc}\,\Sigma_{rc} & \beta_{cc}\,\Sigma_c \end{bmatrix}.
\end{align}
For $\bX = \identity_K$, $\vomega = W$ and these quantities coincide with the ones of Equation~\eqref{eq:h_G}. Coordinates of $\reals^{d+1}$ are indexed by $\{0,1,\dots,d\}$, and $\bh_{\bq,\cA}$, $G_{\bq,\cA\cA}$ denote sub-vectors and principal sub-matrices as before.

\begin{corollary}[Analytical LB for linear bandits under multiple constraints]\label{corr:lb_lin_multi}
For the unrestricted class $\cD_{\btheta}=\reals^{\dlin}$ and $\cD_{\costmat}=\reals^{d\times\dlin}$, the inverse characteristic time is given by Equation~\eqref{eq:dr_dc_lin} with
\begin{align*}
    &D^r_{\rm lin}(\bnu, \epsilon, \bomega, \bp) = \min_{\bq\in\simplex:\ \bX\bq\neq\bX\bp}\ \frac{1}{2}\,\bh_{\bq,\cA_{\bq}}^\top\, G_{\bq,\cA_{\bq}\cA_{\bq}}^{-1}\,\bh_{\bq,\cA_{\bq}}
    = \min_{\bq\in\simplex:\ \bX\bq\neq\bX\bp}\ \frac{1}{2}\min_{\bu\le\mathbf{0}}\|\bh_{\bq}-\bu\|^2_{G_{\bq}^{-1}}\,,\\
    &D^c_{\rm lin}(\bnu, \bomega, \bp) = \min_{j\in[d]} \frac{(\costmat\bX \bp)_j^2}{2 (\Sigma_c)_{j,j}\|\bX\bp\|_{\vomega^{-1}}^2}\,,
\end{align*}
where $\cA_{\bq}\subseteq\{0,\dots,d\}$ is an index set satisfying Conditions~(i) and~(ii) of Equation~\eqref{eq:active_set} with $\bh_{\bq}$ and $G_{\bq}$ from Equation~\eqref{eq:h_G_lin}. If $\bX\bq = \mathbf{0}$, the cost coordinates are removed, i.e., $\cA_{\bq}\subseteq\{0\}$; and if $\bX\bp=\mathbf{0}$, the $j$-th term of $D^c_{\rm lin}$ is $+\infty$.
\end{corollary}

\begin{proof}
Fix $\bomega\in\simplex$ with $\vomega\succ 0$ and $\bp\in\correctset$. We write $\Delta \defn \begin{bmatrix}\varepsilon_{\btheta}^\top\\ \varepsilon_{\costmat}\end{bmatrix}\in\reals^{(d+1)\times\dlin}$, whose first row is the reward shift and whose last $d$ rows are the cost shifts, so that $\bz_a = \Delta\bx_a$ in Equation~\eqref{eq:kl_lin_joint}. By Equation~\eqref{eq:kl_lin_joint},
\begin{align}\label{eq:obj_lin}
  \sumk\bomega_a\KL{\bnu_a}{\tilde\bnu_a} = \frac{1}{2}\sumk\bomega_a\,\bx_a^\top\Delta^\top\Sigma^{-1}\Delta\bx_a = \frac{1}{2}\mathrm{tr}\big(\Sigma^{-1}\Delta\,\vomega\,\Delta^\top\big)\,.
\end{align}
Let $e_0,e_1,\dots,e_d$ be the standard basis of $\reals^{d+1}$, indexed as the coordinates.

\textbf{Step 1: Analysis of $D^r_{\rm lin}(\bnu, \epsilon, \bomega, \bp)$.}
Fix $\bq\in\simplex$ and let $\bv\defn\bq-\bp$. If $\bX\bv=\mathbf{0}$, the reward constraint reads $0>\epsilon$, so the inner problem is infeasible and $\bq$ does not contribute to the minimum over $\bq$. Hence, we assume $\bX\bv\neq\mathbf{0}$. As in the unstructured case (Corollary~\ref{cor:inf-min}), the inner infimum equals the minimum of the convex quadratic program
\begin{align}\label{eq:inner_lin}
  \min_{\Delta}\ \frac{1}{2}\mathrm{tr}\big(\Sigma^{-1}\Delta\,\vomega\,\Delta^\top\big)
  \quad\text{subject to}\quad
  \begin{cases}
    e_0^\top\Delta\bX\bv \;\le\; \btheta^\top\bX\bv-\epsilon\,, \\[2pt]
    \costmat\bX\bq - [e_1,\dots,e_d]^\top\Delta\bX\bq \;\le\; \mathbf{0}\,,
  \end{cases}
\end{align}
where we used $\btheta'^\top\bX\bv = \btheta^\top\bX\bv - e_0^\top\Delta\bX\bv$ and $\costmat'\bX\bq = \costmat\bX\bq - [e_1,\dots,e_d]^\top\Delta\bX\bq$. The objective is strongly convex in $\Delta$ since $\Sigma\succ0$ and $\vomega\succ 0$, and Problem~\eqref{eq:inner_lin} is feasible (for $t>0$ large enough, $\varepsilon_{\btheta} = -t\,\bX\bv$ and $\varepsilon_{\costmat} = t\,\mathbf{1}(\bX\bq)^\top$ satisfy both constraints). Hence, the minimum is attained and strong duality holds.

\textit{Step 1a: Confusing instance for given multipliers.}
With multipliers $\eta\ge 0$ and $\bgamma\in\reals^d$, $\bgamma\ge\mathbf{0}$, and $\bar\bgamma \defn (0,\bgamma)\in\reals^{d+1}$, the Lagrangian of Problem~\eqref{eq:inner_lin} is
\begin{align}\label{eq:lag_lin}
  \cL(\Delta;\eta,\bgamma) = \frac{1}{2}\mathrm{tr}\big(\Sigma^{-1}\Delta\,\vomega\,\Delta^\top\big) + \eta\big(e_0^\top\Delta\bX\bv - \btheta^\top\bX\bv+\epsilon\big) + \bgamma^\top\big(\costmat\bX\bq\big) - \bar\bgamma^\top\Delta\bX\bq\,.
\end{align}
Differentiating with respect to $\Delta$ and equating to $0$:
\begin{align*}
  \Sigma^{-1}\Delta\,\vomega + \eta\, e_0(\bX\bv)^\top - \bar\bgamma(\bX\bq)^\top = 0
  \;\implies\;
  \Delta^* = \Sigma\, M\, \vomega^{-1}\,,\qquad M\defn -\eta\, e_0(\bX\bv)^\top + \bar\bgamma(\bX\bq)^\top\,.
\end{align*}
Reading off the first row and the last $d$ rows of $\Delta^*$, and using $e_0^\top\Sigma = (\sigma_r^2, \Sigma_{rc}^\top)$, the confusing instance for given multipliers is
\begin{align}\label{eq:optim_params_lin}
  \btheta'^* = \btheta + \vomega^{-1}\Big(\eta\,\sigma_r^2\,\bX(\bq-\bp) - (\Sigma_{rc}^\top\bgamma)\,\bX\bq\Big),
  \quad
  \costmat'^* = \costmat + \Big(\eta\,\Sigma_{rc}\,\big(\bX(\bq-\bp)\big)^\top - \Sigma_c\bgamma\,(\bX\bq)^\top\Big)\vomega^{-1}\,.
\end{align}
For $\bX=\identity_K$, this is exactly Equation~\eqref{eq:optim_params}. All the rows of $\costmat'$ move, along the columns of $\Sigma$, and the reward parameter moves along $\Sigma_{rc}^\top\bgamma$ as a result of the cost multipliers.

\textit{Step 1b: The dual function.}
Using $\vomega^{-1}$-inner products, $M\vomega^{-1}M^\top = \eta^2\beta_{rr}\,e_0e_0^\top - \eta\beta_{rc}\,(e_0\bar\bgamma^\top + \bar\bgamma e_0^\top) + \beta_{cc}\,\bar\bgamma\bar\bgamma^\top$. Hence, with $\boldsymbol{\zeta}\defn(\eta,\bgamma)$, the objective at $\Delta^*$ is
\begin{align}\label{eq:opt_value_lin}
  \frac{1}{2}\mathrm{tr}\big(\Sigma^{-1}\Delta^*\vomega\Delta^{*\top}\big) = \frac{1}{2}\mathrm{tr}\big(M\vomega^{-1}M^\top\Sigma\big)
  = \frac{\eta^2\sigma_r^2}{2}\beta_{rr} - \eta\,\beta_{rc}\,\Sigma_{rc}^\top\bgamma + \frac{\bgamma^\top\Sigma_c\bgamma}{2}\beta_{cc}
  = \frac{1}{2}\boldsymbol{\zeta}^\top G_{\bq}\boldsymbol{\zeta}\,.
\end{align}
Similarly, the constraint values at $\Delta^*$ are
\begin{align}\label{eq:constraints_at_opt_lin}
  \btheta'^{*\top}\bX(\bq-\bp) &= \btheta^\top\bX(\bq-\bp) + \eta\,\sigma_r^2\,\beta_{rr} - \beta_{rc}\,\Sigma_{rc}^\top\bgamma = \epsilon-\big(\bh_{\bq} - G_{\bq}\boldsymbol{\zeta}\big)_0 \,, \notag\\
  \costmat'^*\bX\bq &= \costmat\bX\bq + \eta\,\beta_{rc}\,\Sigma_{rc} - \beta_{cc}\,\Sigma_c\,\bgamma = \big(\bh_{\bq} - G_{\bq}\boldsymbol{\zeta}\big)_{1:d}\,.
\end{align}
Equations~\eqref{eq:opt_value_lin} and~\eqref{eq:constraints_at_opt_lin} are identical to Equations~\eqref{eq:opt_value} and~\eqref{eq:constraints_at_opt} of the unstructured case, with the quantities of Equations~\eqref{eq:beta_lin}--\eqref{eq:h_G_lin}. Substituting them in Equation~\eqref{eq:lag_lin}, the dual function is
\begin{align}\label{eq:dual_lin}
  g_{\bq}(\boldsymbol{\zeta}) = \min_{\Delta}\cL(\Delta;\eta,\bgamma) = \boldsymbol{\zeta}^\top \bh_{\bq} - \frac{1}{2}\boldsymbol{\zeta}^\top G_{\bq}\,\boldsymbol{\zeta}\,.
\end{align}

\textit{Step 1c: Positive definiteness of $G_{\bq}$.}
By Equation~\eqref{eq:opt_value_lin}, $\boldsymbol{\zeta}^\top G_{\bq}\boldsymbol{\zeta} = \mathrm{tr}\big((M\vomega^{-1/2})^\top\Sigma\,(M\vomega^{-1/2})\big)\ge 0$, with equality if and only if $M=\mathbf{0}$. Since $e_0$ and $\bar\bgamma$ are orthogonal, $M=\mathbf{0}$ if and only if $\eta\,\bX\bv = \mathbf{0}$ and $\bgamma(\bX\bq)^\top = \mathbf{0}$. As $\bX\bv\neq\mathbf{0}$, this forces $\eta = 0$, and if $\bX\bq\neq\mathbf{0}$, it forces $\bgamma=\mathbf{0}$. Hence, $G_{\bq}\succ 0$ whenever $\bX\bq\neq\mathbf{0}$. If $\bX\bq=\mathbf{0}$, the cost constraint $\costmat'\bX\bq=\mathbf{0}\le\mathbf{0}$ holds for every alternative, so the cost multipliers can be set to $\mathbf{0}$ and only the coordinate $0$ remains, with $G_{\bq,00} = \sigma_r^2\beta_{rr} > 0$.

\textit{Step 1d: Solving the dual problem.}
By strong duality, the inner value of $D^r_{\rm lin}$ is $\max_{\boldsymbol{\zeta}\ge\mathbf{0}} g_{\bq}(\boldsymbol{\zeta})$, which is the non-negative quadratic program~\eqref{eq:dual_qp} with $\bh_{\bq}$ and $G_{\bq}$ from Equation~\eqref{eq:h_G_lin}. Since $G_{\bq}\succ 0$, Steps~1d and~1e of the proof of Corollary~\ref{corr:lb_unstructured_gaussian} apply verbatim: by Equation~\eqref{eq:constraints_at_opt_lin}, the KKT conditions~\eqref{eq:kkt_corr} are again the primal feasibility of the confusing instance~\eqref{eq:optim_params_lin} and complementary slackness, the optimal multipliers are $\boldsymbol{\zeta}^*_{\cA_{\bq}} = G_{\bq,\cA_{\bq}\cA_{\bq}}^{-1}\bh_{\bq,\cA_{\bq}}\ge\mathbf{0}$ and $\boldsymbol{\zeta}^*_{\cA_{\bq}^c}=\mathbf{0}$ for any $\cA_{\bq}$ satisfying~\eqref{eq:active_set}, and
\begin{align*}
  \max_{\boldsymbol{\zeta}\ge\mathbf{0}} g_{\bq}(\boldsymbol{\zeta}) = \frac{1}{2}\,\bh_{\bq,\cA_{\bq}}^\top\, G_{\bq,\cA_{\bq}\cA_{\bq}}^{-1}\,\bh_{\bq,\cA_{\bq}} = \frac{1}{2}\min_{\bu\le\mathbf{0}}\|\bh_{\bq}-\bu\|^2_{G_{\bq}^{-1}}\,.
\end{align*}
In particular, the non-negativity of the multipliers is enforced by Condition~(i) of~\eqref{eq:active_set}, and is not implied by the positive definiteness of $\Sigma$. Plugging $\boldsymbol{\zeta}^*$ in Equation~\eqref{eq:optim_params_lin} gives the confusing instance, and minimising over $\bq$ gives $D^r_{\rm lin}$.

\textbf{Step 2: Analysis of $D^c_{\rm lin}(\bnu, \bomega, \bp)$.}
Fix $j\in[d]$. If $\bX\bp=\mathbf{0}$, then $(\costmat'\bX\bp)_j = 0$ for every $\costmat'$, the set $\{(\costmat'\bX\bp)_j>0\}$ is empty, and the $j$-th infimum is $+\infty$. Hence, we assume $\bX\bp\neq\mathbf{0}$. The constraint $(\costmat'\bX\bp)_j>0$ does not involve $\btheta'$. For any fixed $\varepsilon_{\costmat}$, the first term of Equation~\eqref{eq:kl_lin_sum} is minimised at $\varepsilon_{\btheta} = \varepsilon_{\costmat}^\top\Sigma_c^{-1}\Sigma_{rc}$, where it vanishes. As in the unstructured case (Corollary~\ref{corr:inf-min-cost}), the inner infimum is then the minimum of
\begin{align}\label{eq:Dc_inner_lin}
  \min_{\varepsilon_{\costmat}}\ \frac{1}{2}\mathrm{tr}\big(\Sigma_c^{-1}\varepsilon_{\costmat}\vomega\varepsilon_{\costmat}^\top\big)
  \quad\text{subject to}\quad e_j^\top\varepsilon_{\costmat}\bX\bp \le (\costmat\bX\bp)_j\,,
\end{align}
where, with a slight abuse of notation, $e_j\in\reals^d$ is the $j$-th standard basis vector. The Lagrangian with a scalar multiplier $\gamma_j\ge 0$ is
\begin{align*}
  \cL(\varepsilon_{\costmat};\gamma_j) = \frac{1}{2}\mathrm{tr}\big(\Sigma_c^{-1}\varepsilon_{\costmat}\vomega\varepsilon_{\costmat}^\top\big) + \gamma_j\big(e_j^\top\varepsilon_{\costmat}\bX\bp - (\costmat\bX\bp)_j\big)\,.
\end{align*}
Differentiating with respect to the whole matrix $\varepsilon_{\costmat}$, i.e., with respect to all its rows jointly:
\begin{align*}
  \Sigma_c^{-1}\varepsilon_{\costmat}^*\vomega + \gamma_j\, e_j(\bX\bp)^\top = 0
  \;\implies\;
  \varepsilon_{\costmat}^* = -\gamma_j\,\Sigma_c e_j\,(\bX\bp)^\top\vomega^{-1}\,.
\end{align*}
Substituting back, and using $e_j^\top\Sigma_c\Sigma_c^{-1}\Sigma_c e_j = (\Sigma_c)_{j,j}$, the dual function is
\begin{align*}
  \cL(\gamma_j) = \frac{\gamma_j^2}{2}(\Sigma_c)_{j,j}\|\bX\bp\|^2_{\vomega^{-1}} - \gamma_j^2(\Sigma_c)_{j,j}\|\bX\bp\|^2_{\vomega^{-1}} - \gamma_j(\costmat\bX\bp)_j
  = -\gamma_j(\costmat\bX\bp)_j - \frac{\gamma_j^2}{2}(\Sigma_c)_{j,j}\|\bX\bp\|^2_{\vomega^{-1}}\,,
\end{align*}
which is strictly concave in $\gamma_j$. Its maximiser over $\gamma_j\ge0$ is
\begin{align*}
  \gamma_j^* = \frac{\big(-(\costmat\bX\bp)_j\big)_+}{(\Sigma_c)_{j,j}\|\bX\bp\|^2_{\vomega^{-1}}} = \frac{-(\costmat\bX\bp)_j}{(\Sigma_c)_{j,j}\|\bX\bp\|^2_{\vomega^{-1}}} \ge 0\,,
\end{align*}
since $\bp\in\correctset$ implies $\costmat\bX\bp\le\mathbf{0}$. The non-negativity of the multiplier is thus automatically preserved. By strong duality, the optimal value is $\cL(\gamma_j^*) = \frac{(\costmat\bX\bp)_j^2}{2(\Sigma_c)_{j,j}\|\bX\bp\|^2_{\vomega^{-1}}}$, attained by the confusing instance
\begin{align*}
  \costmat'^* = \costmat + \gamma_j^*\,\Sigma_c e_j\,(\bX\bp)^\top\vomega^{-1}\,,\qquad
  \btheta'^* = \btheta + \gamma_j^*\,(\Sigma_{rc})_j\,\vomega^{-1}\bX\bp\,,
\end{align*}
which makes the $j$-th constraint of $\bp$ exactly tight. Minimising over $j\in[d]$ gives $D^c_{\rm lin}$. As in the unstructured case, $D^c_{\rm lin}$ only depends on the marginal variances $(\Sigma_c)_{j,j}$, and not on $\sigma_r^2$ or $\Sigma_{rc}$: the reward parameter co-moves with the costs at no KL cost.
\end{proof}

\paragraph{Discussion: special cases of Corollary~\ref{corr:lb_lin_multi}.}
Since $D^r_{\rm lin}$ has the same structure as $D^r$ in Corollary~\ref{corr:lb_unstructured_gaussian}, all the special cases (a)--(d) discussed after Corollary~\ref{corr:lb_unstructured_gaussian} hold verbatim, with $\|\bq-\bp\|^2_{W^{-1}}$, $\bq^\top W^{-1}(\bq-\bp)$, $\|\bq\|^2_{W^{-1}}$, $\bmu^\top(\bq-\bp)$ and $\costmat\bq$ replaced by $\|\bX(\bq-\bp)\|^2_{\vomega^{-1}}$, $(\bX\bq)^\top\vomega^{-1}\bX(\bq-\bp)$, $\|\bX\bq\|^2_{\vomega^{-1}}$, $\btheta^\top\bX(\bq-\bp)$ and $\costmat\bX\bq$, respectively. In particular, for uncorrelated rewards and costs ($\Sigma_{rc}=\mathbf{0}$),
\begin{align*}
  D^r_{\rm lin}(\bnu, \epsilon, \bomega, \bp) = \min_{\bq\in\simplex:\ \bX\bq\neq\bX\bp}\left(\frac{\left(\epsilon - \btheta^{\top}\bX(\bq-\bp)\right)_+^2}{2\sigma_r^2 \|\bX(\bq-\bp)\|_{\vomega^{-1}}^2} + \frac{1}{2\|\bX\bq\|_{\vomega^{-1}}^2}\min_{\bz\le\mathbf{0}}\|\costmat\bX\bq-\bz\|^2_{\Sigma_c^{-1}}\right)\,.
\end{align*}
We now make the single-constraint case fully explicit.

\subsection{Analytical Form for Single Constraint Case}
For $d=1$, we write the cost parameter as a vector $\btheta_c\in\reals^{\dlin}$ (i.e., $\costmat = \btheta_c^\top$) and the reward parameter as $\btheta_r \defn \btheta$. The noise covariance is $\Sigma = \begin{bmatrix}
    \sigma_r^2 & \rho \sigma_r\sigma_c\\
    \rho \sigma_r\sigma_c & \sigma_c^2
\end{bmatrix}$, where $\rho\in(-1,1)$ is the Pearson correlation coefficient. For $\bp,\bq\in\simplex$ and $\bomega\in\simplex$, we denote
\begin{align*}
  a \defn \|\bX(\bq-\bp)\|^2_{\vomega^{-1}},\quad
  b \defn (\bX(\bq-\bp))^{\top}\vomega^{-1}\bX\bq,\quad
  c \defn \|\bX\bq\|^2_{\vomega^{-1}},\quad
  c_{\bp} \defn \|\bX\bp\|^2_{\vomega^{-1}}\,,
\end{align*}
and the normalised reward gap and constraint violation of $\bq$
\begin{align*}
  g_r \defn \frac{\epsilon - \btheta_r^\top\bX(\bq-\bp)}{\sigma_r}\,,\qquad g_c \defn \frac{\btheta_c^\top\bX\bq}{\sigma_c}\,.
\end{align*}

\begin{corollary}[Lower Bound for Linear Bandits under Single Constraint]\label{corr:lb_lin_single_const}
For $d=1$ and the unrestricted class, the inverse characteristic time is
\begin{align*}
    \left(T^\ast_{\rm lin}(\bnu, \epsilon)\right)^{-1} = \max_{\bp\in\correctset}\max_{\bomega \in \simplex}  \min \Biggl\{\min_{\bq \in \simplex:\ a>0}\ D_{\bq}\,,\ \frac{(\btheta_c^{\top}\bX\bp)^2}{2\sigma_c^2\, c_{\bp}}\Biggr\} \,,
\end{align*}
where $D_{\bq} = \frac{1}{2}\min_{\bu\in\reals^2,\,\bu\le\mathbf{0}}\big\|(g_r,g_c)-\bu\big\|^2_{M^{-1}}$ with $M\defn\begin{bmatrix} a & -\rho b\\ -\rho b & c\end{bmatrix}$, i.e.,
\begin{align*}
  D_{\bq} =
  \begin{cases}
    0\,, & \text{if } g_r\le 0 \text{ and } g_c\le 0\,,\\[4pt]
    \dfrac{g_r^2}{2a}\,, & \text{if } g_r\ge 0 \text{ and } a\,g_c + \rho b\, g_r \le 0\,,\\[8pt]
    \dfrac{g_c^2}{2c}\,, & \text{if } g_c\ge 0 \text{ and } c\,g_r + \rho b\, g_c \le 0\,,\\[8pt]
    \dfrac{c\, g_r^2 + 2\rho b\, g_r g_c + a\, g_c^2}{2\,(ac-\rho^2 b^2)}\,, & \text{if } c\,g_r + \rho b\, g_c \ge 0 \text{ and } a\,g_c + \rho b\, g_r \ge 0\,.
  \end{cases}
\end{align*}
\end{corollary}

\begin{proof}
For $d=1$, $\Sigma_c = \sigma_c^2$, $\Sigma_{rc}=\rho\sigma_r\sigma_c$, and $(\beta_{rr},\beta_{rc},\beta_{cc}) = (a,b,c)$. Thus, Equation~\eqref{eq:h_G_lin} gives $\bh_{\bq} = (\sigma_r g_r,\ \sigma_c g_c)$ and $G_{\bq} = D_\sigma M D_\sigma$ with $D_\sigma\defn\mathrm{Diag}(\sigma_r,\sigma_c)$. Since $D_\sigma^{-1}$ maps the non-positive orthant onto itself,
\begin{align*}
  \frac{1}{2}\min_{\bu\le\mathbf{0}}\|\bh_{\bq}-\bu\|^2_{G_{\bq}^{-1}} = \frac{1}{2}\min_{\bu\le\mathbf{0}}\|D_\sigma^{-1}\bh_{\bq}-D_\sigma^{-1}\bu\|^2_{M^{-1}} = \frac{1}{2}\min_{\bu\le\mathbf{0}}\|(g_r,g_c)-\bu\|^2_{M^{-1}}\,.
\end{align*}
If $c>0$, $M\succ0$ since $\det M = ac-\rho^2b^2 \ge (1-\rho^2)\,ac > 0$ by the Cauchy--Schwarz inequality $b^2\le ac$. The four cases are the four index sets $\emptyset$, $\{0\}$, $\{1\}$, $\{0,1\}$ of Equation~\eqref{eq:active_set}: for $\cA=\{0\}$, Condition~(i) is $g_r\ge0$ and Condition~(ii) is $g_c + \frac{\rho b}{a}g_r\le 0$; for $\cA=\{1\}$, they are $g_c\ge 0$ and $g_r+\frac{\rho b}{c}g_c\le0$; and for $\cA=\{0,1\}$, Condition~(i) is $M^{-1}(g_r,g_c)^\top\ge\mathbf{0}$, i.e., $c\,g_r+\rho b\,g_c\ge0$ and $a\,g_c+\rho b\,g_r\ge0$. The values follow from $\frac{1}{2}\bh_{\cA}^\top G_{\cA\cA}^{-1}\bh_{\cA}$. If $c=0$, i.e., $\bX\bq=\mathbf{0}$, then $g_c = 0$ and only the first two cases can occur, by Step~1c of the proof of Corollary~\ref{corr:lb_lin_multi}. The cost term is $D^c_{\rm lin}$ of Corollary~\ref{corr:lb_lin_multi} with $(\Sigma_c)_{1,1}=\sigma_c^2$.
\end{proof}

\textbf{Consequences:} \textit{1. Feasibility vs. safely optimal policy identification, and impact of correlation.} Like the multivariate Gaussian case, the lower bound for linear bandits has two parts. The second term tests the feasibility of the loosest $\bp$ in the $\epsilon$-optimal policy set. It depends only on the marginal noise level $\sigma_c$ of the cost, and not on the correlation $\rho$: an alternative that violates the constraint of $\bp$ can shift the reward parameter for free along the correlation. On the other hand, the price of identifying a safely $\epsilon$-optimal policy depends on the coupling of the normalised reward gap $g_r = \frac{1}{\sigma_r}(\epsilon-\btheta_r^{\top}\bX(\bq-\bp))$ and constraint violation $g_c = \frac{1}{\sigma_c}\btheta_c^{\top}\bX\bq$ through the matrix $M$, and the correlation enters only through the off-diagonal term $\rho b$. Moreover, correlation decides which constraints are active: for instance, the reward constraint alone is active ($D_{\bq}=g_r^2/(2a)$) only if $a\,g_c+\rho b\,g_r\le 0$, which is stronger than the feasibility $g_c\le 0$ of $\bq$ whenever $\rho b\,g_r>0$.
In absence of correlation ($\rho=0$), $D_{\bq} = \frac{(g_r)_+^2}{2a} + \frac{(g_c)_+^2}{2c}$, i.e., the lower bound reduces to a minimum between the sum of the weighted reward gap between $\bp$ and $\bq$ and the feasibility gap of $\bq$, and the feasibility gap of $\bp$. One can directly use this reduced bound if the constraints are known.

\textit{2. Retrieving BAI lower bound.} If we further assume both $\bp$ and $\bq$ to be pure strategies, i.e., $\bp = e_{a^\star}$ and $\bq=e_{a}$ for arms $a\ne a^\star$, and remove the constraint (so that only the reward constraint can be active), then $a = \|\bx_a-\bx_{a^\star}\|^2_{\vomega^{-1}}$ and $D_{\bq} = \frac{(\epsilon+\btheta_r^\top(\bx_{a^\star}-\bx_a))_+^2}{2\sigma_r^2\|\bx_a-\bx_{a^\star}\|^2_{\vomega^{-1}}}$, and we retrieve the classic lower bound for $\epsilon$-best arm identification in linear bandits~\citep{soare2015sequential}.

\textit{3. Reduction to testing linear programs (LPs).} \cite{gangrade2024testing} provide the lower bound for testing feasibility of an LP $B\bx \ge 0$ over a $d$-dimensional real space as ${d}{\bgamma^{-2}}$, where $\bgamma$ is the minimum slack.
The second term, i.e., $\max_{\bomega \in \simplex} \max_{\bp\in \correctset} \frac{(\btheta_c^{\top}\bX\bp)^2}{2\sigma_c^2\|\bX\bp\|^2_{\vomega^{-1}}}$, encodes the hardness of the same but in the $\epsilon$-optimal policy set.
While \citet{gangrade2024testing}'s result motivates a confidence interval based algorithm for further sampling, here, we can use the lower bound to select the sampling policy at every step, and design a Track-and-Stop~\citep{garivier:hal-03369546} type algorithm for feasible policy testing with multiple arms. This technique can yield asymptotically optimal algorithm for feasibility testing with empirical constraint estimates, while \cite{gangrade2024testing} designs a special tail bound controlled estimator to achieve the ${d}{\bgamma^{-2}}$ sample complexity.

\clearpage

\clearpage
\section{\MakeUppercase{Structural Reduction of the Lower Bounds}}\label{app:Reduction}

The lower bound of Equation~\eqref{eq:primary_lb} is a $\sup$--$\sup$--$\inf$ problem over an
open, non-convex alternative set. In this section we reduce it to the nested $\max$--$\max$--$\min$
problem used in Theorem~\ref{thm:lb_unstructured}, and establish the regularity of the resulting
objective that the Frank--Wolfe analysis of Appendix~\ref{app:conv_FW} requires. Throughout, $\cD\defn(\cD_{\bmu},\cD_{\costmat})$ is the domain of Assumption~\ref{assmp:constraint_matrix_and_mean}, every alternative instance $\blambda=(\bmu',\costmat')$ is taken in $\cD$, $V(\blambda)\defn\max_{\bv\in\simplex:\costmat'\bv\le\mathbf{0}}{\bmu'}^\top\bv$ (finite by Assumption~\ref{assmp:constraint_matrix_and_mean}.3), and $g_{\bomega}(\blambda)\defn\sumk\bomega_a\KL{\bnu_a}{\blambda_a}$, which is continuous on $\cD$. We recall that the inverse characteristic time is
\begin{align*}
     T^{\star}\left(\bnu,\epsilon\right)^{-1}= \sup_{\bp\in\correctset}\sup_{\bomega\in\simplex} \min\Bigg\{ &\underbrace{\inf_{\blambda\in\altepspr}g_{\bomega}(\blambda)}_{\defn D^r(\bnu, \epsilon, \bomega, \bp)},\ 
\underbrace{\inf_{\blambda \in \altepspc}g_{\bomega}(\blambda)}_{\defn D^c(\bnu, \bomega, \bp)} \Bigg\}\,,
\end{align*}
where $\altepspr\defn\{\blambda\in\cD:{\bmu'}^\top\bp<V(\blambda)-\epsilon\}$ and $\altepspc\defn\{\blambda\in\cD:\costmat'\bp\not\le\mathbf{0}\}$ are defined in Lemma~\ref{lem:structure_alt_set}. In both branches, the alternative reward means $\bmu'$ and cost means $\costmat'$ are optimised jointly.

\subsection{Decomposition of the Alternative Set}

\begin{lemma}[Structure of the alternative set under $\epsilon$-optimality]\label{lem:structure_alt_set}
For every $\bp \in \simplex$, the alternative set $\altepsp\defn\{\blambda\in\cD:\bp\notin\Pi(\blambda,\epsilon)\}$ satisfies
$\altepsp = \altepspr\cup\altepspc$, where $\altepspr$ and $\altepspc$ are defined above, and $\altepspc=\bigcup_{j\in[d]}\altepspcj$ with $\altepspcj \defn \{ \blambda \in\cD : \costmat'_j \bp > 0 \}$.
\end{lemma}

\begin{proof}
By definition, $\bp\in\Pi(\blambda,\epsilon)$ if and only if $\costmat'\bp\le\mathbf{0}$ and ${\bmu'}^\top\bp\ge V(\blambda)-\epsilon$. Hence $\bp\notin\Pi(\blambda,\epsilon)$ if and only if $\costmat'\bp\not\le\mathbf{0}$, i.e.\ $\blambda\in\altepspc$, or ${\bmu'}^\top\bp<V(\blambda)-\epsilon$, i.e.\ $\blambda\in\altepspr$. Finally, $\costmat'\bp\not\le\mathbf{0}$ if and only if $\costmat'_j\bp>0$ for some $j\in[d]$.
\end{proof}

\begin{theorem}[Piecewise convex decomposition]\label{thm:alt-set_union}
Fix $\bp \in \simplex$. Then
\begin{align*}
    \altepsp=\Bigl(\bigcup_{\bq \in \simplex}\altepsprq\Bigr)\;\bigcup\;\Bigl(\bigcup_{j=1}^d \altepspcj\Bigr),
    \qquad
    \altepsprq \defn \bigl\{\blambda\in\cD : {\bmu'}^\top(\bq-\bp) > \epsilon,\ \costmat'\bq\le\mathbf{0} \bigr\}\,,
\end{align*}
and, for every $\bq \in \simplex$ and every $j \in [d]$, the sets $\altepsprq$ and $\altepspcj$ are convex. Consequently, the map $\bomega \mapsto F(\bomega,\bp)$ is the pointwise infimum of the concave
pieces $\{f_\pi\}_{\pi\in\cP}$ of Equation~\eqref{eq:pieces}.
\end{theorem}

\begin{proof}
\textbf{Step 1: Decomposition.} By Lemma~\ref{lem:structure_alt_set}, it suffices to show $\altepspr=\bigcup_{\bq}\altepsprq$. If $\blambda \in \altepsprq$ for some $\bq$, then $\bq$ is feasible under $\costmat'$, so
$V(\blambda) \ge {\bmu'}^\top\bq > {\bmu'}^\top\bp + \epsilon$, i.e.\ $\blambda \in \altepspr$. Conversely, if $\blambda\in\altepspr$, then a maximiser $\bq$ of the linear program defining $V(\blambda)$ satisfies $\costmat'\bq\le\mathbf{0}$ and ${\bmu'}^\top(\bq-\bp)=V(\blambda)-{\bmu'}^\top\bp>\epsilon$, i.e.\ $\blambda\in\altepsprq$.

\textbf{Step 2: Convexity of each piece.} For fixed $\bq$, the constraint
${\bmu'}^\top(\bq-\bp) > \epsilon$ is a strict affine inequality in $\bmu'$ with the \textit{fixed}
direction $\bq - \bp$, and $\costmat'\bq \le \mathbf{0}$ is a system of $d$ affine inequalities in $\costmat'$.
Thus $\altepsprq$ is the intersection of the convex domain $\cD$ with $d+1$ half-spaces, hence convex. Likewise
$\altepspcj = \cD\cap\{\costmat'_j\bp > 0\}$ is convex.

\textbf{Step 3: Concavity.} For fixed $\blambda$, $\bomega \mapsto g_{\bomega}(\blambda)$
is linear. Each piece is an infimum of such linear maps over a set that does not depend on $\bomega$,
hence concave, and $F$ is an infimum of concave functions, hence concave.
\end{proof}

\subsection{Reduction of the Inner Optimisation}

For $\bp,\bq\in\simplex$ and $j\in[d]$, we write the closed sets
\begin{align*}
    \cC_{(\mathrm{r},\bq)}(\bp)\defn\bigl\{\blambda\in\cD:{\bmu'}^\top(\bq-\bp)\ge\epsilon,\ \costmat'\bq\le\mathbf{0}\bigr\}\,,\qquad
    \cC_{(\mathrm{c},j)}(\bp)\defn\bigl\{\blambda\in\cD:\costmat'_j\bp\ge0\bigr\}\,.
\end{align*}

\begin{corollary}[From $\inf$ to $\min$]\label{cor:inf-min}
Fix $\bomega\in\simplex$ and $\bp,\bq\in\simplex$. If $\cC_{(\mathrm{r},\bq)}(\bp)\ne\emptyset$, then $\altepsprq\ne\emptyset$, $\cl{\altepsprq}=\cC_{(\mathrm{r},\bq)}(\bp)$, and
\begin{align*}
    \inf_{\blambda\in\altepsprq}g_{\bomega}(\blambda)
    = \min_{\blambda\in\cC_{(\mathrm{r},\bq)}(\bp)}g_{\bomega}(\blambda)\,.
\end{align*}
The same holds for $\altepspcj$ and $\cC_{(\mathrm{c},j)}(\bp)$, $j \in [d]$.
\end{corollary}

\begin{proof}
\textit{(i) Closure.} Since $\cD$ is closed and the defining inequalities of $\cC_{(\mathrm{r},\bq)}(\bp)$ are non-strict and continuous, $\cC_{(\mathrm{r},\bq)}(\bp)$ is closed and contains $\altepsprq$, so $\cl{\altepsprq}\subseteq\cC_{(\mathrm{r},\bq)}(\bp)$. Conversely, since $\cC_{(\mathrm{r},\bq)}(\bp)\ne\emptyset$, Assumption~\ref{assmp:constraint_matrix_and_mean}.4 gives $\blambda_1\in\altepsprq$. Let $\blambda_0\in\cC_{(\mathrm{r},\bq)}(\bp)$ and $\blambda_s\defn(1-s)\blambda_0+s\blambda_1$ for $s\in(0,1]$. Then $\blambda_s\in\cD$ by convexity of $\cD$, $\costmat'_s\bq\le\mathbf{0}$ as a convex combination, and ${\bmu'_s}^\top(\bq-\bp)\ge(1-s)\epsilon+s\,{\bmu'_1}^\top(\bq-\bp)>\epsilon$. Hence $\blambda_s\in\altepsprq$ and $\blambda_s\to\blambda_0$ as $s\downarrow0$, so $\blambda_0\in\cl{\altepsprq}$.

\textit{(ii) Equality of the infima.} Since $g_{\bomega}$ is continuous and $\altepsprq$ is dense in its closure, $\inf_{\altepsprq} g_{\bomega} = \inf_{\cl{\altepsprq}} g_{\bomega}$.

\textit{(iii) Attainment.} $\cC_{(\mathrm{r},\bq)}(\bp)$ is a closed subset of the bounded domain $\cD$, hence compact, and non-empty, so the continuous function $g_{\bomega}$ attains its infimum on it.

The argument for $\altepspcj$ is identical, with the single constraint $\costmat'_j\bp \ge 0$.
\end{proof}

\begin{corollary}[Splitting the reward branch]\label{cor:split_q}
For fixed $\bomega\in\simplex$ and $\bp \in \simplex$, let $\cG(\bp)\defn\{(\bq,\blambda)\in\simplex\times\cD:\blambda\in\cC_{(\mathrm{r},\bq)}(\bp)\}$. If $\cG(\bp)\ne\emptyset$, then
\begin{align*}
    D^r(\bnu,\epsilon,\bomega,\bp)=\inf_{\blambda\in\altepspr}g_{\bomega}(\blambda)
    = \min_{\bq\in\simplex:\ \cC_{(\mathrm{r},\bq)}(\bp)\ne\emptyset}\ \min_{\blambda\in\cC_{(\mathrm{r},\bq)}(\bp)}g_{\bomega}(\blambda)=\min_{(\bq,\blambda)\in\cG(\bp)}g_{\bomega}(\blambda)\,,
\end{align*}
and otherwise $\altepspr=\emptyset$ and $D^r(\bnu,\epsilon,\bomega,\bp)=+\infty$.
\end{corollary}

\begin{proof}
By Theorem~\ref{thm:alt-set_union} and Fact~\ref{fact:inf_over_union}, the infimum over a union is the
infimum of the infima. Hence, by Corollary~\ref{cor:inf-min}, the left-hand side equals $\inf_{\bq}\min_{\cC_{(\mathrm{r},\bq)}(\bp)} g_{\bomega}=\inf_{(\bq,\blambda)\in\cG(\bp)}g_{\bomega}(\blambda)$, where the infimum runs over the $\bq$ with $\cC_{(\mathrm{r},\bq)}(\bp)\ne\emptyset$, since the others have $\altepsprq=\emptyset$. The set $\cG(\bp)$ is cut out of the compact set $\simplex\times\cD$ by non-strict inequalities that are jointly continuous in $(\bq,\blambda)$, so it is compact. The continuous map $(\bq,\blambda)\mapsto g_{\bomega}(\blambda)$ therefore attains its infimum on $\cG(\bp)$ when $\cG(\bp)\ne\emptyset$, at a pair $(\bq^\star,\blambda^\star)$, which also attains the two nested minima. If $\cG(\bp)=\emptyset$, every $\altepsprq$ is empty, and so is $\altepspr$.
\end{proof}

\begin{proposition}[Uniqueness and continuity of the inner minimiser]\label{prop:unique+continuous}
Consider the Gaussian model with known covariance of Appendix~\ref{app:Gaussian_lb_unstructured}. Let $\bp\in\simplex$, let $\pi\in\cP$ be a piece with $\cC_\pi(\bp)\ne\emptyset$ (Definition~\ref{def:pieces}), and let $\bomega\in\sint$. Then
\begin{enumerate}[leftmargin=*]
    \item the minimiser $\blambda^\star_\pi(\bomega,\bp) \defn
    \argmin_{\blambda\in \cC_\pi(\bp)}g_{\bomega}(\blambda)$
    is unique;
    \item $\bomega \mapsto \blambda_\pi^\star(\bomega,\bp)$ and $\bomega\mapsto f_\pi(\bomega,\bp)$ are continuous on $\sint$.
\end{enumerate}
\end{proposition}

\begin{proof}
\textit{(1) Uniqueness.} In the Gaussian model, $\KL{\bnu_a}{\blambda_a}=\frac12\|\bnu_a-\blambda_a\|^2_{\Sigma^{-1}}$ is strongly convex in
$\blambda_a$. For $\bomega \in \sint$ all weights are strictly positive,
so $g_{\bomega}$ is strongly convex in $\blambda$. A strongly convex function on a
non-empty compact convex set has a unique minimiser, and $\cC_\pi(\bp)$ is compact (Corollary~\ref{cor:inf-min}) and convex (the domain is convex and the constraints are affine in $\blambda$).

\textit{(2) Continuity.} We apply Berge's maximum theorem (Theorem~\ref{thm:berge}) to the minimisation of the jointly continuous map $(\bomega,\blambda)\mapsto g_{\bomega}(\blambda)$ over the \textit{constant} correspondence $\bomega\mapsto\cC_\pi(\bp)$, which is non-empty, compact-valued and trivially continuous. It gives that $f_\pi(\cdot,\bp)$ is continuous and that the argmin correspondence is upper hemicontinuous on $\sint$. Being single-valued by Part (1), $\blambda_\pi^\star(\cdot,\bp)$ is continuous.
\end{proof}

\begin{proposition}[The inner optimiser over $\bq$]\label{prop:q_unique}
Fix $\bp \in \simplex$ with $\cG(\bp)\ne\emptyset$. For every $\bomega\in\simplex$, the set
$Q^\star(\bomega,\bp)$ of the $\bq$ attaining the outer minimum in Corollary~\ref{cor:split_q} is non-empty and compact.
The function $D^r(\bnu,\epsilon,\cdot,\bp)$ is concave and finite on $\simplex$, hence continuous on $\sint$.
\end{proposition}

\begin{proof}
$Q^\star(\bomega,\bp)$ is the projection on the $\bq$-coordinate of the set of minimisers of the continuous map $(\bq,\blambda)\mapsto g_{\bomega}(\blambda)$ on the compact set $\cG(\bp)$; this set of minimisers is non-empty and compact, and so is its projection. $D^r(\bnu,\epsilon,\cdot,\bp)$ is concave by Theorem~\ref{thm:alt-set_union}, and it is finite since it is a minimum of a function that is finite on $\cG(\bp)$. A concave function that is finite on a convex set is continuous on its relative interior.
\end{proof}

The minimiser $\bq^\star$ is not unique in general, and we do not claim its continuity. We handle a non-unique $\bq^\star$ by keeping every $\bq$ as a separate piece $(\mathrm{r},\bq)$ of Equation~\eqref{eq:pieces}.

\begin{corollary}[Cost branch]\label{corr:inf-min-cost}
For fixed $\bomega \in \simplex$ and $\bp \in \simplex$,
$D^c(\bnu,\bomega,\bp) = \min_{j\in[d]:\,\cC_{(\mathrm{c},j)}(\bp)\ne\emptyset}\ \min_{\blambda\in\cC_{(\mathrm{c},j)}(\bp)}g_{\bomega}(\blambda)$, with the convention $\min\emptyset=+\infty$. In the Gaussian model and for $\bomega\in\sint$, the inner minimiser is unique for each $j$, and $f_{(\mathrm{c},j)}(\cdot,\bp)$ is continuous on $\sint$.
\end{corollary}

\begin{proof}
The $\inf$--to--$\min$ conversion for each $j$ is Corollary~\ref{cor:inf-min}, and the minimum over the
finite index set $[d]$ preserves attainment. Uniqueness and continuity are Proposition~\ref{prop:unique+continuous} with $\pi=(\mathrm{c},j)$.
\end{proof}

\subsection{Regularity of the Allocation Objective}

Using Corollaries~\ref{cor:inf-min}--\ref{corr:inf-min-cost}, the characteristic time inverse becomes
$T^{\star}(\bnu,\epsilon)^{-1}=\sup_{\bp \in \correctset}\sup_{\bomega\in\simplex}F(\bomega,\bp)$ with
$F(\bomega,\bp) \defn \min\left\{ F_1(\bomega,\bp),F_2(\bomega,\bp) \right\}$, where
\begin{align*}
    &F_1(\bomega,\bp) \defn D^r(\bnu,\epsilon,\bomega,\bp)=\min_{\bq\in\simplex}F_1(\bomega,\bp,\bq)\,,\quad F_1(\bomega,\bp,\bq)\defn\min_{\blambda\in\cC_{(\mathrm{r},\bq)}(\bp)}g_{\bomega}(\blambda)\,, \quad
    F_2(\bomega,\bp) \defn D^c(\bnu,\bomega,\bp)\,,
\end{align*}
with $F_1(\bomega,\bp,\bq)\defn+\infty$ when $\cC_{(\mathrm{r},\bq)}(\bp)=\emptyset$.

\begin{definition}[Pieces of the objective]\label{def:pieces}
For $\bp\in\simplex$, let $\cP\defn\{(\mathrm{r},\bq):\bq\in\simplex\}\cup\{(\mathrm{c},j):j\in[d]\}$, with the feasible sets
$\cC_{(\mathrm{r},\bq)}(\bp)$ and $\cC_{(\mathrm{c},j)}(\bp)$ defined above. For
$\pi\in\cP$, define
\begin{align}\label{eq:pieces}
    f_\pi(\bomega,\bp\mid\bnu)\defn\min_{\blambda\in\cC_\pi(\bp)}\sumk\bomega_a\KL{\bnu_a}{\blambda_a}\quad(+\infty\text{ if }\cC_\pi(\bp)=\emptyset),
    \qquad
    F(\bomega,\bp\mid\bnu)=\inf_{\pi\in\cP}f_\pi(\bomega,\bp\mid\bnu)\,.
\end{align}
\end{definition}
The identity $F=\inf_\pi f_\pi$ is Corollaries~\ref{cor:split_q} and~\ref{corr:inf-min-cost}. The feasible sets are closed,
convex, and \emph{do not depend on the instance} $\bnu$. By Assumption~\ref{assmp:constraint_matrix_and_mean}.4, the alternative set of every $\bp\in\simplex$ is non-empty, so at least one piece has a non-empty feasible set, and $F(\bomega,\bp\mid\bnu)<\infty$; in the Gaussian model, $F(\bomega,\bp\mid\bnu)\le dD$ (Proposition~\ref{prop:grad_curv_fj}). The pieces $f_j$,
$j\in\Jp\defn\{0,1,\dots,d\}$, used elsewhere are $f_0\defn\inf_{\bq}f_{(\mathrm{r},\bq)}=F_1$ and $f_j\defn f_{(\mathrm{c},j)}$ for $j\in[d]$.

\begin{proposition}[Concavity and first-order structure]\label{prop:concave_danskin}
For every $\bp \in \simplex$ and $j \in \Jp$:
\begin{enumerate}[leftmargin=*]
    \item $f_j(\cdot,\bp)$ and hence $F(\cdot,\bp)$ are concave on $\simplex$;
    \item $f_j(\cdot,\bp)$ is directionally differentiable on $\sint$, and it is differentiable at
    $\bomega$ whenever its inner minimiser is unique, in which case
    $\bigl(\nabla_{\bomega} f_j(\bomega,\bp)\bigr)_a = \KL{\bnu_a}{\blambda^\star_a(\bomega,\bp)}$
    for $a\in[K]$;
    \item {$F(\cdot,\bp)$ can be non-smooth at every $\bomega$ where the minimum over $\Jp$ is attained by
    more than one index, or where $Q^\star(\bomega,\bp)$ is not a singleton; it is non-differentiable at such an
    $\bomega\in\sint$ whenever the gradients of two tied pieces do not differ by a multiple of the all-ones vector.}
    \item {In the Gaussian model, every piece $f_\pi$, $\pi\in\cP$, with a non-empty feasible set is concave on
    $\simplex$ and differentiable on $\sint$ (Proposition~\ref{prop:grad_curv_fj}).}
\end{enumerate}
\end{proposition}

\begin{proof}
(1) is Step 3 of Theorem~\ref{thm:alt-set_union}. (2) is Danskin's theorem
(Lemma~\ref{lemm:differential_existence}): the feasible set does not depend on $\bomega$, the objective
is linear in $\bomega$ with coefficient $\KL{\bnu_a}{\blambda_a}$, and when the minimiser is unique, it is continuous in $\bomega$ by Berge's theorem (as in Part (2) of Proposition~\ref{prop:unique+continuous}), and the gradient is the vector of
per-arm divergences evaluated at the minimiser. For $f_0=F_1$, the feasible set is $\cG(\bp)$ of Corollary~\ref{cor:split_q}, and uniqueness refers to the alternative instance $\blambda^\star$ only. {(3) Let $f_i$ and $f_j$ be two pieces with $f_i(\bomega)=f_j(\bomega)=F(\bomega)$, both differentiable at
$\bomega\in\sint$, and let $\bh$ be a direction with $\sum_a\bh_a=0$ (so that $\bomega\pm s\bh\in\simplex$ for small $s>0$) and
$\langle\bh,\nabla f_i(\bomega)\rangle<\langle\bh,\nabla f_j(\bomega)\rangle$. Since $F\le\min\{f_i,f_j\}$ with equality at $\bomega$,
\begin{align*}
    \limsup_{s\downarrow0}\frac{F(\bomega+s\bh)-F(\bomega)}{s}\le\langle\bh,\nabla f_i(\bomega)\rangle\,,\qquad
    \limsup_{s\downarrow0}\frac{F(\bomega-s\bh)-F(\bomega)}{s}\le-\langle\bh,\nabla f_j(\bomega)\rangle\,.
\end{align*}
If $F$ were differentiable at $\bomega$ along $\bh$ with derivative $g$, the two left-hand sides would equal $g$ and
$-g$, giving $\langle\bh,\nabla f_j(\bomega)\rangle\le g\le\langle\bh,\nabla f_i(\bomega)\rangle$, a contradiction. Such an $\bh$ exists
whenever $\nabla f_i(\bomega)-\nabla f_j(\bomega)$ is not a multiple of the all-ones vector. The inner tie over $\bq$ is the
same argument with the pieces $f_{(\mathrm{r},\bq)}$ of Definition~\ref{def:pieces}.
(4) is Parts 1
and 2 of Proposition~\ref{prop:grad_curv_fj}: every piece is an infimum of functions that are linear in $\bomega$ over
a set that does not depend on $\bomega$, hence concave on $\simplex$; for $\bomega\in\sint$ its objective
$\frac12\sum_a\bomega_a\|\bnu_a-\blambda_a\|^2_{\Sigma^{-1}}$ is strictly convex in $\blambda$, so the minimiser over the
compact convex feasible set is unique, and Danskin's theorem (Lemma~\ref{lemm:differential_existence}) gives
differentiability.}
\end{proof}

\begin{corollary}[Lipschitzness of $F(\bomega,\bp)$]\label{corr:F_lipschitz}
For unstructured Gaussian bandits and every $\bp\in\simplex$, $F(\cdot,\bp)$ is $dD$-Lipschitz on $\simplex$ with
respect to $\norm{\cdot}_{1}$, where $D$ is defined in Equation~\eqref{eq:gauss_constants}. For linear bandits, the same
holds with $dD$ replaced by $dD_{\rm lin}\lambda_{\max}$ (Proposition~\ref{prop:grad_curv_fj_lin}).
\end{corollary}
\begin{proof}
Every piece with a non-empty feasible set is $dD$-Lipschitz on $\simplex$ with respect to $\norm{\cdot}_1$
(Proposition~\ref{prop:grad_curv_fj}, Part 2). Hence for any $\bomega,\bomega'\in\simplex$ and every such piece,
$f_\pi(\bomega,\bp)\ge f_\pi(\bomega',\bp) - dD\norm{\bomega-\bomega'}_{1}$, and taking the infimum over $\pi$ on both sides
gives $F(\bomega,\bp)\ge F(\bomega',\bp) - dD\norm{\bomega-\bomega'}_{1}$. Exchanging $\bomega$ and $\bomega'$ gives the claim.
The linear-bandit case is identical with the constant of Proposition~\ref{prop:grad_curv_fj_lin}.
\end{proof}

\subsection{Reduction of the Outer Maximisation over the Answer}

We now characterise the outer problem $\max_{\bp}$. Two properties matter: the objective is
quasi-concave in $\bp$, and it vanishes exactly on the part of the boundary of $\correctset$ cut out
by the constraints. Together they locate the maximisers in the relative interior, and show that
searching the vertices of $\correctset$ would return its \textit{least} informative answers.

\begin{proposition}[Outer optimisation]\label{prop:finite_p}
For a given instance $\bnu$ and $\epsilon>0$: (i) $\correctset$ is a non-empty compact convex polytope;
(ii) $(\bomega,\bp)\mapsto F(\bomega,\bp)$ is upper semicontinuous on $\simplex\times\simplex$, and $\bp \mapsto F(\bp) \defn \max_{\bomega\in\simplex}F(\bomega,\bp)$ is well defined and upper semicontinuous on $\simplex$.
Hence the outer supremum is attained,
$T^{\star}(\bnu,\epsilon)^{-1}= \max_{\bp\in\correctset}\max_{\bomega\in\simplex}F(\bomega,\bp)$, and
$\cE(\correctset) \defn \argmax_{\bp\in\correctset}F(\bp)$ is non-empty and compact.
\end{proposition}

\begin{proof}
(i) $\correctset = \simplex \cap \{\bp : \bmu^\top\bp \ge \bmu^\top\opt(\bnu)-\epsilon\} \cap \{\bp: \costmat\bp\le\mathbf{0}\}$
is the intersection of the simplex with $d+1$ closed half-spaces, hence a compact convex polytope; it is
non-empty since $\opt(\bnu) \in \correctset$.
(ii) By Corollaries~\ref{cor:inf-min}--\ref{corr:inf-min-cost}, $F(\bomega,\bp)=\inf_{\blambda\in\altepsp}g_{\bomega}(\blambda)$, where $\altepsp$ is non-empty by Assumption~\ref{assmp:constraint_matrix_and_mean}.4. Let $c\in\reals$ and $(\bomega_0,\bp_0)$ with $F(\bomega_0,\bp_0)<c$. Then there is $\blambda\in\Lambda(\bnu,\bp_0,\epsilon)$ with $g_{\bomega_0}(\blambda)<c$. Membership $\blambda\in\Lambda(\bnu,\bp,\epsilon)$ means that $\costmat'_j\bp>0$ for some $j$ or ${\bmu'}^\top\bp<V(\blambda)-\epsilon$; for a fixed $\blambda$, these are strict inequalities that are continuous in $\bp$, so they hold for all $\bp$ in a neighbourhood of $\bp_0$. Moreover, $\bomega\mapsto g_{\bomega}(\blambda)$ is linear, so $g_{\bomega}(\blambda)<c$ for all $\bomega$ in a neighbourhood of $\bomega_0$. Hence $F(\bomega,\bp)\le g_{\bomega}(\blambda)<c$ on a neighbourhood of $(\bomega_0,\bp_0)$, i.e.\ $F$ is jointly upper semicontinuous.
For fixed $\bp$, $F(\cdot,\bp)$ is upper semicontinuous on the compact set $\simplex$, so the maximum over $\bomega$ is attained. Let $F(\bp_0)<c$. For every $\bomega\in\simplex$, joint upper semicontinuity gives an open neighbourhood $U_{\bomega}\times W_{\bomega}$ of $(\bomega,\bp_0)$ on which $F<c$. Finitely many $U_{\bomega_1},\dots,U_{\bomega_m}$ cover the compact set $\simplex$, and on $W\defn\bigcap_{i\le m}W_{\bomega_i}$ we get $F(\bp)<c$. Hence $\bp\mapsto F(\bp)$ is upper semicontinuous, and it attains its maximum on the compact set $\correctset$; the set of maximisers $\cE(\correctset)$ is closed, since it is the superlevel set $\{F\ge\max F\}$ of an upper semicontinuous function, hence compact.
\end{proof}

\begin{proposition}[Quasi-concavity in the correct answer]\label{prop:quasiconcave_p}
For every $\bomega \in \simplex$, the map $\bp \mapsto F(\bomega,\bp)$ is quasi-concave on $\simplex$:
for every $c \in \reals$, the superlevel set $\{\bp \in \simplex : F(\bomega,\bp) \ge c\}$ is convex. In particular, it is quasi-concave on $\correctset$.
\end{proposition}

\begin{proof}
Let $\mathcal{B}_c \defn \{\blambda\in\cD : g_{\bomega}(\blambda) < c\}$, which does not
depend on $\bp$. By Corollaries~\ref{cor:inf-min}--\ref{corr:inf-min-cost}, $F_1(\bomega,\bp) = \inf_{\blambda \in \altepspr}g_{\bomega}(\blambda)$,
so
\begin{align*}
    F_1(\bomega,\bp) \ge c
    \iff \mathcal{B}_c \cap \altepspr = \emptyset
    \iff \forall \blambda \in \mathcal{B}_c:\; {\bmu'}^\top\bp \;\ge\; V(\blambda) - \epsilon\,,
\end{align*}
where the last equivalence is the definition of the reward branch. For \textit{fixed} $\blambda$, the
condition ${\bmu'}^\top\bp \ge V(\blambda)-\epsilon$ is an affine inequality in $\bp$:
both the normal $\bmu'$ and the offset $V(\blambda)-\epsilon$ are determined by
$\blambda$ alone. Hence
\begin{align*}
    \{\bp : F_1(\bomega,\bp) \ge c\} = \bigcap_{\blambda \in \mathcal{B}_c}\bigl\{\bp : {\bmu'}^\top\bp \ge V(\blambda) - \epsilon\bigr\}
\end{align*}
is an intersection of half-spaces, hence convex. The same argument applies to the cost branch: 
$F_2(\bomega,\bp)\ge c$ if and only if every $\blambda \in \mathcal{B}_c$ satisfies $\costmat'\bp \le \mathbf{0}$, which,
for fixed $\blambda$, is again a system of affine inequalities in $\bp$, so
$\{\bp : F_2(\bomega,\bp) \ge c\}$ is convex. Finally,
$\{F \ge c\} = \{F_1\ge c\}\cap\{F_2\ge c\}$ is convex, which is the quasi-concavity of $F(\bomega,\cdot)$.
\end{proof}

\begin{definition}[Slack interior of the answer set]\label{def:slack_interior}
Let $\correctset^{\circ} \defn \{\bp \in \correctset : (\costmat\bp)_j < 0 \ \forall j \in [d] \;\wedge\;
\bmu^\top\bp > V(\bnu) - \epsilon\}$ be the subset of $\correctset$ on which all $d+1$
defining constraints are slack. It is the relative interior of $\correctset$ with respect to those
constraints. It is non-empty under the Slater condition of Assumption~\ref{assmp:constraint_matrix_and_mean}:
if $\costmat\bp_0 < \mathbf{0}$ and $\bp^\star$ is a maximiser of \eqref{eq:sop}, then $\bp_\alpha \defn (1-\alpha)\bp^\star+\alpha\bp_0$ satisfies $\costmat\bp_\alpha<\mathbf{0}$ for
every $\alpha\in(0,1]$, because $\costmat\bp^\star\le\mathbf{0}$, and $\bmu^\top\bp_\alpha>V(\bnu)-\epsilon$ as soon as
$\alpha|\bmu^\top(\bp^\star-\bp_0)|<\epsilon$. It is relatively open in $\simplex$, since it is defined by finitely many
strict inequalities.
\end{definition}

\begin{proposition}[The maximisers are interior]\label{prop:interior_max}
Let $\bp\in\correctset$. For every $\bomega \in \sint$, $F(\bomega,\bp) > 0$ if and only if $\bp \in \correctset^{\circ}$, and
$F(\bomega,\bp)=0$ for every $\bomega\in\simplex$ if one of the $d+1$ defining constraints is active at $\bp$.
Consequently, if $\correctset^{\circ} \ne \emptyset$ then
$\cE(\correctset) \subseteq \correctset^{\circ}$: no maximiser activates a constraint.
\end{proposition}

\begin{proof}
For every piece $\pi$ with $\cC_\pi(\bp)\ne\emptyset$, the minimum defining $f_\pi(\bomega,\bp)$ is attained (Corollary~\ref{cor:inf-min}). For $\bomega\in\sint$, $g_{\bomega}(\blambda)=0$ if and only if $\blambda=\bnu$, since all weights are positive and the divergence vanishes only between equal distributions. Hence, for $\bomega\in\sint$, $f_\pi(\bomega,\bp)=0$ if and only if $\bnu\in\cC_\pi(\bp)$, and $f_\pi(\bomega,\bp)>0$ otherwise (including when $\cC_\pi(\bp)=\emptyset$). For any $\bomega\in\simplex$, $\bnu\in\cC_\pi(\bp)$ implies $f_\pi(\bomega,\bp)\le g_{\bomega}(\bnu)=0$. Recall that $\bnu\in\cD$.

\textit{Cost branch.} $\bnu\in\cC_{(\mathrm{c},j)}(\bp)$ if and only if $(\costmat\bp)_j\ge0$. On $\correctset$ we have $(\costmat\bp)_j \le 0$, so $f_{(\mathrm{c},j)}(\bomega,\bp)>0$ for $\bomega\in\sint$ if and only if the
$j$-th constraint is slack, and $f_{(\mathrm{c},j)}(\cdot,\bp)\equiv0$ on $\simplex$ if it is active.

\textit{Reward branch.} By Corollary~\ref{cor:split_q}, $F_1(\bomega,\bp)=f_{(\mathrm{r},\bq^\star)}(\bomega,\bp)$ for some $\bq^\star$ (or $F_1=+\infty$). Hence, for $\bomega\in\sint$, $F_1(\bomega,\bp)=0$ if and only if $\bnu\in\cC_{(\mathrm{r},\bq)}(\bp)$ for some $\bq\in\simplex$, i.e.\ if and only if some $\bq$ feasible under $\costmat$ satisfies $\bmu^\top(\bq-\bp)\ge\epsilon$, i.e.\ if and only if $V(\bnu)-\bmu^\top\bp\ge\epsilon$. On $\correctset$ the reverse inequality holds, so
$F_1(\bomega,\bp)=0$ if and only if the $\epsilon$-optimality constraint is active. When it is active, $\bnu\in\cC_{(\mathrm{r},\bp^\star)}(\bp)$ for a maximiser $\bp^\star$ of \eqref{eq:sop}, so $F_1(\cdot,\bp)\equiv0$ on $\simplex$.

Combining the two branches, $F(\bomega,\bp) = \min\{F_1,F_2\}>0$ for $\bomega\in\sint$ if and only if $\bp \in \correctset^{\circ}$, and $F(\cdot,\bp)\equiv0$ if $\bp\notin\correctset^{\circ}$.
Since $F(\bp)=\max_{\bomega}F(\bomega,\bp)$, also $F(\bp)>0$ if and only if $\bp\in\correctset^{\circ}$. If $\correctset^{\circ}\ne\emptyset$, then
$\max_{\bp}F(\bp)>0$, so every maximiser lies in $\correctset^{\circ}$.
\end{proof}

\paragraph{Non-smoothness and the Frank--Wolfe sampler.} By
Proposition~\ref{prop:concave_danskin}, $F(\cdot,\bp)$ is concave but non-smooth at ties, and the curvature of its pieces grows at the boundary of $\simplex$. Following~\citep{wang2021fast}, we replace the
gradient by the $r$-sub-differential set of Equation~\eqref{eq:subdiff_defn}, whose behaviour under a perturbation of the instance is controlled in Appendix~\ref{app:conv_FW}; the gradient and curvature bounds required for convergence are derived in
Appendix~\ref{app:grad&curv}.

\clearpage
\section{\MakeUppercase{Gradient and Curvature of Allocation Objective}}\label{app:grad&curv}
This appendix describes the regularity properties of the pieces of the objective that the Frank-Wolfe
analysis uses. For Gaussian reward-costs with known covariance, every piece is a weighted squared
distance to a closed convex set, and all the properties follow from elementary properties of
projections.

\begin{definition}[Interior of a simplex]\label{defn:int_simplex}
For $c\in(0,1/K)$, $\Delta_c\defn\{\bomega\in\simplex:\bomega_a\ge c,\ \forall a\in[K]\}$, and $\sint$ is the set of
allocations with positive entries.
\end{definition}

\subsection{Unstructured Gaussian Bandits}
Each arm $a$ has mean $\bnu_a=(\bmu_a,\costmat_{\cdot,a})\in\reals^{d+1}$ and observations
$\cN(\bnu_a,\Sigma)$ with $\Sigma\succ0$ known, so that
$\KL{\bnu_a}{\blambda_a}=\frac12\|\bnu_a-\blambda_a\|^2_{\Sigma^{-1}}$. We use the constants
\begin{align}\label{eq:gauss_constants}
    R\defn\max_{a\in[K]}\ \sup_{\bnu,\blambda\in(\cD_{\bmu},\cD_{\costmat})}\|\bnu_a-\blambda_a\|_{\Sigma^{-1}}\,,\qquad
    D\defn\frac{R^2}{2d}\,,\qquad
    L_{\bnu}\defn R\sqrt{\frac{d+1}{\lambda_{\min}(\Sigma)}}\,,
\end{align}
which are finite by Assumption~\ref{assmp:constraint_matrix_and_mean}. With this choice, $dD=R^2/2$ bounds every
divergence between two instances of the domain. For a piece $\pi\in\cP$ (Equation~\eqref{eq:pieces}) with
non-empty feasible set $\cC_\pi\defn\cC_\pi(\bp)$, the weighted norm $\|\bz\|^2_{\bomega}\defn\sumk\bomega_a\|\bz_a\|^2_{\Sigma^{-1}}$ gives
\begin{align*}
    f_\pi(\bomega,\bp\mid\bnu)=\min_{\blambda\in\cC_\pi}\tfrac12\|\bnu-\blambda\|^2_{\bomega}\,.
\end{align*}

\begin{proposition}[Regularity of the pieces, Gaussian bandits]\label{prop:grad_curv_fj}
Let $\pi\in\cP$ with $\cC_\pi(\bp)\neq\emptyset$, let $\bnu,\hat\bnu$ be in the domain, and let $\bomega\in\Delta_c$ for some $c>0$.
\begin{enumerate}[leftmargin=*]
\item \emph{Gradient.} The minimiser $\blambda^\star\defn\blambda^\star_\pi(\bomega,\bp\mid\bnu)$ is unique, $f_\pi(\cdot,\bp\mid\bnu)$ is concave on
$\simplex$ and differentiable at $\bomega$, and $\partial_a f_\pi(\bomega,\bp\mid\bnu)=\KL{\bnu_a}{\blambda^\star_a}\in[0,dD]$.
\item \emph{Lipschitzness in the allocation.} For all $\bomega',\bomega''\in\simplex$,
$|f_\pi(\bomega',\bp\mid\bnu)-f_\pi(\bomega'',\bp\mid\bnu)|\le dD\,\|\bomega'-\bomega''\|_1$.
\item \emph{Curvature.} For every $\bx\in\simplex$ and $\alpha\in[0,1]$, with $\bomega''\defn\bomega+\alpha(\bx-\bomega)$,
\begin{align*}
    f_\pi(\bomega'',\bp\mid\bnu)\ \ge\ f_\pi(\bomega,\bp\mid\bnu)+\alpha\langle\bx-\bomega,\nabla_{\bomega}f_\pi(\bomega,\bp\mid\bnu)\rangle-\frac{4dD\alpha^2}{c}\,.
\end{align*}
\item \emph{Lipschitzness in the instance.} For every $\bomega'\in\simplex$,
$|f_\pi(\bomega',\bp\mid\bnu)-f_\pi(\bomega',\bp\mid\hat\bnu)|\le L_{\bnu}\|\bnu-\hat\bnu\|_{\infty,\infty}$.
\item \emph{Gradient perturbation.} For every $a\in[K]$,
\begin{align*}
    \bigl|\partial_a f_\pi(\bomega,\bp\mid\bnu)-\partial_a f_\pi(\bomega,\bp\mid\hat\bnu)\bigr|\ \le\ R\,\Bigl(\frac{1}{\bomega_a}\sum_{b=1}^K\bomega_b\|\bnu_b-\hat\bnu_b\|^2_{\Sigma^{-1}}\Bigr)^{1/2}.
\end{align*}
\end{enumerate}
\end{proposition}
\begin{proof}
Write $W\defn\mathrm{diag}(\bomega_a\Sigma^{-1})_{a\in[K]}$, which is positive definite since $\bomega\in\Delta_c$, so that $\|\bz\|^2_{\bomega}=\bz^\top W\bz$
and $\blambda^\star$ is the $W$-orthogonal projection of $\bnu$ onto the non-empty compact convex set $\cC_\pi$
(Corollary~\ref{cor:inf-min}). We use its variational characterisation: $\blambda^\star$ is the minimiser if and only if
$\langle W(\bnu-\blambda^\star),\bz-\blambda^\star\rangle\le0$ for all $\bz\in\cC_\pi$; the ``only if'' part holds for any
positive semi-definite $W$ and any minimiser.

\textit{(1)} Uniqueness holds because the objective is strictly convex. For fixed $\blambda$, the map
$\bomega\mapsto\sumk\bomega_a\KL{\bnu_a}{\blambda_a}$ is linear, so $f_\pi$ is an infimum of linear functions, hence
concave on $\simplex$. Since $\cC_\pi$ does not depend on $\bomega$ and is compact, and the minimiser is unique, the minimiser is continuous in $\bomega$ on $\sint$ (Proposition~\ref{prop:unique+continuous}), and Danskin's
theorem (Lemma~\ref{lemm:differential_existence}) gives the gradient. It lies in $[0,dD]$ because $\bnu$ and
$\blambda^\star$ are in the domain.

\textit{(2)} Each linear function $\bomega\mapsto\sumk\bomega_a\KL{\bnu_a}{\blambda_a}$, $\blambda\in\cC_\pi$, has coefficients in
$[0,dD]$ and is therefore $dD$-Lipschitz with respect to $\|\cdot\|_1$. An infimum of uniformly Lipschitz functions is
Lipschitz with the same constant.

\textit{(3)} Let $\blambda\defn\blambda^\star$, let $\blambda''$ be a minimiser at $\bomega''$, let $W''$ be the matrix of $\bomega''$,
and let $e_a\defn\|\blambda''_a-\blambda_a\|_{\Sigma^{-1}}$. Writing the variational inequality at $\bomega$ with $\bz=\blambda''$ and at
$\bomega''$ with $\bz=\blambda$, and adding them, gives $\langle W(\bnu-\blambda)-W''(\bnu-\blambda''),\blambda''-\blambda\rangle\le0$, i.e.
\begin{align*}
    \sumk\bomega_a e_a^2=\|\blambda''-\blambda\|^2_W\le\langle(W''-W)(\bnu-\blambda''),\blambda''-\blambda\rangle
    \le R\sumk|\bomega''_a-\bomega_a|\,e_a
    \le R\Bigl(\sumk\frac{(\bomega''_a-\bomega_a)^2}{\bomega_a}\Bigr)^{1/2}\Bigl(\sumk\bomega_a e_a^2\Bigr)^{1/2},
\end{align*}
by the Cauchy--Schwarz inequality in the $\Sigma^{-1}$-inner product and then in $\reals^K$. Since
$\bomega''-\bomega=\alpha(\bx-\bomega)$ with $|\bx_a-\bomega_a|\le1$ and $\|\bx-\bomega\|_1\le2$,
$\sumk(\bomega''_a-\bomega_a)^2/\bomega_a\le2\alpha^2/c$, and therefore $(\sumk\bomega_ae_a^2)^{1/2}\le R\alpha\sqrt{2/c}$.
Now expand $\|\bnu_a-\blambda''_a\|^2_{\Sigma^{-1}}=\|\bnu_a-\blambda_a\|^2_{\Sigma^{-1}}+2\langle\bnu_a-\blambda_a,\blambda_a-\blambda''_a\rangle_{\Sigma^{-1}}+e_a^2$ in
$f_\pi(\bomega'')=\frac12\sumk\bomega''_a\|\bnu_a-\blambda''_a\|^2_{\Sigma^{-1}}$:
\begin{align*}
    f_\pi(\bomega'')=\underbrace{\tfrac12\sumk\bomega''_a\|\bnu_a-\blambda_a\|^2_{\Sigma^{-1}}}_{=f_\pi(\bomega)+\alpha\langle\bx-\bomega,\nabla f_\pi(\bomega)\rangle}
    +\underbrace{\langle W(\bnu-\blambda),\blambda-\blambda''\rangle}_{\ge0}
    +\sumk(\bomega''_a-\bomega_a)\langle\bnu_a-\blambda_a,\blambda_a-\blambda''_a\rangle_{\Sigma^{-1}}
    +\tfrac12\sumk\bomega''_a e_a^2\,.
\end{align*}
The first identity uses Part (1), the second term is non-negative by the variational inequality at $\bomega$, and the last
term is non-negative. By the two Cauchy--Schwarz steps above, the third term is at least
$-R\,\alpha\sqrt{2/c}\cdot R\alpha\sqrt{2/c}=-2R^2\alpha^2/c=-4dD\alpha^2/c$.

\textit{(4)} The feasible set $\cC_\pi$ does not depend on the instance. For every $\blambda\in\cC_\pi$ and every arm,
$\bigl|\|\bnu_a-\blambda_a\|^2_{\Sigma^{-1}}-\|\hat\bnu_a-\blambda_a\|^2_{\Sigma^{-1}}\bigr|\le2R\|\bnu_a-\hat\bnu_a\|_{\Sigma^{-1}}$, and
$\|\bz\|_{\Sigma^{-1}}\le\sqrt{(d+1)/\lambda_{\min}(\Sigma)}\,\|\bz\|_\infty$ for $\bz\in\reals^{d+1}$. Averaging with the weights $\bomega'$
bounds the difference of the two objectives by $L_{\bnu}\|\bnu-\hat\bnu\|_{\infty,\infty}$ uniformly over $\cC_\pi$, and two minima over
the same set differ by at most this amount.

\textit{(5)} Let $P$ be the $W$-projection onto $\cC_\pi$, and $\bu\defn\bnu-P\bnu$, $\hat\bu\defn\hat\bnu-P\hat\bnu$. The residual map $I-P$ of a
projection onto a closed convex set is non-expansive in the norm of the projection, so $\|\bu-\hat\bu\|_W\le\|\bnu-\hat\bnu\|_W$, and
hence $\bomega_a\|\bu_a-\hat\bu_a\|^2_{\Sigma^{-1}}\le\sum_b\bomega_b\|\bnu_b-\hat\bnu_b\|^2_{\Sigma^{-1}}$. By Part (1),
$\partial_af_\pi(\bomega\mid\bnu)=\frac12\|\bu_a\|^2_{\Sigma^{-1}}$ and $\partial_af_\pi(\bomega\mid\hat\bnu)=\frac12\|\hat\bu_a\|^2_{\Sigma^{-1}}$, so
their difference is at most $\frac12(\|\bu_a\|_{\Sigma^{-1}}+\|\hat\bu_a\|_{\Sigma^{-1}})\|\bu_a-\hat\bu_a\|_{\Sigma^{-1}}\le R\|\bu_a-\hat\bu_a\|_{\Sigma^{-1}}$.
\end{proof}

\begin{corollary}[Curvature bound inside $\sint$]\label{corr:bound_curv_sint}
In the setting of Proposition~\ref{prop:grad_curv_fj}, the curvature constant of every piece over $\Delta_c$, in the sense
of Definition~\ref{defn:curvature_const}, is at most $8dD/c$. In particular, it does not blow up as the step size vanishes.
\end{corollary}
\begin{proof}
Part (3) of Proposition~\ref{prop:grad_curv_fj} bounds $\frac{2}{\alpha^2}\bigl[f_\pi(\bomega)+\langle\bomega''-\bomega,\nabla f_\pi(\bomega)\rangle-f_\pi(\bomega'')\bigr]$
by $8dD/c$ uniformly over $\alpha\in(0,1]$, $\bomega\in\Delta_c$ and $\bx\in\simplex$.
\end{proof}

\subsection{Linear Bandits}
For linear bandits, every piece is again a weighted squared distance to a closed convex set, now in the norm
$\|\cdot\|_{V_{\bomega}\otimes\Sigma^{-1}}$ induced by the design matrix $V_{\bomega}=\sum_{\bx}\bomega_{\bx}\bx\bx^\top$, and
Proposition~\ref{prop:grad_curv_fj} transfers with $R$ replaced by the $\Sigma^{-1}$-diameter of the predicted means
$\{(\btheta^\top\bx,B\bx)\}$ over the domain. The sample-complexity
analysis of Appendix~\ref{app:sample_comp_FW} is written for unstructured bandits, and
Remark~\ref{rem:linear_extension} lists the replacements needed for linear bandits.

Analogous to Theorem~\ref{thm:alt-set_union}, for linear bandits we write--

\begin{theorem}[Piecewise convex decomposition, linear bandits]\label{thm:alt-set_union_lin}
Consider the $\epsilon$-optimal pure exploration problem in linear bandits under unknown linear
constraints, and fix a correct answer $\bp \in \correctset$. Then the alternative set decomposes as
\begin{align*}
    \Lambda(\bnu,\bp,\epsilon)=\Bigl(\bigcup_{\bq \in \simplex} \altepsprq\Bigr)\;\bigcup\;\Bigl(\bigcup_{j=1}^d \altepspcj\Bigr),
\end{align*}
where, for every fixed $\bq\in\simplex$ and $j \in [d]$,
$\altepsprq = \{(\btheta',B')\in\cD_{\btheta}\times\cD_{\costmat} : {\btheta'}^\top\bX(\bq-\bp) > \epsilon \wedge B'\bX\bq \le \mathbf{0}\}$ and
$\altepspcj = \{(\btheta',B')\in\cD_{\btheta}\times\cD_{\costmat} : (B'\bX\bp)_j > 0\}$ are convex. Hence $F$ is again an infimum of
concave functions of $\bomega$, one for each alternative policy $\bq$ and one for each constraint.
\end{theorem}

\begin{proof}
The decomposition is Lemma~\ref{lem:structure_alt_set} transported through the linear parameterisation:
$\bp\notin\Pi(\blambda,\epsilon)$ means either that $\bp$ is infeasible under $B'$, i.e.\
$(B'\bX\bp)_j>0$ for some $j\in[d]$, or that some feasible $\bq$ beats it by more than $\epsilon$, i.e.\
${\btheta'}^\top\bX\bq > {\btheta'}^\top\bX\bp + \epsilon$ with $B'\bX\bq\le\mathbf{0}$. As in Step 1 of
Theorem~\ref{thm:alt-set_union}, the requirement that $\bq$ be the maximiser is redundant in the union.

For convexity, fix $\bq$. The map $(\btheta',B')\mapsto {\btheta'}^\top\bX(\bq-\bp)$ is linear in
$\btheta'$ with the fixed direction $\bX(\bq-\bp) \in \reals^{\dlin}$, and
$(\btheta',B')\mapsto B'\bX\bq$ is linear in $B'$ with the fixed direction $\bX\bq$. So $\altepsprq$ is
the intersection of the convex domain with $d+1$ half-spaces in $(\btheta',B')$, hence convex; likewise for $\altepspcj$. Concavity in $\bomega$ follows as in Step 3 of Theorem~\ref{thm:alt-set_union}, since for
fixed $\blambda$ the divergence $\sum_{\bx}\bomega_{\bx}\KL{\bnu_{\bx}}{\blambda_{\bx}}$ is linear in
$\bomega$.
\end{proof}

\begin{proposition}[Regularity of the pieces, linear bandits]\label{prop:grad_curv_fj_lin}
For a piece with closed convex feasible set $\cC^{\rm lin}_\pi$ of parameters $(\btheta',B')$, let
$\mathcal{M}_\pi\defn\{((\btheta'^\top\bx,B'\bx))_{\bx\in\cX}:(\btheta',B')\in\cC^{\rm lin}_\pi\}\subset\reals^{K(d+1)}$ be the set of predicted means,
let $R_{\rm lin}$ be the $\Sigma^{-1}$-diameter of the predicted means over the domain, $\lambda_{\max}\defn\max_{\bx\in\cX}\|\bx\|_2^2$, and
$D_{\rm lin}\defn R_{\rm lin}^2/(2d\lambda_{\max})$. Then all five parts of Proposition~\ref{prop:grad_curv_fj} hold for the piece, with $dD$ replaced by
$dD_{\rm lin}\lambda_{\max}=R_{\rm lin}^2/2$ and $R$ by $R_{\rm lin}$; in particular its curvature constant over $\Delta_c$ is at most
$8dD_{\rm lin}\lambda_{\max}/c$.
\end{proposition}
\begin{proof}
For fixed $\blambda$, the divergence $\sum_{\bx}\bomega_{\bx}\KL{\bnu_{\bx}}{\blambda_{\bx}}$ depends on the parameters only through the predicted means, so
$f_\pi(\bomega)=\min_{\bm\in\mathcal{M}_\pi}\frac12\sum_{\bx}\bomega_{\bx}\|\bnu_{\bx}-\bm_{\bx}\|^2_{\Sigma^{-1}}$. The set $\mathcal{M}_\pi$ is the image of a compact convex set under a
linear map, hence compact and convex, and it does not depend on $\bomega$ or on the instance. The proof of
Proposition~\ref{prop:grad_curv_fj} uses only these properties of the feasible set, the per-arm decomposition of the weighted norm, and the
bound $R$ on the distances, so it applies verbatim with $\cC_\pi$ replaced by $\mathcal{M}_\pi$ and $R$ by $R_{\rm lin}$. Uniqueness in Part 1 is uniqueness of the
minimising predicted means, which is what the gradient formula uses.
\end{proof}

\begin{corollary}[Curvature bound inside $\sint$ for Linear Bandits]\label{corr:bound_curv_sint_lin}
In the setting of Proposition~\ref{prop:grad_curv_fj_lin}, the curvature constant of every piece over $\Delta_c$ is at most
$8dD_{\rm lin}\lambda_{\max}/c$.
\end{corollary}
\clearpage

\clearpage
\section{\MakeUppercase{Tracking Results}}\label{app:tracking}

We use similar as~\citep{wang2021fast} tracking results here conforming with the notations used in this paper. These results help us prove convergence of the Frank-Wolfe iterates (Equation~\eqref{eq:fw_update}) in Appendix~\ref{app:conv_FW}.

\begin{lemma}\label{lemm:C-tracking}
    Let $\{\bx_s\}_{s\ge1}\subset\simplex$ with $\bx_s=e_s$ for $s\in[K]$, so that $A_s=s$ and $N_{k,K}=1$ for every arm. For
    $t\ge K+1$, let $A_t\in\argmin_{k\in[K]}\bigl(N_{k,t-1}-\sum_{s=1}^{t}\bx_{k,s}\bigr)$, ties broken arbitrarily, where
    $N_{k,t}=\sum_{s=1}^t\ind{A_s=k}$. Then for all $t\ge K$ and all $k\in[K]$,
    \begin{align*}
        \sum_{s=1}^t \bx_{k,s} - (K-1) \leq N_{k,t} \leq \sum_{s=1}^t \bx_{k,s} +1\,.
    \end{align*}
\end{lemma}

\begin{proof}
Define the \emph{deficit} of arm $k$ at time $t$ as $\cD_{k,t} \defn N_{k,t} - \sum_{s=1}^t \bx_{k,s}$. Since exactly one arm is
played per round and $\bx_s \in \simplex$, $\sum_{k=1}^K \cD_{k,t} = 0$ for every $t$, and $\cD_{k,K}=0$.

\emph{Upper bound.} We show $\cD_{k,t}\le 1$ by induction on $t\ge K$. The arm $A_t$ minimises $\cD_{k,t-1}-\bx_{k,t}$, and
these $K$ numbers sum to $-1$, so their minimum is negative. If $A_t = k$, then $\cD_{k,t} = \cD_{k,t-1}-\bx_{k,t} + 1 < 1$. If
$A_t \ne k$, then $\cD_{k,t} = \cD_{k,t-1} - \bx_{k,t} \le \cD_{k,t-1} \le 1$.

\emph{Lower bound.} Using $\sum_{j}\cD_{j,t}=0$ and $\cD_{j,t}\le 1$ for every $j$,
$\cD_{k,t} = -\sum_{j\neq k}\cD_{j,t} \ge -(K-1)$.
\end{proof}

\begin{lemma}\label{lemm:tracking_forced}
    At any $t\geq 4K$, the sampling rule of $\framework$ satisfies
    $\bomega_t \in \Delta_{c_t}$ with $c_t \defn \frac{1}{2K\sqrt{tK}}$.
\end{lemma}

\begin{proof}
    \framework{} sets $\bx_s = (1/K,\ldots,1/K)$ at every round $s$ with $\sqrt{s/K}\in\mathbb{N}$, whatever the
    selected answers and the estimates are, and there are $\lfloor \sqrt{t/K}\rfloor$ such rounds up to time $t$. Hence, for every arm $a\in[K]$,
    \begin{align*}
        t\bomega_{a,t} = \sum_{s=1}^t \bx_{a,s} \;\geq\; \frac{1}{K}\left\lfloor \sqrt{\frac{t}{K}}\right\rfloor
        \;\geq\; \frac{1}{K}\left(\sqrt{\frac{t}{K}}-1\right) \;\geq\; \frac{1}{2K}\sqrt{\frac{t}{K}}\,,
    \end{align*}
    where the last step uses $t \geq 4K$. Dividing by $t$ gives
    $\bomega_{a,t} \geq \frac{1}{2K\sqrt{tK}}$ for every $a$.
\end{proof}

\clearpage
\section{\MakeUppercase{Multiple Correct Answers: The Sticky Answer Rule}}\label{app:answer_selection}

The relaxed problem of Section~\ref{sec:lb_epsilon} has a continuum of correct answers, and its
characteristic time carries an outer maximisation over them (Theorem~\ref{thm:lb_unstructured}). This
appendix explains why this outer maximisation cannot be handled by the single-answer analysis
of~\citet{wang2021fast}, defines the answer rule of \framework{} (Equation~\eqref{eq:answer_selection}), and
proves that the selected answer is eventually constant, \textit{without assuming that the easiest answer is
unique}. Throughout this appendix and Appendices~\ref{app:conv_FW}--\ref{app:sample_comp_FW}, the reward-costs
are jointly Gaussian with known covariance $\Sigma\succ0$ (Appendix~\ref{app:Gaussian_lb_unstructured}).

\paragraph{Notation.} For an instance $\bnu \in (\cD_{\bmu},\cD_{\costmat})$ and a policy $\bp\in\simplex$ we write
$F(\bomega,\bp\mid\bnu)$ for the objective of Theorem~\ref{thm:lb_unstructured}. The formula is meaningful
for every $\bp \in\simplex$, and $F(\bomega,\bp\mid\bnu)=0$ whenever $\bp$ is not in the slack interior
$\correctset^{\circ}$ (Proposition~\ref{prop:interior_max} for $\bp\in\correctset$; for $\bp\notin\correctset$, the
instance $\bnu$ itself belongs to the alternative set of $\bp$). We define
\begin{align*}
    \Fstar(\bp\mid\bnu) \defn \max_{\bomega\in\simplex}F(\bomega,\bp\mid\bnu)\,,\qquad
    \kappa(\bnu) \defn \max_{\bp\in\simplex}\Fstar(\bp\mid\bnu) = T^{\star}(\bnu,\epsilon)^{-1}\,,\qquad
    \cE(\correctset) \defn \argmax_{\bp\in\correctset}\Fstar(\bp\mid\bnu)\,.
\end{align*}
$\Fstar(\cdot\mid\bnu)$ is the function denoted $F(\bp)$ in Proposition~\ref{prop:finite_p}, and
$\cE(\correctset)$ is the set of \textit{easiest answers}. By Propositions~\ref{prop:finite_p}
and~\ref{prop:interior_max}, $\cE(\correctset)$ is non-empty, compact, and contained in $\correctset^{\circ}$. We
write $\kappa$ for $\kappa(\bnu)$ when $\bnu$ is the true instance. As in
Assumption~\ref{assmp:constraint_matrix_and_mean}, the true instance $\bnu$ is an interior point of the domain
$(\cD_{\bmu},\cD_{\costmat})$; we let $\varrho_{\rm dom}>0$ be such that every $\bnu'$ with
$\|\bnu'-\bnu\|_{\infty,\infty}<\varrho_{\rm dom}$ lies in the domain.

\subsection{Why an Answer Rule is Needed}\label{app:why_answer_rule}

\textbf{1. The union over answers sits outside the infimum.} In a single-answer problem, the alternative set
is a union of convex pieces, and this union sits \textit{inside} the infimum, i.e.,  $F(\bomega) = \min_j f_j(\bomega)$
is a minimum of concave functions, hence concave, and its maximisers form a convex set. This is the
structure exploited by~\citet{wang2021fast}, and it is the structure of $F(\cdot,\bp\mid\bnu)$ for a
\textit{fixed} answer $\bp$ (Proposition~\ref{prop:concave_danskin}). In our problem the union over the correct
answers sits \textit{outside}--
\begin{align*}
    T^{\star}(\bnu,\epsilon)^{-1} = \max_{\bomega\in\simplex}\;\max_{\bp\in\correctset}\; F(\bomega,\bp\mid\bnu)\,,
\end{align*}
and $\bomega\mapsto\max_{\bp}F(\bomega,\bp\mid\bnu)$ is a maximum of concave functions, which is not concave in
general. Proposition~\ref{prop:quasiconcave_p} gives quasi-concavity in $\bp$ for a fixed $\bomega$, and
Proposition~\ref{prop:concave_danskin} gives concavity in $\bomega$ for a fixed $\bp$, but they together do
not ensure joint quasi-concavity in $(\bomega,\bp)$

\textbf{2. Oscillating answers lose optimality.} If $\cE(\correctset)$ contains two answers $\bp^{1}\neq\bp^{2}$
with different oracle allocations, a plug-in answer that keeps oscillating between neighbourhoods of $\bp^1$
and $\bp^2$ drives the sampling proportions towards a mixture of the two oracle allocations, and we cannot guaranty that such a mixture is optimal for any answer. For finitely many answers, this is the failure
mode of Track-and-Stop identified by~\citet{Degenne2019PureEW}, who repair it by \textit{sticking} to the
first plausible easiest answer in a fixed total order. With infinitely many answers, a sticky rule over
the whole answer space can fail~\citep{poiani2025pure}.

\textbf{3. Our device.} We apply the sticky rule of~\citet{Degenne2019PureEW} to a \textit{finite grid}
$\Grid\subset\simplex$ of candidate answers. On a finite set, the rule provably settles on one answer after
a $\delta$-independent time (Lemma~\ref{lem:sticky_stabilisation}). The price is a discretisation of the
answer set: \framework{} matches the characteristic time $\Tstareta(\bnu,\epsilon)$ of the grid, which
converges to $T^{\star}(\bnu,\epsilon)$ as the mesh $\eta$ vanishes (Lemma~\ref{lem:grid_approx}). No
assumption on $\cE(\correctset)$ is made. %

\begin{remark}[Why a grid, and not Sticky-Sequence Track-and-Stop]\label{rem:why_grid}
Our problem satisfies the conditions of the lower bound of~\citet{poiani2025pure}: the answer set is compact, an
identifiable answer exists, and $\bnu\rightrightarrows\correctset$ is
continuous (Appendix~\ref{app:lb_unstructured}). Their Sticky-Sequence Track-and-Stop attains
$T^\star(\bnu,\epsilon)$, instead of $\Tstareta(\bnu,\epsilon)$, under these conditions and given an answer oracle. This oracle must, at every round,
select a point of $\bigcup_{\bnu'\in\mathcal{R}_t}\argmax_{\bp}\Fstar(\bp\mid\bnu')$, the easiest answers of
all instances in a confidence region $\mathcal{R}_t$. Each $\argmax_{\bp}\Fstar(\bp\mid\bnu')$ is a
non-concave maximisation over $\simplex$, and the union ranges over a continuum of instances. The
authors note that the method is not computationally efficient. Our rule replaces this oracle by
$|\Grid|$ concave maximisations over $\bomega$ at the rounds $2^k$ (Appendix~\ref{app:complexity}), and
yields a non-asymptotic bound (Lemma~\ref{lem:sample_complexity}). The price is the gap between
$\Tstareta$ and $T^\star$, which~\citet[App.~F.1]{poiani2025pure} identify as inherent to
discretisation. Here it vanishes as $\eta\to0$ (Lemma~\ref{lem:grid_approx}), and the grid always
contains an identifiable answer for $\eta<\eta_0$. We do not quantify the rate of
$\Tstareta\to T^\star$ in $\eta$.
\end{remark}

\subsection{The Answer Rule}

\begin{definition}[Sticky grid answer rule]\label{def:answer_rule}
Fix $\eta>0$, a finite grid $\Grid\subset\simplex$ of mesh $\eta$, i.e.\ every $\bp\in\simplex$ has some
$\bg\in\Grid$ with $\|\bp-\bg\|_1\le\eta$, and a total order $\prec$ on $\Grid$. Let $L_{\bnu}$ be the constant of
Equation~\eqref{eq:gauss_constants}, let $\varrho_t$ be the radius of
Lemma~\ref{lemm:concentration_event}, and let $\zeta_k\defn 1/k$. Answers are updated at the rounds
$t_k\defn2^k$, $k\ge k_0\defn\lceil\log_2(4K)\rceil$. At the update $k$, \framework{} computes, for every
$\bg\in\Grid$, a value $\hat\kappa_k(\bg)$ with
\begin{align*}
    \bigl|\hat\kappa_k(\bg)-\Fstar(\bg\mid\hat\bnu_{t_k})\bigr|\le\zeta_k\,,
\end{align*}
sets the tolerance $e_k\defn\zeta_k+L_{\bnu}\varrho_{t_k}$ and the set of \textit{plausible easiest grid answers}
\begin{align}\label{eq:answer_selection_grid}
    D_k\defn\Bigl\{\bg\in\Grid:\ \hat\kappa_k(\bg)\ \ge\ \max_{\bg'\in\Grid}\hat\kappa_k(\bg')-2e_k\Bigr\}\,,
\end{align}
and selects $\bp_t\defn\min_{\prec}D_k$, the first element of $D_k$ in the order, for every
$t\in[t_k,t_{k+1})$. If $\hat\bnu_{t_k}$ is outside the domain, it keeps the previous answer; before $t_{k_0}$,
$\bp_t$ is the first element of $\Grid$.
\end{definition}
Equation~\eqref{eq:answer_selection} of the main text is this rule. The set $D_k$ is never empty, since it
contains the maximiser of $\hat\kappa_k$. The chosen answer $\bp_t$ depends only on the data at the
last update $t_k\le t$. Its stickiness comes from the fixed order, which resolves the ties between nearly
easiest grid answers in the same way at every update. All the quantities involved in the rule are known to
the learner-- $D$ is fixed by the domain and $\varrho_t$ by $\Sigma$ and $K$. Computing $\hat\kappa_k(\bg)$ is a
concave maximisation over $\bomega$, whose cost we bound in Appendix~\ref{app:complexity}.

We define the corresponding quantities of the true instance:
\begin{align*}
    \kapeta\defn\max_{\bg\in\Grid}\Fstar(\bg\mid\bnu)\,,\qquad
    \Mset\defn\argmax_{\bg\in\Grid}\Fstar(\bg\mid\bnu)\,,\qquad
    \pbar\defn\min_{\prec}\Mset\,,\qquad
    \Tstareta(\bnu,\epsilon)\defn\kapeta^{-1}\,,
\end{align*}
and the gap $\gamma_{\eta}\defn\kapeta-\max\{\Fstar(\bg\mid\bnu):\bg\in\Grid\setminus\Mset\}$, with
$\gamma_\eta\defn+\infty$ if $\Mset=\Grid$. Since $\Grid$ is finite, $\gamma_\eta>0$. The answer $\pbar$ is
the \textit{sticky easiest grid answer}.

\subsection{Regularity in the Instance}

\begin{lemma}[Uniform Lipschitzness in the instance]\label{lem:uniform_lipschitz_instance}
For all $\bnu,\bnu'\in(\cD_{\bmu},\cD_{\costmat})$, with $L_{\bnu}$ of Equation~\eqref{eq:gauss_constants},
\begin{align*}
    \sup_{\bomega\in\simplex,\ \bp\in\simplex}\bigl|F(\bomega,\bp\mid\bnu)-F(\bomega,\bp\mid\bnu')\bigr| \;\le\; L_{\bnu}\,\|\bnu-\bnu'\|_{\infty,\infty}\,.
\end{align*}
The same bound holds for every piece $f_{\pi}$, $\pi\in\cP$, of Equation~\eqref{eq:pieces} separately.
Consequently, $\sup_{\bp\in\simplex}|\Fstar(\bp\mid\bnu)-\Fstar(\bp\mid\bnu')|\le L_{\bnu}\|\bnu-\bnu'\|_{\infty,\infty}$
and $|\kappa(\bnu)-\kappa(\bnu')|\le L_{\bnu}\|\bnu-\bnu'\|_{\infty,\infty}$.
\end{lemma}
\begin{proof}
For every piece, this is Part 4 of Proposition~\ref{prop:grad_curv_fj}: the feasible sets of the pieces are cut out by
constraints that involve $\bp$, $\bq$ and the alternative instance only, never the instance $\bnu$
(Definition~\ref{def:pieces}). The constant depends neither on $\bp$ nor on the piece, and the argument does not use
$\bp\in\correctset$, so the bound is uniform over $\bp\in\simplex$, $\bomega\in\simplex$ and the pieces. A minimum, and a supremum, of functions that are
uniformly $L_{\bnu}$-Lipschitz in $\bnu$ is $L_{\bnu}$-Lipschitz in $\bnu$.
\end{proof}

\subsection{The Grid Approximates the Characteristic Time}

\begin{lemma}[Grid approximation]\label{lem:grid_approx}
Under Assumption~\ref{assmp:constraint_matrix_and_mean}, $\kapeta\le\kappa$ for every grid. There exists
$\eta_0>0$, depending on $(\bnu,\epsilon)$ only, such that $\kapeta>0$ for every grid of mesh $\eta<\eta_0$, and
$\kapeta\to\kappa$ as $\eta\to0$. Equivalently, $\Tstareta(\bnu,\epsilon)\ge T^{\star}(\bnu,\epsilon)$ and
$\Tstareta(\bnu,\epsilon)\to T^{\star}(\bnu,\epsilon)$ as $\eta\to0$.
\end{lemma}
\begin{proof}
The first claim holds because $\kapeta$ is a maximum of $\Fstar(\cdot\mid\bnu)$ over a subset of $\simplex$.
Let $\bp^\star\in\cE(\correctset)$. By Proposition~\ref{prop:interior_max} and the Slater condition of
Assumption~\ref{assmp:constraint_matrix_and_mean}, $\bp^\star\in\correctset^{\circ}$. The set $\correctset^{\circ}$ is
defined by finitely many strict inequalities, so it is relatively open in $\simplex$, i.e., there is $\rho>0$ such that
every $\bp\in\simplex$ with $\|\bp-\bp^\star\|_1<\rho$ lies in $\correctset^{\circ}$. For $\eta<\rho$, the grid has a
point $\bg_\eta$ with $\|\bg_\eta-\bp^\star\|_1\le\eta$, hence $\bg_\eta\in\correctset^{\circ}$ and
$\kapeta\ge\Fstar(\bg_\eta\mid\bnu)>0$ (Proposition~\ref{prop:interior_max}); take $\eta_0\defn\rho$.

For the convergence, let $\bomega^\star\in\argmax_{\bomega}F(\bomega,\bp^\star\mid\bnu)$; we show that $\bp\mapsto F(\bomega^\star,\bp\mid\bnu)$ is lower
semi-continuous at $\bp^\star$. Let $\bp_n\to\bp^\star$, and choose pieces $\pi_n$ and $\blambda_n\in\cC_{\pi_n}(\bp_n)$ with
$\sumk\bomega^\star_a\KL{\bnu_a}{\blambda_{n,a}}\le F(\bomega^\star,\bp_n\mid\bnu)+1/n$. Along a subsequence that realises the $\liminf$, the domain
is compact, so $\blambda_n\to\bar\blambda$, and either infinitely many $\pi_n$ are the same cost piece $(\mathrm{c},j)$, or infinitely many are
reward pieces $(\mathrm{r},\bq_n)$ with $\bq_n\to\bar\bq\in\simplex$. The constraints $\costmat'_j\bp\ge0$, respectively ${\bmu'}^\top(\bq-\bp)\ge\epsilon$ and
$\costmat'\bq\le\mathbf{0}$, are non-strict and jointly continuous in $(\blambda,\bp,\bq)$, so they pass to the limit:
$\bar\blambda\in\cC_{(\mathrm{c},j)}(\bp^\star)$, respectively $\bar\blambda\in\cC_{(\mathrm{r},\bar\bq)}(\bp^\star)$ (Corollary~\ref{cor:inf-min}). Hence
$F(\bomega^\star,\bp^\star\mid\bnu)\le\sumk\bomega^\star_a\KL{\bnu_a}{\bar\blambda_a}=\liminf_nF(\bomega^\star,\bp_n\mid\bnu)$. Applied to $\bp_n=\bg_\eta$,
\begin{align*}
    \kappa\ \ge\ \kapeta\ \ge\ \Fstar(\bg_\eta\mid\bnu)\ \ge\ F(\bomega^\star,\bg_\eta\mid\bnu)\,,\qquad
    \liminf_{\eta\to0}F(\bomega^\star,\bg_\eta\mid\bnu)\ \ge\ F(\bomega^\star,\bp^\star\mid\bnu)=\kappa\,,
\end{align*}
so $\kapeta\to\kappa$.
\end{proof}

\subsection{The Selected Answer Settles}

\begin{lemma}[Stabilisation of the sticky answer]\label{lem:sticky_stabilisation}
Let $k_{\eta}$ be the smallest $k\ge k_0$ such that $t_k\ge t_0$ (Lemma~\ref{lemm:concentration_event}),
$\varrho_{t_k}<\varrho_{\rm dom}$ and $4e_{k}<\gamma_\eta$; since $e_k$ and $\varrho_{t_k}$ decrease to $0$, these
conditions then hold for every $k\ge k_\eta$, and $k_\eta$ depends on $(\bnu,\epsilon,\eta,K,d,\Sigma)$ but not
on $\delta$. For every $k\ge k_\eta$, on the concentration event $\Cev{t_k}$ of
Lemma~\ref{lemm:concentration_event},
\begin{align*}
    D_k=\Mset\qquad\text{and hence}\qquad \bp_t=\pbar\quad\text{for every } t\in[t_k,t_{k+1})\,.
\end{align*}
\end{lemma}
\begin{proof}
On $\Cev{t_k}$, $\|\hat\bnu_{t_k}-\bnu\|_{\infty,\infty}\le\varrho_{t_k}<\varrho_{\rm dom}$
(Lemma~\ref{lemm:concentration_event}), so $\hat\bnu_{t_k}$ lies in the domain and
Lemma~\ref{lem:uniform_lipschitz_instance} applies: for every $\bg\in\Grid$,
\begin{align*}
    \bigl|\hat\kappa_k(\bg)-\Fstar(\bg\mid\bnu)\bigr|
    \le\bigl|\hat\kappa_k(\bg)-\Fstar(\bg\mid\hat\bnu_{t_k})\bigr|+\bigl|\Fstar(\bg\mid\hat\bnu_{t_k})-\Fstar(\bg\mid\bnu)\bigr|
    \le\zeta_k+L_{\bnu}\varrho_{t_k}=e_k\,.
\end{align*}
In particular, $\max_{\Grid}\hat\kappa_k\in[\kapeta-e_k,\kapeta+e_k]$. If $\bg\in\Mset$, then
$\hat\kappa_k(\bg)\ge\kapeta-e_k\ge\max_{\Grid}\hat\kappa_k-2e_k$, so $\bg\in D_k$. If $\bg\notin\Mset$,
then $\hat\kappa_k(\bg)\le\kapeta-\gamma_\eta+e_k<\kapeta-3e_k\le\max_{\Grid}\hat\kappa_k-2e_k$, using
$4e_k<\gamma_\eta$, so $\bg\notin D_k$. Hence $D_k=\Mset$, and its first element is $\pbar$.
\end{proof}

\begin{remark}[Unique easiest grid answer]\label{rem:unique_easiest}
If $\Mset=\{\bg\}$ is a singleton, then $\pbar=\bg$ whatever the order, and the order plays no role. We do
not assume it. Ties between grid answers, and continuum of easiest answers in $\correctset$, are allowed.
\end{remark}

\begin{remark}[De-amortised updates]\label{rem:deamortised}
The answer computed from the data of round $t_k$ can be adopted at round $t_{k+1}$ instead of $t_k$, which
lets the $|\Grid|$ evaluations of an update be spread evenly over the $2^k$ rounds of $[t_k,t_{k+1})$
(Appendix~\ref{app:complexity}). Lemma~\ref{lem:sticky_stabilisation} then holds with $\bp_t=\pbar$ for every
$t\in[t_{k+1},t_{k+2})$, and the proof of Lemma~\ref{lem:sample_complexity} covers both variants.
\end{remark}

\begin{remark}[Practical answer update]\label{rem:practical_answer}
The experiments of Section~\ref{sec:experiments} and Appendix~\ref{app:additional_exp} use a cheaper answer
update: one trust-region ascent step per round on the quasi-concave map $\bp\mapsto F(\bomega_t,\bp\mid\hat\bnu_t)$
(Proposition~\ref{prop:quasiconcave_p}), accepted only if it increases $F$ (Appendix~\ref{app:complexity}).
$\delta$-correctness holds for this update as well (Lemma~\ref{lemm:stopping} allows any history-dependent
candidate), but Theorem~\ref{thm:asymp_opt} is proved for the rule of Definition~\ref{def:answer_rule}.
\end{remark}

\clearpage
\section{\MakeUppercase{Convergence of Frank-Wolfe Optimiser for Allocations}}\label{app:conv_FW}
This appendix proves that the Frank--Wolfe allocations of \framework{} converge to an optimal allocation
of the sticky easiest grid answer $\pbar$ (Appendix~\ref{app:answer_selection}). The argument follows the
recursion of~\citet[Theorem 7]{wang2021fast}, with three changes. (i) The objective is an infimum over
the infinitely many pieces of Equation~\eqref{eq:pieces}, so the $r$-sub-differential collects the
gradients of all the nearly active pieces, including one piece per alternative policy $\bq$. (ii) The
sub-differential is computed at the empirical instance; instead of a continuity argument, we bound its
deviation from the true one \emph{quantitatively} (Lemma~\ref{lem:perturbation}), which yields explicit
rates. (iii) The curvature bound of Proposition~\ref{prop:grad_curv_fj} does not blow up as the step
size vanishes. Throughout, the bandit is unstructured with Gaussian reward-costs and known $\Sigma\succ0$,
and $R$, $D$, $L_{\bnu}$ are the constants of Equation~\eqref{eq:gauss_constants}.

\subsection{The \texorpdfstring{$r$}{r}-Sub-Differential}

For $\bomega\in\sint$, $r>0$, $\bp\in\simplex$ and an instance $\bnu$ of the domain, the set of
\emph{$r$-active pieces} and the $r$-sub-differential are
\begin{align*}
    &\cJ_r(\bomega,\bp\mid\bnu)\defn\bigl\{\pi\in\cP:\ f_\pi(\bomega,\bp\mid\bnu)<F(\bomega,\bp\mid\bnu)+r\bigr\}\,,\\
    &\subdiff\defn\cl{\mathrm{conv}}\bigl\{\nabla_{\bomega}f_\pi(\bomega,\bp\mid\bnu):\pi\in\cJ_r(\bomega,\bp\mid\bnu)\bigr\}\,,
\end{align*}
which is Equation~\eqref{eq:subdiff_defn} written with the pieces of Equation~\eqref{eq:pieces}. Since
$F=\inf_\pi f_\pi$ and $r>0$, $\cJ_r$ is non-empty. By Proposition~\ref{prop:grad_curv_fj}, all the
gradients lie in $[0,dD]^K$, so $\subdiff$ is a non-empty compact convex set. For every
$\by\in\reals^K$, $\min_{\bh\in\subdiff}\langle\by,\bh\rangle=\inf_{\pi\in\cJ_r}\langle\by,\nabla_{\bomega}f_\pi\rangle$, because a
linear function has the same infimum over a set and over its closed convex hull. The map
$\bx\mapsto\min_{\bh\in\subdiff}\langle\bx-\bomega,\bh\rangle$ is concave and continuous on $\simplex$, so the
Frank--Wolfe vertex
\begin{align}\label{eq:x_update}
    \bx\in\argmax_{\bx'\in\simplex}\ \min_{\bh\in\subdiff}\langle\bx'-\bomega,\bh\rangle
\end{align}
exists. When finitely many pieces are active, Equation~\eqref{eq:x_update} is the matrix game of
Section~\ref{subsec:alloc}, solved by one linear program; Appendix~\ref{app:complexity} discusses the
reward pieces, which are indexed by $\bq\in\simplex$.

\textbf{Iterates.} \framework{} sets $\bomega_K=(1/K,\ldots,1/K)$ and, for $t\ge K+1$,
$\bomega_t=\frac{t-1}{t}\bomega_{t-1}+\frac1t\bx_t$, so that $t\bomega_t=\sum_{s\le t}\bx_s$ with
$\bx_s=e_s$ for $s\le K$. At a \emph{forced} round, i.e.\ if $\sqrt{t/K}\in\mathbb{N}$ or $\hat\bnu_{t-1}$ is
outside the domain, $\bx_t=(1/K,\ldots,1/K)$. At a \emph{Frank--Wolfe} round, $\bx_t$ solves
Equation~\eqref{eq:x_update} with $(\bomega,r,\bp,\bnu)=(\bomega_{t-1},r_t,\bp_{t-1},\hat\bnu_{t-1})$, i.e.\ at the answer
selected at the previous round and at the current estimate.

\subsection{Three Properties of the Sub-Differential}

\begin{lemma}[Supergradient property]\label{lem:supergradient}
Let $\bomega\in\sint$, $r>0$, and $\bomega'\in\simplex$. Every $\bh\in\subdiff$ satisfies
$\langle\bomega'-\bomega,\bh\rangle\ge F(\bomega',\bp\mid\bnu)-F(\bomega,\bp\mid\bnu)-r$.
\end{lemma}
\begin{proof}
Let $\pi\in\cJ_r(\bomega,\bp\mid\bnu)$. Since $f_\pi$ is concave on $\simplex$ and differentiable at $\bomega$
(Proposition~\ref{prop:grad_curv_fj}), $F(\bomega')\le f_\pi(\bomega')\le f_\pi(\bomega)+\langle\bomega'-\bomega,\nabla f_\pi(\bomega)\rangle
<F(\bomega)+r+\langle\bomega'-\bomega,\nabla f_\pi(\bomega)\rangle$. The inequality passes to convex combinations and limits.
\end{proof}

\begin{corollary}[Curvature of $F(\bomega,\bp)$]\label{corr:F_curvature}
Let $\bomega\in\Delta_c$ for some $c>0$, $\bx\in\simplex$, $r>0$, and $\alpha\in(0,1]$ with $4dD\alpha<r$. Then
$\bomega''\defn(1-\alpha)\bomega+\alpha\bx$ satisfies
\begin{align*}
    F(\bomega'',\bp\mid\bnu)\ \ge\ F(\bomega,\bp\mid\bnu)+\alpha\min_{\bh\in\subdiff}\langle\bx-\bomega,\bh\rangle-\frac{4dD\alpha^2}{c}\,.
\end{align*}
\end{corollary}
\begin{proof}
Fix $\theta\in(0,r-4dD\alpha)$ and a piece $\pi$ with $f_\pi(\bomega'')\le F(\bomega'')+\theta$. By Part 2 of
Proposition~\ref{prop:grad_curv_fj} and Corollary~\ref{corr:F_lipschitz}, with $\|\bomega''-\bomega\|_1\le2\alpha$,
\begin{align*}
    f_\pi(\bomega)\le f_\pi(\bomega'')+2dD\alpha\le F(\bomega'')+\theta+2dD\alpha\le F(\bomega)+\theta+4dD\alpha<F(\bomega)+r\,,
\end{align*}
so $\pi\in\cJ_r(\bomega,\bp\mid\bnu)$ and $\nabla f_\pi(\bomega)\in\subdiff$. Part 3 of Proposition~\ref{prop:grad_curv_fj} and
$f_\pi(\bomega)\ge F(\bomega)$ give
\begin{align*}
    F(\bomega'')\ge f_\pi(\bomega'')-\theta\ge F(\bomega)+\alpha\langle\bx-\bomega,\nabla f_\pi(\bomega)\rangle-\frac{4dD\alpha^2}{c}-\theta
    \ge F(\bomega)+\alpha\min_{\bh\in\subdiff}\langle\bx-\bomega,\bh\rangle-\frac{4dD\alpha^2}{c}-\theta\,.
\end{align*}
Letting $\theta\to0$ proves the claim.
\end{proof}

\begin{lemma}[Perturbation of the sub-differential]\label{lem:perturbation}
Let $\bomega\in\sint$, $\bp\in\simplex$, $\bnu,\hat\bnu$ in the domain, and let
\begin{align*}
    \eta\defn L_{\bnu}\|\hat\bnu-\bnu\|_{\infty,\infty}\,,\qquad
    \delta\defn\sup_{\pi\in\cP}\ \bigl\|\nabla_{\bomega}f_\pi(\bomega,\bp\mid\bnu)-\nabla_{\bomega}f_\pi(\bomega,\bp\mid\hat\bnu)\bigr\|_\infty\,,
\end{align*}
where the supremum is over the pieces with non-empty feasible sets. Then, for every $r>2\eta$:
\begin{enumerate}[leftmargin=*]
    \item \emph{Sandwich of the active sets.} $\cJ_{r-2\eta}(\bomega,\bp\mid\bnu)\subseteq\cJ_r(\bomega,\bp\mid\hat\bnu)\subseteq\cJ_{r+2\eta}(\bomega,\bp\mid\bnu)$.
    \item \emph{Vertices.} $\delta\le R\,\max_{a\in[K]}\bigl(\bomega_a^{-1}\sum_{b}\bomega_b\|\bnu_b-\hat\bnu_b\|^2_{\Sigma^{-1}}\bigr)^{1/2}$.
    \item \emph{Frank--Wolfe vertex.} If $\bx$ solves Equation~\eqref{eq:x_update} for $H_F(\bomega,r,\bp\mid\hat\bnu)$, then for
    every $\bomega'\in\simplex$,
    \begin{align*}
        \min_{\bh\in H_F(\bomega,r-2\eta,\bp\mid\bnu)}\langle\bx-\bomega,\bh\rangle\ \ge\ F(\bomega',\bp\mid\bnu)-F(\bomega,\bp\mid\bnu)-r-2\eta-4\delta\,.
    \end{align*}
\end{enumerate}
\end{lemma}
\begin{proof}
\textit{(1)} By Part 4 of Proposition~\ref{prop:grad_curv_fj}, every piece, and hence their infimum $F$, moves by at most $\eta$
when the instance changes from $\bnu$ to $\hat\bnu$. If $f_\pi(\bnu)<F(\bnu)+r-2\eta$, then
$f_\pi(\hat\bnu)\le f_\pi(\bnu)+\eta<F(\bnu)+r-\eta\le F(\hat\bnu)+r$. If $f_\pi(\hat\bnu)<F(\hat\bnu)+r$, then
$f_\pi(\bnu)\le f_\pi(\hat\bnu)+\eta<F(\hat\bnu)+r+\eta\le F(\bnu)+r+2\eta$.

\textit{(2)} This is Part 5 of Proposition~\ref{prop:grad_curv_fj}, uniformly over the pieces.

\textit{(3)} Write $\hat H\defn H_F(\bomega,r,\bp\mid\hat\bnu)$. Since $\|\bx-\bomega\|_1\le2$ and $\|\bomega'-\bomega\|_1\le2$, changing the instance
in a gradient changes its inner product with $\bx-\bomega$ or $\bomega'-\bomega$ by at most $2\delta$. On the one hand, by Part
(1), every generator of $H_F(\bomega,r-2\eta,\bp\mid\bnu)$ is $\nabla f_\pi(\bomega\mid\bnu)$ for some $\pi\in\cJ_r(\bomega,\bp\mid\hat\bnu)$, so
\begin{align*}
    \min_{\bh\in H_F(\bomega,r-2\eta,\bp\mid\bnu)}\langle\bx-\bomega,\bh\rangle
    \ge\inf_{\pi\in\cJ_r(\bomega,\bp\mid\hat\bnu)}\langle\bx-\bomega,\nabla f_\pi(\bomega\mid\hat\bnu)\rangle-2\delta
    =\max_{\bx'\in\simplex}\min_{\bh\in\hat H}\langle\bx'-\bomega,\bh\rangle-2\delta\,.
\end{align*}
On the other hand, choosing $\bx'=\bomega'$ and using Part (1) again,
\begin{align*}
    \max_{\bx'\in\simplex}\min_{\bh\in\hat H}\langle\bx'-\bomega,\bh\rangle
    \ge\inf_{\pi\in\cJ_r(\bomega,\bp\mid\hat\bnu)}\langle\bomega'-\bomega,\nabla f_\pi(\bomega\mid\hat\bnu)\rangle
    \ge\inf_{\pi\in\cJ_{r+2\eta}(\bomega,\bp\mid\bnu)}\langle\bomega'-\bomega,\nabla f_\pi(\bomega\mid\bnu)\rangle-2\delta\,,
\end{align*}
and Lemma~\ref{lem:supergradient} with $r+2\eta$ bounds the last infimum from below by $F(\bomega')-F(\bomega)-r-2\eta$.
\end{proof}

\subsection{Contraction of the Frank-Wolfe Iterates}

Fix an answer $\bp\in\simplex$ and let $\bomega^\star\in\argmax_{\bomega\in\simplex}F(\bomega,\bp\mid\bnu)$, so that
$F(\bomega^\star,\bp\mid\bnu)=\Fstar(\bp\mid\bnu)$. The optimality gap is
$\Delta_t\defn\Fstar(\bp\mid\bnu)-F(\bomega_t,\bp\mid\bnu)\in[0,\Fstar(\bp\mid\bnu)]$, the upper bound because $F\ge0$.

\begin{lemma}[Contraction of $\Delta_t$]\label{lem:contraction}
Let $t\ge K+1$ with $\bomega_{t-1}\in\Delta_c$ for some $c>0$.
\begin{enumerate}[leftmargin=*]
\item \emph{Forced round.} If $\bx_t=(1/K,\ldots,1/K)$, then $\Delta_t\le(1-\frac1t)\Delta_{t-1}+\frac1t\Fstar(\bp\mid\bnu)$.
\item \emph{Frank--Wolfe round.} If $\bx_t$ solves Equation~\eqref{eq:x_update} for $H_F(\bomega_{t-1},r_t,\bp\mid\hat\bnu)$ with $\hat\bnu$ in the
domain, and $\eta,\delta$ are the quantities of Lemma~\ref{lem:perturbation} at $(\bomega_{t-1},\bp,\bnu,\hat\bnu)$ with
\begin{align}\label{eq:contraction_cond}
    r_t\ge4\eta\qquad\text{and}\qquad t\,r_t>8dD\,,
\end{align}
then
\begin{align*}
    \Delta_t\ \le\ \Bigl(1-\frac1t\Bigr)\Delta_{t-1}+\frac{r_t+2\eta+4\delta}{t}+\frac{4dD}{c\,t^2}\,.
\end{align*}
\end{enumerate}
\end{lemma}
\begin{proof}
\textit{(1)} $F(\cdot,\bp\mid\bnu)$ is concave and non-negative, so $F(\bomega_t)\ge(1-\frac1t)F(\bomega_{t-1})+\frac1tF(\bx_t)\ge(1-\frac1t)F(\bomega_{t-1})$;
subtract both sides from $\Fstar(\bp\mid\bnu)$.

\textit{(2)} Let $\alpha\defn1/t$ and $r'\defn r_t-2\eta\ge r_t/2$. Condition~\eqref{eq:contraction_cond} gives
$4dD\alpha<r_t/2\le r'$, so Corollary~\ref{corr:F_curvature} applies with $r'$, and Lemma~\ref{lem:perturbation}(3) with
$\bomega'=\bomega^\star$ bounds its middle term:
\begin{align*}
    F(\bomega_t)\ \ge\ F(\bomega_{t-1})+\alpha\bigl(\Delta_{t-1}-r_t-2\eta-4\delta\bigr)-\frac{4dD\alpha^2}{c}\,.
\end{align*}
Subtracting both sides from $\Fstar(\bp\mid\bnu)$ gives the claim.
\end{proof}

The next lemma unrolls the contraction on the rounds where the answer has settled and the estimates
concentrate. The two error terms of Lemma~\ref{lem:contraction} are controlled by the concentration event of
Lemma~\ref{lemm:concentration_event}: on $\Cev{t-1}$, $\eta\le L_{\bnu}\varrho_{t-1}=\bar\eta\,(t-1)^{-1/8}$ by Part 1, and
$\delta\le\bar\delta\,(t-1)^{-1/8}$ by Lemma~\ref{lem:perturbation}(2), Part 2 of Lemma~\ref{lemm:concentration_event} and
$\bomega_{a,t-1}\ge c_{t-1}=(2K\sqrt{(t-1)K})^{-1}$ (Lemma~\ref{lemm:tracking_forced}), where
\begin{align}\label{eq:eta_delta_bar}
    \bar\eta\defn2L_{\bnu}\sqrt{\bar\lambda}\,K^{3/4}\,,\qquad
    \bar\delta\defn R\,\bigl(2K^{3/2}\cdot2\bigr)^{1/2}=2RK^{3/4}\,.
\end{align}
Let $s_0$ be the smallest integer such that $s_0\ge\max\{t_1,4K\}$ (with $t_1$ of Lemma~\ref{lemm:concentration_event}) and, for
every $s\ge s_0$,
\begin{align}\label{eq:s0}
    \varrho_s<\varrho_{\rm dom}\,,\qquad r_{s+1}\ge4\bar\eta\,s^{-1/8}\,,\qquad (s+1)\,r_{s+1}>8dD\,.
\end{align}
With $r_t=t^{-1/16}$, the three conditions are monotone in $s$, so $s_0$ is a finite constant that depends on
$(\bnu,K,d,\Sigma)$ only.

\begin{lemma}[Convergence of the Frank--Wolfe iterates]\label{lem:conv_FW}
Let $r_t=t^{-1/16}$, let $\bp\in\simplex$, and let $s_0\le t_a<t$. Assume that, for every round $s\in(t_a,t]$, the
event $\Cev{s-1}$ holds, and round $s$ is either forced or a Frank--Wolfe round at the answer $\bp_{s-1}=\bp$. Then
\begin{align*}
    \Fstar(\bp\mid\bnu)-F(\bomega_t,\bp\mid\bnu)\ \le\ \varepsilon(t_a,t)\defn
    \Fstar(\bp\mid\bnu)\Bigl(\frac{t_a}{t}+\frac{1}{\sqrt{tK}}\Bigr)+\frac{16}{15}t^{-1/16}+\frac{8}{7}\bigl(2\bar\eta+4\bar\delta\bigr)t^{-1/8}+16dDK^{3/2}t^{-1/2}\,.
\end{align*}
\end{lemma}
\begin{proof}
On $\Cev{s-1}$ with $s-1\ge s_0$, $\hat\bnu_{s-1}$ is in the domain (Lemma~\ref{lemm:concentration_event} and
Equation~\eqref{eq:s0}), so round $s$ is forced only if $\sqrt{s/K}\in\mathbb{N}$, and there are at most $\sqrt{t/K}$ such rounds
in $(t_a,t]$. At a Frank--Wolfe round, Condition~\eqref{eq:contraction_cond} holds by Equation~\eqref{eq:s0}, and
$\bomega_{s-1}\in\Delta_{c_{s-1}}$ with $4dD/(c_{s-1}s^2)\le8dDK^{3/2}s^{-3/2}$. Multiplying the two inequalities of
Lemma~\ref{lem:contraction} by $s$, they read $s\Delta_s\le(s-1)\Delta_{s-1}+b_s$, with
$b_s\le r_s+(2\bar\eta+4\bar\delta)(s-1)^{-1/8}+8dDK^{3/2}s^{-1/2}$ at a Frank--Wolfe round and $b_s\le\Fstar(\bp\mid\bnu)$ at a forced round.
Summing over $s\in(t_a,t]$, using $\Delta_{t_a}\le\Fstar(\bp\mid\bnu)$, $\sum_{s\le t}s^{-1/16}\le\frac{16}{15}t^{15/16}$,
$\sum_{u=1}^{t}u^{-1/8}\le\frac87t^{7/8}$ and $\sum_{s\le t}s^{-1/2}\le2\sqrt t$, and dividing by $t$ gives the claim.
\end{proof}

\begin{remark}[Schedule of $r_t$]\label{rem:rt_schedule}
The analysis needs $r_t$ to dominate the estimation error $\bar\eta\,t^{-1/8}$ of the active pieces, which is why the theory uses
$r_t=t^{-1/16}$; any schedule with $t^{1/8}r_t\to\infty$ and $r_t\to0$ works, with the rate $t^{-1/16}$ replaced accordingly. The
experiments use $r_t=t^{-0.9}/K$ (Section~\ref{sec:experiments}).
\end{remark}

\clearpage
\section{\MakeUppercase{Concentration of the Estimates}}\label{app:concentration}

This appendix collects the two probabilistic ingredients of the analysis: a perturbation bound for the
objective in the instance (Corollary~\ref{corr:F_instance_lipschitz}), and a concentration event whose
complement has summable probability (Lemma~\ref{lemm:concentration_event}). Throughout, the reward-costs
are jointly Gaussian with known covariance $\Sigma\succ0$, and $\bar\lambda\defn\lambda_{\max}(\Sigma)$.
Lemma~\ref{lemm:concentration_event} controls in one event the estimation error in sup-norm, needed
by the answer rule and the stopping statistic, and the estimation error weighted by the allocation, needed
by the sub-differential (Lemma~\ref{lem:perturbation}).

\begin{corollary}[Lipschitzness in the instance]\label{corr:F_instance_lipschitz}
    {For every $\bp\in\simplex$, all $\bnu,\hat\bnu$ in the domain and every $\bomega\in\simplex$,
    $|F(\bomega,\bp\mid\bnu) - F(\bomega,\bp\mid\hat{\bnu})| \le L_{\bnu}\,\|\bnu-\hat{\bnu}\|_{\infty,\infty}$, with $L_{\bnu}$ of
    Equation~\eqref{eq:gauss_constants}. In particular, if $\bp\in\correctset^{\circ}$ and
    $L_{\bnu}\|\bnu-\hat\bnu\|_{\infty,\infty}<F(\bomega,\bp\mid\bnu)$ for some $\bomega\in\sint$, then $\bp\in\Pi(\hat\bnu,\epsilon)^{\circ}$.}
\end{corollary}

\begin{proof}
{The feasible sets of the pieces do not depend on the instance (Definition~\ref{def:pieces}), and each piece is
$L_{\bnu}$-Lipschitz in the instance (Proposition~\ref{prop:grad_curv_fj}, Part 4). An infimum of uniformly Lipschitz
functions is Lipschitz with the same constant. For the last claim, $F(\bomega,\bp\mid\hat\bnu)>0$, and a strictly positive
value certifies that all $d+1$ constraints are slack at $\bp$ under $\hat\bnu$ (Proposition~\ref{prop:interior_max}).}
\end{proof}

\begin{lemma}[Concentration event]\label{lemm:concentration_event}
Let $t_0\defn16K^5$ and, for $t\ge t_0$,
\begin{align*}
    \Cev{t}\defn\Bigl\{\sumk N_{a,t}\,\|\hat\bnu_{a,t}-\bnu_a\|^2_{\Sigma^{-1}}\le t^{1/4}\Bigr\}\,,
    \qquad \varrho_t\defn2\sqrt{\bar\lambda}\,K^{3/4}\,t^{-1/8}\,.
\end{align*}
\begin{enumerate}[leftmargin=*]
    \item \emph{Sup-norm error.} On $\Cev{t}$, $\|\hat\bnu_t-\bnu\|_{\infty,\infty}\le\varrho_t$.
    \item \emph{Weighted error.} On $\Cev{t}$, $\sumk\bomega_{a,t}\|\hat\bnu_{a,t}-\bnu_a\|^2_{\Sigma^{-1}}\le2t^{-3/4}$,
    where $\bomega_t$ is the Frank--Wolfe iterate of round $t$.
    \item \emph{Tail.} If $t^{1/4}\ge8K(d+1)$, then $\prob(\Cev{t}^c)\le Kt\exp\bigl(-t^{1/4}/(4K)\bigr)$.
    \item \emph{Window.} Let $\htundbar\defn\lceil T^{8/11}\rceil$, $\Wev(T)\defn\bigcap_{t=\lfloor\htundbar/4\rfloor}^{T}\Cev{t}$, where
    $\Cev{t}$ is the sure event for $t<t_0$, and $t_1\defn\max\{t_0,(8K(d+1))^4\}$. Then
    \begin{align*}
        \sum_{T\ge1}\prob\bigl(\Wev(T)^c\bigr)\;\le\;C_{\cE}\defn(8t_1)^{11/8}+\sum_{t\ge t_1}(8t)^{11/8}\,Kt\,\exp\Bigl(-\frac{t^{1/4}}{4K}\Bigr)\;<\;\infty\,.
    \end{align*}
\end{enumerate}
The event $\Cev{t}$ and the bounds do not depend on the answers selected by \framework{}.
\end{lemma}
\begin{proof}
\textit{Sampling counts.} Forced exploration gives $t\bomega_{a,t}=\sum_{s\le t}\bx_{a,s}\ge\frac{\sqrt t}{2K^{3/2}}$ for
every arm and every $t\ge4K$ (Lemma~\ref{lemm:tracking_forced}), whatever the answers are, and C-tracking gives
$N_{a,t}\ge t\bomega_{a,t}-(K-1)$ (Lemma~\ref{lemm:C-tracking}). For $t\ge t_0$, $\frac{\sqrt t}{2K^{3/2}}\ge2K$, hence
\begin{align}\label{eq:counts}
    N_{a,t}\ \ge\ \tfrac12\,t\bomega_{a,t}\ \ge\ \frac{\sqrt t}{4K^{3/2}}\qquad\forall a\in[K],\ t\ge t_0\,.
\end{align}
\textit{(1)} On $\Cev{t}$, each arm satisfies $\|\hat\bnu_{a,t}-\bnu_a\|^2_{\Sigma^{-1}}\le t^{1/4}/N_{a,t}\le4K^{3/2}t^{-1/4}$ by
Equation~\eqref{eq:counts}, and $\|\bx\|_\infty\le\|\bx\|_2\le\sqrt{\bar\lambda}\,\|\bx\|_{\Sigma^{-1}}$ gives
$\|\hat\bnu_{a,t}-\bnu_a\|_\infty\le\varrho_t$.

\textit{(2)} By Equation~\eqref{eq:counts}, $\bomega_{a,t}\le2N_{a,t}/t$, so on $\Cev{t}$ the weighted error is at most
$\frac{2}{t}\sumk N_{a,t}\|\hat\bnu_{a,t}-\bnu_a\|^2_{\Sigma^{-1}}\le2t^{-3/4}$.

\textit{(3)} If $\Cev{t}$ fails, some arm $a$ has $N_{a,t}\|\hat\bnu_{a,t}-\bnu_a\|^2_{\Sigma^{-1}}>t^{1/4}/K$. Let
$\hat\bnu_{a,(n)}$ be the empirical mean of the first $n$ observations of arm $a$; these observations are
i.i.d.\ $\cN(\bnu_a,\Sigma)$, so $n\|\hat\bnu_{a,(n)}-\bnu_a\|^2_{\Sigma^{-1}}$ follows a $\chi^2_{d+1}$ distribution. A union
bound over the arms and over the possible values $n\in[1,t]$ of $N_{a,t}$ gives
$\prob(\Cev{t}^c)\le Kt\,\prob(\chi^2_{d+1}>t^{1/4}/K)$. By the inequality of~\citet{laurent2000adaptive},
$\prob\bigl(\chi^2_m\ge m+2\sqrt{mx}+2x\bigr)\le e^{-x}$ for every $x>0$. For $y\ge8m$, the choice $x=y/4$ gives
$m+2\sqrt{mx}+2x=m+\sqrt{my}+y/2\le y/8+y/\sqrt8+y/2\le y$, hence $\prob(\chi^2_m\ge y)\le e^{-y/4}$. With $m=d+1$
and $y=t^{1/4}/K\ge8(d+1)$, this is the claim.

\textit{(4)} Since $\htundbar\ge T^{8/11}$, a round $t$ belongs to the window of $T$ only if
$\lfloor\htundbar/4\rfloor\le t$, i.e.\ $T^{8/11}<4t+4$, which implies $T<(8t)^{11/8}$ for $t\ge1$. The windows that contain a round
$t<t_1$ belong to fewer than $(8t_1)^{11/8}$ values of $T$, and we bound their probability by one. For the other
values of $T$, a union bound and Part (3) give
$\prob(\Wev(T)^c)\le\sum_{t\ge t_1,\ t\in\text{window}}Kt\exp(-t^{1/4}/(4K))$. Exchanging the sums over $T$ and $t$
gives $C_{\cE}$, which is finite because the summand decays as a stretched exponential.
\end{proof}

\clearpage
\section{\MakeUppercase{Stopping Criterion}}\label{app:stopping}

\begin{replemma}{lemm:stopping}[Stopping with correctness]
   {Let $\hat{\bpi}_t$ be any candidate policy that is a function of the history up to round $t$. The algorithm that stops at
   the first round $t\ge K$ with
   \begin{align*}
        \mathrm{stat}_t\defn t\,F(\hat\bomega_t,\hat{\bpi}_t\mid\hat\bnu_t)=\min_{\pi\in\cP}\ \min_{\blambda\in\cC_\pi(\hat{\bpi}_t)}\sumk N_{a,t}\KL{\hat{\bnu}_{a,t}}{\blambda_a} > \beta(t,\delta)
   \end{align*}
   and recommends $\hat{\bpi}_t$ satisfies $\prob(\tau_\delta<\infty,\ \hat{\bpi}_{\tau_\delta}\notin\correctset)\le\delta$,} where
   \begin{align*}
       \beta(t,\delta) = 2(d+1)\sum_{a=1}^K \ln \left(4+\ln \left(N_{a,t}\right)\right)+ {(d+1)K}\,\mathcal{T}\left(\frac{\ln \left(1/\delta\right)}{{(d+1)K}}\right)
   \end{align*}
   and $\mathcal{T}$ is the function of Lemma~\ref{lemm:Kauffman martinagle stopping}, with $\mathcal{T}(x)=x+\bigO(\ln x)$.
\end{replemma}
\begin{proof}
{\textbf{Step 0: The candidate can be any history-dependent policy.} Step 2 below only uses that, at every round, the
candidate $\hat{\bpi}_t$ is a function of the history: if the candidate is not a correct answer, the true instance $\bnu$ belongs
to its alternative set, and the statistic is bounded by the self-normalised deviation of $\hat\bnu_t$ from $\bnu$, whatever the
candidate is. Hence $\delta$-correctness holds for the sticky answer $\bp_t$ of Definition~\ref{def:answer_rule}, for its
de-amortised variant, and for the practical answer update of Remark~\ref{rem:practical_answer}. It also holds if the
statistic is replaced by any lower bound on it, such as the certified lower bound of Appendix~\ref{app:complexity}, since this
only delays stopping. Finiteness of $\tau_\delta$ is a consequence of Lemma~\ref{lem:sample_complexity}, and is not needed for
correctness. We do not use the empirical safely optimal policy $\argmax_{\hat{\costmat}_t\bpi\leq0} \hat{\bmu}_t^{\top}\bpi$ as
candidate: it is a vertex of the empirical feasible polytope, and whenever a constraint is active at it,
$F(\bomega,\hat{\bpi}_t\mid\hat\bnu_t)=0$ for every $\bomega$ (Proposition~\ref{prop:interior_max}), so that the test would never
trigger.}

\textbf{Step 1: The statistic at a wrong candidate.} {Let $\bp\notin\correctset$. Then $\bnu$ lies in the domain and $\bp\notin\Pi(\bnu,\epsilon)$, so
$\bnu$ belongs to one of the feasible sets $\cC_\pi(\bp)$: either $(\costmat\bp)_j>0$ for some $j$, and $\bnu\in\cC_{(\mathrm{c},j)}(\bp)$,
or $\bmu^\top\bp<\bmu^\top\opt(\bnu)-\epsilon$, and $\bnu\in\cC_{(\mathrm{r},\opt(\bnu))}(\bp)$. Hence
$\mathrm{stat}_t(\bp)\le\sumk N_{a,t}\KL{\hat\bnu_{a,t}}{\bnu_a}$, whatever $\bp\notin\correctset$ is.}

\textbf{Step 2: Correctness of stopping threshold.} Let $G\defn\{\tau_{\delta} < \infty,\ \hat{\bpi}_{\tau_{\delta}} \notin \correctset\}$. On $G$, at $t=\tau_\delta$ we have $\mathrm{stat}_t>\beta(t,\delta)$ and $\hat\bpi_t\notin\correctset$, so Step 1 with $\bp=\hat\bpi_t$ gives
\begin{align}
    \prob(G)
    \le \prob\Big( \exists t \ge K :\sumk N_{a,t}\KL{\hat{\bnu}_{a,t}}{\bnu_a} > \beta(t,\delta)\Big)\,. \label{eq:stop_dev}
\end{align}
We whiten the observations. The $s$-th observation $X_{a,s}\in\reals^{d+1}$ of arm $a$ is distributed as $\cN(\bnu_a,\Sigma)$, so $Y_{a,s}\defn\Sigma^{-1/2}X_{a,s}\sim\cN(\Sigma^{-1/2}\bnu_a,\identity_{d+1})$. Let $\bar Y_{a,t}\defn\Sigma^{-1/2}\hat\bnu_{a,t}$ be the empirical mean of the $N_{a,t}$ whitened observations of arm $a$. Since the two Gaussians share the covariance $\Sigma$,
\begin{align*}
    \KL{\hat{\bnu}_{a,t}}{\bnu_a}
    = \frac12 \|\hat{\bnu}_{a,t} - \bnu_a\|_{\Sigma^{-1}}^2
    = \frac{1}{2}\|\bar Y_{a,t} - \Sigma^{-1/2}\bnu_a\|_2^2
    = \sum_{j=1}^{d+1}\frac{\bigl(\bar Y_{a,t,j} - (\Sigma^{-1/2}\bnu_a)_j\bigr)^2}{2}\,.
\end{align*}
Each summand is the divergence between two unit-variance Gaussians. The coordinates of $Y_{a,s}$ are independent, and the arms are independent, so the right-hand side of \eqref{eq:stop_dev} involves $(d+1)K$ independent unit-variance Gaussian streams, where stream $(a,j)$ has $N_{a,t}$ samples at round $t$. The streams of the same arm are sampled at the same rounds; this does not affect Lemma~\ref{lemm:Kauffman martinagle stopping}, whose proof only uses that the product of the per-stream mixture supermartingales is a supermartingale, which holds since the streams are independent given the sampling decisions. Lemma~\ref{lemm:Kauffman martinagle stopping} with $|S|=(d+1)K$ streams gives the threshold
$\sum_{a\in[K]}\sum_{j\in[d+1]}2\ln(4+\ln N_{a,t})+(d+1)K\mathcal{T}(\ln(1/\delta)/((d+1)K))=\beta(t,\delta)$, and therefore $\prob(G)\le\delta$.
\end{proof}

{\paragraph{Connection to sequential hypothesis testing and e-values.}} This stopping rule can be specialised to test feasibility of a linear optimisation problems with constraints over the observation distributions. In addition, we can use the stopping rule for linear bandits (Lemma~\ref{lemm:stopping_lin}) to test optimality of a regressor, while a part of it dictates the outcomes and the other part imposes a constraint. We find such examples in constrained regression literature~\citep{chen2018robust}.
{Finally, the threshold $\beta(t,\delta)$ is calibrated by the mixture martingales of~\citet{kaufmann2021mixture}, which are e-processes; the test therefore has an anytime-valid reading as a sequential test of constrained hypotheses, in the spirit of the e-classes of~\cite{clerico2024optimal}.} Recently, \cite{agrawal2025stopping} design power-one tests for hypothesis generated by a finite set of constraints. Our stopping rules can be used to generate two-sided sequential tests with multiple multivariate Gaussian and linear regression-generated hypothesis with linear constraints.

\begin{lemma}[Stopping with correctness in linear bandits]\label{lemm:stopping_lin}
Consider the linear bandit model of Appendix~\ref{app:lb_epsilon_lin} with arm set $\cX=\{\bx_1,\dots,\bx_K\}$. Let $V_t\defn\sum_{\bx\in\cX} N_{\bx,t}\bx\bx^\top$, let $(\hat\btheta_t,\hat\costmat_t)$ be the least-squares estimate, defined once $V_t\succ0$, and let the candidate $\bp_t$ be any function of the history up to round $t$. For $(\btheta',\costmat')$, write $\varepsilon_{\btheta}\defn\hat\btheta_t-\btheta'$ and $\varepsilon_{\costmat}\defn\hat\costmat_t-\costmat'$. Stopping at the first round $t$ with $V_t\succ0$ and $N_{\bx,t}\ge1$ for all $\bx\in\cX$ such that
\begin{align*}
    \mathrm{stat}_t\defn\min_{(\btheta',\costmat') \in \cl{\Lambda(\hat\bnu_t, \bp_t, \epsilon)}}\ \frac{\|\varepsilon_{\btheta}-\varepsilon_{\costmat}^\top\Sigma_c^{-1}\Sigma_{rc}\|_{V_t}^2}{2S}+\frac12\mathrm{tr}\big(\Sigma_c^{-1}\varepsilon_{\costmat}V_t\varepsilon_{\costmat}^\top\big) > \beta(t,\delta)\,,
\end{align*}
and recommending $\bp_t$ is $\delta$-correct, where $S= \sigma_r^2 - \Sigma_{rc}^\top\Sigma_c^{-1}\Sigma_{rc}$, the alternative set is that of Theorem~\ref{thm:lb_lin}, and $\beta(t,\delta) = 2(d+1)\sum_{\bx\in\cX} \ln \left(4+\ln \left(N_{\bx,t}\right)\right)+ (d+1)K\,\mathcal{T}\left(\frac{\ln \left(1/\delta\right)}{(d+1)K}\right)$.
\end{lemma}
\begin{proof}
For $\bnu'=(\btheta',\costmat')$, let $\bnu'_{\bx}\defn({\btheta'}^\top\bx,\costmat'\bx)\in\reals^{d+1}$ be the mean of arm $\bx$, and let $\hat\bnu_{\bx,t}$ be the mean of arm $\bx$ under $(\hat\btheta_t,\hat\costmat_t)$.

\textbf{Step 1: The statistic is a weighted divergence.} The mean difference of arm $\bx$ is $\hat\bnu_{\bx,t}-\bnu'_{\bx}=(\varepsilon_{\btheta}^\top\bx,\varepsilon_{\costmat}\bx)$. Decomposing the Gaussian divergence into the conditional law of the reward given the cost and the marginal law of the cost,
\begin{align*}
    \KL{\hat\bnu_{\bx,t}}{\bnu'_{\bx}}=\frac{\bigl(\varepsilon_{\btheta}^\top\bx-\Sigma_{rc}^\top\Sigma_c^{-1}\varepsilon_{\costmat}\bx\bigr)^2}{2S}+\frac12\,\bx^\top\varepsilon_{\costmat}^\top\Sigma_c^{-1}\varepsilon_{\costmat}\bx\,.
\end{align*}
Multiplying by $N_{\bx,t}$ and summing over $\bx\in\cX$ gives $\sum_{\bx}N_{\bx,t}\KL{\hat\bnu_{\bx,t}}{\bnu'_{\bx}}$ equal to the objective in $\mathrm{stat}_t$.

\textbf{Step 2: The statistic at a wrong candidate.} As in Step 1 of the proof of Lemma~\ref{lemm:stopping}, if $\bp\notin\correctset$, then $\bnu=(\btheta,\costmat)\in\Lambda(\hat\bnu_t,\bp,\epsilon)$, so that $\mathrm{stat}_t\le\sum_{\bx}N_{\bx,t}\KL{\hat\bnu_{\bx,t}}{\bnu_{\bx}}$.

\textbf{Step 3: Projection.} Let $\bar\bnu_{\bx,t}$ be the empirical mean of the observations of arm $\bx$. Equip $(\reals^{d+1})^{K}$ with the inner product $\langle u,v\rangle_N\defn\sum_{\bx}N_{\bx,t}u_{\bx}^\top\Sigma^{-1}v_{\bx}$. The least-squares estimate satisfies $[\hat\btheta_t,\hat\costmat_t^\top]^\top=\bigl(\sum_{\bx}N_{\bx,t}\bar\bnu_{\bx,t}\bx^\top\bigr)V_t^{-1}$, which is also the minimiser of $\|\bar\bnu_t-(M\bx)_{\bx}\|_N$ over the matrices $M\in\reals^{(d+1)\times\dlin}$, because the first-order condition of this minimisation does not depend on $\Sigma$. Hence $\hat\bnu_t$ is the $\langle\cdot,\cdot\rangle_N$-orthogonal projection of $\bar\bnu_t$ onto the subspace $\{(M\bx)_{\bx}\}$, which contains $\bnu$, and Pythagoras' theorem gives $\|\hat\bnu_t-\bnu\|_N\le\|\bar\bnu_t-\bnu\|_N$, i.e.
\begin{align*}
\sum_{\bx}N_{\bx,t}\KL{\hat\bnu_{\bx,t}}{\bnu_{\bx}}\le\sum_{\bx}N_{\bx,t}\KL{\bar\bnu_{\bx,t}}{\bnu_{\bx}}\,.
\end{align*}

\textbf{Step 4: Threshold.} The right-hand side is the deviation controlled in Step 2 of the proof of Lemma~\ref{lemm:stopping}, with the $K$ arms of $\cX$. Hence $\prob(\tau_\delta<\infty,\ \bp_{\tau_\delta}\notin\correctset)\le\prob(\exists t:\sum_{\bx}N_{\bx,t}\KL{\bar\bnu_{\bx,t}}{\bnu_{\bx}}>\beta(t,\delta))\le\delta$.
\end{proof}

\clearpage

\clearpage
\section{\MakeUppercase{Sample Complexity Analysis of} \framework}\label{app:sample_comp_FW}
We now prove the non-asymptotic sample complexity of \framework, from which Theorem~\ref{thm:asymp_opt}
follows. The proof assembles five ingredients: the stabilisation of the sticky answer
(Appendix~\ref{app:answer_selection}), the convergence of the Frank--Wolfe allocation
(Appendix~\ref{app:conv_FW}), the tracking guarantee (Appendix~\ref{app:tracking}), the concentration event
(Appendix~\ref{app:concentration}), and the stopping threshold (Appendix~\ref{app:stopping}). The structure
follows~\citet{wang2021fast} and~\citet{Degenne2019PureEW}.

\paragraph{Setting.} The bandit is unstructured with Gaussian reward-costs of known covariance
$\Sigma\succ0$, and Assumption~\ref{assmp:constraint_matrix_and_mean} holds. \framework{} runs with a grid $\Grid$
of mesh $\eta\in(0,\eta_0)$ (Lemma~\ref{lem:grid_approx}), the schedule $r_t=t^{-1/16}$, and the threshold
$\beta(t,\delta)$ of Lemma~\ref{lemm:stopping}. We write $\kapeta$, $\pbar$, $\Tstareta(\bnu,\epsilon)=\kapeta^{-1}$
and $k_\eta$ as in Appendix~\ref{app:answer_selection}, $s_0$ as in Equation~\eqref{eq:s0}, $C_{\cE}$ and
$\htundbar=\lceil T^{8/11}\rceil$ as in Lemma~\ref{lemm:concentration_event}, and $\varepsilon(t_a,t)$ as in
Lemma~\ref{lem:conv_FW} with $\Fstar(\pbar\mid\bnu)=\kapeta$. Finally,
\begin{align*}
    &\bar\beta(T,\delta)\defn2(d+1)K\ln(4+\ln T)+(d+1)K\,\mathcal{T}\Bigl(\frac{\ln(1/\delta)}{(d+1)K}\Bigr)\ \ge\ \beta(T,\delta)\,,
    \\
    &\varepsilon(T)\defn\varepsilon(\htundbar,T)+L_{\bnu}\varrho_T+\frac{2dD(K-1)}{T}\,.
\end{align*}

\begin{lemma}[Non-asymptotic sample complexity]\label{lem:sample_complexity}
Let $T_0$ be the smallest integer such that $\lfloor\underline{h}(T)/4\rfloor\ge\max\{s_0,t_{k_\eta}\}$ for every $T\ge T_0$, and
\begin{align*}
    T_1(\delta)\defn\max\Bigl\{T_0,\ \sup\bigl\{T\ge T_0:\ T\bigl(\kapeta-\varepsilon(T)\bigr)\le\bar\beta(T,\delta)\bigr\}\Bigr\}\,.
\end{align*}
Then $T_1(\delta)<\infty$, and the stopping time of \framework{} satisfies
\begin{align*}
    \expect[\tau_\delta]\ \le\ T_1(\delta)+1+C_{\cE}\,.
\end{align*}
\end{lemma}

\begin{proof}
\textbf{Step 1: The answer has settled.} Let $T\ge T_0$ and assume that $\Wev(T)$ holds. Let $s\in[\htundbar,T]$, and let $k$ be
such that $t_k\le s<t_{k+1}$. Then $t_k>s/2\ge\lfloor\htundbar/4\rfloor\ge t_{k_\eta}$, so $k\ge k_\eta$, and $\Cev{t_k}$ holds because
$t_k$ lies in the window $[\lfloor\htundbar/4\rfloor,T]$. Lemma~\ref{lem:sticky_stabilisation} gives $\bp_s=\pbar$. For the
de-amortised rule of Remark~\ref{rem:deamortised}, the answer in force at $s$ is computed from the data of round
$t_{k-1}>s/4\ge\lfloor\htundbar/4\rfloor$, and the same argument applies with $k-1\ge k_\eta$.

\textbf{Step 2: The allocation has converged.} Still on $\Wev(T)$, every round $s\in(\htundbar,T]$ satisfies the assumptions of
Lemma~\ref{lem:conv_FW} with $\bp=\pbar$ and $t_a=\htundbar\ge s_0$: $\Cev{s-1}$ holds since $s-1\ge\htundbar\ge\lfloor\htundbar/4\rfloor$,
and $\bp_{s-1}=\pbar$ by Step 1. Hence $\kapeta-F(\bomega_T,\pbar\mid\bnu)\le\varepsilon(\htundbar,T)$.

\textbf{Step 3: The statistic grows linearly.} By Step 1, the candidate at round $T$ is $\pbar$. By C-tracking
(Lemma~\ref{lemm:C-tracking}), the deficits $N_{a,T}-T\bomega_{a,T}$ lie in $[-(K-1),1]$ and sum to zero, so at most $K-1$ of them are
positive and $\|\hat\bomega_T-\bomega_T\|_1\le2(K-1)/T$. On $\Cev{T}$, $\hat\bnu_T$ is in the domain and
$\|\hat\bnu_T-\bnu\|_{\infty,\infty}\le\varrho_T$. Corollaries~\ref{corr:F_lipschitz} and~\ref{corr:F_instance_lipschitz} and Step 2 give
\begin{align}\label{eq:sc_stat}
    T\,F(\hat\bomega_T,\pbar\mid\hat\bnu_T)\ \ge\ T\bigl(F(\bomega_T,\pbar\mid\bnu)-dD\|\hat\bomega_T-\bomega_T\|_1-L_{\bnu}\varrho_T\bigr)\ \ge\ T\bigl(\kapeta-\varepsilon(T)\bigr)\,.
\end{align}

\textbf{Step 4: Taking expectations.} If $\tau_\delta>T$, the test of Lemma~\ref{lemm:stopping} has failed at round $T$, so the
left-hand side of Equation~\eqref{eq:sc_stat} is at most $\beta(T,\delta)\le\bar\beta(T,\delta)$. For $T>T_1(\delta)$, this contradicts
Equation~\eqref{eq:sc_stat}; hence $\{\tau_\delta>T\}\subseteq\Wev(T)^c$ for every $T>T_1(\delta)$, and
\begin{align*}
    \expect[\tau_\delta]=\sum_{T\ge0}\prob(\tau_\delta>T)\ \le\ T_1(\delta)+1+\sum_{T>T_1(\delta)}\prob\bigl(\Wev(T)^c\bigr)\ \le\ T_1(\delta)+1+C_{\cE}
\end{align*}
by Part 4 of Lemma~\ref{lemm:concentration_event}. Finally, $\varepsilon(T)\to0$ and $\bar\beta(T,\delta)=\bigO(\ln\ln T)$ as $T\to\infty$, while
$\kapeta>0$ (Lemma~\ref{lem:grid_approx}), so the set in the definition of $T_1(\delta)$ is bounded.
\end{proof}

\begin{reptheorem}{thm:asymp_opt}[Asymptotic $\eta$-Optimality]
{Let the bandit be unstructured with Gaussian reward-costs of known covariance, let
Assumption~\ref{assmp:constraint_matrix_and_mean} hold, and let $\eta\in(0,\eta_0)$. \framework{} with the sticky grid answer rule
of mesh $\eta$ is $\delta$-correct for every $\delta\in(0,1)$, and
\begin{align*}
    \limsup_{\delta\rightarrow0}\frac{\expect[\tau_\delta]}{\log(1/\delta)}\ \le\ \Tstareta(\bnu,\epsilon)\,,\qquad\text{where}\quad
    T^\star(\bnu,\epsilon)\le\Tstareta(\bnu,\epsilon)\xrightarrow[\eta\to0]{}T^\star(\bnu,\epsilon)\,.
\end{align*}
No uniqueness of the easiest answer is assumed.}
\end{reptheorem}

\begin{proof}
{\textit{Correctness.} By Lemma~\ref{lem:sample_complexity}, $\tau_\delta<\infty$ almost surely, and the recommendation is the
candidate $\bp_{\tau_\delta}$ that triggered the test; Lemma~\ref{lemm:stopping} gives
$\prob(\tau_\delta<\infty,\ \bp_{\tau_\delta}\notin\correctset)\le\delta$.

\textit{Rate.} Fix $\xi\in(0,\kapeta/2)$, and let $T_\xi$ be such that, for every $T\ge T_\xi$, $\varepsilon(T)\le\xi$ and
$2(d+1)K\ln(4+\ln T)\le\xi T$. Let $A_\delta\defn(d+1)K\mathcal{T}\bigl(\ln(1/\delta)/((d+1)K)\bigr)$. Every $T\ge\max\{T_0,T_\xi\}$ with
$T(\kapeta-\varepsilon(T))\le\bar\beta(T,\delta)$ satisfies $T(\kapeta-2\xi)\le A_\delta$. Hence
$T_1(\delta)\le\max\{T_0,T_\xi,A_\delta/(\kapeta-2\xi)\}$, where only the last term depends on $\delta$. Since
$\mathcal{T}(x)=x+\bigO(\ln x)$ as $x\to\infty$~\citep{kaufmann2021mixture}, $A_\delta/\ln(1/\delta)\to1$, and Lemma~\ref{lem:sample_complexity}
gives $\limsup_{\delta\to0}\expect[\tau_\delta]/\ln(1/\delta)\le(\kapeta-2\xi)^{-1}$. Letting $\xi\to0$ gives the bound $\kapeta^{-1}=\Tstareta(\bnu,\epsilon)$.
The comparison with $T^\star(\bnu,\epsilon)$ is Lemma~\ref{lem:grid_approx}.}
\end{proof}

\begin{remark}[What the guarantee does and does not say]\label{rem:eta_optimality}
Together with Theorem~\ref{thm:lb_unstructured}, Theorem~\ref{thm:asymp_opt} sandwiches the asymptotic sample complexity of
\framework{} between $T^\star(\bnu,\epsilon)$ and $\Tstareta(\bnu,\epsilon)$, and the gap closes as $\eta\to0$: \framework{} is
\emph{asymptotically $\eta$-optimal}. The grid is the price of handling a continuum of correct answers without assuming a
unique easiest answer; the same trade-off appears in~\citet{poiani2025pure}. Two quantities depend on the grid: the
$\delta$-independent burn-in $T_0$ grows as the gap $\gamma_\eta$ shrinks (through $k_\eta$), and a grid of mesh $\eta$ in $\ell_1$ has
$|\Grid|=\bigO((c/\eta)^{K-1})$ points for an absolute constant $c$, which is exponential in $K$ but independent of the number $d$ of
constraints. Neither affects the leading term $\Tstareta(\bnu,\epsilon)\log(1/\delta)$.
\end{remark}

\begin{remark}[Where the constraints enter]
The $d$ unknown constraints enter through the constants $R$, $D$ and $L_{\bnu}$ of Equation~\eqref{eq:gauss_constants}, which are
polynomial in $d$, through the dimension $d+1$ of the observations in $\bar\beta$ and in the concentration event, and through the
$d$ cost pieces of the sub-differential. None of them introduces an exponential dependence on $d$.
\end{remark}

\begin{remark}[Linear bandits]\label{rem:linear_extension}
The lower bound (Theorem~\ref{thm:lb_lin}) and the $\delta$-correctness of the stopping rule (Lemma~\ref{lemm:stopping_lin}) are proved
for linear bandits. For the sample complexity, the proof above goes through with the following replacements, which we do not
write out: the weighted norm $\|\cdot\|_{\bomega}$ of Appendix~\ref{app:grad&curv} becomes the norm induced by
$V_{\bomega}\otimes\Sigma^{-1}$, so that every piece is again a squared distance to a closed convex set and
Proposition~\ref{prop:grad_curv_fj} holds with the diameter of the predicted means; forced exploration is carried out on a
spanning set of arms, so that $\lambda_{\min}(V_{N_t})\gtrsim\sqrt t$; and the concentration event is defined with the
self-normalised norm $\|\hat\btheta_t-\btheta\|_{V_{N_t}}$, for which a tail bound with summable probabilities follows
from~\citet{abbasi2011improved}. We therefore state Theorem~\ref{thm:asymp_opt} for unstructured bandits only.
\end{remark}

\clearpage
\section{\MakeUppercase{Pseudocode of} \framework{} \MakeUppercase{for Linear Bandits}}\label{app:lin_algo}
\setlength{\textfloatsep}{10pt}
\begin{algorithm}[h!]
\caption{\framework~ - \textbf{P}ure explo\textbf{R}ation \textbf{U}nder u\textbf{N}known lin\textbf{E}ar constraints (Linear Bandits)\label{alg:prune_linear}}
\begin{algorithmic}[1]
\STATE \textbf{Input:} Confidence level $\delta\in(0,1)$, {grid $\Grid$ with order $\prec$, schedule $\{r_t\}_{t\ge1}$}
\STATE \textbf{Initialise:} Sample each arm once, so that $\bomega_K= (1/K, \ldots , 1/K)$, {$t\leftarrow K$, $\bp_K\leftarrow\min_\prec\Grid$}
\LOOP
\STATE {\textbf{Answer rule:} if $t=2^k$ for an integer $k\ge k_0$, update $\bp_t$ by Equation~\eqref{eq:answer_selection}; else $\bp_t\leftarrow\bp_{t-1}$}
\STATE {\textbf{Stopping rule:} if the statistic of Lemma~\ref{lemm:stopping_lin} at $\bp_t$ exceeds its threshold, \textbf{recommend} $\bp_t$ and stop}
\IF{$\sqrt{(t+1)/K}\in\mathbb{N}$ or $(\hat{\btheta}_t,\Hat{\costmat}_t) \notin (\cD_{\btheta},\cD_{\costmat})$}
\STATE \textbf{Forced Exploration:} {$\bx_{t+1} \leftarrow (1/K, \ldots , 1/K)$}
\ELSE
\STATE \textbf{$\blambda$-player:} Compute the confusing instances {of the pieces at $\bp_t$} (Appendix~\ref{app:lb_epsilon_lin})
\STATE \textbf{FW vertex:} {$\bx_{t+1}\in\argmax_{\bx\in\simplex}\min_{\bh\in H_F(\bomega_t,r_{t+1},\bp_t)}\langle\bx-\bomega_t,\bh\rangle$} (Equation~\eqref{eq:fw_update})
\ENDIF
\STATE {$\bomega_{t+1}\leftarrow\frac{t}{t+1}\bomega_t+\frac{1}{t+1}\bx_{t+1}$, and play $\bx_{A_{t+1}}$ with $A_{t+1}\in\argmin_{a} N_{a,t} - (t+1)\bomega_{a,t+1}$}
\STATE \textbf{Feedback and update:} observe $(R_{t+1},C_{t+1}) \in \reals^{d+1}$, {update the least-squares estimate (Equation~\eqref{eq:ridge} with zero regularisation once $V_t\succ0$)}, $t\leftarrow t+1$
\ENDLOOP
\end{algorithmic}
\end{algorithm}

The only change for linear bandits is that we additionally estimate the regression parameters $\btheta$ and $B$. We deploy a ridge regressor~\citep{tikhonov1977solutions} that uses the history of reward-cost observations across arms to estimate the parameters as
    \begin{align}\label{eq:ridge}
    \begin{pmatrix}
        \hat{\btheta}_{t} &\hat{B}_t^\top
    \end{pmatrix}
        =  \left(\lambda_{\rm reg} I_{\dlin} + \sum_{s=1}^{t} \bx_{A_s}\bx_{A_s}^\top\right)^{-1} \left(\sum_{s=1}^{t} \bx_{A_s} 
        \begin{pmatrix}
            R_s & C_s^\top
        \end{pmatrix}\right)\in\reals^{\dlin\times(d+1)}\,.
    \end{align}
Here, $\lambda_{\rm reg} \ge 0$ is the regularisation parameter. Once $V_t=\sum_{s\le t}\bx_{A_s}\bx_{A_s}^\top\succ0$, \framework{} uses $\lambda_{\rm reg}=0$, i.e.\ the least-squares estimate of Lemma~\ref{lemm:stopping_lin}.

\clearpage
\section{\MakeUppercase{Additional Experimental Results and Computational Resources}}\label{app:additional_exp}

\begin{figure}[h!]
    \centering
    \begin{minipage}{0.48\textwidth}
    \centering
        \includegraphics[width=0.9\textwidth]{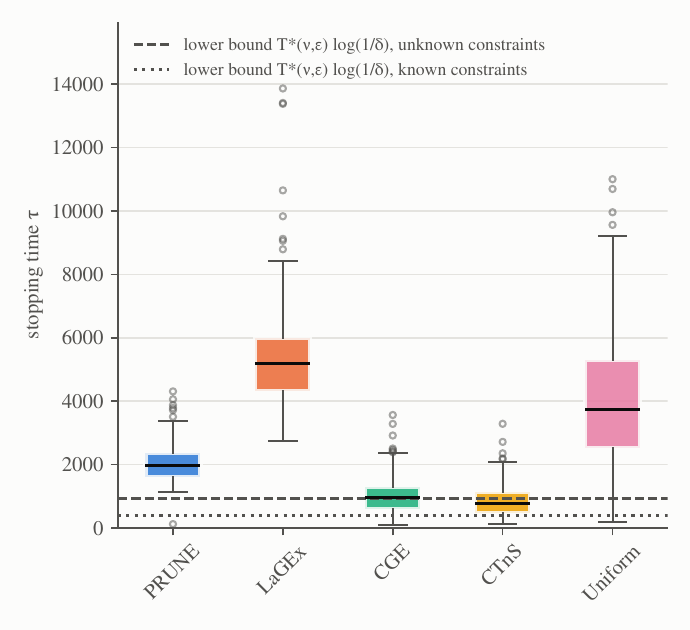}
    \end{minipage}\hfill
    \begin{minipage}{0.48\textwidth}
    \centering
        \includegraphics[width=0.9\textwidth]{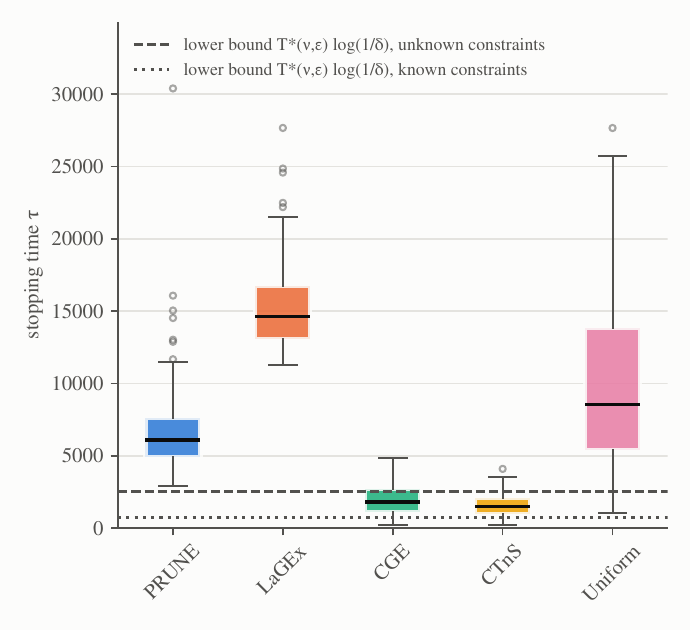}
    \end{minipage}
    \caption{Performance of \framework{} on simulated instances of \citet{carlsson2024pure}. \textbf{Left:} ``Easy'' instance; \textbf{Right:} ``Hard'' instance. We set $\epsilon = 0.05$, and confidence level $\delta=0.1$. Each experiment is averaged over {$200$} runs.}\label{fig:carlsson_instances}
\end{figure}

\textbf{Competing Algorithms.} We test \framework{}'s performance against the following baselines: 1. \textsc{LAGEX}: the best performing Lagrangian-relaxation based lower bound driven algorithm prescribed by \citet{das2024learning}. It solves the relaxed lower bound as a two player zero-sum game; 2. \textsc{CGE:} similar gamification-based lower bound driven algorithm for multiple known linear constraint proposed by~\citet{carlsson2024pure}; 3. \textsc{CTnS}: Track-and-Stop style lower bound driven algorithm for multiple known linear constraint proposed by~\citet{carlsson2024pure}; and finally 4. \textsc{Uniform}: that samples all the arms in a round robin fashion. To make the comparison fair, we have adapted all the baselines for $\epsilon$-optimal policy identification.

\subsection{More Simulated Instances}
We run additional experiments to validate efficiency of \framework{} on the two simulated bandit environments of~\citet[Fig.~3]{carlsson2024pure}. Both have $K=5$ arms and the two constraints $\bp_1+\bp_2\le0.5$ and $\bp_3+\bp_4\le0.5$, i.e.\ $\costmat\bp\le\mathbf{0}$ with
$\costmat = \begin{pmatrix}
    0.5 & 0.5 & -0.5 & -0.5 & -0.5\\
    -0.5 & -0.5 & 0.5 & 0.5 & -0.5
\end{pmatrix}$ (using $\sum_a\bp_a=1$). Rewards are $\cN(\bmu_a,1)$ and costs $\cN(\costmat_{\cdot,a},\identity_2)$, independent of each other ($\Sigma=\identity_3$).

\textit{1. Easy instance:} $\bmu = (1.0, 0.5, 0.4, 0.95, 0.8)$; the safely optimal policy is $\bp^\star=(\frac12,0,0,\frac12,0)$, with both constraints tight.

\textit{2. Hard instance:} $\bmu = (1.0, 0.5, 0.4, 0.4, 0.5)$; the safely optimal policy is $\bp^\star=(\frac12,0,0,0,\frac12)$, with the first constraint tight.

\textbf{Setting.} We use $\epsilon=0.05$, $\delta=0.1$, $200$ runs per algorithm on the same seeds, and the threshold $\log((1+\log t)/\delta)$. The known-constraint baselines \textsc{CTnS}, \textsc{CGE} and \textsc{Uniform} of~\citet{carlsson2024pure} ignore the cost observations. \framework{} returned a policy outside $\Pi(\bnu,\epsilon)$ in $1.0\%$ (Easy) and $1.5\%$ (Hard) of the runs, below $\delta=10\%$; \textsc{LAGEX} made no error.

\textbf{Observations.}We plot the comparison of sample complexities in Figure~\ref{fig:carlsson_instances}. Among the algorithms that learn the constraints, \framework{} needs $2.6\times$ (Easy) and $2.3\times$ (Hard) fewer samples on average than \textsc{LAGEX}. \framework{} is about as fast as the known-constraint \textsc{CTnS} ($2044$ vs $2101$ on Easy, $6601$ vs $5951$ on Hard) and faster than \textsc{CGE} and \textsc{Uniform}, although it also has to learn the constraints.

\subsection{Large Instance: The IMDB-50K Dataset}
\label{app:imdb}
 
Our real-data experiment reuses, verbatim, the movie-recommendation instance of \citet{carlsson2024pure}, so that our stopping times are directly comparable with theirs. The instance is derived from the IMDB-50K Movie Dataset. Since the exact numerical values are not tabulated in \citet{carlsson2024pure}, we reproduce them here from the authors' public implementation\footnote{\url{https://github.com/e-carlsson/constraint-pure-exploration}, files \texttt{IMDB/imdb\_env.py} and \texttt{ini\_imdb.py}.} for reproducibility.
 
\paragraph{Construction.} The dataset provides a $600 \times 2000$ matrix of simulated user ratings on a $1$--$5$ scale (600 users, 2000 movies) together with a binary movie-genre incidence matrix over $25$ genres. The arms are the first $K = 12$ movies of this pool.\footnote{The authors' code draws a random permutation of the 2000 columns with a fixed seed and then \emph{sorts} it, so the permutation is the identity and the selection reduces to the first twelve columns of \texttt{user\_reviews\_uncensored.csv}.} The mean reward $\bmu_a$ of arm $a$ is the empirical mean rating of movie $a$ across the 600 users, and $\sigma_a$ its empirical standard deviation; rewards are then sampled as $R_a \sim \mathcal
N(\bmu_a, \sigma_a^2)$. Costs are $\cN(\costmat_{\cdot,a},\identity_3)$, independent of the reward. \framework{}, \textsc{LAGEX} and the arm-based baselines assume a covariance shared by all arms; they use the largest standard deviation, $\max_a\sigma_a=1.324$, for the reward, which makes every arm sub-Gaussian with this variance proxy and keeps the stopping rule $\delta$-correct, at the price of conservativeness. The known-constraint baselines use the exact per-arm variances.
\begin{figure}[t!]
    \centering
    \begin{minipage}{0.48\textwidth}
    \centering
        \includegraphics[width=0.9\textwidth]{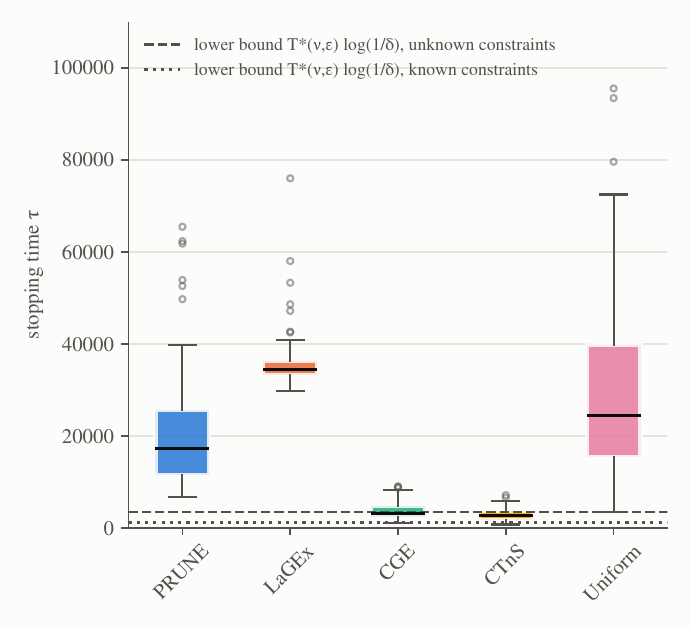}
    \end{minipage}\hfill
    \begin{minipage}{0.48\textwidth}
    \centering
        \includegraphics[width=0.9\textwidth]{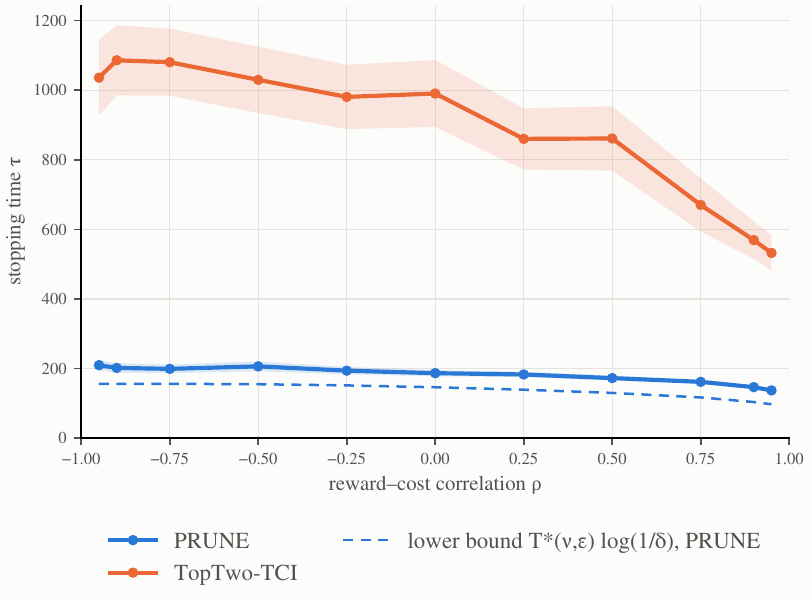}
    \end{minipage}
    \caption{Performance of \framework{}: \textbf{1. Left:} IMDB-50K dataset with $d=3$, $K=12$, $\epsilon=0.05$, and $\delta=0.1$; and \textbf{2. Right:} effect of reward-cost correlation on sample complexity of against \textsc{TopTwo-TCI} in ``Hard'' instance of \citet{lardy2025constrained} with $\eps=0.16$ and $\delta=0.01$. Each experiment is averaged over $100$ runs.   }\label{fig:rho_sweep_and_imdb}
\end{figure}
\paragraph{Mean rewards and genres.} Table~\ref{tab:imdb} lists the twelve arms. Genre tags are \textbf{A}~=~action, \textbf{D}~=~drama, \textbf{F}~=~family; a movie may carry several tags, and arms $6$, $10$ and $12$ carry none of the three constrained genres.
 
\begin{table}[h]
\centering
\small
\begin{tabular}{@{}rlccc c@{}}
\toprule
$a$ & Movie & $\bmu_a$ & $\sigma_a$ & Genres & $\bp^\star_a$ \\
\midrule
1  & The Net                       & 3.6717 & 1.2596 & \textbf{A},\,\textbf{D} & 0.3 \\
2  & Happily N'Ever After          & 2.9717 & 1.3065 & \textbf{F}     & 0.3 \\
3  & Tomorrowland                  & 2.9400 & 1.3099 & \textbf{A},\,\textbf{F} & 0.0 \\
4  & American Hero                 & 3.5200 & 1.3238 & \textbf{A},\,\textbf{D} & 0.0 \\
5  & Das Boot                      & 3.1783 & 1.2997 & \textbf{D}     & 0.4 \\
6  & Final Destination 3           & 2.0233 & 0.9314 & --    & 0.0 \\
7  & Licence to Kill               & 2.7883 & 1.2163 & \textbf{A}     & 0.0 \\
8  & The Hundred-Foot Journey      & 2.9667 & 1.3122 & \textbf{D}     & 0.0 \\
9  & The Matrix                    & 2.3733 & 1.1429 & \textbf{A}     & 0.0 \\
10 & Creature                      & 2.5317 & 1.1950 & --    & 0.0 \\
11 & The Basket                    & 2.5483 & 1.1902 & \textbf{D}     & 0.0 \\
12 & Star Trek: The Motion Picture & 2.5367 & 1.1536 & --    & 0.0 \\
\bottomrule
\end{tabular}
\caption{The $K=12$ arms of the IMDB-50K instance, with empirical mean ratings $\bmu_a$, empirical standard deviations $\sigma_a$, constrained-genre membership, and the safely optimal policy $\bp^\star$.}
\label{tab:imdb}
\end{table}
 
Compactly,
\begin{align*}
\bmu^\top = \big(& 3.6717,\; 2.9717,\; 2.9400,\; 3.5200,\; 3.1783,\; 2.0233,\\
                 & 2.7883,\; 2.9667,\; 2.3733,\; 2.5317,\; 2.5483,\; 2.5367 \big).
\end{align*}
 
\textbf{Constraints.} The specification of \citet{carlsson2024pure} requires a policy to place at most $0.3$ on action movies, at least $0.3$ on drama movies, and at least $0.3$ on family movies. In their inhomogeneous form $\costmat^{\mathrm{C}}\bp \le \bc$ this reads
\[
\big(\costmat^{\mathrm{C}}\big)^{\!\top} =
\begin{pmatrix}
 1 & -1 &  0 \\
 0 &  0 & -1 \\
 1 &  0 & -1 \\
 1 & -1 &  0 \\
 0 & -1 &  0 \\
 0 &  0 &  0 \\
 1 &  0 &  0 \\
 0 & -1 &  0 \\
 1 &  0 &  0 \\
 0 &  0 &  0 \\
 0 & -1 &  0 \\
 0 &  0 &  0
\end{pmatrix},
\qquad
\bc = \begin{pmatrix} 0.3 \\ -0.3 \\ -0.3\end{pmatrix},
\]
displayed transposed to fit the column: row $a$ of $(\costmat^{\mathrm{C}})^{\!\top}$ holds the coefficients of arm $a$ in the action, drama and family constraints respectively, with signs flipped on the two $\ge$ constraints.
 
Our formulation uses the homogeneous form $\costmat\bp \le \mathbf{0}$ of Section~\ref{sec:formulation}. Since $\mathbf{1}^\top\bp = 1$ for every $\bp \in \simplex$, the two are equivalent under $\costmat \defn \costmat^{\mathrm{C}} - \bc\,\mathbf{1}^\top$, giving
\begin{equation}
\label{eq:imdb-B}
\costmat^\top =
\begin{pmatrix}
 0.7 & -0.7 &  0.3 \\
-0.3 &  0.3 & -0.7 \\
 0.7 &  0.3 & -0.7 \\
 0.7 & -0.7 &  0.3 \\
-0.3 & -0.7 &  0.3 \\
-0.3 &  0.3 &  0.3 \\
 0.7 &  0.3 &  0.3 \\
-0.3 & -0.7 &  0.3 \\
 0.7 &  0.3 &  0.3 \\
-0.3 &  0.3 &  0.3 \\
-0.3 & -0.7 &  0.3 \\
-0.3 &  0.3 &  0.3
\end{pmatrix},
\end{equation}
so that $d = 3$ and $K = 12$. We rescale the rows of Equation~\eqref{eq:imdb-B} to unit $\ell_2$ norm to comply with Assumption~\ref{assmp:constraint_matrix_and_mean}; this is a reparametrisation of the same feasible set and leaves $\bp^\star$ unchanged.

\textbf{Observations.} Over $100$ runs, \framework{} stops after $20813$ samples on average (median $17313$), and it returned a policy outside $\Pi(\bnu,\epsilon)$ in $1\%$ of the runs. It needs $1.7\times$ fewer samples on average than \textsc{LAGEX} ($35883$), the other algorithm that learns the constraints, and $1.4\times$ fewer than \textsc{Uniform} ($29605$), which is given the constraints. The adaptive known-constraint baselines \textsc{CTnS} ($2866$) and \textsc{CGE} ($3740$) are $7.3\times$ and $5.6\times$ faster than \framework{}. On this instance with $d=3$ constraints, learning the constraints from noisy observations is thus the dominant cost.

\subsection{Effect of Reward-Cost Correlation}

\textbf{Instance.} We run this experiment on the same ``Hard'' instance of~\citep{lardy2025constrained} with $\epsilon=0.16$ in the moderate confidence regime $\delta=0.01$ (Section~\ref{sec:experiments}). 

\textbf{Observations.} We test \framework{}'s performance with varying values of reward-cost correlation in $(-1,1)$ against the best performing algorithm of~\citet{lardy2025constrained} i.e., \textsc{TopTwo-TCI} (Figure~\ref{fig:rho_sweep_and_imdb}). Both algorithms need fewer samples as $\rho$ increases, and the decrease is steeper for \textsc{TopTwo-TCI}. \framework{} needs $3.9$--$5.3\times$ fewer samples than \textsc{TopTwo-TCI} across the values of $\rho$ (e.g.\ $209.5$ vs $1036$ at $\rho=-0.95$, $186.7$ vs $990.6$ at $\rho=0$, and $137.1$ vs $532.4$ at $\rho=0.95$). Moreover, \textsc{TopTwo-TCI}, which returns a single arm, errs in $9$--$18\%$ of the runs, against at most $1\%$ for \framework{}. 

\subsection{Ablation for \framework{}'s Runtime on Number of Constraints}
\textbf{Instance.} We fix $K=10$ arms and increase the number of constraints from $d=1$ to $d=14$. The
instances are nested: the instance with $d$ constraints keeps the first $d$ rows of a fixed pool of $14$
constraints. The mean rewards are
\[
  \bmu = (1.000,\ 0.781,\ 0.741,\ 0.649,\ 0.587,\ 0.560,\ 0.442,\ 0.396,\ 0.356,\ 0.351),
\]
with $\bmu_1 = 1$ and $\bmu_2,\dots,\bmu_{10}$ drawn uniformly from $[0.3, 0.9]$ and sorted. The cost means
$C_{ja}$ of constraint $j$ and arm $a$ are drawn uniformly from $[0,1]$. For arm~1 they are drawn from
$[0.85,1]$, so that the reward-optimal arm is costly under every constraint. The thresholds are
$\bgamma_j = \frac{1}{K}\sum_{a} C_{ja} + 0.05$, and the constraint matrix is $B_{ja} = C_{ja} - \bgamma_j$. Hence
the uniform policy is strictly feasible, and the safely optimal policy $\bp^\star$ is a mixture. All draws use a
fixed seed. Reward and costs are jointly Gaussian with known covariance
$\Sigma = \mathrm{diag}(0.1,\, 0.09\,\mathbf{1}_d)$. As $d$ grows, the number of constraints active at $\bp^\star$
increases from $1$ to $7$ and the support of $\bp^\star$ from $2$ to $8$ arms (Table~\ref{tab:constraint-scaling}).

\begin{table}[h]
\centering
\caption{Structure of the instances: number of constraints active at $\bp^\star$ and size of the support of
$\bp^\star$.}
\label{tab:constraint-scaling}
\small
\begin{tabular}{l*{14}{c}}
\toprule
$d$ & 1 & 2 & 3 & 4 & 5 & 6 & 7 & 8 & 9 & 10 & 11 & 12 & 13 & 14 \\
\midrule
active constraints & 1 & 1 & 2 & 3 & 3 & 3 & 3 & 3 & 2 & 2 & 4 & 6 & 7 & 7 \\
$|\mathrm{supp}(\bp^\star)|$ & 2 & 2 & 3 & 4 & 4 & 4 & 4 & 4 & 3 & 3 & 5 & 7 & 8 & 8 \\
\bottomrule
\end{tabular}
\end{table}

\paragraph{Algorithm and parameters.}
\begin{itemize}
  \item  We run PRUNE with the minimisation over the witness policy $\bq$ solved by successive linear approximations.
    It uses $K+1$ starting points (the $K$ pure arms and the plug-in LP solution), at most $40$ iterations
    per start, and a line search over the step sizes $2^{-k}$, $k=0,\dots,9$. The $(d+1)$-dimensional
    non-negative dual QP of every witness is solved by a Cholesky factorisation followed by non-negative least
    squares, which is polynomial in $d$. No lazy updates are used.
  \item \textbf{Confidence and stopping.} $\epsilon = 0.05$, $\delta = 0.1$, and the heuristic threshold
    $\log\bigl((1+\log t)/\delta\bigr)$ in place of $\beta(t,\delta)$.
\end{itemize}

\paragraph{Measurement.} For every $d$ we run one episode of \framework{}: the $K$ initial pulls followed by $150$ rounds,
with a seed that depends on $d$. We report the wall-clock run time per round, averaged over the rounds of this
episode. A round includes the answer update, the Frank--Wolfe allocation step, C-tracking, the parameter update,
and the stopping test. All timings are single-threaded (Python3 with NumPy and SciPy) on an otherwise idle machine.

\begin{figure}[h!]
    \centering        \includegraphics[width=0.4\textwidth]{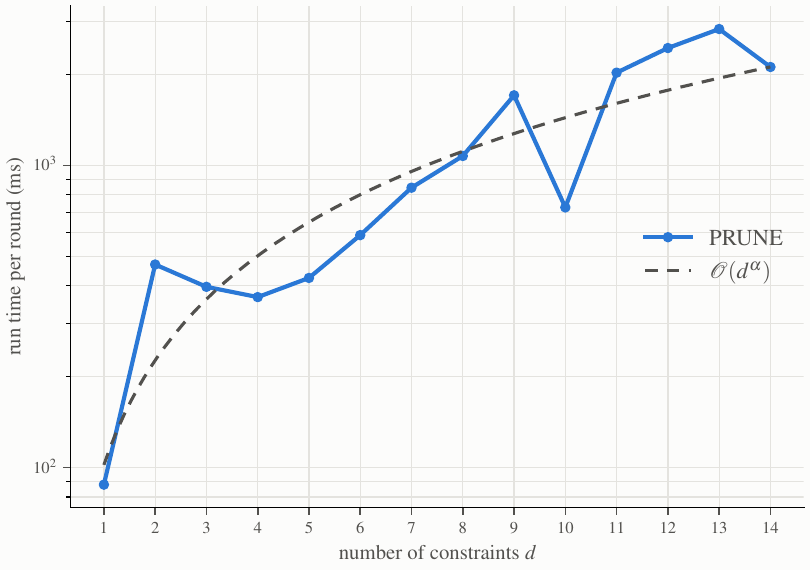}
    \caption{Effect of number of constraints $(d)$ on \framework{}'s runtime per round. $\alpha\approx 2$ for the fitted polynomial.}\label{fig:effect_of_d}
\end{figure}

\textbf{Observation.} Figure~\ref{fig:effect_of_d} shows that the run time per round of \framework{} grows polynomially in the number of constraints $d$ on these instances. {This is consistent with our complexity analysis, and contrasts with the exponential growth in $d$ expected by~\citet{lardy2025constrained}.}

\subsection{Computational Resources}

All experiments were run on a single commodity laptop: a 13th-generation Intel\textsuperscript{\textregistered}
Core\textsuperscript{\texttrademark} i7-1370P processor (14 cores, 6
performance and 8 efficiency, exposing 20 hardware threads) with
$32$\,GiB of RAM, running Ubuntu 22.04.5 LTS. No GPU was used at any stage;
the machine's integrated graphics played no role in computation, and
neither \framework{} nor any of the baselines requires hardware
acceleration. Every method we compare is CPU-bound, with the per-round
cost dominated by the linear programs of Equations~\eqref{eq:fw_update}
and~\eqref{eq:sop}; the independent runs used to produce
Table~\ref{tab:lardy}, Figure~\ref{fig:carlsson_instances} and the IMDB-50K results of
Appendix~\ref{app:imdb} are parallel across random seeds
and were distributed over the available threads. 
\clearpage
\section{\MakeUppercase{Computational Complexity of }\framework{}}\label{app:complexity}

We state the per-round cost of \framework{}(Algorithm~\ref{alg:prune}). Every step of a round is a closed-form update or a small
linear program, except the evaluation of the allocation objective
\begin{align*}
  F(\bomega,\bp) = \min\bigl\{F_1(\bomega,\bp),\, F_2(\bomega,\bp)\bigr\},
  \qquad
  F_1(\bomega,\bp) = \min_{\bq\in\simplex} g_{\bomega,\bp}(\bq),
\end{align*}

where $g_{\bomega,\bp}(\bq) \triangleq \min_{(\bmu',B')\in \mathrm{cl}(\Lambda^r(\bnu,\bp,\epsilon,\bq))}\sum_{a=1}^K \bomega_a
\mathrm{KL}\bigl(\bmu_a,B_a \,\|\, \bmu'_a,B'_a\bigr)$ and $F_2(\bomega,\bp)=\min_{j\in[d]} f_j(\bomega,\bp)$ is the cost
branch. The cost of \framework{} is therefore governed by the cost of one evaluation of $F$,
which we analyse first. Throughout, $m \triangleq d+1$ and $s \triangleq \min\{K, d+1\}$.

\textbf{Per-round operations}

A round $t$ of \framework{} performs the following operations.
\begin{enumerate}
  \item \textbf{Statistics update.} One running mean of the observed $(R_t, C_t)\in\mathbb{R}^{d+1}$:
        $\mathcal O(d)$.
  \item \textbf{Answer update.} {Only at the rounds $t_k=2^k$; see the paragraph \emph{Cost of the sticky answer rule} below
        for the rule of Definition~\ref{def:answer_rule}, and the paragraph \emph{Practical answer update} for the variant
        used in the experiments.}
  \item \textbf{Sub-differential set.} The sub-differential set $H_F(\bomega_t, r_{t+1}, \bp_t\mid\hat\bnu_t)$ of Equation~\eqref{eq:subdiff_defn} is the
        closed convex hull of the gradients $\nabla_{\bomega} f_\pi(\bomega_t,\bp_t\mid\hat\bnu_t)$ of the pieces whose value is within
        $r_{t+1}$ of $F$. By Proposition~\ref{prop:concave_danskin} each gradient is the vector of per-arm divergences at the corresponding
        confusing instance, which is available in closed form from the dual multipliers of that piece: $\mathcal O(K + d^2)$ per piece.
  \item \textbf{Frank--Wolfe step.} Equation~\eqref{eq:fw_update} asks for
        $\bx_{t+1} \in \argmax_{\bx\in\simplex} \min_{\bh\in H_F} \langle \bx-\bomega_t, \bh\rangle$. When a single piece
        is active this is the coordinate maximum of its gradient, $\mathcal O(K)$. In general it is the value of a matrix
        game between the simplex and the $|H_F|$ active gradients, i.e.\ a linear program with $K+1$ variables and
        $|H_F|$ constraints.
  \item \textbf{C-tracking and forced exploration.} {$\argmin_a N_{a,t}-(t+1)\bomega_{a,t+1}$}: $\mathcal O(K)$.
  \item \textbf{Stopping rule.} The GLR statistic of Lemma~\ref{lemm:stopping} equals $t\,F(N_t/t, \bp_t)$, i.e.\ one more
        evaluation of $F$. It needs to be computed only when $t\,F(\omega_t,p_t)$ is of the order of the threshold
        $\beta(t,\delta)$ (we use $t\,F(\bomega_t,\bp_t)\ge \beta(t,\delta)/2$). Skipping the test in the other rounds
        can only delay stopping, so $\delta$-correctness is unaffected.
\end{enumerate}

\textbf{Evaluation oracle.} The analysis of Appendices~\ref{app:answer_selection}--\ref{app:sample_comp_FW} assumes, as is standard for
Track-and-Stop-type algorithms, that for given $(\bomega,\bp,\hat\bnu)$ the value $F(\bomega,\bp\mid\hat\bnu)$, a minimising piece, and the
gradients of the $r$-active pieces are computed exactly. Every step below is exact except the minimisation over the confusing
policy $\bq$ in the reward branch, which is non-convex and which the implementation solves by a local search (paragraph
\emph{Minimisation over the policy $\bq$}). An inexact $\bq$-search can only \emph{over}-estimate $F$; to keep
$\delta$-correctness unconditional, the stopping test can use the certified lower bound on $F_1$ given by weak LP duality at the
returned dual multipliers, since a lower bound on the statistic only delays stopping (Lemma~\ref{lemm:stopping}).

\textbf{Cost of the sticky answer rule.} At the update $k$, Definition~\ref{def:answer_rule} needs, for each of the $|\Grid|$ grid
answers $\bg$, a $\zeta_k$-accurate value of $\Fstar(\bg\mid\hat\bnu_{t_k})=\max_{\bomega\in\simplex}F(\bomega,\bg\mid\hat\bnu_{t_k})$, with
$\zeta_k=1/k$. This is the maximisation of a concave function (Proposition~\ref{prop:concave_danskin}). At an interior $\bomega$, the
gradient of a minimising piece is a supergradient of $F(\cdot,\bg\mid\hat\bnu_{t_k})$, with sup-norm at most $dD$
(Proposition~\ref{prop:grad_curv_fj}). Entropic mirror ascent, whose iterates stay in $\sint$, therefore returns after
$n(\zeta)\defn\lceil2(dD)^2\ln K/\zeta^2\rceil$ iterations an averaged allocation $\bar\bomega$ with
$\Fstar(\bg\mid\hat\bnu)-\zeta\le F(\bar\bomega,\bg\mid\hat\bnu)\le\Fstar(\bg\mid\hat\bnu)$~\citep[Section 4.2]{bubeck2015convex}, and
$\hat\kappa_k(\bg)\defn F(\bar\bomega,\bg\mid\hat\bnu)$ has the accuracy required by Definition~\ref{def:answer_rule}. An update thus costs
$|\Grid|\,n(\zeta_k)=\bigO(|\Grid|\,d^2D^2k^2\ln K)$ evaluations of $F$ with one supergradient each, and up to round $T$ there are
at most $\log_2T$ updates, i.e.\ $\bigO(|\Grid|\,d^2D^2\ln K\,(\log_2T)^3)$ evaluations in total, or $o(1)$ evaluations per round
on average. With the de-amortised rule of Remark~\ref{rem:deamortised}, the evaluations of update $k$ are spread over the $2^k$
rounds of $[t_k,t_{k+1})$, so that round $t$ performs $\bigO(|\Grid|\,d^2D^2\ln K\,(\log_2t)^2/t)$ of them, which is at most a
constant that depends on the grid only. The grid size $|\Grid|=\bigO((c/\eta)^{K-1})$ is exponential in $K$ and independent of $d$
(Remark~\ref{rem:eta_optimality}).

\textbf{Practical answer update.} The experiments of Section~\ref{sec:experiments} and Appendix~\ref{app:additional_exp} replace the
grid rule by a warm-started local update at every round: the candidate answer $\bp_t\in\Pi(\hat\bnu_t,\epsilon)$ is improved by one
trust-region step of sequential linear programming on the quasi-concave map $\bp\mapsto F(\bomega_t,\bp\mid\hat\bnu_t)$
(Proposition~\ref{prop:quasiconcave_p}), and the step is accepted only if it increases $F$. A step evaluates $F(\bomega_t,\bp_t)$
together with its pieces, solves a linear program with $K+1$ variables and one constraint per active piece, and evaluates $F$
once more at the trial point. If $\bp_t$ leaves $\Pi(\hat\bnu_t,\epsilon)^\circ$, where $F(\cdot,\bp_t)=0$
(Proposition~\ref{prop:interior_max}), it is re-initialised by one linear program of size $(K+1)\times(d+1)$. This update is
$\delta$-correct (Lemma~\ref{lemm:stopping}), but Theorem~\ref{thm:asymp_opt} is proved for the sticky grid rule.

\textbf{Cost of one evaluation of $F(\bomega,\bp)$.} We count the operations for the closed forms of Appendix~\ref{app:Gaussian_lb_unstructured}, which give the inner minima when the minimising alternatives lie in the domain; otherwise, the domain constraints are added to the inner quadratic programs. One evaluation has the following components.

\paragraph{Cost branch.} For $\bp$ with $(\costmat\bp)_j\le0$ and an unrestricted domain, $f_j(\bomega,\bp) = (\costmat\bp)_j^2 / \bigl(2(\Sigma_c)_{jj}\|\bp\|^2_{W^{-1}}\bigr)$
with $W=\mathrm{diag}(\bomega)$ (Appendix~\ref{app:Gaussian_lb_unstructured}), so $F_2$ and the $d$ cost-branch gradients cost $\mathcal O(Kd)$.

\paragraph{Reward branch for a fixed confusing policy $\bq$.} For fixed $\bq$, $g_{\bomega,\bp}(\bq)$ is a convex quadratic program
in $(\bmu',\costmat')$ with $d+1$ linear constraints. Its dual has $m=d+1$ non-negative variables,
\[
  g_{\bomega,\bp}(\bq) = \max_{\eta\in\mathbb{R}_{\ge 0}^{m}} \;\eta^\top b(\bq) - \tfrac12\,\eta^\top M(\bq)\,\eta,
  \qquad
  b(\bq) = \begin{pmatrix} \epsilon - \bmu^\top(\bq-\bp) \\ Bq \end{pmatrix},
\]
\[
  M(\bq) = \begin{pmatrix}
     \sigma_r^2\,\|\bq-\bp\|_{W^{-1}}^2 & -\langle \bq-\bp, \bq\rangle_{W^{-1}}\,\Sigma_{rc}^\top \\
     -\langle \bq-\bp, \bq\rangle_{W^{-1}}\,\Sigma_{rc} & \|\bq\|_{W^{-1}}^2\,\Sigma_c
  \end{pmatrix},
\]
where $\langle x,y\rangle_{W^{-1}} = \sum_a x_a y_a/\omega_a$. Only three weighted inner products depend on $\bq$,
so forming $b(\bq)$ and $M(\bq)$ costs $\mathcal O(Kd)$. The dual is a non-negative quadratic program in dimension $m$. We
solve it exactly by enumerating its $2^m-1$ active sets, each requiring one linear solve of size at most $m$.
This exact enumeration costs $\mathcal O(2^{m} m^3)$, which is cheap for the small $d$ of practice. An interior-point method solves the same problem to any fixed accuracy in $\bigO(m^4)$ operations, and an active-set method such as non-negative least squares (Lawson--Hanson) is exact and efficient in practice.

Given the optimal $\eta^\star$, the confusing instance and the per-arm divergences, i.e.\
the gradient in $\bomega$, follow in $\mathcal O(K+d^2)$.

\paragraph{Minimisation over the policy $\bq$.} The map $\bq\mapsto g_{\bomega,\bp}(\bq)$ is not convex, so
$F_1$ is a non-convex minimisation over $\simplex$. \framework{} solves it by successive linear approximations that takes $\bigO(K)$ step.

\textbf{Per-round Complexity of \framework{}.} Hence, {excluding the answer rule, whose cost is given above, and counting the
$\bq$-search as $\bigO(K)$ evaluations of the reward branch,} one round of \framework{} costs $\bigO\left( K^2d + Kd^4\right)$.

\subsection{Linear bandits}
\label{app:complexity:linear}

In linear bandits a policy $\bq$ acts through $X\bq\in\mathbb{R}^{\dlin}$, and the weighted norms
$\|\cdot\|_{W^{-1}}$ of the unstructured case are replaced by $\|X\cdot\|_{V(\bomega)^{-1}}$ with
$V(\bomega)=\sum_a\bomega_a \bx_a \bx_a^\top$. One evaluation of $F$ therefore costs:
\begin{itemize}
  \item forming and inverting $V(\bomega)$ once: $O(K\dlin^2 + \dlin^3)$;
  \item for each policy $\bq$: computing $X\bq$ and $X(\bq-\bp)$ in $\bigO(Kd_{\mathrm{lin}})$, the three quadratic forms in
        $V(\bomega)^{-1}$ in $\bigO(\dlin^2)$, the vector $b(\bq)$ in $\bigO(d\,\dlin)$, and the
        $m$-dimensional dual in $\bigO(m^4)$;
  \item the cost branch, in closed form: $\bigO(Kd_{\mathrm{lin}} + \dlin^2 + d\,\dlin)$.
\end{itemize}
Hence the overall per-round complexity of \framework{} for linear bandit is given by-- $\bigO\left( K^2\dlin^2 + K\dlin^3 +Kd^4 + Kd\dlin\right)$.

The ridge estimates of Equation~\eqref{eq:ridge} are updated with the Sherman--Morrison formula, in
$\bigO(\dlin^2)$ for the inverse Gram matrix and $\bigO(d\,\dlin^2)$ for $(\hat{\btheta}_t,\hat B_t)$.
The stopping rule of Lemma~\ref{lemm:stopping_lin} is one evaluation with $V(\bomega)$ replaced by $V_t$. The remaining operations
are as in the unstructured case. 
\clearpage
\section{\MakeUppercase{Auxiliary Definitions and Results}}
\label{app:aux}

\begin{theorem}[Berge's Maximum Theorem]
\label{thm:berge}
Let $\cU$ and $\cV$ be topological spaces, $f: \cU \times \cV \rightarrow \reals$ be continuous, and $C: \cU \rightrightarrows \cV$ be a continuous correspondence with non-empty compact values. Then $f^\ast(u) = \max_{v \in C(u)} f(u,v)$ is continuous, and $C^\ast(u) = \{v \in C(u) : f^\ast(u) = f(u,v)\}$ is upper hemicontinuous with non-empty compact values~\citep{berge1963topological}. The same holds for minimisation.
\end{theorem}

\begin{lemma}[\cite{ossb}]\label{lemm:differential_existence}
    Let $\mathbb{X}$ be a metric space and $Y$ be a nonempty open subset of $\mathbb{R}^{K}$. Let $u:\mathbb{X}\times Y \rightarrow \mathbb{R}$ be such that $\frac{\partial u}{\partial y}$ exists and is continuous on $\mathbb{X}\times Y$. For each $y\in Y$, let $x^{\star}(y)$ minimise $u(x,y)$ over $x\in\mathbb{X}$. Set
    \begin{align*}
        v(y) = u(x^{\star}(y),y).
    \end{align*}
    Assume that $x^{\star}: Y \rightarrow \mathbb{X}$ is a continuous function. Then $v$ is continuously differentiable and 
 \begin{align*}
     \frac{d}{dy}v(y) = \frac{\partial u}{\partial y}(x^{\star}(y),y).
 \end{align*}\end{lemma}

\begin{fact}[$\inf$ and $\min$ over Union of Sets]\label{fact:inf_over_union}
    Let us consider an ordered universe $S$ and a set $A \subset S$ which is union of $|I|$ sets, i.e. $A = \cup_{i \in I} A_i$ and $A_i \subset S$. If the following statements are true:
    \begin{enumerate}
        \item $a \triangleq \inf A$ exists, and 
        \item $a_i \triangleq \inf A_i$ exists for each $i \in I$,
    \end{enumerate}
    they imply that $a= \inf \{a_i : i \in I\}$. The same holds true for $\min$.
\end{fact}

\begin{lemma}[Theorem 9 in \citep{kaufmann2021mixture}]\label{lemm:Kauffman martinagle stopping}
    Let $\delta>0$, let $\bnu$ be a bandit model whose arms are independent unit-variance Gaussian distributions with means $\bmu$, and let $S \subseteq[K]$. Then, with $d_{KL}(x,y)\defn(x-y)^2/2$ and $\hat\bmu_{a,t}$ the empirical mean of arm $a$,
$$
\mathbb{P}_\nu\left[\exists t \in \mathbb{N}: \sum_{a \in S} {N}_{a,t} d_{K L}\left(\hat\bmu_{a,t}, \bmu_a\right) \geq \sum_{a \in S} 2 \ln \left(4+\ln \left({N}_{a,t}\right)\right)+|S| \mathcal{T}\left(\frac{\ln \left(\frac{1}{\delta}\right)}{|S|}\right)\right] \leq \delta\,.
$$
Here, $\mathcal{T}: \mathbb{R}^{+} \rightarrow \mathbb{R}^{+}$is such that $\mathcal{T}(x)=2 \tilde{h}_{3 / 2}\left(\frac{h^{-1}(1+x)+\ln \left(\frac{\pi^2}{3}\right)}{2}\right)$ with
\begin{align*}
\forall u \geq 1, \quad h(u) & =u-\ln (u) \\
\forall z \in[1, e], \forall x \geq 0, \quad \tilde{h}_z(x) & = \begin{cases}\exp \left(\frac{1}{h^{-1}(x)}\right) h^{-1}(x) & \text { if } x \geq h^{-1}\left(\frac{1}{\ln (z)}\right) \\
z(x-\ln (\ln (z))) & \text { else }\end{cases} \,.
\end{align*}
\end{lemma}

\begin{definition}\label{defn:curvature_const}
    The curvature constant of a concave differentiable function $\psi(\cdot): \mathcal{K} \rightarrow \real$ with respect to a compact set $\mathcal{K}$ is defined as:
    \begin{align*}
        C_{\psi}(\mathcal{K}) \defn \sup_{\substack{\bx,\bz\in\mathcal{K}\\\alpha\in(0,1]\\\by = \bx+\alpha(\bz-\bx)}} \frac{2}{\alpha^2}\left[ \psi(\bx)-\psi(\by) + \langle \by-\bx,\nabla\psi(\bx)\rangle \right]
    \end{align*}
\end{definition}

\clearpage
\end{document}